\documentclass[12pt]{article}

\usepackage[margin=1in]{geometry}

\usepackage{setspace}

\usepackage{graphicx}

\usepackage{enumitem}

\usepackage{microtype}
\usepackage{subfigure}
\usepackage{booktabs}
\usepackage{comment}
\usepackage{wrapfig}
\usepackage{arydshln}
\usepackage{enumitem}
\usepackage{multirow}
\usepackage{url}
\usepackage{natbib}
\usepackage{authblk}

\RequirePackage[colorlinks,citecolor=blue,linkcolor=blue,urlcolor=blue,pagebackref]{hyperref}

\usepackage{amsmath}
\usepackage{amssymb}
\usepackage{mathtools}
\usepackage{amsfonts}
\usepackage{bm}
\usepackage{bbm}

\usepackage{algorithm}
\usepackage{algorithmic}

\def\1{\bm{1}}

\def\eps{{\epsilon}}

\DeclareMathAlphabet{\mathsfit}{\encodingdefault}{\sfdefault}{m}{sl}
\SetMathAlphabet{\mathsfit}{bold}{\encodingdefault}{\sfdefault}{bx}{n}

\newcommand{\E}{\mathbb{E}}

\newcommand{\R}{\mathbb{R}}

\newcommand{\KL}{D_{\mathrm{KL}}}
\newcommand{\Var}{\mathrm{Var}}

\DeclareMathOperator*{\argmin}{arg\,min}

\newcommand{\p}[1]{\left(#1\right)}
\newcommand{\sqb}[1]{\left[#1\right]}
\newcommand{\cb}[1]{\left\{#1\right\}}

\newcommand{\bigp}[1]{\big(#1\big)}

\newcommand{\abs}[1]{\left|#1\right|}

\newcommand{\norm}[1]{\left\|#1\right\|}

\newcommand{\Pp}{\mathbb P}
\newcommand{\G}{\mathbb G_n}
\newcommand{\Pn}{\mathbb P_n}

\newcommand{\op}{\mathrm{op}}

\newcommand{\supp}{\mathrm{supp}}
\newcommand{\sgn}{\mathrm{sgn}}
\newcommand{\cC}{\mathcal C}
\newcommand{\cF}{\mathcal F}
\newcommand{\cP}{\mathcal P}
\newcommand{\cT}{\mathcal T}
\newcommand{\cX}{\mathcal X}
\newcommand{\cS}{\mathcal S}

\newcommand{\cG}{\mathcal G}
\newcommand{\cI}{\mathcal I}
\newcommand{\cB}{\mathcal B}

\newcommand{\inner}[2]{\left\langle #1,#2\right\rangle}

\newcommand{\wh}{\widehat}
\newcommand{\wt}{\widetilde}

\usepackage{amsthm}

\theoremstyle{plain}

\newtheorem{theorem}{Theorem}[section]
\newtheorem{lemma}[theorem]{Lemma}

\newtheorem{corollary}[theorem]{Corollary}
\newtheorem{proposition}[theorem]{Proposition}

\newtheorem{definition}{Definition}[section]
\newtheorem{assumption}{Assumption}[section]

\newtheorem*{remark}{Remark}

\usepackage[textsize=tiny]{todonotes}
\usepackage{multirow}
\usepackage{wrapfig}
\usepackage{subfigure}

\usepackage{xcolor}
\newcount\Comments  
\newcommand{\kibitz}[2]{\ifnum\Comments=1\textcolor{#1}{#2}\fi}

\usepackage{listings}

\usepackage{tabularx}

\usepackage[capitalize,noabbrev]{cleveref}

\allowdisplaybreaks

\title{Minimax-Optimal Estimation and Debiased Inference for Sparse Neural Network Regression}

\author{Masahiro Kato\thanks{Email: \texttt{mkato-csecon@g.ecc.u-tokyo.ac.jp}}$\,$}

\affil{The University of Tokyo}

\date{\today}

\begin{document}

\maketitle

\begin{abstract}
This study considers nonparametric regression with neural networks. We model the regression function by sparse neural networks; that is, a small number of the weights and biases are nonzero, while the number of parameters may exceed the sample size. For neural networks trained with an $\ell_1$ penalty, we first show that the estimated regression function attains the minimax rate for the squared estimation error, up to logarithmic factors, when the regression function is a composition of functions in Besov spaces. Then, for a penalized estimator near a sparse parameter whose neural network approximates the regression function, we apply the debiased Lasso, where the derivatives of the neural network with respect to its parameters play the role of the basis functions in series regression, and show the pointwise and uniform rates of convergence of the debiased estimator. Finally, we show that the debiased estimator is asymptotically normal at each point and is approximated by a Gaussian process over a compact set of covariate values, which yields pointwise confidence intervals and uniform confidence bands for the regression function.
\end{abstract}


\section{Introduction}
Neural networks have become standard tools for nonparametric regression. For example, we fit a feedforward neural network to observations and use the fitted neural network as an estimate of the regression function. The characteristics of nonparametric regression with neural networks lie in data adaptivity; that is, while series or sieve regression uses fixed basis functions to approximate the regression function, neural networks learn the basis functions themselves from data.

Thanks to this property, it is known that neural networks theoretically attain better estimation error rates in several cases. For example, estimators based on deep neural networks with a small number of nonzero weights attain the minimax rate over compositional function classes up to logarithmic factors \citep{SchmidtHieber2020nonparametric,SchmidtHieber2024correctionto,Ohn2022nonconvexsparse}.

These studies bound the $L_2$ risk. In contrast, results on the uniform convergence of the estimated regression function and on inference for it are limited. For series estimators with a fixed basis, the existing asymptotic theory gives such results, including rates of convergence in the $L_2$ norm and in the sup norm, pointwise asymptotic normality, strong approximation of the estimated function, and uniform confidence bands for the function and its linear functionals \citep{Belloni2015somenew}. This study develops these results for a sparse neural network. For the pointwise and uniform results, we treat the first-order expansion of the neural network in its parameters as a series regression whose basis functions are the derivatives of the neural network with respect to its parameters.

\subsection{Contribution}
\label{sec:contribution}
In this study, we consider nonparametric regression with sparse neural networks, in which the regression function is approximated by a neural network with only a small number of nonzero weights and biases. We train the neural network with an $\ell_1$ penalty. Our contributions are as follows.
\begin{itemize}
\item When the regression function is a composition of functions in Besov spaces, a global minimizer of the penalized least squares objective over a neural network constructed for this class attains the minimax rate for the squared estimation error up to logarithmic factors (Theorem~\ref{thm:besov-global-penalty}).
\item For a penalized estimator, we apply the debiased Lasso and derive the linearization of the debiased estimator, its pointwise rate of convergence and its asymptotic normality (Theorem~\ref{thm:bahadur} and Corollary~\ref{cor:function-pointwise}).
\item We derive the uniform rate of convergence of the debiased estimator and a Gaussian process approximation to its estimation error over a compact set of covariate values (Theorems~\ref{thm:uniform-rate} and~\ref{thm:process-approximation}).
\item The Gaussian process approximation gives uniform confidence bands for the regression function by a multiplier bootstrap (Theorems~\ref{thm:multiplier-process} and~\ref{thm:uniform-band}). For linear functionals such as partial derivatives and weighted average derivatives, we give the pointwise results and simultaneous confidence intervals over finite families (Corollary~\ref{cor:functional-pointwise} and Theorem~\ref{thm:functional-band}).
\end{itemize}

First, as mentioned above, we start from approximating the regression function $f_0$ by feedforward neural networks $f_\theta$ parameterized by $\theta$. Under the sparsity assumption, we train the neural networks by using empirical risk minimization with the $\ell_1$ penalty (Lasso) and show its minimax optimal rate of convergence, following the arguments in \citet{SchmidtHieber2020nonparametric}. 
For the minimax rate, we construct a neural network for the compositional class and show that a global minimizer of the penalized least squares objective over this neural network attains the rate $n^{-2\beta_*/(2\beta_*+t_*)}$ for the squared estimation error up to logarithmic factors, where $\beta_*$ and $t_*$ are the effective smoothness and dimension defined in Section~\ref{sec:function-class}. This is the minimax rate under the conditions of Theorem~\ref{thm:besov-global-penalty}. \citet{SchmidtHieber2020nonparametric} and \citet{Ohn2022nonconvexsparse} obtain the minimax rate up to logarithmic factors for compositions of H\"older functions, the former by least squares under a constraint on the number of nonzero weights and biases and the latter with a nonconvex penalty. Our result differs from theirs in that the components of the composition belong to Besov spaces, which allow the smoothness of a component to vary over its domain, and in that the penalty is the $\ell_1$ norm of the weights and biases.

Next, we consider obtaining an asymptotically normal estimator of the regression function from the estimate. For that purpose, we apply the debiased Lasso and correct the first-order bias caused by the $\ell_1$ penalty. For the pointwise and uniform results, we expand the debiased estimator of $f_0(x)$ around a sparse parameter whose neural network approximates $f_0$. At a fixed $x$, the leading term is the sample average of the influence function centered at its mean, and we denote its standard deviation by $v_x/\sqrt n$. The other two terms are the remainder of the linearization and the approximation bias that remains after the population counterpart of the debiasing step. When both are negligible relative to $v_x/\sqrt n$, the influence function satisfies a Lindeberg condition, and $v_x$ is estimated consistently, the $t$-statistic of the debiased estimator at $x$ is asymptotically standard normal. The same linearization holds uniformly over $x$ in a compact set $\cX$, and the sup norm of its leading term is at most of order $\sup_{x\in\cX}v_x\sqrt{\log n/n}$ in probability.

We also study neural networks for piecewise linear regression with unknown breaks (Appendix~\ref{supp:pwa-proof}) and for a single-index model (Appendix~\ref{supp:psim}).

\subsection{Related Work}
\label{sec:related-work}
\citet{SchmidtHieber2020nonparametric}, with the correction in \citet{SchmidtHieber2024correctionto}, shows that least squares over sparse ReLU neural networks attains the minimax rate for the squared estimation error over compositional H\"older classes up to logarithmic factors when the constraint on the number of nonzero weights and biases is chosen according to the smoothness and the dimensions of the components. \citet{Ohn2022nonconvexsparse} replaces this constraint with the clipped $\ell_1$ penalty and shows that the estimator attains the rate without knowledge of the smoothness.

For the pointwise and uniform results, we build on the theory of series estimators. \citet{Belloni2015somenew} derives pointwise normality and a strong approximation to the estimated function for a known basis, and \citet{Cattaneo2020partitioning} establishes strong approximations and uniform inference for the regression function and its derivatives for partitioning-based series estimators. In our analysis, the basis functions are the derivatives of the neural network with respect to its parameters. They depend on the parameter, and we bound their change between a sparse parameter whose neural network approximates $f_0$ and the penalized estimator.

We correct the bias of the $\ell_1$ penalty by the debiased Lasso \citep{VandeGeer2014onasymptoticallyoptimal,Jankova2018semiparametric}. Post-regularization inference uses orthogonal scores to construct confidence intervals in high-dimensional models \citep{ningliu2017,belloniwei2018}, including uniform confidence bands for a continuum of functional parameters \citep{Belloni2018uniformlyvalid}. Inference that uses the inverse Hessian and remains valid under misspecification is available in linear and generalized linear models \citep{liangtan2025}.

Sieve estimation with neural networks has been studied without a penalty, and inference for nonlinear sieve estimators is based on extremum estimators whose sieve dimension grows slowly with the sample size \citep{Chen1999improvedrates,Chen2015sievewald}. Deep neural networks are also used to estimate nuisance functions \citep{Farrell2021deepneural,Farrell2020deeplearning}, and inference has been developed for functions estimated by deep neural networks in generalized nonparametric models and in models for the conditional hazard \citep{mengli2026,su2026}.

\subsection{Contents}
\label{sec:contents}
Section~\ref{sec:model} defines the variables and the estimands and summarizes our approach. Section~\ref{sec:method} defines the penalized estimator and the debiased estimator. Section~\ref{sec:approximation-assumptions} gives the function class and its approximation by sparse neural networks, Section~\ref{sec:debiased-inference} analyzes the estimation error for the regression function, Section~\ref{sec:process} gives the Gaussian process approximation and confidence bands, and Section~\ref{sec:linear-functionals} extends the results to linear functionals. Section~\ref{sec:numerical-experiments} reports numerical experiments, Section~\ref{sec:discussion} discusses the results, and Section~\ref{sec:conclusion} concludes. The appendices contain the proofs, and Appendix~\ref{sec:weights} treats inference on the neural network weights when the regression function is itself a sparse neural network.

\section{Setup}
\label{sec:model}

We observe a response and covariates generated by a nonparametric regression model and estimate the regression function and its linear functionals.

\subsection{Variables}

We observe $Z_i=(X_i,Y_i)$, $i=1,\ldots,n$, which are independent and distributed as $Z=(X,Y)$, where $Y\in\R$ is the response, $X\in\R^d$ is the covariate, and
\begin{equation}
Y=f_0(X)+\eps,
\qquad
\E\sqb{\eps\mid X}=0.
\label{eq:model}
\end{equation}
The regression function $f_0$ is unknown. The covariate has distribution $P_X$ and takes values in a set $\cX_0\subset\R^d$, and $\sigma^2(x)=\E\sqb{\eps^2\mid X=x}$ denotes the conditional variance of the disturbance.

\paragraph{Notation.}
For a vector $v$, $\norm v_q$ denotes its $\ell_q$ norm, $\norm v_0$ the number of its nonzero elements, and $\supp(v)=\cb{j:v_j\ne0}$ its support, and $e_j$ is the $j$th unit vector. For a matrix $A$, $\norm A_{\max}$ denotes the largest absolute entry, $\norm A_{\op}$ the operator norm, $\norm A_{\infty\to\infty}$ the largest absolute row sum, and $A^+$ the Moore--Penrose inverse. For symmetric matrices, $\lambda_{\min}(A)$ is the smallest eigenvalue of $A$, and $A\preceq B$ means that $B-A$ is positive semidefinite. For a function $h$ of the covariate, let $P_Xh=\int h dP_X$, also when $h$ depends on the data, and let $\norm h_{P_X,2}=(P_Xh^2)^{1/2}$. Moreover, $\norm h_\infty$ is the supremum of $\abs h$ over the domain of $h$, $\norm h_{\infty,T}=\sup_{x\in T}\abs{h(x)}$ for a nonempty set $T$, and $\norm h_{L_p(D)}$ is the $L_p$ norm with respect to Lebesgue measure on $D$. For a random variable $W$, $\norm W_{\psi_1}$ and $\norm W_{\psi_2}$ denote the sub-exponential and sub-Gaussian Orlicz norms. The support $\operatorname{supp}(Q)$ of a distribution $Q$ on a Euclidean space is the smallest closed set with $Q$-probability one.

For a function $h$ of $Z$, we write $Ph=\E\sqb{h(Z)}$, $\Pn h=\frac{1}{n}\sum^n_{i=1}h(Z_i)$ for the expectation under the empirical distribution $\Pn$, $\G h=\sqrt n(\Pn-P)h$, $\norm h_{P,2}=(Ph^2)^{1/2}$ and $\norm h_{n,2}=(\Pn h^2)^{1/2}$. Asymptotic statements are as $n\to\infty$. The neural network architecture, the number of parameters, the sparsity level, the index sets of the estimands and the class of distributions may depend on $n$, and we suppress this dependence. We write $\Rightarrow$ and $\to_P$ for convergence in distribution and in probability. For nonnegative sequences, $a_n\lesssim b_n$ means $a_n\le Cb_n$, $a_n\asymp b_n$ means that both $a_n\lesssim b_n$ and $b_n\lesssim a_n$ hold, and $a_n\gg b_n$ means $a_n/b_n\to\infty$. Constants denoted by $C$ may change from line to line, but they do not depend on $n$ or on the distribution within the specified class. A factor $\operatorname{polylog}(n)$ is bounded by a fixed power of $\log n$ for large $n$. Finally, $z_+=\max\cb{z,0}$, $\mathbbm{1}\sqb{\cdot}$ is the indicator function, $\Phi$ is the distribution function of $N(0,1)$, and $\operatorname{diam}(I)$ is the length of an interval $I$.

\subsection{Estimand}
\label{sec:estimand}

We consider two estimands, the regression function and its linear functionals.

\paragraph{Regression function.}
The first estimand is the value $f_0(x)$ of the regression function at a point $x$. For the uniform results, we fix a compact set $\cX\subseteq\cX_0$, and the estimand is the function $x\mapsto f_0(x)$ on $\cX$.

\paragraph{Linear functionals.}
The second estimand is a linear functional of the regression function. Let $\mathcal W_n$ be an index set. For $w\in\mathcal W_n$, let
\begin{equation}
L_wf=\int(D_wf)(x) \mu_w(dx),
\label{eq:linear-functional}
\end{equation}
where $D_w$ is either the identity or a partial derivative $\partial/\partial x_k$, and $\mu_w$ is a known finite signed measure on $\cX$. The estimand is $L_wf_0$, and we assume that this integral exists for $f_0$. Examples of such functionals include the following:
\begin{itemize}
\item the function value $f(x)$ at a point $x\in\cX$, for which $D_w$ is the identity and $\mu_w$ is the point mass at $x$;
\item the difference $f(x)-f(x')$ between the function values at two points $x,x'\in\cX$, for which $D_w$ is the identity and $\mu_w$ is the difference between the point masses at $x$ and $x'$;
\item the partial derivative $\partial_kf(x)$ at a point $x\in\cX$, for which $D_w$ is $\partial/\partial x_k$ and $\mu_w$ is the point mass at $x$;
\item the weighted average derivative $\int\partial_kf(x)\omega(x) dx$, for which $D_w$ is $\partial/\partial x_k$ and $\mu_w$ has density $\omega$ with respect to Lebesgue measure.
\end{itemize}

\subsection{Summary of Our Approach}
\label{sec:approach}

We estimate $f_0$ in two steps. Let $f_\theta$ be a feedforward neural network, where $\theta\in\R^{p_n}$ is the vector of its weights and biases. We first train the neural network by least squares with an $\ell_1$ penalty on $\theta$. The penalty shrinks the weights and biases toward zero, and the estimates of $f_0(x)$ and $L_wf_0$ computed from the trained neural network are therefore biased. In the second step, we correct this bias to first order by the debiased Lasso.

For the estimator obtained in the first step, we bound the $L_2$ norm of the estimation error and show that the estimator attains the minimax rate up to logarithmic factors when $f_0$ is a composition of functions in Besov spaces. For the debiased estimator, we show the rate of convergence and asymptotic normality at each point $x$, the uniform rate of convergence over $\cX$, and a Gaussian process approximation to the estimation error over $\cX$, which gives confidence intervals and uniform confidence bands. We then extend these results to the linear functionals.

To derive the results for the debiased estimator, we expand the neural network in its parameters. Let $\theta_0$ be a sparse parameter, with at most $s_n$ nonzero elements, such that $f_{\theta_0}$ approximates $f_0$. Around $\theta_0$, we have
\begin{equation*}
f_\theta(x)\approx f_{\theta_0}(x)+J_{\theta_0}(x)^\top(\theta-\theta_0),
\qquad
J_\theta(x)=\nabla_\theta f_\theta(x),
\end{equation*}
so that the $p_n$ derivatives of the neural network with respect to its parameters play the role of the approximating functions in series regression. We then write the error of the debiased estimator as the sum of a sample average, a remainder, and an approximation bias. We bound the three terms to show the rates of convergence, apply a central limit theorem to the sample average at each point to show the asymptotic normality, and couple the sample averages over $\cX$ with a Gaussian process to approximate the estimation error over $\cX$.

\section{Nonparametric Regression with Sparse Neural Networks}
\label{sec:method}

In this section, we define the penalized estimator and the debiased estimator. Algorithm~\ref{alg:estimation} summarizes the procedure.

\subsection{Feedforward Neural Networks}
\label{sec:networks}

Let $L=L_n$ be the number of hidden layers and let $(N_0,N_1,\ldots,N_L,N_{L+1})$ be the width vector, with $N_0=d$ and $N_{L+1}=1$. The hidden layers $\ell=1,\ldots,L$ are defined by
\begin{align}
h_0(x)&=x,\nonumber\\
z_\ell(x)&=W_\ell h_{\ell-1}(x)+b_\ell,\nonumber\\
h_\ell(x)&=\rho\p{z_\ell(x)},
\label{eq:network-recursion}
\end{align}
and the output of the neural network is
\begin{equation}
f_\theta(x)=W_{L+1}h_L(x)+b_{L+1}.
\label{eq:network-output}
\end{equation}
The activation $\rho$ is applied to each element of $z_\ell(x)$. Examples are the ReLU $\rho(u)=\max\cb{u,0}$ and the Softplus function $\rho(u)=\log(1+\exp(u))$.

The weight matrices and bias vectors are affine functions of the parameter $\theta\in\R^{p_n}$, whose dimension $p_n$ may exceed $n$:
\begin{equation}
(W_\ell,b_\ell)=(W_\ell^{\circ},b_\ell^{\circ})+\mathcal L_\ell\theta,
\qquad \ell=1,\ldots,L+1,
\label{eq:affine-architecture}
\end{equation}
where the constants $(W_\ell^{\circ},b_\ell^{\circ})$ and the linear maps $\mathcal L_\ell$ are fixed by the architecture. In a fully connected neural network, $\theta$ lists every entry of every $W_\ell$ and $b_\ell$, and
\begin{equation*}
p_n=\sum_{\ell=1}^{L+1}(N_\ell N_{\ell-1}+N_\ell).
\end{equation*}
Entries that are fixed at known values or shared are also covered by \eqref{eq:affine-architecture}. The gradient of the neural network with respect to its parameter, which we also call its Jacobian, and its Hessian are denoted by
\begin{equation*}
J_\theta(x)=\nabla_\theta f_\theta(x)\in\R^{p_n},
\qquad
K_\theta(x)=\nabla_\theta^2 f_\theta(x)\in\R^{p_n\times p_n}.
\end{equation*}

\subsection{Sparsity}
\label{sec:sparsity}

We approximate the regression function $f_0$ by a neural network with only a small number of nonzero weights and biases. Let $\theta_0\in\R^{p_n}$ denote the parameter of this neural network, which is deterministic and has at most $s_n$ nonzero elements:
\begin{equation*}
S_0=\supp(\theta_0),
\qquad
\abs{S_0}\le s_n.
\end{equation*}
The positions $S_0$ of the nonzero elements are unknown, and the $\ell_1$ penalty encourages zero weights and biases without specifying their positions in advance.

\subsection{Penalized Regression}
\label{sec:penalized-regression}

Let $\Theta_n\subset\R^{p_n}$ be a nonempty compact convex parameter set, such as a box, and let
\begin{equation}
\ell_\theta(Z)=\frac12\p{Y-f_\theta(X)}^2
\label{eq:loss}
\end{equation}
be the squared loss. For a penalty level $\lambda_n>0$, the penalized estimator $\wh\theta$ is a minimizer over $\theta\in\Theta_n$ of
\begin{equation}
Q_n(\theta)=\Pn\ell_\theta+\lambda_n\norm{\theta}_1,
\label{eq:pen-objective}
\end{equation}
and the estimator of $f_0$ is $\wh f=f_{\wh\theta}$. As for the Lasso in linear regression, we take $\lambda_n\asymp\sqrt{\log p_n/n}$.

\subsection{Debiasing the Estimator}
\label{sec:estimators}

To correct the bias caused by the $\ell_1$ penalty to first order, we use the debiased Lasso \citep{VandeGeer2014onasymptoticallyoptimal}. Let $\cT_n$ index the estimands: $t=x$ for the value of the regression function at $x$ and $t=w\in\mathcal W_n$ for a linear functional. Let $\chi_t(\theta)$ be the value of the estimand $t$ when the regression function is $f_\theta$, that is,
\begin{equation*}
\chi_x(\theta)=f_\theta(x),
\qquad
\chi_w(\theta)=L_wf_\theta.
\end{equation*}

The correction uses the score
\begin{equation}
U_\theta(Z)=J_\theta(X)\p{Y-f_\theta(X)},
\label{eq:score}
\end{equation}
which is the negative gradient of the loss \eqref{eq:loss} in $\theta$, and the Hessian of the empirical loss at $\wh\theta$,
\begin{equation}
\wh H
=
\Pn\sqb{J_{\wh\theta}(X)J_{\wh\theta}(X)^\top
-\p{Y-f_{\wh\theta}(X)}K_{\wh\theta}(X)}.
\label{eq:empirical-hessian}
\end{equation}
Let $\wh a_t=\nabla\chi_t(\wh\theta)$, so that $\wh a_x=J_{\wh\theta}(x)$ and $\wh a_w=L_wJ_{\wh\theta}$, with $L_w$ applied to each element. Since $\wh H$ need not be invertible, we solve the equation $\wh Hm=\wh a_t$ approximately by the linear program
\begin{equation}
\wh m_t
\in
\argmin_{m\in\R^{p_n}}\norm{m}_1
\quad\text{subject to}\quad
\norm{\wh Hm-\wh a_t}_\infty\le\mu_{t,n},
\label{eq:dantzig-direction}
\end{equation}
where $\mu_{t,n}\ge0$ is a tolerance. If the program has more than one solution, $\wh m_t$ is the one with the smallest Euclidean norm, and if it is infeasible, $\wh m_t=0$.

The debiased estimator is
\begin{equation}
\wt\chi_t
=
\chi_t(\wh\theta)
+\wh m_t^\top\Pn U_{\wh\theta}.
\label{eq:onestep}
\end{equation}
For the value of the regression function at $x$, we also use the notation $\wt f(x)=\wt\chi_x$. The estimated influence functions, evaluated at the observations, and the estimated variance are
\begin{align}
\wh\psi_{i,t}
&=
\wh m_t^\top J_{\wh\theta}(X_i)\p{Y_i-f_{\wh\theta}(X_i)},
\label{eq:estimated-influence}\\
\wh v_t^2
&=
\Pn\sqb{\p{\wh\psi_t-\Pn\wh\psi_t}^2}.
\label{eq:estimated-variance}
\end{align}
The standard error of $\wt\chi_t$ is $\wh v_t/\sqrt n$, where $\wh v_t$ is replaced by $\max\cb{\wh v_t,n^{-1}}$ to avoid division by zero in the $t$-statistics.

\begin{algorithm}[t]
\caption{Estimation of the regression function and its linear functionals}
\label{alg:estimation}
\begin{algorithmic}[1]
\REQUIRE Observations $(X_i,Y_i)$, $i=1,\ldots,n$; neural network $f_\theta$ and parameter set $\Theta_n$; penalty level $\lambda_n$; finite set $\cT\subseteq\cT_n$ of estimands and tolerances $\mu_{t,n}$, $t\in\cT$; level $\alpha\in(0,1)$.
\STATE Train the neural network by computing $\wh\theta\in\argmin_{\theta\in\Theta_n}\cb{\frac{1}{2n}\sum^n_{i=1}(Y_i-f_\theta(X_i))^2+\lambda_n\norm{\theta}_1}$.
\STATE Compute $\Pn U_{\wh\theta}=\frac{1}{n}\sum^n_{i=1}J_{\wh\theta}(X_i)(Y_i-f_{\wh\theta}(X_i))$ and the Hessian $\wh H$ in \eqref{eq:empirical-hessian}.
\FOR{each $t\in\cT$}
\STATE Compute $\wh a_t=\nabla\chi_t(\wh\theta)$ and the solution $\wh m_t$ of the linear program \eqref{eq:dantzig-direction}.
\STATE Compute the debiased estimate $\wt\chi_t=\chi_t(\wh\theta)+\wh m_t^\top\Pn U_{\wh\theta}$.
\STATE Compute $\wh v_t$ as the maximum of $n^{-1}$ and the square root of \eqref{eq:estimated-variance}.
\ENDFOR
\ENSURE The estimate $\wh f=f_{\wh\theta}$, the debiased estimates $\wt\chi_t$, and the pointwise confidence intervals $\sqb{\wt\chi_t\pm z_{1-\alpha/2}\wh v_t/\sqrt n}$ for $t\in\cT$, where $z_{1-\alpha/2}$ is the $(1-\alpha/2)$ quantile of the standard normal distribution.
\end{algorithmic}
\end{algorithm}

Appendix~\ref{supp:algorithmic} describes a damped prox-linear method for the minimization in Algorithm~\ref{alg:estimation} and the computation of the linear program without forming $\wh H$. Section~\ref{sec:confidence-bands} constructs uniform confidence bands from the same quantities by a multiplier bootstrap.

\section{Approximation}
\label{sec:approximation-assumptions}

We take the regression function from a class of compositions of functions in Besov spaces and show at what rate sparse neural networks approximate the functions in this class.

\subsection{Function Class}
\label{sec:function-class}

The regression function belongs to a compositional class in the sense of \citet{SchmidtHieber2020nonparametric} whose components belong to Besov spaces and have bounded norms. For a cube $D=[a,b]^t$, an integer $m\ge1$, and $v\in\R^t$, let $\Delta_v^mh(x)=\sum_{k=0}^m(-1)^{m-k}\binom mk h(x+kv)$ if $x$ and $x+mv$ lie in $D$ and $\Delta_v^mh(x)=0$ otherwise, and let $\omega_m(h,u)_p=\sup_{\norm v_2\le u}\norm{\Delta_v^mh}_{L_p(D)}$. For $\beta>0$ and $0<p,\nu\le\infty$, the Besov norm \citep{DeVorePopov1988interpolation,Suzuki2019adaptivitydeep} with $m_\beta=\lfloor\beta\rfloor+1$ is
\begin{equation}
\norm h_{B^\beta_{p,\nu}(D)}
=
\norm h_{L_p(D)}
+\p{\int_0^\infty\p{u^{-\beta}\omega_{m_\beta}(h,u)_p}^\nu\frac{du}{u}}^{1/\nu},
\label{eq:besov-ball-norm}
\end{equation}
with the supremum over $u>0$ of $u^{-\beta}\omega_{m_\beta}(h,u)_p$ in place of the integral for $\nu=\infty$. This is a quasi-norm if $p<1$ or $\nu<1$. Let $B^\beta_{p,\nu}(D,R)$ denote the set of $h$ with $\norm h_{B^\beta_{p,\nu}(D)}\le R$.

Fix $q\ge0$, dimension vectors $\mathbf d=(d_0,\ldots,d_{q+1})$ with $d_0=d$ and $d_{q+1}=1$, $\mathbf t=(t_0,\ldots,t_q)$ with $1\le t_i\le d_i$, smoothness $\boldsymbol\beta=(\beta_0,\ldots,\beta_q)$, integrability $\mathbf p=(p_0,\ldots,p_q)$ and fine indices $\boldsymbol\nu=(\nu_0,\ldots,\nu_q)$ with $0<p_i,\nu_i\le\infty$, a radius $R\ge1$, and intervals $[a_i,b_i]$, $i=0,\ldots,q+1$, with
\begin{equation}
\abs{a_i},\abs{b_i}\le R,
\qquad
b_i-a_i\ge R^{-1}.
\label{eq:stage-intervals}
\end{equation}
Let $\cF=\mathcal G(q,\mathbf d,\mathbf t,\boldsymbol\beta,\mathbf p,\boldsymbol\nu,R)$ be the set of functions $f=g_q\circ\cdots\circ g_0$ with $g_i=(g_{ij})_j:[a_i,b_i]^{d_i}\to[a_{i+1},b_{i+1}]^{d_{i+1}}$, where each $g_{ij}$ depends on at most $t_i$ of its arguments and belongs as a function of these arguments to $B^{\beta_i}_{p_i,\nu_i}([a_i,b_i]^{t_i},R)$. By \eqref{eq:stage-intervals}, the constants below depend on the intervals only through $R$. We assume
\begin{equation}
\gamma_i=\beta_i-\frac{t_i}{p_i}>0,
\qquad i=0,\ldots,q,
\label{eq:holder-exponent}
\end{equation}
with $t_i/p_i=0$ for $p_i=\infty$. We take each component to be its unique continuous representative, which exists under \eqref{eq:holder-exponent} by Lemma~\ref{lem:besov-embedding} in Appendix~\ref{supp:besov-class}.

The exponent in the bound on the squared estimation error over $\cF$ is determined by the effective smoothness indices $\beta_i^*=\beta_i\prod_{l=i+1}^q\min\cb{\gamma_l,1}$ and the dimensions $t_i$ through
\begin{equation}
\phi_n=\max_{i=0,\ldots,q}n^{-2\beta_i^*/(2\beta_i^*+t_i)},
\label{eq:phi-n}
\end{equation}
and the effective smoothness and dimension are $(\beta_*,t_*)=(\beta_{i_*}^*,t_{i_*})$ for an index $i_*$ attaining the maximum. For $q=0$ and $t_0=d$, the rate $\phi_n=n^{-2\beta_0/(2\beta_0+d)}$ is the usual minimax rate for the squared $L_2$ error in nonparametric regression with $d$ covariates and smoothness $\beta_0$.

\subsection{Approximation by Sparse Neural Networks}
\label{sec:network-approximation}

We approximate $f_0\in\cF$ by sparse neural networks in two ways. In the first, every weight and bias can depend on $f_0$, and the rate depends on $(\beta_*,t_*)$. In the second, which is used for the uniform results, only the weights with which the terms of a B-spline expansion of each component function are summed depend on $f_0$. The rate then depends on the effective smoothness indices for the sup norm,
\begin{equation*}
\gamma_i^*=\gamma_i\prod_{l=i+1}^q\min\cb{\gamma_l,1},
\qquad i=0,\ldots,q.
\end{equation*}
Let $(\gamma_*,\bar t_*)=(\gamma_{j_*}^*,t_{j_*})$ for an index $j_*$ that attains $\max_in^{-2\gamma_i^*/(2\gamma_i^*+t_i)}$, that is, minimizes $\gamma_i^*/t_i$.

We combine the Besov approximation of \citet[Proposition~1]{Suzuki2019adaptivitydeep} with the composition argument of \citet[Lemma~3]{SchmidtHieber2020nonparametric} and then replace the activation of each ReLU unit by $\rho_\tau(u)=\tau\log(1+\exp(u/\tau))$ with $\tau>0$. A neural network with the activation $\rho_\tau$ is a Softplus neural network with rescaled weights and biases and the same number of nonzero elements. Let $\iota$ be the number of indices $l\ge1$ with $\gamma_l=1$, and for a neural network with weight matrices $W_1,\ldots,W_{L+1}$, let $\Lambda_N=\sum_{\ell=1}^L\prod_{k=\ell+1}^{L+1}\norm{W_k}_{\infty\to\infty}$.

\begin{proposition}[Approximation of the compositional Besov class by sparse neural networks]
\label[proposition]{prop:besov-network-approximation}
Suppose \eqref{eq:holder-exponent} holds. There is a constant $C$, depending only on $(q,\mathbf d,\mathbf t,\boldsymbol\beta,\mathbf p,\boldsymbol\nu,R)$, such that for every integer $N\ge C$ there are an architecture with the ReLU activation, of the form \eqref{eq:network-recursion}--\eqref{eq:network-output}, with depth $L\le C\log N$ and width at most $CN$, and a set $I_N$ of at most $CN\log N$ of its weight and bias positions, neither of which depends on $f_0$, with the following properties for every $f_0\in\cF$.
\begin{enumerate}[label=(\roman*)]
\item There are weights and biases supported in $I_N$ and bounded in absolute value by $C$ whose neural network $f^{\mathrm{ReLU}}$ satisfies
\begin{equation}
\norm{f^{\mathrm{ReLU}}-f_0}_{L_\infty([a_0,b_0]^d)}
\le CN^{-\beta_*/t_*}(\log N)^{\iota}.
\label{eq:besov-relu-approx}
\end{equation}
\item There are weights and biases supported in $I_N$ and bounded in absolute value by $C$, of which only the weights in $q+1$ of the weight matrices depend on $f_0$, whose neural network $f^{\mathrm{ReLU}}$ satisfies
\begin{equation}
\norm{f^{\mathrm{ReLU}}-f_0}_{L_\infty([a_0,b_0]^d)}
\le CN^{-\gamma_*/\bar t_*}(\log N)^{\iota}.
\label{eq:besov-linear-approx}
\end{equation}
\end{enumerate}
In both cases, the neural network $f^{\tau}$ with the same weights and biases and activation $\rho_\tau$ satisfies
\begin{equation*}
\norm{f^{\tau}-f^{\mathrm{ReLU}}}_{L_\infty([a_0,b_0]^d)}\le\tau\Lambda_N\log2,
\qquad
\Lambda_N\le N^C,
\end{equation*}
where $\Lambda_N$ is computed from the weight matrices of $f^{\mathrm{ReLU}}$. For $s\asymp N\log N$, the neural network $f^{\tau}$ has at most $s$ nonzero weights and biases and approximates $f_0$ in the sup norm with error at most $Cs^{-\beta_*/t_*}(\log s)^{\beta_*/t_*+\iota}$ in (i) if $\tau\Lambda_N\le N^{-\beta_*/t_*}$ and at most $Cs^{-\gamma_*/\bar t_*}(\log s)^{\gamma_*/\bar t_*+\iota}$ in (ii) if $\tau\Lambda_N\le N^{-\gamma_*/\bar t_*}$.
\end{proposition}

The proof is shown in Appendix~\ref{supp:besov-class}.

\section{Estimation Error Analysis}
\label{sec:debiased-inference}
\label{sec:estimation}

We study the errors of the penalized estimator $\wh f$ and of the debiased estimator $\wt\chi_t$ as $n\to\infty$. We first show that a global minimizer of the penalized least squares objective attains the minimax rate over $\cF$ up to logarithmic factors. We then consider a penalized estimator near the sparse parameter $\theta_0$ of Section~\ref{sec:sparsity} and bound the $L_2$ norm of its estimation error. For the debiased estimator, we derive the linearization, the asymptotic normality at each point, and the uniform rate of convergence.

\subsection{Minimax Optimality of a Global Minimizer}
\label{sec:global-minimizer}

Proposition~\ref{prop:besov-network-approximation} gives a sparse neural network that approximates $f_0\in\cF$. We bound the estimation error of a global minimizer of the penalized least squares objective over the weights and biases of a neural network whose architecture is fixed in advance. The observations are independent and identically distributed pairs $(X,Y)$ with $Y=f_0(X)+\eps$ and $f_0\in\cF$, the distribution $P_X$ of the covariate on $[a_0,b_0]^{d_0}$ is arbitrary, and $\E\sqb{\exp(t\eps)\mid X}\le\exp(\sigma^2t^2/2)$ for every real $t$, with fixed $\sigma$. Let $[\ell,u]\subseteq[-G,G]$ be a known interval that contains the output range of the class, with $G<\infty$ fixed and $\ell<u$.

The neural network uses the activation $\rho_\tau$ of Section~\ref{sec:network-approximation} with $\tau=N^{-A}$ for a sufficiently large fixed $A$, and $\theta$ is the vector of its weights and biases. Its input is $A_0^{-1}(x)$, where $A_0(z)=a_0+(b_0-a_0)z$ is applied to each element of $z\in[0,1]^{d_0}$, and $F_\theta(x)$ denotes the result of applying the fixed output map $C_\tau(v)=\ell+\rho_\tau(v-\ell)-\rho_\tau(v-u)$ to its output. Let $b=\beta_*/t_*$.

\begin{theorem}[Estimation error of a global minimizer]
\label[theorem]{thm:besov-global-penalty}
For each sufficiently large integer $N\le n$ there is a neural network architecture that depends only on $N$ and the class and has $p_N\le CN\log N$ parameters, depth $L_N\le C\log N$ and width at most $CN$, with the following property. Let $\wh f=F_{\wh\theta}$ for any measurable global minimizer
\begin{equation}
\wh\theta\in\argmin_{\theta\in\R^{p_N}}
\cb{\frac{1}{2n}\sum_{i=1}^n(Y_i-F_\theta(X_i))^2+\lambda_n\norm{\theta}_1},
\qquad \lambda_n=\frac{(\log n)^2}{n}.
\label{eq:besov-global-objective}
\end{equation}
A measurable minimizer exists, and uniformly over the distributions described above we have
\begin{equation}
\E\sqb{\norm{\wh f-f_0}_{L_2(P_X)}^2}
\le C\p{N^{-2b}(\log N)^{2\iota}+\frac{N(\log n)^3}{n}}.
\label{eq:besov-global-risk}
\end{equation}
Taking $N\asymp(n(\log n)^{2\iota-3})^{1/(2b+1)}$ gives the bound $C\phi_n(\log n)^{(6b+2\iota)/(2b+1)}$. Suppose $t_i\le\min_{j<i}d_j$ for $1\le i\le q$, $[a_i,b_i]=[0,1]$ for all $i$, and the radius $R$ of the class is sufficiently large. Then, for any fixed $\sigma^2>0$, the minimax risk is at least $c_\sigma\phi_n$ when the disturbances are $N(0,\sigma^2)$ and independent of the covariate, whose distribution does not depend on $f_0$ and has a density on the unit cube bounded above and away from zero.
\end{theorem}

The proof is shown in Appendix~\ref{supp:global-prediction-risk}.

The upper and lower bounds have the same polynomial exponent and differ by a power of $\log n$. The penalty level $(\log n)^2/n$ is of smaller order than the level $\sqrt{\log p_n/n}$ used in the rest of this section, and the relation between the two sets of assumptions is discussed in Section~\ref{sec:discussion-conditions}. Section~\ref{sec:discussion-minimax} compares the bounds with the bounds of \citet{SchmidtHieber2020nonparametric} and \citet{Ohn2022nonconvexsparse}.

\subsection{Assumptions}
\label{sec:oracle}

The remaining results of this section and the results of Sections~\ref{sec:process} and~\ref{sec:linear-functionals} concern a penalized estimator near $\theta_0$. For these results, the activation $\rho$ is three times continuously differentiable and its first three derivatives are bounded, as for the Softplus function, and Appendix~\ref{supp:relu-main} gives conditions under which the oracle inequality, the linearization and the pointwise results also hold for the ReLU. We state the assumptions on the sample, on the approximation and on the penalized estimator here, and Section~\ref{sec:bahadur} adds those for the debiased estimator.

Let $\cP_n$ denote a class of distributions of $Z$. When the assumptions of a result hold uniformly over $\cP_n$, with common constants and with the probabilities of the events they involve tending to one uniformly, its conclusions also hold uniformly over $\cP_n$. Appendix~\ref{supp:primitive} gives sufficient conditions for the assumptions that involve the approximating neural network, and Section~\ref{sec:discussion-conditions} discusses them.

\paragraph{Sample and disturbances.}
The observations are independent and identically distributed, and the disturbances are sub-Gaussian conditionally on the covariate.

\begin{assumption}[Sample]
\label[assumption]{ass:sample}
For each $n$, the vectors $Z_1,\ldots,Z_n$ are independent copies of $Z$ satisfying \eqref{eq:model}. The covariate $X$ takes values in a compact set $\cX_0\subset\R^d$ contained in a sup-norm ball whose radius is bounded uniformly in $n$, and its distribution $P_X$ is otherwise unrestricted. There are constants $0<\underline\sigma^2\le\overline\sigma^2<\infty$ with $\underline\sigma^2\le\sigma^2(x)\le\overline\sigma^2$ for all $x\in\cX_0$.
\end{assumption}

\begin{assumption}[Disturbances]
\label[assumption]{ass:disturbances}
There is a constant $K_\eps<\infty$ such that, for all $x\in\cX_0$, the conditional distribution of $\eps$ given $X=x$ is sub-Gaussian with $\psi_2$-norm at most $K_\eps$.
\end{assumption}

\paragraph{Approximation.}
Let $r_0=f_0-f_{\theta_0}$ denote the approximation error. We call the case $f_0=f_{\theta_0}$ the exactly sparse model. The results for the class $\cF$ use a sparse parameter $\theta_0$ for which the approximation error satisfies a bound such as that of Proposition~\ref{prop:besov-network-approximation}(i) and the population score $PU_{\theta_0}$ is small.

\begin{assumption}[Approximation]
\label[assumption]{ass:approximation}
For each $f_0\in\cF$ and each $n$ there is a parameter $\theta_0$ with $\norm{\theta_0}_0\le s_n$ and $\norm{PU_{\theta_0}}_\infty\le c_S\lambda_n$, where $c_S$ is the constant in the population score bound of Assumption~\ref{ass:rsc}, such that
\begin{equation}
\norm{f_0-f_{\theta_0}}_{P_X,2}\le c_{s_n},
\qquad
\norm{f_0-f_{\theta_0}}_\infty\le\bar\ell_{s_n}c_{s_n},
\label{eq:approximation-constants}
\end{equation}
where $c_s\le Cs^{-\beta_*/t_*}(\log s)^{\gamma_c}$ with $\gamma_c\ge0$, and $\bar\ell_s\ge1$ is polylogarithmic in $s$.
\end{assumption}

\paragraph{Restricted eigenvalues.}
Let $J_0=J_{\theta_0}$, $K_0=K_{\theta_0}$ and $u_0=Y-f_{\theta_0}(X)$, and let $G_0=P\sqb{J_0J_0^\top}$ be the Gram matrix of the derivatives of the neural network. The Hessian of the population risk is
\begin{equation*}
H(\theta)
=\nabla_\theta^2P\ell_\theta
=P\sqb{J_\theta J_\theta^\top-\p{Y-f_\theta(X)}K_\theta}.
\end{equation*}
At $\theta_0$, the population score $\zeta_0=PU_{\theta_0}$ and the Hessian $H_0=H(\theta_0)$ are
\begin{equation}
\zeta_0=P\sqb{J_0r_0},
\qquad
H_0=G_0-P\sqb{r_0K_0}.
\label{eq:misspecified-hessian}
\end{equation}
In the exactly sparse model, $u_0=\eps$, $\zeta_0=0$, and
\begin{equation}
H_0=G_0.
\label{eq:exact-hessian}
\end{equation}

The eigenvalue conditions are imposed on cones that contain the estimation errors of $\wh\theta$ and $\wh m_t$. For $S\subseteq\{1,\ldots,p_n\}$ and $c\ge1$, let
\begin{equation*}
\cC(S,c)=\cb{\Delta:\norm{\Delta_{S^c}}_1\le c\norm{\Delta_S}_1},
\end{equation*}
where $\Delta_S$ is the subvector of $\Delta$ with indices in $S$ and $S^c=\cb{1,\ldots,p_n}\setminus S$. The cone for $\wh\theta$ is $\cC(S_0,3)$. The cone for $\wh m_t$ depends on the population counterpart of the linear program \eqref{eq:dantzig-direction}, which is the linear equation
\begin{equation}
H_0m_{0,t}=a_{0,t},
\qquad
a_{0,t}=\nabla_\theta\chi_t(\theta_0).
\label{eq:population-direction}
\end{equation}
The gradient $a_{0,t}$ equals $J_0(x)$ for $t=x$ and $L_wJ_0$ for $t=w$, and the equation can have a solution $m_{0,t}$ when $H_0$ has no inverse. For a solution $m_{0,t}$, let $T_t=\supp(m_{0,t})$. The cone for $\wh m_t$ is $\cC(T_t,1)$.

\begin{assumption}[Restricted eigenvalues]
\label[assumption]{ass:restricted-eigenvalues}
There are constants $0<\kappa_0\le\Lambda_0<\infty$, not depending on $n$, such that
\begin{equation}
\kappa_0\norm\Delta_2^2\le\Delta^\top H_0\Delta
\quad\text{and}\quad
\Delta^\top G_0\Delta\le\Lambda_0\norm\Delta_2^2
\qquad\text{for all }\Delta\in\cC(S_0,3),
\label{eq:restricted-eigenvalues}
\end{equation}
and $\kappa_0\norm\Delta_2^2\le\Delta^\top H_0\Delta$ for all $\Delta\in\cC(T_t,1)$ and all $t\in\cT_n$.
\end{assumption}

\paragraph{Penalized estimator.}
Let $r_n>0$ be such that the ball $\cB_n=\{\theta:\norm{\theta-\theta_0}_2\le r_n\}$ lies in the relative interior of the parameter set $\Theta_n$, and let
\begin{equation}
\mathcal D_n(\Delta)
=
\Pn\ell_{\theta_0+\Delta}-\Pn\ell_{\theta_0}
-\inner{\nabla\Pn\ell_{\theta_0}}{\Delta}
\label{eq:empirical-bregman}
\end{equation}
be the remainder of the first-order Taylor expansion of the empirical loss at $\theta_0$. The results hold for every measurable estimator $\wh\theta\in\Theta_n$ that satisfies
\begin{align}
Q_n(\wh\theta)&\le Q_n(\theta_0),
\label{eq:ideal-neural-lasso}\\
\norm{\wh\theta-\theta_0}_2&\le r_n,
\label{eq:benchmark-localization}\\
\mathcal D_n(\wh\theta-\theta_0)&\ge0,
\label{eq:benchmark-one-sided-curvature}
\end{align}
where $Q_n$ is the penalized objective \eqref{eq:pen-objective}. A minimizer of $Q_n$ satisfies \eqref{eq:ideal-neural-lasso}.

\begin{assumption}[Score bound and restricted strong convexity]
\label[assumption]{ass:rsc}
There are constants $c_S,c_E\ge0$ with $c_0=c_S+c_E<1/2$ and $\kappa>0$ such that
\begin{equation}
\norm{P U_{\theta_0}}_\infty\le c_S\lambda_n
\label{eq:population-score-bound}
\end{equation}
and, on an event $\mathcal E_{\mathrm{loc},n}$ whose probability tends to one as $n\to\infty$,
\begin{equation}
\norm{(\Pn-P) U_{\theta_0}}_\infty\le c_E\lambda_n.
\label{eq:empirical-score-bound}
\end{equation}
On the same event, every $\Delta\in\cC(S_0,3)$ with $\norm{\Delta}_2\le r_n$ satisfies
\begin{equation}
\mathcal D_n(\Delta)
\ge
\frac\kappa2\norm{\Delta}_2^2.
\label{eq:rsc}
\end{equation}
\end{assumption}

On $\mathcal E_{\mathrm{loc},n}$, the bounds \eqref{eq:population-score-bound} and \eqref{eq:empirical-score-bound} give
\begin{equation}
\norm{\Pn U_{\theta_0}}_\infty\le c_0\lambda_n.
\label{eq:score-bound}
\end{equation}
This bound, \eqref{eq:ideal-neural-lasso} and \eqref{eq:benchmark-one-sided-curvature} imply that $\wh\theta-\theta_0$ lies in the cone $\cC(S_0,3)$, and restricted strong convexity then bounds its $\ell_1$ and $\ell_2$ norms.

\subsection{Estimation Error of the Penalized Estimator}
\label{sec:estimation-rate}

The following theorem bounds the error of a penalized estimator $\wh\theta$ that satisfies \eqref{eq:ideal-neural-lasso}--\eqref{eq:benchmark-one-sided-curvature}.

\begin{theorem}[Oracle inequality for the penalized estimator]
\label[theorem]{thm:oracle}
Take $\lambda_n>0$ and let $\mathcal A_n$ be the event on which $\wh\theta$ satisfies \eqref{eq:ideal-neural-lasso}--\eqref{eq:benchmark-one-sided-curvature}. On the intersection of $\mathcal A_n$ and the event $\mathcal E_{\mathrm{loc},n}$ of Assumption~\ref{ass:rsc}, we have
\begin{align}
\norm{\wh\theta-\theta_0}_1
&\le C\frac{s_n\lambda_n}{\kappa},
\label{eq:l1-rate}\\
\norm{\wh\theta-\theta_0}_2
&\le C\frac{\sqrt{s_n}\lambda_n}{\kappa},
\label{eq:l2-rate}\\
\mathcal D_n(\wh\theta-\theta_0)
&\le C\frac{s_n\lambda_n^2}{\kappa},
\label{eq:prediction-rate}
\end{align}
with a numerical constant $C$. For a class of distributions $\cP_n$ with common $\kappa>0$, the inequalities hold with probability tending to one uniformly over $\cP_n$ if $\inf_{P\in\cP_n}P^n(\mathcal A_n\cap\mathcal E_{\mathrm{loc},n})\to1$.
\end{theorem}

The proof is shown in Appendix~\ref{supp:penalized-estimator}.

The bound on $\wh\theta-\theta_0$ gives a bound on the estimation error $\wh f-f_0$ through the second-order Taylor expansion of $f_\theta(x)$ in $\theta$ around $\theta_0$,
\begin{equation}
f_\theta(x)
=
f_{\theta_0}(x)+J_0(x)^\top(\theta-\theta_0)
+\frac12(\theta-\theta_0)^\top K_{\bar\theta}(x)(\theta-\theta_0),
\label{eq:sieve-expansion}
\end{equation}
where $\bar\theta$ depends on $x$ and lies on the segment joining $\theta_0$ and $\theta$. Let $\Gamma_{2,n}$ be the supremum of $\abs{b^\top K_\theta(x)c}$ over $\theta\in\cB_n$, $x\in\operatorname{supp}(P_X)\cup\cX$, and unit vectors $b,c\in\cC(S_0,3)\cup\cS_{q_n}$, where $\cS_k=\{v\in\R^{p_n}:\norm v_0\le k\}$ for an integer $k\ge1$ and $q_n$ is the bound on the number of nonzero elements of $m_{0,t}$ in Assumption~\ref{ass:direction}.

\begin{theorem}[$L_2$ rate of convergence of the penalized estimator]
\label[theorem]{thm:l2-rate}
Suppose Assumption~\ref{ass:rsc} holds, $\wh\theta$ satisfies \eqref{eq:ideal-neural-lasso}--\eqref{eq:benchmark-one-sided-curvature}, and the upper bound in \eqref{eq:restricted-eigenvalues} holds. Then, on the event $\mathcal E_{\mathrm{loc},n}$ of Assumption~\ref{ass:rsc}, we have
\begin{equation}
\norm{\wh f-f_0}_{P_X,2}
\le
\norm{f_0-f_{\theta_0}}_{P_X,2}
+C\Lambda_0^{1/2}\frac{\sqrt{s_n}\lambda_n}{\kappa}
+C\Gamma_{2,n}\frac{s_n\lambda_n^2}{\kappa^2},
\label{eq:l2-rate-bound}
\end{equation}
where $C$ is a numerical constant.
\end{theorem}

\begin{proof}
Let $\Delta=\wh\theta-\theta_0$. The proof of Theorem~\ref{thm:oracle} shows that $\Delta\in\cC(S_0,3)$, and \eqref{eq:benchmark-localization} gives $\norm\Delta_2\le r_n$, so the segment joining $\theta_0$ and $\wh\theta$ lies in $\cB_n$. By \eqref{eq:sieve-expansion},
\begin{equation*}
\wh f(x)-f_{\theta_0}(x)=J_0(x)^\top\Delta+\frac12\Delta^\top K_{\bar\theta(x)}(x)\Delta
\end{equation*}
for some $\bar\theta(x)$ on this segment. The $L_2(P_X)$ norm of the first term is $(\Delta^\top G_0\Delta)^{1/2}\le\Lambda_0^{1/2}\norm\Delta_2$, and the second term is bounded by $\Gamma_{2,n}\norm\Delta_2^2/2$ uniformly on $\operatorname{supp}(P_X)$. The triangle inequality and \eqref{eq:l2-rate} give \eqref{eq:l2-rate-bound}.
\end{proof}

Over the class $\cF$, the bound \eqref{eq:l2-rate-bound} is of order $\phi_n^{1/2}$ up to logarithmic factors at the penalty level $\lambda_n\asymp\sqrt{\log p_n/n}$ with $\log p_n\asymp\log n$ and the sparsity level
\begin{equation}
s_n\asymp\p{\frac{n}{\log n}}^{t_*/(2\beta_*+t_*)}.
\label{eq:estimation-sparsity}
\end{equation}

\begin{corollary}[Minimax-optimal estimation]
\label[corollary]{cor:minimax-estimation}
Suppose Assumptions~\ref{ass:sample}, \ref{ass:disturbances}, and~\ref{ass:approximation} hold over $\cF$, and that Assumption~\ref{ass:rsc}, the upper bound in \eqref{eq:restricted-eigenvalues}, and \eqref{eq:ideal-neural-lasso}--\eqref{eq:benchmark-one-sided-curvature} hold with probability tending to one uniformly over $f_0\in\cF$, with $\kappa$ bounded away from zero and $\Lambda_0$ bounded. Let $\lambda_n$ and $s_n$ be as above, and suppose $\Gamma_{2,n}\sqrt{s_n\log p_n/n}$ is bounded. Then there is a constant $C$ such that, as $n\to\infty$,
\begin{equation}
\sup_{f_0\in\cF}
\Pp_{f_0}\p{
\norm{\wh f-f_0}_{P_X,2}
>C\p{\frac{\log n}{n}}^{\beta_*/(2\beta_*+t_*)}(\log n)^{\gamma_c}
}
\longrightarrow0.
\label{eq:minimax-estimation-rate}
\end{equation}
Suppose, in addition, that the class satisfies the restrictions on $t_i$, $[a_i,b_i]$ and $R$ in Theorem~\ref{thm:besov-global-penalty} and that the class of distributions contains the regression models in which the disturbance is $N(0,1)$ and independent of $X$ and $X$ has a common density on $[0,1]^d$ that is bounded above and away from zero. Then there are constants $c>0$ and $n_0$ such that, for $n\ge n_0$,
\begin{equation}
\inf_{\check f}\sup_{f_0\in\cF}\Pp_{f_0}\p{\norm{\check f-f_0}_{P_X,2}\ge c\sqrt{\phi_n}}\ge\frac12,
\label{eq:minimax-estimation-lower}
\end{equation}
where $\Pp_{f_0}$ is the probability when the regression function is $f_0$ and the infimum is over all estimators.
\end{corollary}

The proof is shown in Appendix~\ref{supp:penalized-estimator}.

The expansion \eqref{eq:sieve-expansion} also bounds the error of $\wh f$ at each point. For a nonempty $T\subseteq\cX$, let $J_T=\sup_{x\in T}\norm{J_0(x)}_\infty$. On the event $\mathcal A_n\cap\mathcal E_{\mathrm{loc},n}$ of Theorem~\ref{thm:oracle}, we have
\begin{equation*}
\norm{\wh f-f_0}_{\infty,T}
\le \norm{r_0}_{\infty,T}
+C J_T s_n\lambda_n/\kappa
+C\Gamma_{2,n}s_n\lambda_n^2/\kappa^2,
\end{equation*}
since the linear term is at most $J_T\norm{\wh\theta-\theta_0}_1$ and the quadratic term is at most $\Gamma_{2,n}\norm{\wh\theta-\theta_0}_2^2/2$. The case $T=\{x\}$ is a pointwise bound, and the case $T=\cX$ gives uniform convergence whenever the right-hand side tends to zero and the event has probability tending to one.

\subsection{Linearization of the Debiased Estimator}
\label{sec:bahadur}

We expand the debiased estimator around its population counterpart. Let $\chi_{0,t}$ denote the estimand, so that $\chi_{0,x}=f_0(x)$ and $\chi_{0,w}=L_wf_0$. With the solution $m_{0,t}$ of \eqref{eq:population-direction}, the population counterpart of the debiased estimator \eqref{eq:onestep} is
\begin{equation}
\chi_{0,t}^\dagger
=
\chi_t(\theta_0)+m_{0,t}^\top\zeta_0,
\label{eq:dagger-target}
\end{equation}
which equals $\chi_t(\theta_0)$ in the exactly sparse model. For the value of the regression function at $x$, it is
\begin{equation}
f_0^\dagger(x)
=f_{\theta_0}(x)+m_{0,x}^\top P\sqb{J_0r_0},
\label{eq:function-dagger}
\end{equation}
and the approximation bias is
\begin{equation*}
f_0(x)-f_0^\dagger(x)
=
r_0(x)-m_{0,x}^\top P\sqb{J_0r_0}.
\end{equation*}

The error of $\wt\chi_t$ relative to $\chi_{0,t}^\dagger$ is approximated by a centered sample average of the influence function $\psi_t$, where
\begin{equation}
\psi_t(Z)=m_{0,t}^\top U_{\theta_0}(Z),
\qquad
v_t^2=\Var(\psi_t(Z)).
\label{eq:influence}
\end{equation}
The mean of $\psi_t$ is $P\psi_t=m_{0,t}^\top\zeta_0$. Let $\underline v_n=\inf_{t\in\cT_n}v_t$ and $\overline v_n=\sup_{t\in\cT_n}v_t$.

The remainder of this approximation is bounded under three assumptions. The first concerns the solution $m_{0,t}$ and the linear program for $\wh m_t$. The other two bound the derivatives of the functionals and of the loss, and the errors of the empirical Hessian, gradients and score.

\begin{assumption}[Sparsity of $m_{0,t}$ and restricted eigenvalues of $\wh H$]
\label[assumption]{ass:direction}
For every $t\in\cT_n$, there is a solution $m_{0,t}$ to \eqref{eq:population-direction}. With $T_t=\supp(m_{0,t})$, uniformly in $t$,
\begin{equation*}
\abs{T_t}\le q_n,
\qquad
\norm{m_{0,t}}_1\le M_n,
\qquad
\norm{m_{0,t}}_2\le M_{2,n}.
\end{equation*}
There is a constant $\kappa_m>0$ such that, with probability tending to one as $n\to\infty$,
\begin{equation}
\inf_{t\in\cT_n}
\inf_{\Delta\in\cC(T_t,1)\setminus\{0\}}
\frac{\Delta^\top\wh H\Delta}{\norm\Delta_2^2}
\ge\kappa_m.
\label{eq:direction-re}
\end{equation}
\end{assumption}

Let $H_Z(\theta)=\nabla_\theta^2\ell_\theta(Z)$ and $\mathcal K_n=\cC(S_0,3)\cup\cS_{q_n}$.

\begin{assumption}[Curvature of the functionals $\chi_t$ and bound on the third derivatives]
\label[assumption]{ass:smoothness}
With probability tending to one as $n\to\infty$, for every $\theta\in\cB_n$,
\begin{align}
\sup_{t\in\cT_n}\abs{\Delta^\top\nabla^2\chi_t(\theta)\Delta}
&\le L_{\chi,n}\norm\Delta_2^2
\quad\text{for all }\Delta\in\mathcal K_n,
\label{eq:target-smooth}\\
\abs{\Pn D^3\ell_\theta[a,b,c]}
&\le L_{3,n}\norm a_1\norm b_2\norm c_2
\quad\text{for all }a\in\R^{p_n}, b,c\in\mathcal K_n,
\label{eq:third-envelope}
\end{align}
where $D^3\ell_\theta[a,b,c]=\sum_{j,k,l}a_jb_kc_l \partial^3\ell_\theta/\partial\theta_j\partial\theta_k\partial\theta_l$.
\end{assumption}

\begin{assumption}[Errors of the empirical Hessian, gradients and score]
\label[assumption]{ass:empirical}
With probability tending to one as $n\to\infty$,
\begin{align}
\sup_{t\in\cT_n}\norm{(\Pn H_Z(\theta_0)-H_0)m_{0,t}}_\infty&\le\eta_{H,n},
\label{eq:hessian-error}\\
\sup_{t\in\cT_n}\norm{\wh a_t-a_{0,t}}_\infty&\le\eta_{a,n},
\label{eq:loading-error}\\
\norm{(\Pn-P)U_{\theta_0}}_\infty&\le\eta_{0,n}.
\label{eq:score-noise}
\end{align}
\end{assumption}

Suppose that the tolerances in \eqref{eq:dantzig-direction} satisfy
\begin{equation}
\mu_{t,n}\ge\eta_{H,n}+\eta_{a,n}+3L_{3,n}M_{2,n}\frac{\sqrt{s_n}\lambda_n}{\kappa}
\label{eq:mu-canonical-feasible}
\end{equation}
uniformly in $t$. With $\mu_n=\sup_t\mu_{t,n}$, the remainder of the linearization is bounded by
\begin{equation}
\mathfrak R_n
=
12\mu_n\frac{s_n\lambda_n}{\kappa}
+\frac{8q_n\mu_n}{\kappa_m}\p{\eta_{0,n}+\norm{\zeta_0}_\infty}
+\frac92\p{L_{3,n}M_n+L_{\chi,n}}\frac{s_n\lambda_n^2}{\kappa^2}.
\label{eq:remainder-bound}
\end{equation}

\begin{theorem}[Linearization of the debiased estimator]
\label[theorem]{thm:bahadur}
Suppose Assumptions~\ref{ass:rsc}, \ref{ass:direction}, \ref{ass:smoothness}, and~\ref{ass:empirical} hold, $\wh\theta$ satisfies \eqref{eq:ideal-neural-lasso}--\eqref{eq:benchmark-one-sided-curvature}, and $\wh m_t$ is defined by \eqref{eq:dantzig-direction} with tolerances satisfying \eqref{eq:mu-canonical-feasible}. Then, with probability tending to one as $n\to\infty$, we have
\begin{equation}
\sup_{t\in\cT_n}
\abs{
\wt\chi_t-\chi_{0,t}^\dagger
-(\Pn-P)\psi_t
}
\le \mathfrak R_n.
\label{eq:bahadur}
\end{equation}
\end{theorem}

The proof is shown in Appendix~\ref{supp:linearization}.

\subsection{Pointwise Rate of Convergence and Asymptotic Normality}
\label{sec:function-inference}

For the debiased estimator $\wt f(x)$ at a point $x\in\cX$, the influence function is $\psi_x(Z)=m_{0,x}^\top J_0(X)u_0$ with variance $v_x^2$. If $0<v_x^2<\infty$, then \eqref{eq:bahadur} with $t=x$ and Chebyshev's inequality give the pointwise rate of convergence $\abs{\wt f(x)-f_0(x)}=O_P\p{v_x/\sqrt n+\mathfrak R_n+\abs{f_0(x)-f_0^\dagger(x)}}$. When $v_x^2\asymp s_n$ and the last two terms are $o_P(\sqrt{s_n/n})$, the rate is $\sqrt{s_n/n}$.

The asymptotic normality of the $t$-statistic $\sqrt n(\wt f(x)-f_0(x))/\wh v_x$ requires, in addition, a central limit theorem for the influence function and a consistent estimator of $v_x$.

\begin{assumption}[Lindeberg condition and consistent variance estimation]
\label[assumption]{ass:clt}
For a fixed $t\in\cT_n$, the standardized influence function satisfies a uniform Lindeberg condition over $P\in\cP_n$, $\underline v_n$ is bounded away from zero, and
\begin{equation*}
\sup_{P\in\cP_n}
\Pp_P\p{\abs{\wh v_t/v_t-1}>\eta}\to0
\end{equation*}
for every $\eta>0$.
\end{assumption}

\begin{corollary}[Pointwise normality]
\label[corollary]{cor:function-pointwise}
Suppose the conditions of Theorem~\ref{thm:bahadur} and Assumption~\ref{ass:clt} hold with $t=x$, and
\begin{equation*}
\frac{\sqrt n \mathfrak R_n}{v_x}\to0
\quad\text{and}\quad
\frac{\sqrt n\abs{f_0(x)-f_0^\dagger(x)}}{v_x}\to0.
\end{equation*}
Then, as $n\to\infty$,
\begin{equation*}
\frac{\sqrt n(\wt f(x)-f_0(x))}{\wh v_x}
\Rightarrow N(0,1),
\end{equation*}
and, for fixed $0<\alpha<1$ and the $(1-\alpha/2)$ quantile $z_{1-\alpha/2}$ of the standard normal distribution, $\sqb{\wt f(x)\pm z_{1-\alpha/2}\wh v_x/\sqrt n}$ is an asymptotic $(1-\alpha)$ confidence interval for $f_0(x)$.
\end{corollary}

\begin{proof}
By Theorem~\ref{thm:bahadur} and the two conditions, $\sqrt n(\wt f(x)-f_0(x))/v_x=\sqrt n(\Pn-P)\psi_x/v_x+o_P(1)$. The Lindeberg condition in Assumption~\ref{ass:clt} gives the asymptotic normality of the first term, and Slutsky's lemma replaces $v_x$ with $\wh v_x$.
\end{proof}

\subsection{Uniform Rate of Convergence}
\label{sec:uniform}

We next consider the process $x\mapsto\wt f(x)$ over the set $\cX$. In the rest of this section and in Section~\ref{sec:process}, the assumptions of Theorem~\ref{thm:bahadur} hold with an index set $\cT_n\supseteq\cX$, so that $\wh m_x$ is defined by \eqref{eq:dantzig-direction} at every $x\in\cX$. Let $\underline v_\cX=\inf_{x\in\cX}v_x$, $\overline v_\cX=\sup_{x\in\cX}v_x$, and
\begin{equation}
b_n^\dagger=\sup_{x\in\cX}\abs{f_0(x)-f_0^\dagger(x)}.
\label{eq:sup-bias}
\end{equation}
Probabilities and expectations that involve suprema over $\cX$ are outer probabilities and outer expectations \citep{vanderVaart1996weakconvergence}.

Suppose $\underline v_\cX>0$ for each $n$. For every $x\in\cX$, we have
\begin{equation}
\frac{\sqrt n(\wt f(x)-f_0(x))}{v_x}
=
\frac{\G\psi_x}{v_x}
+R_{1n}(x)
+R_{2n}(x),
\label{eq:uniform-linearization}
\end{equation}
where $R_{1n}(x)=\sqrt n(\wt f(x)-f_0^\dagger(x)-(\Pn-P)\psi_x)/v_x$ and $R_{2n}(x)=\sqrt n(f_0^\dagger(x)-f_0(x))/v_x$. By \eqref{eq:bahadur} and \eqref{eq:sup-bias}, we have, with probability tending to one as $n\to\infty$,
\begin{equation*}
\sup_{x\in\cX}\abs{R_{1n}(x)}\le\frac{\sqrt n \mathfrak R_n}{\underline v_\cX}
\quad\text{and}\quad
\sup_{x\in\cX}\abs{R_{2n}(x)}\le\frac{\sqrt n b_n^\dagger}{\underline v_\cX}.
\end{equation*}

The rate at which the first term in \eqref{eq:uniform-linearization} grows depends on how $m_{0,x}/v_x$ varies with $x$ and on the size of $\cX$. Let $b_{A,n}=\norm{r_0}_\infty$, where the sup norm is taken over $\operatorname{supp}(P_X)\cup\cX$.

\begin{assumption}[Regularity conditions over $\cX$]
\label[assumption]{ass:process}
The set $\cX$ is compact and $\sup_{x\in\cX}\norm x_\infty\le R_\cX$ for a constant $R_\cX$. Its covering numbers in the sup norm satisfy $N(\cX,\norm\cdot_\infty,\eta)\le(1+4R_\cX/\eta)^{d_\cX}$ for all $\eta>0$ and some $d_\cX\ge1$ independent of $n$. The standard deviations of the influence functions satisfy $\underline v_\cX\ge n^{-1}$ for all sufficiently large $n$. There are sequences $L_{m,n}$, $M_{v,n}$, $\varrho_n$, and $\Gamma_{J,n}$ such that
\begin{align}
\norm{\frac{m_{0,x}}{v_x}-\frac{m_{0,x'}}{v_{x'}}}_1
&\le L_{m,n}\norm{x-x'}_\infty
\quad\text{for all }x,x'\in\cX,
\label{eq:direction-lipschitz}\\
M_{v,n}=\sup_{x\in\cX}\frac{\norm{m_{0,x}}_1}{v_x},
\qquad
\varrho_n&=\sup_{x\in\cX}\frac{\norm{m_{0,x}}_2}{v_x},
\qquad
\Gamma_{J,n}=\sup_{x'\in\operatorname{supp}(P_X)}\norm{J_0(x')}_\infty.\nonumber
\end{align}
Moreover, $b_{A,n}$ is bounded, $M_{v,n}\norm{\zeta_0}_\infty\le1$, and there is a constant $C_L$ such that
\begin{equation}
L_{m,n}+M_{v,n}+\Gamma_{J,n}+\varrho_n^{-1}\le n^{C_L},
\qquad
M_{v,n}\Gamma_{J,n}\log n\le C_L\sqrt n.
\label{eq:polynomial-complexity}
\end{equation}
\end{assumption}

\begin{theorem}[Uniform rate of convergence]
\label[theorem]{thm:uniform-rate}
Suppose the assumptions of Theorem~\ref{thm:bahadur} hold, together with Assumptions~\ref{ass:sample}, \ref{ass:disturbances}, and~\ref{ass:process}. Then, as $n\to\infty$, we have
\begin{equation}
\sup_{x\in\cX}\frac{\abs{\G\psi_x}}{v_x}=O_P\p{\sqrt{\log n}}
\label{eq:uniform-rate-linear}
\end{equation}
and
\begin{equation}
\sup_{x\in\cX}\abs{\wt f(x)-f_0(x)}
=O_P\p{\overline v_\cX\sqrt{\frac{\log n}{n}}+\mathfrak R_n+b_n^\dagger}.
\label{eq:uniform-rate}
\end{equation}
\end{theorem}

The proof is shown in Appendix~\ref{supp:uniform-rate}.

\subsection{Uniform Rate of Convergence over the Compositional Class}
\label{sec:class-uniform}

For $f_0\in\cF$, the three terms in \eqref{eq:uniform-rate} can be written as functions of the sparsity level $s_n$. The following conditions on the approximation error, the approximation bias, the variance and the remainder are imposed on one approximating neural network $f_{\theta_0}$, together with Assumptions~\ref{ass:direction}--\ref{ass:empirical}.

The approximation error in the sup norm satisfies
\begin{equation}
\sup_{f_0\in\cF}
\inf_{\substack{\norm{\theta}_0\le s:\\
\norm{P U_\theta}_\infty\le c_S\lambda_n}}
\norm{f_\theta-f_0}_\infty
\le C s^{-\gamma_*/\bar t_*}\ell_s,
\label{eq:approx-upper}
\end{equation}
where $\ell_s\ge1$ is polylogarithmic in $s$. Without the restriction on $PU_\theta$, Proposition~\ref{prop:besov-network-approximation}(ii) gives this bound with $\ell_s=(\log s)^{\gamma_*/\bar t_*+\iota}$.

The approximation bias is bounded by a multiple of the approximation error. For a parameter $\theta$ with $\norm{PU_\theta}_\infty\le c_S\lambda_n$, suppose that the equation $H(\theta)m_{\theta,x}=J_\theta(x)$ has a solution $m_{\theta,x}$, and let
\begin{equation*}
f_\theta^\dagger(x)
=
f_\theta(x)+m_{\theta,x}^\top P[J_\theta(X)(f_0(X)-f_\theta(X))],
\end{equation*}
which is \eqref{eq:function-dagger} with $\theta$ in place of $\theta_0$. If
\begin{equation}
\sup_{x\in\cX}P\abs{m_{\theta,x}^\top J_\theta(X)}\le L_s,
\label{eq:dagger-envelope}
\end{equation}
then, with the sup norm taken over $\operatorname{supp}(P_X)\cup\cX$,
\begin{equation}
\sup_{x\in\cX}\abs{f_0(x)-f_\theta^\dagger(x)}
\le (1+L_s)\norm{f_0-f_\theta}_\infty,
\label{eq:dagger-bias-transfer}
\end{equation}
because $f_0(x)-f_\theta^\dagger(x)=r_\theta(x)-P\sqb{m_{\theta,x}^\top J_\theta(X)r_\theta(X)}$ for $r_\theta=f_0-f_\theta$. We suppose that $\theta_0$ attains the order of the approximation error in \eqref{eq:approx-upper} and satisfies \eqref{eq:dagger-envelope}, so that, with $\ell_s^\dagger=(1+L_s)\ell_s$, we have
\begin{equation}
\sup_{x\in\cX}\abs{f_0(x)-f_{\theta_0}^\dagger(x)}
\lesssim s_n^{-\gamma_*/\bar t_*}\ell_{s_n}^\dagger.
\label{eq:corrected-bias-upper}
\end{equation}

The size of the support of $m_{0,x}$ and the variance satisfy
\begin{equation}
q_n\lesssim s_n,
\qquad
v_x^2\asymp s_n
\label{eq:function-scaling}
\end{equation}
uniformly over $\cX$. Let $\mathfrak R_{n,x}$ denote the right-hand side of \eqref{eq:remainder-bound} computed with the tolerance $\mu_{x,n}$ and with the bounds in Assumptions~\ref{ass:direction} and~\ref{ass:smoothness} for the single estimand $f_0(x)$. The linearization \eqref{eq:bahadur} is required to hold over $x\in\cX$ with $\sup_{x\in\cX}\mathfrak R_{n,x}$ in place of $\mathfrak R_n$, and
\begin{equation}
\sup_{x\in\cX}\mathfrak R_{n,x}\le A_n\frac{s_n\log p_n}{n}
\label{eq:function-remainder}
\end{equation}
with probability tending to one, for a deterministic sequence $A_n\ge1$.

At the sparsity level
\begin{equation}
s_n\asymp\p{\frac{n}{\log n}}^{\bar t_*/(2\gamma_*+\bar t_*)},
\label{eq:minimax-band-sparsity}
\end{equation}
the bound $\sqrt{s_n\log n/n}$ on the sample average and the bound \eqref{eq:corrected-bias-upper} on the approximation bias are of the same order up to the factor $\ell_{s_n}^\dagger$.

\begin{corollary}[Uniform rate of convergence over the compositional class]
\label[corollary]{cor:sup-norm-rate}
Consider a family $\mathcal P_n$ of distributions whose regression functions belong to $\cF$. Suppose the conditions of Theorem~\ref{thm:uniform-rate} hold uniformly over $\mathcal P_n$. For each distribution, suppose \eqref{eq:corrected-bias-upper}, \eqref{eq:function-scaling}, and \eqref{eq:function-remainder} hold at the same $s_n$-sparse $\theta_0$ used in that theorem, with uniform bounds over $\mathcal P_n$. Let $A_n$ be polylogarithmic in $n$ and $\log p_n\asymp\log n$. Then, as $n\to\infty$, uniformly over $\mathcal P_n$, we have
\begin{equation*}
\sup_{x\in\cX}\abs{\wt f(x)-f_0(x)}
=O_P\p{\sqrt{\frac{s_n\log n}{n}}+s_n^{-\gamma_*/\bar t_*}\ell_{s_n}^\dagger+A_n\frac{s_n\log n}{n}}.
\end{equation*}
If $\ell_{s_n}^\dagger=(1+L_{s_n})\ell_{s_n}$ is bounded by a fixed power of $\log n$ uniformly over $\mathcal P_n$, then the choice \eqref{eq:minimax-band-sparsity} gives the rate $(\log n/n)^{\gamma_*/(2\gamma_*+\bar t_*)}\operatorname{polylog}(n)$ uniformly over $\mathcal P_n$.
\end{corollary}

\begin{proof}
Under \eqref{eq:function-scaling}, $\overline v_\cX\lesssim\sqrt{s_n}$. At the parameter $\theta_0$ in Theorem~\ref{thm:uniform-rate}, \eqref{eq:corrected-bias-upper} bounds $b_n^\dagger$ and \eqref{eq:function-remainder} bounds the remainder of the linearization, which is the only use of $\mathfrak R_n$ in the proof of that theorem. The theorem gives the first claim. At \eqref{eq:minimax-band-sparsity}, $\sqrt{s_n\log n/n}$ and $s_n^{-\gamma_*/\bar t_*}\ell_{s_n}^\dagger$ are each bounded by $(\log n/n)^{\gamma_*/(2\gamma_*+\bar t_*)}$ times a fixed power of $\log n$, and $A_ns_n\log n/n$ is of smaller polynomial order because $\gamma_*>0$.
\end{proof}

\section{Gaussian Process Approximation and Confidence Bands}
\label{sec:process}

We approximate the estimation error of $\wt f$ over $\cX$, divided at each point by the standard deviation $v_x/\sqrt n$ of the sample average in \eqref{eq:bahadur}, by a Gaussian process. A multiplier bootstrap then gives the critical value of uniform confidence bands for the regression function. For the compositional class, we state the conditions on the sparsity level $s_n$ under which the confidence intervals and bands are valid.

\subsection{Gaussian Process Approximation}
\label{sec:gaussian-approximation}

The process $x\mapsto\G\psi_x/v_x$ in \eqref{eq:uniform-linearization} need not converge weakly in $\ell^\infty(\cX)$, and we approximate it by a Gaussian process that changes with $n$. Let
\begin{equation*}
\mathcal V_n=\operatorname{span}\{m_{0,x}:x\in\cX\}\subseteq\R^{p_n},
\end{equation*}
and let $O_n\in\R^{p_n\times k_n}$ have orthonormal columns whose span contains $\mathcal V_n$, so that $m_{0,x}=O_n\alpha_x$ with $\alpha_x=O_n^\top m_{0,x}$ and $\norm{\alpha_x}_2=\norm{m_{0,x}}_2$. The projected score and its covariance matrix are
\begin{equation*}
g(Z)=O_n^\top U_{\theta_0}(Z)=O_n^\top J_0(X)u_0,
\qquad
\Omega_n=\Var(g(Z))\in\R^{k_n\times k_n},
\end{equation*}
and we have $\psi_x=\alpha_x^\top g$ and $v_x^2=\alpha_x^\top\Omega_n\alpha_x$. The coupling in the Euclidean norm uses the quantities
\begin{equation*}
\xi_{V,n}=\sup_{x'\in\operatorname{supp}(P_X)}\norm{O_n^\top J_0(x')}_2,
\qquad
\lambda_{V,n}=\norm{O_n^\top G_0O_n}_{\op},
\qquad
\beta_{3,n}=\E\sqb{\norm{O_n^\top J_0(X)}_2^3\abs{u_0}^3},
\end{equation*}
and the coupling in the sup norm uses the quantities
\begin{equation*}
\varsigma_n=\sup_{x\in\cX}\frac{\norm{\alpha_x}_1}{v_x},
\qquad
\xi_{V,n}^\infty=\sup_{x'\in\operatorname{supp}(P_X)}\norm{O_n^\top J_0(x')}_\infty,
\qquad
\beta_{\infty,n}=\E\sqb{\norm{\bar g}_2^2\norm{\bar g}_\infty}+\E\sqb{\norm{T}_2^2\norm{T}_\infty},
\end{equation*}
where $\bar g=g(Z)-Pg$ and $T\sim N(0,\Omega_n)$.

Let $a_n\ge1$ be a sequence such that
\begin{equation}
\frac{a_n^3\varrho_n^3k_n\beta_{3,n}}{\sqrt n}\to0
\label{eq:yurinskii-rate}
\end{equation}
or
\begin{equation}
\frac{a_n^3\varsigma_n^3\beta_{\infty,n}\log(2k_n)}{\sqrt n}\to0.
\label{eq:linf-coupling-rate}
\end{equation}
For a random vector $\mathcal N_n\sim N(0,\Omega_n)$, the process
\begin{equation}
\mathbb B_n(x)=\frac{\alpha_x^\top \mathcal N_n}{v_x},
\qquad x\in\cX,
\label{eq:gaussian-process}
\end{equation}
is a centered Gaussian process with unit variances and covariance function $\E\sqb{\mathbb B_n(x)\mathbb B_n(x')}=\alpha_x^\top\Omega_n\alpha_{x'}/(v_xv_{x'})$.

\begin{theorem}[Strong approximation by a Gaussian process]
\label[theorem]{thm:process-approximation}
Suppose the conditions of Theorem~\ref{thm:uniform-rate} hold and $a_n$ satisfies \eqref{eq:yurinskii-rate} or \eqref{eq:linf-coupling-rate}. Then, on a suitably enlarged probability space, there is a random vector $\mathcal N_n\sim N(0,\Omega_n)$ such that, as $n\to\infty$, the process \eqref{eq:gaussian-process} satisfies
\begin{equation}
\sup_{x\in\cX}\abs{\frac{\G\psi_x}{v_x}-\mathbb B_n(x)}=o_P(a_n^{-1}).
\label{eq:linear-coupling}
\end{equation}
The process $\mathbb B_n$ has Lipschitz continuous paths and
\begin{equation}
\E\sqb{\sup_{x\in\cX}\abs{\mathbb B_n(x)}}\le C\sqrt{\log n}.
\label{eq:gaussian-sup}
\end{equation}
If, in addition, $\sqrt n \mathfrak R_n/\underline v_\cX=o_P(a_n^{-1})$ holds, then
\begin{equation}
\frac{\sqrt n(\wt f(x)-f_0^\dagger(x))}{v_x}=\mathbb B_n(x)+o_P(a_n^{-1})
\quad\text{in }\ell^\infty(\cX),
\label{eq:process-approximation-dagger}
\end{equation}
and if also $\sqrt n b_n^\dagger/\underline v_\cX=o(a_n^{-1})$ holds, then
\begin{equation}
\frac{\sqrt n(\wt f(x)-f_0(x))}{v_x}=\mathbb B_n(x)+o_P(a_n^{-1})
\quad\text{in }\ell^\infty(\cX).
\label{eq:process-approximation}
\end{equation}
\end{theorem}

The proof is shown in Appendix~\ref{supp:process-proofs}.

\subsection{Multiplier Bootstrap}
\label{sec:multiplier}

The critical value of the bands is obtained from a Gaussian multiplier process. Let $\xi_1,\ldots,\xi_n$ be $N(0,1)$ variables that are independent of each other and of the data. The multiplier process is
\begin{equation}
Z_n^*(x)
=
\frac{1}{\sqrt n}
\sum_{i=1}^n
\xi_i
\frac{\wh\psi_{i,x}-\Pn\wh\psi_x}{\wh v_x},
\qquad x\in\cX,
\label{eq:process-multiplier}
\end{equation}
where $\wh\psi_{i,x}$ and $\wh v_x$ are given by \eqref{eq:estimated-influence} and \eqref{eq:estimated-variance}. Let $c_{1-\alpha}^*$ be the conditional $(1-\alpha)$ quantile of $\sup_{x\in\cX}\abs{Z_n^*(x)}$ given $Z_1,\ldots,Z_n$.

The accuracy of the multiplier process depends on the estimation of the influence functions and of the covariance matrix of the projected score. For $j=1,\ldots,p_n$, let $\wh U^{(j)}$ and $U_0^{(j)}$ denote the $j$th elements of $U_{\wh\theta}$ and $U_{\theta_0}$, and let
\begin{equation}
\begin{gathered}
\wh\sigma_U=\max_{1\le j\le p_n}\p{\Pn\p{\wh U^{(j)}}^2}^{1/2},
\qquad
\delta_U=\max_{1\le j\le p_n}\p{\Pn\p{\wh U^{(j)}-U_0^{(j)}}^2}^{1/2},\\
\bar e_n=\sup_{x\in\cX}\frac{\norm{\wh m_x-m_{0,x}}_1}{v_x}\wh\sigma_U+M_{v,n}\delta_U.
\end{gathered}
\label{eq:influence-error-process}
\end{equation}
Let $\wh\Omega_n=\Pn\sqb{(g-\Pn g)(g-\Pn g)^\top}$ and $\epsilon_{\Omega,n}=\norm{\wh\Omega_n-\Omega_n}_{\op}$.

\begin{theorem}[Estimation of the influence functions and the covariance matrix]
\label[theorem]{thm:matrix-estimation}
Suppose the conditions of Theorem~\ref{thm:uniform-rate} hold.
\begin{enumerate}
\item On the event of Theorem~\ref{thm:bahadur},
\begin{equation}
\sup_{x\in\cX}\abs{\frac{\wh v_x}{v_x}-1}
\le\bar e_n+\varrho_n^2\norm{\wh\Omega_n-\Omega_n}_{\op}.
\label{eq:variance-process-bound}
\end{equation}
\item With $k_n^\circ=\max\cb{k_n,2}$, as $n\to\infty$,
\begin{equation}
\norm{\wh\Omega_n-\Omega_n}_{\op}
=O_P\p{
\frac{\xi_{V,n}^2\log n\log k_n^\circ}{n}
+\sqrt{\frac{\xi_{V,n}^2\lambda_{V,n}\log n\log k_n^\circ}{n}}
+\lambda_{V,n}\sqrt{\frac{k_n}{n}}
+\frac{\lambda_{V,n}k_n}{n}
}.
\label{eq:matrix-rate}
\end{equation}
\item Suppose, in addition, that $\sup_{\theta\in\cB_n}\Pn(a^\top H_Z(\theta)b)^2\le\Gamma_{H,n}^2\norm a_1^2\norm b_2^2$ for all $a\in\R^{p_n}$ and $b\in\mathcal K_n$ with probability tending to one. Then, with probability tending to one, we have
\begin{equation*}
\delta_U\le\frac{3\Gamma_{H,n}\sqrt{s_n}\lambda_n}{\kappa},
\qquad
\bar e_n\le
\frac{8q_n\mu_n}{\kappa_m\underline v_\cX}
\p{\Gamma_{J,n}\p{\Pn u_0^2}^{1/2}+\delta_U}
+M_{v,n}\delta_U.
\end{equation*}
\end{enumerate}
\end{theorem}

The proof is shown in Appendix~\ref{supp:multiplier}.

When these errors are small, the multiplier process has approximately the same distribution as $\mathbb B_n$.

\begin{theorem}[Gaussian multiplier bootstrap]
\label[theorem]{thm:multiplier-process}
Suppose the conditions of Theorem~\ref{thm:process-approximation} hold for a sequence $a_n\ge1$, and
\begin{equation}
\sqrt{\log p_n} \bar e_n
+\sqrt{\log n} \p{\bar e_n+\varrho_n^2\epsilon_{\Omega,n}}
+\varrho_n\sqrt{\log n}
\min\cb{\epsilon_{\Omega,n}^{1/2},\frac{\epsilon_{\Omega,n}}{\lambda_{\min}(\Omega_n)^{1/2}}}
=o_P(a_n^{-1}),
\label{eq:multiplier-rate}
\end{equation}
where the last ratio is $+\infty$ for $\lambda_{\min}(\Omega_n)=0$. Then, on a suitably enlarged probability space, there is a centered Gaussian process $\mathbb B_n^*$ on $\cX$ that is independent of the data and has the same distribution as $\mathbb B_n$, such that, for every $\eta>0$, as $n\to\infty$,
\begin{equation}
\Pp\p{\sup_{x\in\cX}\abs{Z_n^*(x)-\mathbb B_n^*(x)}>\eta a_n^{-1}\Bigm| Z_1,\ldots,Z_n}\to_P0.
\label{eq:multiplier-coupling}
\end{equation}
\end{theorem}

The proof is shown in Appendix~\ref{supp:multiplier}.

\subsection{Uniform Confidence Bands}
\label{sec:confidence-bands}

We consider two bands centered at $\wt f(x)$. The first has asymptotic coverage probability $1-\alpha$ when the approximation bias and the remainder of the linearization are negligible, and the second has at least this coverage without that condition. The second is enlarged by a deterministic function $b_n$ on $\cX$ that bounds the bias and by a deterministic sequence $\overline R_n$ that bounds the remainder:
\begin{align}
\cI_n(x)
&=
\sqb{
\wt f(x)-c_{1-\alpha}^*\frac{\wh v_x}{\sqrt n},
\wt f(x)+c_{1-\alpha}^*\frac{\wh v_x}{\sqrt n}
},
\label{eq:uniform-band}\\
\cI_n^{\mathrm B}(x)
&=
\sqb{
\wt f(x)-c_{1-\alpha}^*\frac{\wh v_x}{\sqrt n}-b_n(x)-\overline R_n,
\wt f(x)+c_{1-\alpha}^*\frac{\wh v_x}{\sqrt n}+b_n(x)+\overline R_n
},
\qquad x\in\cX.
\label{eq:bias-aware-process-band}
\end{align}

\begin{theorem}[Uniform confidence bands]
\label[theorem]{thm:uniform-band}
Suppose the conditions of Theorems~\ref{thm:process-approximation} and~\ref{thm:multiplier-process} hold with $a_n=(\log n)^{1/2}$.
\begin{enumerate}
\item If the remainder and the bias $b_n^\dagger$ satisfy
\begin{equation}
\sqrt{\log n} \frac{\sqrt n}{\underline v_\cX}\p{\mathfrak R_n+b_n^\dagger}\to_P0,
\label{eq:band-remainder-process}
\end{equation}
then, as $n\to\infty$, the coverage probability satisfies
\begin{equation*}
\Pp\p{f_0(x)\in\cI_n(x)\text{ for all }x\in\cX}\to1-\alpha.
\end{equation*}
\item If $b_n(x)\ge\abs{f_0(x)-f_0^\dagger(x)}$ for all $x\in\cX$ and $\Pp(\mathfrak R_n\le\overline R_n)\to1$, then the enlarged band satisfies
\begin{equation}
\liminf_{n\to\infty}\Pp\p{f_0(x)\in\cI_n^{\mathrm B}(x)\text{ for all }x\in\cX}\ge1-\alpha,
\label{eq:bias-aware-process-coverage}
\end{equation}
without \eqref{eq:band-remainder-process}.
\item In both cases the critical value satisfies $c_{1-\alpha}^*=O_P(\sqrt{\log n})$. With probability tending to one, we have, uniformly in $x\in\cX$,
\begin{equation}
\operatorname{diam}(\cI_n(x))\le Cv_x\sqrt{\frac{\log n}{n}},
\qquad
\operatorname{diam}(\cI_n^{\mathrm B}(x))\le Cv_x\sqrt{\frac{\log n}{n}}+2b_n(x)+2\overline R_n.
\label{eq:uniform-band-width}
\end{equation}
\end{enumerate}
\end{theorem}

The proof is shown in Appendix~\ref{supp:uniform-bands}.

Appendix~\ref{supp:finite-targets} gives simultaneous confidence sets for finite families of estimands.

\subsection{Confidence Intervals and Bands over the Compositional Class}
\label{sec:class-bands}

For $f_0\in\cF$, condition \eqref{eq:band-remainder-process} becomes a condition on $s_n$. Under \eqref{eq:function-scaling}, the standard error of $\wt f(x)$ is of order $\sqrt{s_n/n}$. The bound \eqref{eq:corrected-bias-upper} on the approximation bias and the bound \eqref{eq:function-remainder} on the remainder are negligible relative to it if
\begin{equation}
s_n
\gg
n^{\bar t_*/(2\gamma_*+\bar t_*)}
(\ell_{s_n}^\dagger)^{2\bar t_*/(2\gamma_*+\bar t_*)}
\label{eq:undersmooth-lower}
\end{equation}
and
\begin{equation}
\frac{A_n\sqrt{s_n}\log p_n}{\sqrt n}\to0.
\label{eq:function-upper}
\end{equation}
For the band, condition \eqref{eq:band-remainder-process} requires the ratios of the remainder and the approximation bias to the standard error to be $o((\log n)^{-1/2})$, and the conditions become
\begin{equation}
\frac{A_n\sqrt{s_n}\log p_n\sqrt{\log n}}{\sqrt n}\to0
\label{eq:simultaneous-remainder}
\end{equation}
and
\begin{equation}
s_n
\gg
(n\log n)^{\bar t_*/(2\gamma_*+\bar t_*)}
(\ell_{s_n}^\dagger)^{2\bar t_*/(2\gamma_*+\bar t_*)}.
\label{eq:simultaneous-undersmooth-lower}
\end{equation}

\begin{theorem}[Confidence intervals and bands over the compositional class]
\label[theorem]{thm:function-rate}
Suppose \eqref{eq:approx-upper}, \eqref{eq:dagger-bias-transfer}, \eqref{eq:corrected-bias-upper}, \eqref{eq:function-scaling}, and \eqref{eq:function-remainder} hold uniformly over $\cF$, $\log p_n\asymp\log n$, and the linearization of Theorem~\ref{thm:bahadur} holds with remainder bounded by $\mathfrak R_{n,x}$ uniformly in $x$ and over $\cF$. Suppose also that Assumption~\ref{ass:clt} holds uniformly over $\cF$ for each $x$.
\begin{enumerate}
\item If \eqref{eq:undersmooth-lower} and \eqref{eq:function-upper} hold, then the pointwise confidence interval in Corollary~\ref{cor:function-pointwise} is valid uniformly over $\cF$ as $n\to\infty$.
\item If, in addition, the conditions of Theorems~\ref{thm:process-approximation} and~\ref{thm:multiplier-process} hold uniformly with $a_n=(\log n)^{1/2}$, and \eqref{eq:simultaneous-remainder} and \eqref{eq:simultaneous-undersmooth-lower} hold, then the coverage probability $\Pp(f_0(x)\in\cI_n(x)\text{ for all }x\in\cX)$ of the band \eqref{eq:uniform-band} converges to $1-\alpha$ uniformly over $\cF$ as $n\to\infty$.
\end{enumerate}
\end{theorem}

The proof is shown in Appendix~\ref{supp:uniform-bands}.

\section{Linear Functionals}
\label{sec:linear-functionals}

We extend the results of Sections~\ref{sec:debiased-inference} and~\ref{sec:process} from the values of the regression function to the linear functionals $L_wf_0$, $w\in\mathcal W_n$, of \eqref{eq:linear-functional}. For smooth activations, $f_\theta(x)$ has bounded mixed derivatives in $(\theta,x)$ on $\cB_n\times\cX$, so that
\begin{equation*}
\chi_w(\theta)=L_wf_\theta,
\qquad
a_{0,w}=L_wJ_0,
\qquad
\nabla_\theta^2\chi_w(\theta)=L_wK_\theta,
\end{equation*}
with $L_w$ applied to each element of $J_0$ and $K_\theta$. The influence function $\psi_w$ and its variance $v_w^2$ are given by \eqref{eq:influence} with $t=w$, and the approximation bias of the debiased estimator $\wt\chi_w$ is
\begin{equation}
L_wf_0-\chi_{0,w}^\dagger=L_wr_0-m_{0,w}^\top P\sqb{J_0r_0},
\label{eq:functional-bias}
\end{equation}
where $m_{0,w}$ and $\chi_{0,w}^\dagger$ are defined by \eqref{eq:population-direction} and \eqref{eq:dagger-target}.

\subsection{Pointwise Rate of Convergence and Inference}

For a single functional, the results of Section~\ref{sec:function-inference} hold with the influence function $\psi_w$ and the approximation bias \eqref{eq:functional-bias} in place of the corresponding quantities for a function value. The constant $L_{\chi,n}$ in \eqref{eq:target-smooth} then bounds $\abs{\Delta^\top(L_wK_\theta)\Delta}/\norm\Delta_2^2$ over $\theta\in\cB_n$ and nonzero $\Delta\in\mathcal K_n$. If $0<v_w^2<\infty$, Chebyshev's inequality and \eqref{eq:bahadur} with $t=w$ give the pointwise rate of convergence $\abs{\wt\chi_w-L_wf_0}=O_P\p{v_w/\sqrt n+\mathfrak R_n+\abs{L_wf_0-\chi_{0,w}^\dagger}}$.

\begin{corollary}[Pointwise inference for linear functionals]
\label[corollary]{cor:functional-pointwise}
Suppose the conditions of Theorem~\ref{thm:bahadur} and Assumption~\ref{ass:clt} hold with $t=w$. If, as $n\to\infty$,
\begin{equation*}
\frac{\sqrt n \mathfrak R_n}{v_w}\to0
\quad\text{and}\quad
\frac{\sqrt n\abs{L_wf_0-\chi_{0,w}^\dagger}}{v_w}\to0,
\end{equation*}
then
\begin{equation*}
\frac{\sqrt n(\wt\chi_w-L_wf_0)}{\wh v_w}
\Rightarrow N(0,1),
\end{equation*}
uniformly over any distribution class on which the conditions hold uniformly, and $\sqb{\wt\chi_w\pm z_{1-\alpha/2}\wh v_w/\sqrt n}$ is an asymptotic $(1-\alpha)$ confidence interval for $L_wf_0$.
\end{corollary}

\begin{proof}
The proof is that of Corollary~\ref{cor:function-pointwise} with $w$ in place of $x$ and \eqref{eq:functional-bias} in place of $f_0(x)-f_0^\dagger(x)$.
\end{proof}

\subsection{Simultaneous Confidence Intervals for Several Functionals}

For a finite family $\mathcal W_n$ with $N_n=\abs{\mathcal W_n}\ge2$, let $Z_n^*(w)$, $w\in\mathcal W_n$, be the multiplier process \eqref{eq:process-multiplier} with $w$ in place of $x$, and let $c_{1-\alpha}^*$ be the conditional $(1-\alpha)$ quantile of $\max_{w\in\mathcal W_n}\abs{Z_n^*(w)}$.

\begin{theorem}[Simultaneous confidence intervals for a finite family of linear functionals]
\label[theorem]{thm:functional-band}
Suppose Theorem~\ref{thm:bahadur} holds uniformly over $t\in\mathcal W_n$ and Assumption~\ref{ass:gaussian} in Appendix~\ref{supp:finite-targets} holds with $\cG_n=\mathcal W_n$. If, as $n\to\infty$,
\begin{equation*}
\sqrt{\log N_n}
\max_{w\in\mathcal W_n}
\frac{\sqrt n}{v_w}
\p{
\mathfrak R_n+\abs{L_wf_0-\chi_{0,w}^\dagger}
}
\to0,
\end{equation*}
then
\begin{equation*}
\Pp\p{
L_wf_0\in
\sqb{
\wt\chi_w-c_{1-\alpha}^*\frac{\wh v_w}{\sqrt n},
\wt\chi_w+c_{1-\alpha}^*\frac{\wh v_w}{\sqrt n}
}
\text{ for every }w\in\mathcal W_n
}
\to1-\alpha,
\end{equation*}
uniformly over distribution classes satisfying the assumptions uniformly.
\end{theorem}

\begin{proof}
The claim is the first part of Theorem~\ref{thm:grid-band} in Appendix~\ref{supp:finite-targets} with $\cG_n=\mathcal W_n$ and $\mathfrak R_{n,t}=\mathfrak R_n$, because $\chi_{0,w}=L_wf_0$ and the approximation bias of $\wt\chi_w$ is \eqref{eq:functional-bias}.
\end{proof}

When the remainder and the approximation bias are not negligible, the second part of Theorem~\ref{thm:grid-band} gives intervals enlarged by bounds on these two terms.

\begin{remark}[Continuum of functionals]
When the index set $\mathcal W$ is a compact subset of a Euclidean space, the expansion \eqref{eq:uniform-linearization} and Theorems~\ref{thm:uniform-rate}, \ref{thm:process-approximation}, \ref{thm:multiplier-process} and~\ref{thm:uniform-band} hold for the process $w\mapsto\wt\chi_w$ over $\mathcal W$ with the same proofs. The assumptions of Theorem~\ref{thm:bahadur} are imposed with $\cT_n\supseteq\mathcal W$, and Assumption~\ref{ass:process} and the conditions of Sections~\ref{sec:uniform} and~\ref{sec:process} are imposed with $w$, $m_{0,w}$, $\psi_w$, $v_w$ and the approximation bias \eqref{eq:functional-bias} in place of the corresponding quantities for a function value.
\end{remark}

\section{Numerical Experiments}
\label{sec:numerical-experiments}

We generate data from known regression functions and evaluate the estimation error at individual covariate values and its maximum over a set of covariate values. We first estimate only the output weights, then estimate the hidden units as well, and finally consider a single-index model and piecewise linear regression. Appendix~\ref{supp:additional-numerical-experiments} gives the details of the designs and further results.

\subsection{Regression with Fixed Hidden Units}
\label{sec:experiments-fixed}

We fix the hidden units of a neural network and estimate only the output weights by penalized least squares, which makes the neural network linear in the estimated parameters. We take $20$ basis functions formed from second differences of the Softplus function, a regression function with five nonzero output weights, and a nonuniform fixed design of size $1{,}000$. When the debiasing step uses the inverse of the empirical Gram matrix, the debiased estimator equals the least squares estimator. Since the disturbances are Gaussian, the estimation errors of this estimator at $91$ evaluation points in $[0.05,0.95]$ are jointly Gaussian with mean zero conditional on the design. We compute their standard deviations, which are the standard errors, from the known variance of the disturbances.

At $x=0.5$, the absolute estimation error is at most $1.96$ standard errors in $94.1\%$ of $1{,}000$ samples, but this holds at all $91$ points simultaneously in only $21.0\%$ of them. With the $95\%$ critical value $3.226$ of the Gaussian multiplier process in place of $1.96$, this proportion is $96.1\%$.

\begin{figure}[t]
\centering
\begin{minipage}[t]{0.49\linewidth}
\centering
\includegraphics[width=\linewidth]{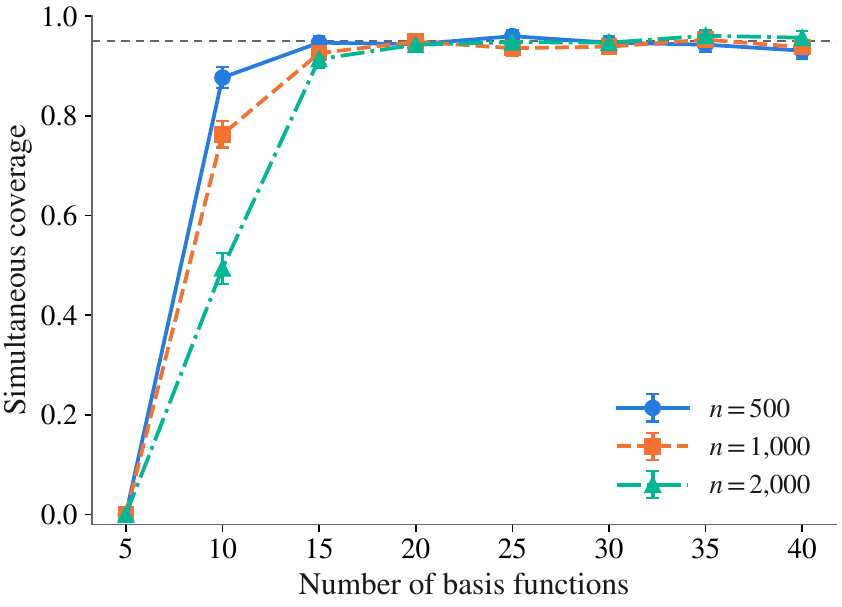}
\end{minipage}
\begin{minipage}[t]{0.49\linewidth}
\centering
\includegraphics[width=\linewidth]{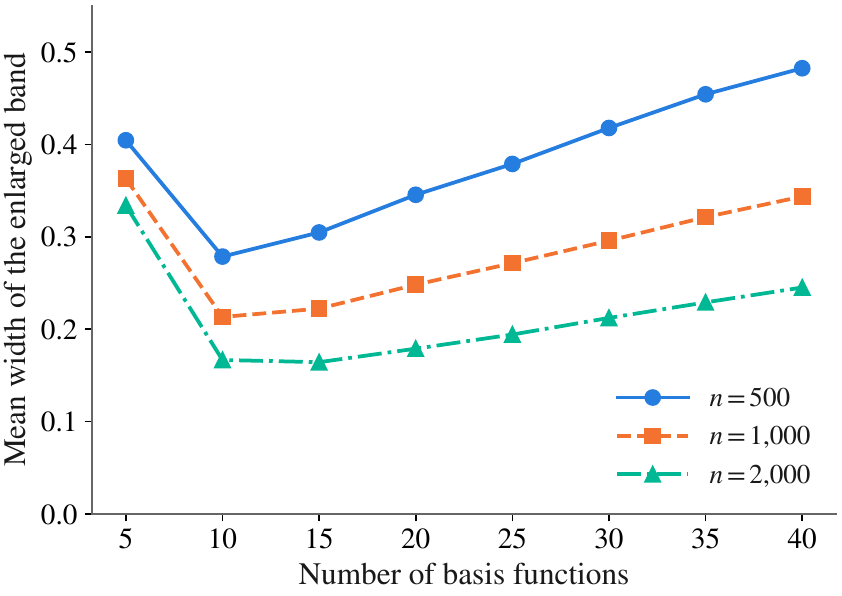}
\end{minipage}
\caption{Bands in the regression with fixed hidden units against the number of basis functions. Left: simultaneous coverage of the band $\cI_n$, with vertical bars extending $1.96$ Monte Carlo standard errors in each direction and a dashed line at the nominal level. Right: mean width of the enlarged band $\cI_n^{\mathrm B}$.}
\label{fig:sieve-frontier}
\end{figure}

When the regression function is not in the span of the basis functions, the least squares estimator is centered at the projection of the regression function onto this span under the design. For the regression function $\sin(2\pi x)+0.5\sin(4\pi x)$ on equispaced designs, a larger number of basis functions reduces the approximation error, which is the difference between the regression function and this projection, and increases the standard deviation of the estimator. We compute the band $\cI_n$ in \eqref{eq:uniform-band} and the enlarged band $\cI_n^{\mathrm B}$ in \eqref{eq:bias-aware-process-band}, where $b_n$ is the maximum absolute approximation error over the evaluation points and $\overline R_n=0$. Figure~\ref{fig:sieve-frontier} shows the simultaneous coverage of $\cI_n$ and the mean width of $\cI_n^{\mathrm B}$. With $5$ basis functions, the band $\cI_n$ does not cover the regression function in any sample, and with $20$ or more, its coverage lies between $0.931$ and $0.961$. The enlarged band has coverage at least $0.936$ in every setting. Its mean width is smallest with $10$ basis functions at $n=500$ and $n=1{,}000$ and with $15$ at $n=2{,}000$, because the standard deviation of the estimator decreases with $n$ whereas the approximation error does not.

\subsection{Regression with Estimated Hidden Units}
\label{sec:experiments-estimated}

We estimate the weights and biases of the hidden units together with the output weights and the output bias. The regression function is one of the neural networks $\rho(3x_1-3x_2-1)-\rho(2x_1+3x_2-1)$ and $\rho(3x_1-3x_2)-\rho(2x_1+3x_2)$, whose hidden biases equal $-1$ and $0$, respectively. The covariate has dimension $d=500$, so that the neural network with two hidden units has $p_n=1{,}005$ weights and biases. In the debiasing step, we compare the Hessian $\wh H$ in \eqref{eq:empirical-hessian} with the Gauss--Newton matrix $\Pn\sqb{J_{\wh\theta}J_{\wh\theta}^\top}$, which omits the second term of $\wh H$.

Table~\ref{tab:softplus-function} shows the estimation errors and the widths of the uniform confidence bands over $100$ points. For both regression functions, the errors of all three estimators fall as $n$ increases, and both debiased estimators have smaller maximum errors than the penalized estimator at every sample size. When the hidden biases are zero, the maximum errors of the debiased estimators are less than half of that of the penalized estimator. The errors are larger when the hidden biases equal $-1$, because the $\ell_1$ penalty shrinks them and at least one of them is estimated as zero in every sample. The estimates of the other weights compensate for this change, so that the error of the estimated regression function falls with $n$, whereas $\norm{\wh\theta-\theta_0}_1$ does not.

\begin{table}[t]
\centering
\caption{Estimation errors and widths of the uniform confidence bands in the two-unit neural network with $d=500$ and $p_n=1{,}005$, averaged over $1{,}000$ samples. The maximum error is the maximum absolute error over $100$ points.}
\label{tab:softplus-function}
\scalebox{0.8}{
\begin{tabular}{crrrrrrrr}
\toprule
\multirow{2}{*}{\shortstack{Hidden\\biases}} & & $\norm{\wh\theta-\theta_0}_1$ & $L_2(P_X)$ error & \multicolumn{3}{c}{Maximum error} & \multicolumn{2}{c}{Width of the band} \\
\cmidrule(lr){3-3}\cmidrule(lr){4-4}\cmidrule(lr){5-7}\cmidrule(lr){8-9}
& $n$ & Penalized & Penalized & Penalized & Hessian & Gauss--Newton & Hessian & Gauss--Newton \\
\midrule
\multirow{4}{*}{$-1$} & 1,000 & 4.28 & 0.255 & 0.855 & 0.487 & 0.507 & 0.124 & 0.134 \\
 & 2,000 & 4.45 & 0.160 & 0.545 & 0.347 & 0.349 & 0.075 & 0.081 \\
 & 4,000 & 4.84 & 0.129 & 0.434 & 0.268 & 0.284 & 0.053 & 0.056 \\
 & 8,000 & 4.99 & 0.113 & 0.367 & 0.233 & 0.249 & 0.039 & 0.041 \\
\midrule
\multirow{4}{*}{$0$} & 1,000 & 2.38 & 0.147 & 0.432 & 0.182 & 0.174 & 0.097 & 0.102 \\
 & 2,000 & 2.04 & 0.078 & 0.242 & 0.108 & 0.105 & 0.064 & 0.067 \\
 & 4,000 & 1.85 & 0.050 & 0.164 & 0.073 & 0.072 & 0.046 & 0.048 \\
 & 8,000 & 1.71 & 0.036 & 0.121 & 0.054 & 0.053 & 0.034 & 0.035 \\
\bottomrule
\end{tabular}
}
\end{table}

None of the bands covers the regression function at all $100$ points in any sample. Since $f_0=f_{\theta_0}$, the error $\wt f(x)-f_0(x)$ of the debiased estimator is, by \eqref{eq:supp-master-decomp} with $m=0$, the sum of $\wh m_x^\top\Pn U_{\theta_0}$, $(\wh a_x-\wh H\wh m_x)^\top(\wh\theta-\theta_0)$, and a term that is quadratic in $\wh\theta-\theta_0$. The standard error accounts for the first term only. The second term is at most the largest tolerance of the linear program times $\norm{\wh\theta-\theta_0}_1$. At $n=8{,}000$ with the Hessian, the median over the samples of its maximum over the $100$ points is $8.8$ standard errors when the hidden biases are zero and $32.7$ when they equal $-1$, compared with a critical value of about $3.0$. Table~\ref{tab:two-unit-terms} gives the three terms at all sample sizes.

When the neural network only approximates the regression function, debiasing with the Gauss--Newton matrix can leave a first-order bias (Theorem~\ref{thm:gn-failure}). In the neural network with two weights of Corollary~\ref{cor:gn-function}, the approximating neural network $f_{\theta_0}$ equals the regression function on $[-1/4,1/4]$ but not on the whole support $[-1,1]$ of the covariate. We estimate both weights by penalized least squares and debias the same penalized estimate with each of the two matrices, using the same covariance and Gaussian critical value. At $n=50{,}000$, the maximum of the absolute $t$-statistic over $[-1/4,1/4]$ is at most the critical value in $90.4\%$ of the samples with the Hessian and in $83.2\%$ with the Gauss--Newton matrix. The probabilities of this event under the Gaussian approximation as $n\to\infty$ are $95.0\%$ and $86.7\%$, respectively (Table~\ref{tab:two-weight-bands}).

\subsection{Single-Index and Piecewise Linear Models}
\label{sec:experiments-models}

We first consider the single-index model $f_0(x_1,v)=g_0(x_1+w_0^\top v)$ with a smooth $1$-periodic link $g_0$. The parameters of the neural network are the vector $w$ in the index and the coefficients of the link in a periodic basis of dimension $K$ formed from second differences of the Softplus function. A preliminary estimate of $w_0$ from one half of the sample is the starting value for the penalized estimator, which is computed from the other half. Appendix~\ref{supp:psim} proves the $L_2$ rate of convergence of the penalized estimator in this model and gives the uniform confidence band for the link (Theorem~\ref{thm:psim-link-band}).

\begin{figure}[t]
\centering
\begin{minipage}[t]{0.49\linewidth}
\centering
\includegraphics[width=\linewidth]{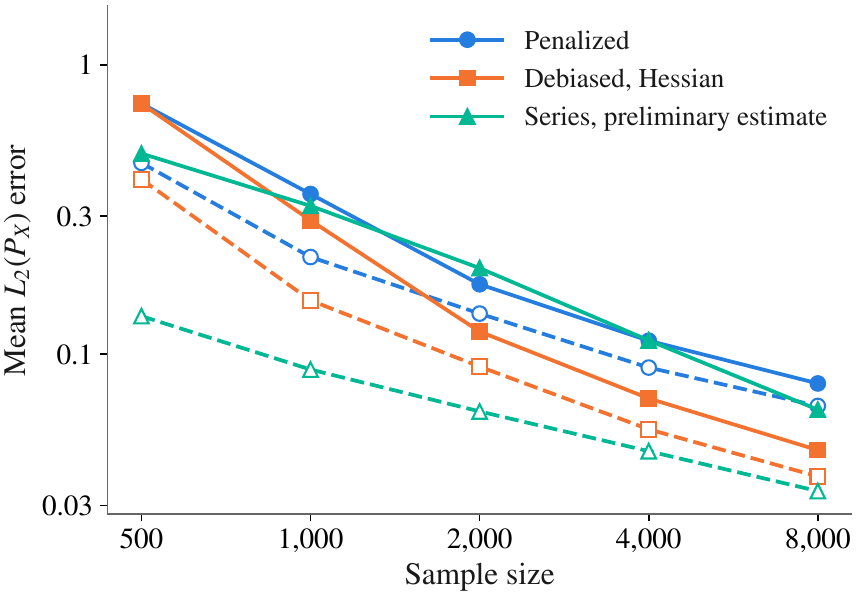}
\end{minipage}
\begin{minipage}[t]{0.49\linewidth}
\centering
\includegraphics[width=\linewidth]{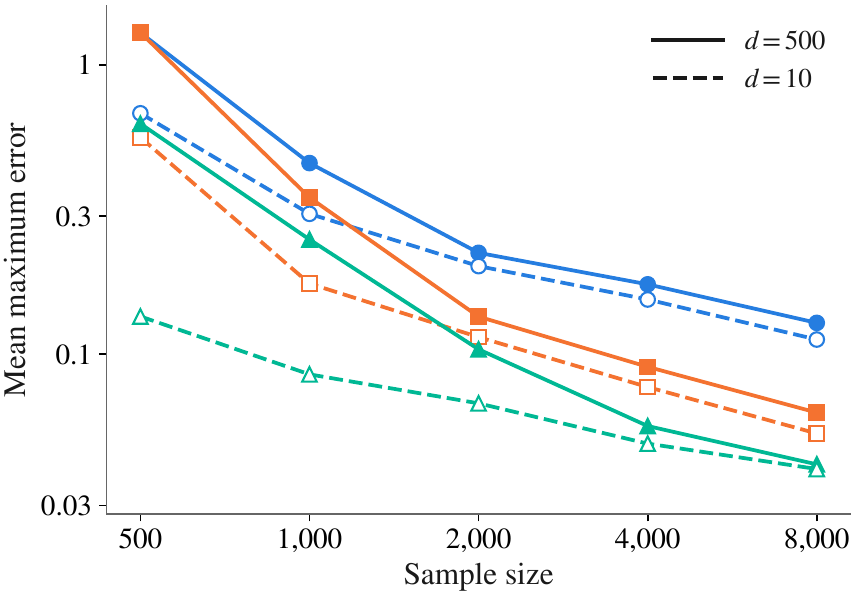}
\end{minipage}
\caption{Mean estimation errors in the periodic single-index model over $1{,}000$ samples, on logarithmic scales. Left: $L_2(P_X)$ norm of the error of the regression function. Right: maximum absolute error of the link over $400$ equally spaced points. The legend in the left panel gives the estimators and the legend in the right panel gives the dimension $d$ of the covariates, for both panels.}
\label{fig:single-index-errors}
\end{figure}

Figure~\ref{fig:single-index-errors} shows the estimation errors when $w_0$ has three nonzero elements and the covariates have dimension $d=10$ or $d=500$. We compare the penalized and debiased estimators with the series estimator of the link that uses the preliminary estimate of $w_0$ in the index. The errors of all three estimators fall as $n$ increases, and from $n=1{,}000$ on the debiased estimator has smaller errors than the penalized estimator. With $d=500$ and $n\ge1{,}000$, the error of the debiased estimator in the $L_2(P_X)$ norm is also smaller than that of the series estimator, because the estimate of $w_0$ obtained jointly with the link is more accurate than the preliminary estimate.

The uniform confidence bands around the debiased estimators of the link have coverage below the nominal level at these sample sizes. At $n=8{,}000$, the coverage for $d=10$ and $d=500$ is $0.325$ and $0.029$ with the Hessian and $0.490$ and $0.310$ with the Gauss--Newton matrix, compared with $0.936$ and $0.928$ for the band of the series estimator. The coverage is low mainly because, as in Section~\ref{sec:experiments-estimated}, the error of the debiased estimator of $g_0(z)$ contains the term $(\wh a_z-\wh H\wh m_z)^\top(\wh\theta-\theta_0)$, for which the standard error does not account. In this model, the solution $m_{0,z}$ of \eqref{eq:population-direction} depends neither on $w_0$ nor on $g_0$, and it satisfies the constraints of the linear program. When it replaces $\wh m_z$, this term is smaller and the coverage at $n=8{,}000$ is $0.929$ for $d=10$ and $0.933$ for $d=500$. Appendix~\ref{supp:periodic-grid-comparisons} gives the results at all sample sizes and the bands for the regression function.

We next consider continuous piecewise linear regression with unknown breaks \citep{Feder1975segmented,Hansen2017regressionkink}. The neural network is $f_\theta(x)=a+b^\top x+\sum_{j=1}^Jc_j(x_1+w_j^\top v-\tau_j)_+$ with $x=(x_1,v)$, so that the breaks lie on the hyperplanes $x_1+w_j^\top v=\tau_j$. Appendix~\ref{supp:pwa-proof} shows the asymptotic normality of the debiased estimator of the parameter and gives simultaneous confidence bands for the regression function and the breaks (Theorem~\ref{thm:pwa-inference}). With two break lines and two covariates, these bands cover the regression function on a $25\times25$ grid and both break lines at 51 points each jointly in $95.1\%$ of samples at $n=500$ and in $99.7\%$ at $n=8{,}000$ (Table~\ref{tab:unknown-break-simulation}).

\section{Discussion}
\label{sec:discussion}

We compare the results with existing minimax rates and with series estimators, and we discuss the conditions on the approximating neural network and the pointwise and uniform rates of convergence.

\subsection{Minimax Rates}
\label{sec:discussion-minimax}

For the compositional H\"older class, Corollary~1 of \citet{SchmidtHieber2020nonparametric}, with the depth condition corrected by \citet{SchmidtHieber2024correctionto}, bounds the expected squared estimation error by $C\phi_n(\log n)^3$ for the least squares estimator over sparse ReLU neural networks whose depth is of order $\log n$ and whose number of nonzero weights and biases is constrained to be of order $n\phi_n\log n$. For the same class, \citet{Ohn2022nonconvexsparse} obtains the bound $C\phi_n(\log n)^6$ with the clipped $\ell_1$ penalty. With the $\ell_1$ penalty, Theorem~\ref{thm:besov-global-penalty} gives $C\phi_n(\log n)^{(6b+2\iota)/(2b+1)}$ over the compositional Besov class, where the power of the logarithm is smaller than three when $\iota\le1$.

For $p_i=\nu_i=\infty$, the compositional Besov class contains the compositional H\"older class of \citet{SchmidtHieber2020nonparametric} with noninteger $\beta_i$ after a constant enlargement of the radius, since a function whose H\"older norm of noninteger order $\beta$ is at most $R$ belongs to $B^\beta_{\infty,\infty}$ with norm at most $CR$. We then have $\gamma_i=\beta_i$, and \eqref{eq:phi-n} gives their rate. For finite $p_l$, the factor $\min\cb{\gamma_l,1}$ in the effective smoothness $\beta_i^*$ is smaller than $\min\cb{\beta_l,1}$ when $\gamma_l<1$, because the error in approximating $g_i$ propagates through each $g_l$ with $l>i$ in the sup norm and $g_l$ is H\"older continuous with exponent $\gamma_l$.

For $p_i<2$, the class also contains functions whose smoothness varies over the domain. For example, a continuous function on $[0,1]^d$ that is affine on each cell of a partition into finitely many polyhedra belongs to $B^{1+1/p}_{p,\infty}([0,1]^d,R)$ for every $0<p\le\infty$ and a radius $R$ that depends on the function and on $p$ (Lemma~\ref{lem:besov-piecewise-linear}), and this smoothness satisfies \eqref{eq:holder-exponent} with $t_0=d$ when $p>d-1$. For $d=1$ and $q=0$, the exponent $2\beta_0/(2\beta_0+1)$ of $n^{-1}$ in $\phi_n$ for these functions, with $\beta_0=1+1/p$, approaches one as $p$ decreases to zero.

The lower bound of order $\phi_n$ in Theorem~\ref{thm:besov-global-penalty} assumes $t_i\le\min_{j<i}d_j$, and this condition cannot in general be dropped. For example, when $d_0=1$, $d_1=2$, $t_0=1$, $t_1=2$, $\beta_0=3/2$, $\beta_1=1/2$ and all $p_i$ and $\nu_i$ are infinite, every function in the class is a $1/2$-H\"older function of its single input, so that the rate $n^{-1/2}$ is attainable for the squared estimation error, whereas $\phi_n=n^{-1/3}$.

The upper bound in Theorem~\ref{thm:besov-global-penalty} is for an architecture constructed for the class. For such a bound, it is not sufficient that sparse neural networks of the architecture approximate the regression functions well. Proposition~\ref{prop:global-unit-box} considers a fully connected architecture with the Softplus activation and maximum width $3n$, in which sparse neural networks with weights and biases in $[-1,1]$ approximate every function from $[0,1]$ to $[-1,1]$ with Lipschitz constant at most one at the rate $n^{-1/3}$. It gives a sequence of distributions of the data under which the squared estimation error of a global minimizer over these weights and biases has no polynomial rate for any deterministic sequence of penalty levels. The number of parameters of this architecture is larger than $n$, whereas the architecture in Theorem~\ref{thm:besov-global-penalty} has at most $CN\log N$ parameters, which is of smaller order than $n$ for the choice of $N$ that gives the bound $C\phi_n(\log n)^{(6b+2\iota)/(2b+1)}$.

\subsection{Comparison with Series Estimators}
\label{sec:discussion-series}

Suppose that the neural network is linear in $\theta$, so that $\wh H$ is its empirical Gram matrix. If this matrix is invertible, $\mu_{t,n}=0$ and $\chi_t$ is affine, then $\wh m_t=\wh H^{-1}\wh a_t$, and $\wt\chi_t$ equals the series estimator of the same estimand studied by \citet{Belloni2015somenew}.

A neural network that is nonlinear in $\theta$ differs from this case in two respects. First, the Gram matrix $G_0$ of its derivatives need not be invertible. For example, the derivatives with respect to the incoming weights of a hidden unit are zero when its outgoing weights are zero. A solution $m_{0,t}$ of \eqref{eq:population-direction} takes the place of $Q^{-1}a_{0,t}$ in the linearization of the series estimator, where $Q=\E\sqb{p(X_i)p(X_i)^\top}$ is the Gram matrix of the basis $p$. Second, the derivatives $J_\theta$ depend on $\theta$. The derivative of the population score $PU_\theta$ at $\theta_0$ is therefore $-H_0$, which can differ from $-G_0$ when $f_{\theta_0}\ne f_0$, and the bounds on the estimation error contain a term for the second derivatives $K_\theta$, which are zero for a fixed basis. This term is the third one in \eqref{eq:l2-rate-bound}. The first two terms there, the error of approximating $f_0$ by $f_{\theta_0}$ and the error from estimating the nonzero elements of $\theta_0$ with the $\ell_1$ penalty, correspond to the terms $c_k$ and $\sqrt{k/n}$ in Theorem 4.1 of \citet{Belloni2015somenew}, with the number $k$ of series terms replaced by $s_n\log p_n$.

The assumptions of Sections~\ref{sec:oracle}--\ref{sec:uniform} have counterparts in Conditions A.1--A.6 of \citet{Belloni2015somenew}, from which they differ as follows. The eigenvalue bounds of Assumption~\ref{ass:restricted-eigenvalues} are imposed on cones, whereas Condition A.2 bounds all eigenvalues of $Q$. Assumption~\ref{ass:disturbances} strengthens the moment condition A.4 to sub-Gaussian tails. The conditions \eqref{eq:direction-lipschitz} and \eqref{eq:polynomial-complexity} on $m_{0,x}/v_x$ take the place of Condition A.5 on the Lipschitz constant of the normalized basis. For linear functionals indexed by a continuum, the same conditions on $m_{0,w}/v_w$ and the lower bound $v_w\ge n^{-1}$ of Assumption~\ref{ass:process} take the place of Condition A.6, which concerns the Lipschitz constant and the norm of the vector of the values of the functional at the basis functions.

For the Gaussian process approximation, the proof under \eqref{eq:yurinskii-rate} applies Yurinskii's coupling to the $k_n$-dimensional projected score, as in Theorem 4.4 of \citet{Belloni2015somenew}, where $m_{0,x}=Q^{-1}p(x)$ and $k_n=k$. Under \eqref{eq:linf-coupling-rate}, it couples the projected score in the sup norm by Corollary 2.3 of \citet{Cattaneo2025yurinskii}. When $\varrho_n$, $\varsigma_n$, and $\lambda_{V,n}$ are bounded and $\xi_{V,n}+\xi_{V,n}^\infty\lesssim\sqrt{k_n}$, the two conditions hold if $a_n^6k_n^5/n\to0$ and $a_n^6k_n^3\log^2(2k_n)/n\to0$, respectively (Appendix~\ref{supp:process-proofs}).

\subsection{Conditions on the Approximating Neural Network}
\label{sec:discussion-conditions}

Proposition~\ref{prop:besov-network-approximation}(i) gives the bounds in \eqref{eq:approximation-constants} with $\gamma_c=\beta_*/t_*+\iota$ and $\bar\ell_s=1$ for a neural network of the form \eqref{eq:affine-architecture} with the Softplus activation. Corollary~\ref{cor:minimax-estimation} imposes further conditions on the same $\theta_0$. Appendix~\ref{supp:primitive} gives sufficient conditions for the bound on the population score (Proposition~\ref{prop:irrelevant-inputs}) and for the restricted strong convexity (Proposition~\ref{prop:rsc-verification}). These conditions do not follow from Proposition~\ref{prop:besov-network-approximation}, for whose neural networks the bounds on the derivatives in Lemma~\ref{lem:softplus-envelopes} grow as a power of $N$. For the debiasing step, the same appendix gives sufficient conditions for the bounds in Assumptions~\ref{ass:smoothness} and~\ref{ass:empirical} for finite sets of function values and elements of $\theta$ (Proposition~\ref{prop:derivative-envelopes}).

Assumption~\ref{ass:restricted-eigenvalues} allows $G_0$ to be singular. The bounds are imposed only on the cones that contain the estimation errors of $\wh\theta$ and $\wh m_t$, and the lower bound is imposed on $H_0=G_0-P\sqb{r_0K_0}$, whose quadratic form can be positive at a null vector of $G_0$ under approximation error. When $f_0=f_{\theta_0}$, we have $H_0=G_0$, and degeneracy of $G_0$ inside the cones is excluded. Proposition~\ref{prop:rsc-verification} derives the restricted strong convexity \eqref{eq:rsc} and the restricted eigenvalue condition \eqref{eq:direction-re} from these population bounds under conditions on the empirical Hessian. Requiring $\kappa$ to stay bounded away from zero while the sparsity level grows restricts the architecture and $\theta_0$ (Proposition~\ref{prop:inactive-rsc}). In place of an exact solution $m_{0,t}$ of \eqref{eq:population-direction}, the linearization of the debiased estimator also holds with a sparse vector that solves this equation up to a sufficiently small residual (Corollary~\ref{cor:approx-direction}).

For the uniform rate of convergence over the compositional class, condition \eqref{eq:dagger-envelope} holds with $L_s=M_sB_{J,s}$ if $\sup_x\norm{m_{\theta,x}}_1\le M_s$ and $\max_jP\abs{J_{\theta,j}(X)}\le B_{J,s}$, and with a constant $L_s$ for the link in the periodic single-index model of Appendix~\ref{supp:psim}. Under \eqref{eq:function-scaling}, the choice $L_s=M_sB_{J,s}$ is at least of order $\sqrt{s_n}$ when $\max_jP\sqb{J_{0,j}(X)^2}$ is bounded and the output bias is an element of $\theta$, so that a polylogarithmic $L_s$ then requires a direct bound on the left-hand side of \eqref{eq:dagger-envelope}. Under the conditions of Corollary~\ref{cor:target-scale} and $q_n\lesssim s_n$, the sequence $A_n$ in \eqref{eq:function-remainder} is bounded when the output is linear in $\theta$ and can grow like $\sqrt{s_n}$ otherwise.

Condition \eqref{eq:benchmark-one-sided-curvature} on the penalized estimator holds if the empirical loss is convex along the segment joining $\theta_0$ and $\wh\theta$, which is weaker than convexity on the ball $\cB_n$ (Lemma~\ref{lem:integrated-curvature}). Theorems~\ref{thm:psim-estimation} and~\ref{thm:pwa-inference} give the rates of convergence without this condition in the periodic single-index model and in piecewise linear regression with unknown breaks.

The assumptions of Theorem~\ref{thm:besov-global-penalty} do not imply the conditions of Corollary~\ref{cor:function-pointwise}, under which the debiased estimator is asymptotically normal. At the penalty level $(\log n)^2/n$ of that theorem, the bound \eqref{eq:empirical-score-bound} on the empirical score fails with probability tending to one at every deterministic sequence of parameters whose neural networks converge to $f_0$ in $L_2(P_X)$, in the Gaussian submodel of Proposition~\ref{prop:global-reference-score}. Appendix~\ref{supp:global-fit} also bounds the error of the debiased estimator computed from this global minimizer (Proposition~\ref{prop:global-function-error}) and shows that a normal approximation centered at $f_0(x)$ cannot hold uniformly over a class of H\"older functions if the estimator converges at the rate $n^{-1/2}$ when $f_0=0$ (Proposition~\ref{prop:global-pointwise-obstructions}).

\subsection{Pointwise and Uniform Rates of Convergence}
\label{sec:discussion-uniform}

The variance $v_x^2$ and the approximation bias after the debiasing step can vary with $x$. A bound on the $L_2$ norm of the estimation error alone therefore does not determine the error of the estimated function at each point or the accuracy of its Gaussian approximation. In the exactly sparse model with constant conditional variance $\sigma^2$, we have $v_x^2=\sigma^2 J_0(x)^\top G_0^+J_0(x)$ on the support of $P_X$, and its average over $P_X$ is $\sigma^2\operatorname{rank}(G_0)$. When $v_x^2\asymp s_n$ holds uniformly over this support, as \eqref{eq:function-scaling} requires for $\cX\supseteq\operatorname{supp}(P_X)$, the rank of $G_0$ is therefore of order $s_n$.

When some $p_i$ is finite, $\gamma_*/\bar t_*$ can be smaller than $\beta_*/t_*$, and Corollaries~\ref{cor:minimax-estimation} and~\ref{cor:sup-norm-rate} then use different approximating neural networks and sparsity levels. If $p_i$ is infinite for all $i$, the two ratios are equal. The indices $\gamma_i^*$ also give a lower bound on the estimation error in the sup norm, because a smooth bump of width $h\in(0,1]$ and height $h^{\gamma_i}$ has a norm in $B^{\beta_i}_{p_i,\nu_i}$ that is bounded uniformly in $h$. By this lower bound (Theorem~\ref{thm:function-minimax-band}), the rate of Corollary~\ref{cor:sup-norm-rate} cannot be improved beyond logarithmic factors when $\mathcal P_n$ contains the distributions with Gaussian disturbances used for that bound.

For the confidence bands, condition \eqref{eq:band-remainder-process} requires the approximation bias and the remainder to be negligible relative to the standard error. Undersmoothing makes the approximation bias negligible, while the condition on the remainder limits how large the sparsity level can be. The band $\cI_n^{\mathrm B}$ does not require this condition, because it is enlarged by a deterministic bound on $\abs{f_0-f_0^\dagger}$ and by a bound on the remainder of the linearization. The undersmoothing condition \eqref{eq:simultaneous-undersmooth-lower} holds, for example, for
\begin{equation*}
s_n
\asymp
(n\log n)^{\bar t_*/(2\gamma_*+\bar t_*)}u_n,
\qquad u_n\to\infty,
\end{equation*}
where $u_n$ satisfies $\log u_n=o(\log n)$, $u_n/(\ell_{s_n}^\dagger)^{2\bar t_*/(2\gamma_*+\bar t_*)}\to\infty$ and \eqref{eq:simultaneous-remainder}. By \eqref{eq:uniform-band-width} and \eqref{eq:function-scaling}, the maximal width of the band is then bounded, in probability, by a constant times
\begin{equation*}
\sup_{x\in\cX}\frac{v_x\sqrt{\log n}}{\sqrt n}
\asymp
n^{-\gamma_*/(2\gamma_*+\bar t_*)}
(\log n)^{(\gamma_*+\bar t_*)/(2\gamma_*+\bar t_*)}
 u_n^{1/2}.
\end{equation*}
Under the additional conditions of Theorem~\ref{thm:function-minimax-band}, the expected width of confidence bands with uniform coverage over $\cF$ has a lower bound with the same polynomial exponent. Appendix~\ref{supp:band-width} shows that the conditions for inference cannot hold uniformly over the distributions used for that bound if the approximation error is of the smaller order in Proposition~\ref{prop:besov-network-approximation}(i) and the sparsity level satisfies \eqref{eq:estimation-sparsity}, and the remark in the same appendix gives a compositional class over which these conditions cannot all hold uniformly.

For a partial derivative, the first term of the approximation bias \eqref{eq:functional-bias} involves the derivative of the approximation error. Approximation in the $C^1$ norm on $\cX$ is sufficient to control this term, and for a weighted average derivative with a smooth weight function that vanishes on the boundary of $\cX$, integration by parts gives another bound. As for series estimators, the variance $v_w^2$ for a partial derivative can be of larger order than that for a function value, so the rates in Corollary~\ref{cor:sup-norm-rate} and Theorem~\ref{thm:function-rate}, which use \eqref{eq:function-scaling}, are specific to function values.

\section{Conclusion}
\label{sec:conclusion}

This study considered nonparametric regression with sparse neural networks trained with an $\ell_1$ penalty. When the regression function is a composition of functions in Besov spaces, a global minimizer of the penalized least squares objective over a neural network constructed for this class attains the minimax rate for the squared estimation error up to logarithmic factors. For a penalized estimator near a sparse parameter whose neural network approximates the regression function, we applied the debiased Lasso, where the derivatives of the neural network with respect to its parameters play the role of the basis functions in series regression. Under the conditions in Sections~\ref{sec:debiased-inference} and~\ref{sec:process}, we showed the pointwise and uniform rates of convergence of the debiased estimator, its asymptotic normality at each point, and its approximation by a Gaussian process over a compact set of covariate values. These results yield pointwise confidence intervals and uniform confidence bands for the regression function, and we extended the analysis to its linear functionals.

\bibliography{arXiv2.bbl}

\bibliographystyle{tmlr}

\clearpage

\appendix
\section*{Guide to the Appendices}
\addcontentsline{toc}{section}{Guide to the Appendices}
Appendices~\ref{supp:besov-class}--\ref{supp:gaussian} prove the results of the main text. Appendix~\ref{supp:besov-class} concerns the approximation by sparse neural networks, Appendix~\ref{supp:l2-proofs} the upper and lower bounds on the estimation error, Appendix~\ref{supp:linearization} the linearization of the debiased estimator, and Appendix~\ref{supp:gaussian} the uniform rate of convergence, the Gaussian process approximation and the confidence bands. Appendix~\ref{supp:primitive} gives sufficient conditions for the assumptions of Sections~\ref{sec:oracle} and~\ref{sec:bahadur}, and Appendix~\ref{supp:band-width} bounds the width of confidence bands. Appendices~\ref{supp:pwa-proof} and~\ref{supp:psim} treat piecewise linear regression with unknown breaks and the periodic single-index model. Appendix~\ref{supp:full-hessian} compares the Hessian with the Gauss--Newton matrix in the debiasing step, and Appendix~\ref{supp:global-fit} studies the debiased estimator at a global minimizer of the penalized objective. Appendix~\ref{sec:weights} treats inference on the weights, Appendix~\ref{supp:algorithmic} treats approximate optimization, and Appendix~\ref{supp:additional-numerical-experiments} reports additional numerical experiments.

\section{Proofs of the Results on Approximation}
\label{supp:besov-class}

This appendix proves Proposition~\ref{prop:besov-network-approximation}. We approximate the component functions of $f_0$ by the ReLU neural networks of \citet{Suzuki2019adaptivitydeep}, in a form with bounded weights and biases, and compose them as in \citet{SchmidtHieber2020nonparametric}. The constant $C$ depends only on the parameters $(q,\mathbf d,\mathbf t,\boldsymbol\beta,\mathbf p,\boldsymbol\nu,R)$ of the class.

\subsection{Properties of Functions in Besov Spaces}

The following lemma gives the continuous representatives of the component functions in Section~\ref{sec:function-class} and bounds their moduli of continuity.

\begin{lemma}[H\"older continuity of functions in a Besov space]
\label[lemma]{lem:besov-embedding}
Let $h\in B^\beta_{p,\nu}([0,1]^t,R)$ with $\gamma=\beta-t/p>0$. Then $h$ has a continuous representative with $\norm h_\infty\le CR$ that satisfies, for $x,y\in[0,1]^t$ with $u=\norm{x-y}_\infty$,
\begin{equation*}
\abs{h(x)-h(y)}\le CR \varpi_\gamma(u),
\qquad
\varpi_\gamma(u)=
\begin{cases}
u^{\min\cb{\gamma,1}}, & \gamma\ne1,\\
u\log(e/u), & \gamma=1,
\end{cases}
\end{equation*}
where $\varpi_1(0)=0$ and $C$ depends only on $(t,\beta,p,\nu)$.
\end{lemma}

\begin{proof}
Let $m\ge2$ be an integer with $\beta<\min\cb{m,m-1+1/p}$, and let $M^t_{k,j}(x)=\prod_{i=1}^tN_m(2^kx_i-j_i)$ be the tensor-product cardinal B-splines of degree $m$ in \citet{Suzuki2019adaptivitydeep}. By equations (13) and (14) in the appendix of that paper, which are due to \citet{DeVorePopov1988interpolation}, we have $h=\sum_{k\ge0}h_k$ in $L_p$ with $h_k=\sum_j\alpha_{k,j}M^t_{k,j}$ and
\begin{equation}
\max_j\abs{\alpha_{k,j}}\le\norm{(\alpha_{k,j})_j}_p\le CR2^{-k\gamma}.
\label{eq:bspline-coefficients}
\end{equation}
At each point at most $(m+1)^t$ of the functions $M^t_{k,j}$ are nonzero, and they satisfy $0\le M^t_{k,j}\le1$ and $\norm{\nabla M^t_{k,j}}_\infty\le C2^k$. Hence, we have $\norm{h_k}_\infty\le CR2^{-k\gamma}$ and $\norm{\nabla h_k}_\infty\le CR2^{k(1-\gamma)}$. Since $\gamma>0$, the series converges uniformly to a continuous representative with $\norm h_\infty\le CR$, and
\begin{equation*}
\abs{h(x)-h(y)}\le CR\sum_{k\ge0}\min\cb{2^{-k\gamma},u2^{k(1-\gamma)}}.
\end{equation*}
We bound the minimum by its second entry for $2^{-k}\ge u$ and by its first for $2^{-k}<u$. For $\gamma\ne1$, both partial sums are geometric and at most $Cu^{\min\cb{\gamma,1}}$. For $\gamma=1$, the first has at most $1+\log_2(1/u)$ terms, each equal to $u$, and the second is at most $Cu$.
\end{proof}

The next lemma is used in Section~\ref{sec:discussion-minimax}.

\begin{lemma}[Continuous piecewise linear functions]
\label[lemma]{lem:besov-piecewise-linear}
Let $f$ be continuous on $[0,1]^d$ and affine on each cell of a partition of $[0,1]^d$ into finitely many polyhedra. For every $0<p\le\infty$, there is a radius $R$, depending on $f$ and $p$, such that $f$ belongs to $B^{1+1/p}_{p,\infty}([0,1]^d,R)$.
\end{lemma}

\begin{proof}
Let $\beta=1+1/p$, so that $m_\beta\ge2$. If $x,x+v,\ldots,x+m_\beta v$ lie in one cell, then $\Delta_v^{m_\beta}f(x)=0$. For a constant $C_f$ depending on $f$ and $p$, the remaining points $x$ form a set of volume at most $C_f\norm v_2$, on which $\abs{\Delta_v^{m_\beta}f(x)}\le C_f\norm v_2$ because $f$ is Lipschitz. After $C_f$ is enlarged, we obtain $\omega_{m_\beta}(f,u)_p\le C_fu^{1+1/p}$, which bounds the norm \eqref{eq:besov-ball-norm} for $\nu=\infty$.
\end{proof}

\subsection{Approximation of the Component Functions}

We express $f_0$ by functions on unit cubes and approximate each of them by a sum of subnetworks, one for each term of a B-spline expansion.

\begin{lemma}[Component functions on unit cubes]
\label[lemma]{lem:unit-cube-components}
Let $f_0=g_q\circ\cdots\circ g_0\in\cF$ and $A_i(z)=a_i+(b_i-a_i)z$, applied to each argument. Let $h_{ij}=A_{i+1}^{-1}\circ g_{ij}\circ A_i$ for $i<q$ and $h_{q1}=g_{q1}\circ A_q$, as functions of the $t_i$ arguments on which $g_{ij}$ depends, and let $h_i=(h_{ij})_j$. Then $f_0=h_q\circ\cdots\circ h_0\circ A_0^{-1}$, every $h_{ij}$ with $i<q$ takes values in $[0,1]$, and every $h_{ij}$ belongs to $B^{\beta_i}_{p_i,\nu_i}([0,1]^{t_i},R')$ with $R'$ depending only on $(\mathbf t,\boldsymbol\beta,\mathbf p,\boldsymbol\nu,R)$.
\end{lemma}

\begin{proof}
The first two claims are immediate, as in equation (21) of \citet{SchmidtHieber2020nonparametric}. For the third, let $c=b_i-a_i\in[R^{-1},2R]$. By a change of variables, the $L_{p_i}$ norm of $g_{ij}\circ A_i$ is $c^{-t_i/p_i}$ times that of $g_{ij}$ and $\omega_m(g_{ij}\circ A_i,u)_{p_i}=c^{-t_i/p_i}\omega_m(g_{ij},cu)_{p_i}$, so the norm \eqref{eq:besov-ball-norm} of $g_{ij}\circ A_i$ is at most $\max\cb{c^{-t_i/p_i},c^{\gamma_i}}R$. For $i<q$, the map $A_{i+1}^{-1}$ subtracts a constant of absolute value at most $R$, whose moduli are zero, and multiplies by at most $R$.
\end{proof}

\begin{lemma}[Subnetworks for the terms of a B-spline expansion]
\label[lemma]{lem:bspline-subnetworks}
Let $1\le t\le d'$, $\beta>0$, $0<p,\nu\le\infty$, $\gamma=\beta-t/p>0$ and $R'>0$, and let $C$ depend only on $(d',t,\beta,p,\nu,R')$. For every integer $N\ge C$ there is an architecture with the ReLU activation and inputs in $[0,1]^{d'}$ that consists of at most $CN$ parallel subnetworks, each with depth at most $C\log N$ and width at most $C$, and an affine sum of their outputs. For every continuous function $h$ on $[0,1]^{d'}$ that depends on $t$ of its arguments and belongs as a function of these arguments to $B^\beta_{p,\nu}([0,1]^t,R')$, the following hold with weights and biases bounded in absolute value by $C$.
\begin{enumerate}[label=(\roman*)]
\item One choice of the weights and biases, in which only the weights of the affine sum depend on $h$, approximates $h$ in the sup norm with error at most $CN^{-\gamma/t}$.
\item Another choice, in which all weights and biases may depend on $h$, has error at most $CN^{-\beta/t}$.
\end{enumerate}
\end{lemma}

\begin{proof}
We first approximate one B-spline $M^t_{k,l}$ of $t$ given arguments $z_1,\ldots,z_t$ by a subnetwork. Let $\delta=N^{-1-\beta/t}$. Lemma~1 of \citet{Suzuki2019adaptivitydeep} gives a ReLU neural network $\check M$ with depth at most $C\log N$, width at most $C$, and weights and biases of absolute value at most $2(m+1)^m$ such that $\norm{M^t_{0,0}-\check M}_{L_\infty(\R^t)}\le\delta$ and $\check M$ vanishes outside $[0,m+1]^t$. The scales $k$ below are at most some $H\le C\log N$. To compute the inputs $2^kz_r-l_r$ of $\check M$, the first layer of the subnetwork computes the positive and negative parts of $z_r-2^{-k}l_r$, where $2^{-k}\abs{l_r}\le C$ if $M^t_{k,l}$ does not vanish on $[0,1]^t$, and $H$ further layers multiply both parts by two in the first $k$ layers and by one in the others. The output of the subnetwork then differs from $M^t_{k,l}$ by at most $\delta$ and vanishes outside $2^{-k}(l+[0,m+1]^t)$. A sum of at most $CN$ such outputs with weights bounded by $C$ therefore differs from the same sum of B-splines by at most $CN\delta=CN^{-\beta/t}$. It remains to select the terms of the expansion in the proof of Lemma~\ref{lem:besov-embedding}, whose coefficients are bounded by \eqref{eq:bspline-coefficients}.

For (i), we take all terms at the scales $k\le J=\lfloor t^{-1}\log_2N\rfloor$, whose number is at most $CN$, for every choice of $t$ of the $d'$ arguments, and give weight zero in the affine sum to the terms of the other choices. The omitted terms contribute at most $\sum_{k>J}\norm{h_k}_\infty\le C2^{-J\gamma}\le CN^{-\gamma/t}$ to the error. For $p=\infty$, we have $\gamma=\beta$, and this choice also proves (ii).

For (ii) with $p<\infty$, Lemma~2 of \citet{Suzuki2019adaptivitydeep}, with the error measured in the sup norm, gives a sum of at most $N$ terms of the expansion, at scales $k\le C\log N$, with error at most $CN^{-\beta/t}$. Since every subnetwork is connected to all inputs, it can approximate any of these terms.
\end{proof}

\subsection{Approximation of the Compositions}

\begin{proof}[Proof of Proposition~\ref{prop:besov-network-approximation}]
For the first part, we apply Lemma~\ref{lem:bspline-subnetworks}(ii) with $(d',t,\beta,p,\nu)=(d_i,t_i,\beta_i,p_i,\nu_i)$ to the functions $h_{ij}$ in Lemma~\ref{lem:unit-cube-components} and obtain neural networks $\wh h_{ij}$ with errors in the sup norm of at most $\varepsilon_i=CN^{-\beta_i/t_i}$. For the second part, let $\wh h_{ij}$ be those given by part (i) of the lemma, with $\varepsilon_i=CN^{-\gamma_i/t_i}$.

\paragraph{Composition.}
For $i<q$, we compose $\wh h_{ij}$ with the clipping $v\mapsto(v)_+-(v-1)_+$, which does not increase the error because $h_{ij}$ takes values in $[0,1]$. As in Section~7.1 of \citet{SchmidtHieber2020nonparametric}, we place the neural networks with the same $i$, which have a common architecture, in parallel, connect those for $i=0,\ldots,q$, and absorb $A_0^{-1}$ into the first layer. The resulting neural network $f^{\mathrm{ReLU}}$ has depth at most $C\log N$ and width at most $CN$, and its weights and biases are bounded by $C$ and vanish outside a set $I_N$ of at most $CN\log N$ positions. Neither the architecture nor $I_N$ depends on $f_0$, and in the second part only the weights of the affine sums, which belong to $q+1$ of the weight matrices, depend on $f_0$.

Let $H_i=h_i\circ\cdots\circ h_0$, let $\wt H_i$ be its approximation, and let $e_i=\sup_u\norm{H_i(u)-\wt H_i(u)}_\infty$. As in Lemma~3 of \citet{SchmidtHieber2020nonparametric}, the triangle inequality and Lemma~\ref{lem:besov-embedding} give $e_0\le\varepsilon_0$ and $e_i\le C\varpi_{\gamma_i}(e_{i-1})+\varepsilon_i$. Since each $\varpi_\gamma$ is nondecreasing on $[0,1]$ and satisfies $\varpi_\gamma(y+z)\le C(\varpi_\gamma(y)+\varpi_\gamma(z))$, induction over $i$ yields
\begin{equation*}
e_q\le C\sum_{i=0}^q\varpi_{\gamma_q}\circ\cdots\circ\varpi_{\gamma_{i+1}}(\varepsilon_i)
\le C\sum_{i=0}^q\varepsilon_i^{\prod_{l>i}\min\cb{\gamma_l,1}}(\log(e/\varepsilon_i))^{\iota},
\end{equation*}
where the second inequality uses $(y\log(e/y))^a\le y^a\log(e/y)$ and $\log(e/y^a)\le\log(e/y)$ for $0<y\le1$ and $0<a\le1$. Since $\log(e/\varepsilon_i)\le C\log N$ and the power of $\varepsilon_i$ is $CN^{-\beta_i^*/t_i}$ and $CN^{-\gamma_i^*/t_i}$, respectively, the choice of $i_*$ and $j_*$ gives \eqref{eq:besov-relu-approx} and \eqref{eq:besov-linear-approx}.

\paragraph{Replacement of the activation.}
For $0\le\ell\le L$ let $F_\ell$ be the neural network that uses ReLU in the hidden layers $1,\ldots,\ell$ and $\rho_\tau$ in the layers $\ell+1,\ldots,L$, so that $F_0=f^\tau$ and $F_L=f^{\mathrm{ReLU}}$. The outputs of layer $\ell$ in $F_{\ell-1}$ and $F_\ell$ differ by at most $\tau\log2$ in the sup norm, because $0\le\rho_\tau(v)-(v)_+\le\tau\log2$. The subsequent layers of both neural networks form the same map, which is Lipschitz in the sup norm with constant $\prod_{k=\ell+1}^{L+1}\norm{W_k}_{\infty\to\infty}$ because $0\le\rho_\tau'\le1$. Hence, we have
\begin{equation}
\abs{f^\tau(x)-f^{\mathrm{ReLU}}(x)}
\le\sum_{\ell=1}^L\abs{F_{\ell-1}(x)-F_\ell(x)}
\le\tau\log2\sum_{\ell=1}^L\prod_{k=\ell+1}^{L+1}\norm{W_k}_{\infty\to\infty}
=\tau\Lambda_N\log2.
\label{eq:activation-replacement}
\end{equation}
The $q+1$ matrices $W_k$ that contain the weights of the affine sums satisfy $\norm{W_k}_{\infty\to\infty}\le CN$. The rows of the other matrices have at most $C$ nonzero entries, which are bounded by $C$. Since $L\le C\log N$, we obtain
\begin{equation}
\prod_{k=1}^{L+1}\max\cb{1,\norm{W_k}_{\infty\to\infty}}\le N^{C},
\qquad
\Lambda_N\le LN^{C},
\label{eq:row-norm-product}
\end{equation}
and therefore $\Lambda_N\le N^C$ after an increase of $C$. The errors in terms of $s$ follow from $N\asymp s/\log s$ and the conditions on $\tau\Lambda_N$.
\end{proof}

\section{Proofs of the Bounds on the Estimation Error}
\label{supp:l2-proofs}

This appendix proves Theorems~\ref{thm:besov-global-penalty} and~\ref{thm:oracle} and Corollary~\ref{cor:minimax-estimation}. We begin with the lower bound, which is used for the first of these theorems and for the corollary.

\subsection{Lower Bound over the Compositional Class}

We follow the proof of Theorem~3 of \citet{SchmidtHieber2020nonparametric}, which composes sums of bumps with powers of the first argument. In the class $\cF$, the powers $u\mapsto u_1^{\gamma_l}$ with $\gamma_l<1$ need not have finite Besov norms, and we replace them by localized functions with bounded norms.

\begin{lemma}[Localized functions in the compositional Besov class]
\label[lemma]{lem:besov-codebook}
Let $t\ge1$, $\beta>0$, $0<p,\nu\le\infty$, $D=[0,1]^t$ and $K\ge1$.
\begin{enumerate}[label=(\roman*)]
\item Let $0<r\le1$ and $a\ge0$, and let $G$ be a smooth function on $\R^t$ with $\abs G\le Kr^a$ and with derivatives of order $m_\beta$ bounded by $Kr^{a-m_\beta}$ on $D$. Suppose $G$ vanishes on $D$ outside a set whose volume $V$ satisfies $V^{1/p}\le Kr^{\beta-a}$. Then $\norm G_{B^\beta_{p,\nu}(D)}$ is at most a constant that depends only on $(t,\beta,p,\nu,K)$.
\item Suppose $t_i\le\min_{j<i}d_j$ for $1\le i\le q$ and $[a_i,b_i]=[0,1]$ for all $i$. Let $0\le j\le q$ and $A=\prod_{l>j}\min\cb{\gamma_l,1}$. If the radius $R$ of $\cF$ is sufficiently large and $r>0$ is sufficiently small, depending on $K$ and on the other parameters of the class, then for every continuous $G:[0,1]^{t_j}\to[0,r]$ with $\norm G_{B^{\beta_j}_{p_j,\nu_j}}\le K$ the function $x\mapsto r^{A-1}G(x_1,\ldots,x_{t_j})$ belongs to $\cF$.
\item Let $\phi\in C^\infty(\R^t)$ be supported in $[0,1]^t$ with $0\le\phi\le1$ and $c_1=\int\phi^2>0$. Let $b=1/k$ for an integer $k$ with $J=k^t\ge8$, and let $z_1,\ldots,z_J$ be the lower corners of the $J$ grid cells of side $b$ in $D$. The functions $F_\xi(u)=b^\beta\sum_{j=1}^J\xi_j\phi((u-z_j)/b)$, $\xi\in\{0,1\}^J$, have norms in $B^\beta_{p,\nu}(D)$ that are bounded uniformly in $b$ and $\xi$. There is a set $\Xi\subset\{0,1\}^J$ with at least $2^{J/8}+1$ elements such that $c_1b^{2\beta}/8\le\norm{F_\xi-F_{\xi'}}_{L_2(D)}^2\le c_1b^{2\beta}$ for all distinct $\xi,\xi'\in\Xi$.
\end{enumerate}
\end{lemma}

\begin{proof}
For (i), let $m=m_\beta$. On $D$ we have $\abs{\Delta_v^mG}\le C\min\cb{r^a,\norm v_2^mr^{a-m}}$, and $\Delta_v^mG$ vanishes outside the union of $m+1$ translates of the set in the statement. This gives
\begin{equation*}
\norm G_{L_p(D)}\le Cr^\beta,\qquad
\omega_m(G,u)_p\le Cr^\beta\min\cb{1,(u/r)^m}.
\end{equation*}
Since $m>\beta>0$, integrating the last bound in \eqref{eq:besov-ball-norm} over $u\le r$ and $u>r$, or taking the supremum over $u$ for $\nu=\infty$, gives the claim.

For (ii), we construct component functions with values in $[0,1]$ whose composition is the given function. For $i<j$, let $g_{ik}(u)=u_k$ for $k\le t_j$ and $g_{ik}=0$ for $k>t_j$, which is possible because $t_j\le\min\cb{d_0,\ldots,d_j}$. Let $g_{j1}(u)=G(u_1,\ldots,u_{t_j})$. For $l>j$, let $r_l=r_{l-1}^{\min\cb{\gamma_l,1}}$ with $r_j=r$. If $\gamma_l\ge1$, let $g_{l1}(u)=u_1$. If $\gamma_l<1$, let $g_{l1}(u)=T_{r_{l-1}}(u_1,\ldots,u_{t_l})$ with
\begin{equation*}
T_r(y)=r^{\gamma_l}\psi(y/r),\qquad \psi(y)=y_1\chi(y),
\end{equation*}
where $\chi$ is a smooth function supported in $[-2,2]^{t_l}$ with $0\le\chi\le1$ and $\chi=1$ on $[0,1]^{t_l}$. The remaining components of $g_l$, $l\ge j$, are zero. The support of $T_r$ has volume at most $Cr^{t_l}$, so (i) with $a=\gamma_l=\beta_l-t_l/p_l$ bounds its Besov norm uniformly in $r$, and (i) with $r=1$ covers constants and coordinate maps. On $[0,1]^{t_l}$ we have $0\le T_r\le2r^{\gamma_l}$, which is at most one for small $r$. Since $T_r(rv,0,\ldots,0)=r^{\gamma_l}v$ for $0\le v\le1$, each $g_l$ with $l>j$ maps $(r_{l-1}v,0,\ldots,0)$ to $(r_lv,0,\ldots,0)$. The composition at $x$ is therefore $r_qG(x_1,\ldots,x_{t_j})/r$, and $r_q=r^A$.

For (iii), the supports of the terms of $F_\xi$ have disjoint interiors, so (i) with $r=b$ and $a=\beta$ bounds the norms. We have $\norm{F_\xi-F_{\xi'}}_{L_2(D)}^2=c_1b^{2\beta+t}\mathrm H(\xi,\xi')$ for the Hamming distance $\mathrm H$. By the Varshamov--Gilbert bound, as in the proof of Theorem~3 of \citet{SchmidtHieber2020nonparametric}, there are at least $2^{J/8}+1$ elements of $\{0,1\}^J$ with pairwise Hamming distances at least $J/8$. The bounds follow from $Jb^t=1$.
\end{proof}

\begin{lemma}[Lower bound on the estimation error over the compositional class]
\label[lemma]{lem:minimax-estimation-lower}
Suppose the class satisfies the restrictions on $t_i$, $[a_i,b_i]$ and $R$ in Theorem~\ref{thm:besov-global-penalty}, the disturbances are $N(0,\sigma^2)$ with fixed $\sigma^2>0$ and independent of the covariate, and the distribution of the covariate does not depend on $f_0$ and has a density on $[0,1]^d$ bounded above and away from zero. Then there are constants $c_\sigma>0$ and $n_0$ such that, for $n\ge n_0$,
\begin{equation*}
\inf_{\check f}\sup_{f_0\in\cF}\Pp_{f_0}\p{\norm{\check f-f_0}_{P_X,2}\ge c_\sigma\sqrt{\phi_n}}\ge\frac12,
\end{equation*}
where the infimum is over all estimators.
\end{lemma}

\begin{proof}
Let $\underline\rho$ and $\overline\rho$ be positive lower and upper bounds on the density of the covariate. We use Lemma~\ref{lem:besov-codebook}(iii) with $(t,\beta,p,\nu)=(t_{i_*},\beta_{i_*},p_{i_*},\nu_{i_*})$ and $b=1/m_n$, where
\begin{equation*}
m_n=\left\lceil\p{\frac{72\overline\rho c_1n}{\min\cb{1,\sigma^2}\log2}}^{1/(2\beta_*+t)}\right\rceil.
\end{equation*}
By part (ii) with $j=i_*$, $r=b^\beta$ and $K$ equal to the bound on the norms in part (iii), for which $r^A=b^{\beta_*}$, the functions $f_\xi(x)=b^{\beta_*-\beta}F_\xi(x_1,\ldots,x_t)$, $\xi\in\Xi$, belong to $\cF$ for all large $n$. Their pairwise squared distances in $L_2[0,1]^d$ lie between $c_1b^{2\beta_*}/8$ and $c_1b^{2\beta_*}$. Let $M=\abs{\Xi}-1\ge2^{J/8}$ with $J=m_n^t$. By the choice of $m_n$, we have $n\overline\rho c_1b^{2\beta_*}\le\min\cb{1,\sigma^2}J\log2/72\le\min\cb{1,\sigma^2}\log M/9$. The Kullback--Leibler divergence between the distributions of the sample under $f_\xi$ and $f_{\xi'}$ is therefore at most $n\overline\rho\norm{f_\xi-f_{\xi'}}_{L_2[0,1]^d}^2/(2\sigma^2)\le\log M/18$. By equation (15.34) of \citet{Wainwright2019highdimensional}, this also bounds the mutual information between the sample and an index that is uniformly distributed on $\Xi$.

The functions $f_\xi$ are $2\delta_n$-separated in $\norm\cdot_{P_X,2}$ with $2\delta_n=(\underline\rho c_1/8)^{1/2}b^{\beta_*}$, which is at least $2c_\sigma\sqrt{\phi_n}$ for a constant $c_\sigma>0$ because $b\asymp n^{-1/(2\beta_*+t)}$. Fano's inequality in the form of Proposition 15.12 of \citet{Wainwright2019highdimensional}, with the loss $z\mapsto\mathbbm{1}\sqb{z\ge\delta_n}$, gives
\begin{equation*}
\inf_{\check f}\sup_{f_0\in\cF}\Pp_{f_0}\p{\norm{\check f-f_0}_{P_X,2}\ge\delta_n}
\ge1-\frac{(1/18)\log M+\log2}{\log(M+1)},
\end{equation*}
which is at least $1/2$ for all large $n$ because $M\to\infty$.
\end{proof}

\subsection{Global Minimizer of the Penalized Objective}
\label{supp:global-prediction-risk}

We compare the value of the objective at a global minimizer with its value at a parameter $\theta^\circ$ whose neural network approximates $f_0$.

\begin{proof}[Proof of Theorem~\ref{thm:besov-global-penalty}]
We first construct $\theta^\circ$, then approximate the neural networks at all minimizers by a finite set of functions, and finally bound the risk by a deviation inequality on this set.

\paragraph{Architecture and approximation error.}
We use the architecture in the proof of Proposition~\ref{prop:besov-network-approximation}, with the input $A_0^{-1}(x)$ in the unit cube and followed by the map $C_\tau$. It depends only on $N$ and the class, and $\theta$ lists the weights and biases at the positions $I_N$. By that proof, there is a parameter $\theta^\circ$ with $\norm{\theta^\circ}_\infty\le C$, and therefore $\norm{\theta^\circ}_1\le Cp_N$, whose ReLU neural network approximates $h_q\circ\cdots\circ h_0$ on the unit cube with error at most $CN^{-b}(\log N)^\iota$. By \eqref{eq:activation-replacement} and \eqref{eq:row-norm-product}, the activation $\rho_\tau$ changes the output by at most $\tau N^{C_1}$ for a constant $C_1$. The map $C_\tau$ takes values in $[\ell,u]$, is $1$-Lipschitz, and differs by at most $\tau\log2$ from the clipping to $[\ell,u]$, which does not increase the error. For $\tau=N^{-A}$ with $A\ge C_1+b$, we obtain $\norm{F_{\theta^\circ}-f_0}_\infty\le CN^{-b}(\log N)^\iota$.

\paragraph{Approximation of the minimizers by a finite set.}
Let $Q_n$ be the objective in \eqref{eq:besov-global-objective}. It is continuous, and every minimizer satisfies $\norm\theta_1\le Q_n(0)/\lambda_n$, so the measurable maximum theorem gives a measurable minimizer. Since $\eps$ is conditionally sub-Gaussian and $\abs{f_0}\le G$, there is a constant $C_2$ with $\Pn Y^2\le C_2$ except on an event with probability at most $Ce^{-cn}$. On the event $\Pn Y^2\le C_2$, all minimizers belong to the cube $[-Cn,Cn]^{p_N}$. On this cube, the weight matrices have maximum absolute row sum at most $Cnp_N$, the inputs are bounded by one, and $\rho_\tau$ is $1$-Lipschitz with $\rho_\tau(0)\le1$. Iterating the recursion \eqref{eq:network-recursion} for two parameters shows that $F_\theta(x)$ is Lipschitz in $\theta$, with respect to the sup norm, with constant at most $(Cnp_N)^{L_N+2}$. A grid on the cube therefore gives a deterministic finite set $\mathcal H$ of functions $F_\theta$ with $\log\abs{\mathcal H}\le Cp_N(\log n)^2$ that contains, for every $\theta$ in the cube, a function within $1/n$ of $F_\theta$ in the sup norm.

\paragraph{Upper bound on the risk.}
For a fixed function $f$ with values in $[\ell,u]$, let $\delta_f=f-f_0$, $r_f=\E\sqb{\delta_f(X)^2}$ and $D_f=(Y-f(X))^2-(Y-f_0(X))^2=\delta_f(X)^2-2\eps\delta_f(X)$. We have $\E\sqb{\exp(zD_f)\mid X}\le\exp((z+2\sigma^2z^2)\delta_f(X)^2)$, and since $\abs{\delta_f}\le2G$, an expansion for $\abs z\le c$ gives $\log\E\sqb{\exp(z(D_f-r_f))}\le Cz^2r_f$. The Chernoff bound at a small fixed $z$ and at $-z$ and a union bound show that, with probability at least $1-n^{-2}$,
\begin{equation*}
\abs{\Pn D_f-r_f}\le\frac{r_f}2+\frac{C\log(2n^2(\abs{\mathcal H}+1))}{n}
\qquad\text{for all }f\in\mathcal H\cup\{F_{\theta^\circ}\}.
\end{equation*}
On the intersection of this event with $\Pn Y^2\le C_2$, replacing $\wh f$ by the nearest element of $\mathcal H$ changes $\Pn D_{\wh f}$ and $r_{\wh f}$ by at most $C/n$. Since $Q_n(\wh\theta)\le Q_n(\theta^\circ)$ gives $\Pn D_{\wh f}\le\Pn D_{F_{\theta^\circ}}+2\lambda_n\norm{\theta^\circ}_1$, it follows that
\begin{equation*}
r_{\wh f}\le C\p{r_{F_{\theta^\circ}}+\lambda_np_N+\frac{p_N(\log n)^2+\log n}{n}}
\le C\p{N^{-2b}(\log N)^{2\iota}+\frac{N(\log n)^3}{n}}.
\end{equation*}
On the complement, whose probability is at most $n^{-2}+Ce^{-cn}$, we have $r_{\wh f}\le4G^2$. Taking expectations proves \eqref{eq:besov-global-risk}, and substituting the stated choice of $N$ gives the bound in terms of $\phi_n$.

\paragraph{Lower bound.}
Under the conditions for the lower bound, Lemma~\ref{lem:minimax-estimation-lower} and Markov's inequality give $\sup_{f_0\in\cF}\E\sqb{\norm{\check f-f_0}_{P_X,2}^2}\ge c_\sigma^2\phi_n/2$ for every estimator $\check f$ and all sufficiently large $n$. Since the minimax risk does not increase with $n$ and $\phi_n\le1$, the bound holds for every $n$ after a decrease of $c_\sigma$.
\end{proof}

\begin{remark}[Approximate minimizers and least squares without a penalty]
The bound \eqref{eq:besov-global-risk} also holds for a measurable estimator whose objective value is within $1/n$ of the global minimum, because this value is at most $Q_n(0)+1/n$ and the excess adds at most $2/n$ to the comparison with $\theta^\circ$. The least squares estimator without a penalty over a fixed box that contains $\theta^\circ$, with the output map $C_\tau$, attains the same rate on this architecture, because $\mathcal H$ contains a function within $1/n$ of $F_\theta$ for every $\theta$ in the box and the comparison holds with zero penalty.
\end{remark}

\subsection{Global Minimizers in a Fully Connected Architecture}
\label{supp:global-box}

We give a fully connected architecture in which a global minimizer of \eqref{eq:pen-objective} over weights and biases in $[-1,1]$ does not attain a polynomial rate, although sparse neural networks of this architecture approximate the univariate Lipschitz functions at the rate $n^{-1/3}$. Unlike in Theorem~\ref{thm:besov-global-penalty}, the activation is not rescaled and the output is not clipped.

Let $\rho(z)=\log(1+e^z)$. For a parameter set $\Theta_n$ and a deterministic $\tau_n\ge0$, we consider measurable $\wh\theta\in\Theta_n$ with
\begin{equation}
Q_n(\wh\theta)\le\inf_{\theta\in\Theta_n}Q_n(\theta)+\tau_n.
\label{eq:global-box-objective}
\end{equation}

\begin{proposition}[Global minimizers in a fully connected architecture]
\label[proposition]{prop:global-unit-box}
Let $d=1$ and $\cX_0=[0,1]$. For each $n\ge3$ there is a fully connected architecture with the Softplus activation, of the form \eqref{eq:network-recursion}--\eqref{eq:network-output}, with depth at most $C\log n$ and maximum width $3n$, such that the following hold with $\Theta_n=[-1,1]^{p_n}$.
\begin{enumerate}
\item For every $f:[0,1]\to[-1,1]$ with Lipschitz constant at most one, there is $\theta\in\Theta_n$ with at most $C(n^{1/3}+\log n)$ nonzero elements and $\norm{f_\theta-f}_{L_\infty[0,1]}\le Cn^{-1/3}$.
\item Let $P_X$ be the uniform distribution on the $n$ points $x_j=j/(n+1)$, $j=1,\ldots,n$, let $\eps$ be a Rademacher variable independent of $X$, and let $f_0\equiv1/2$, so that Assumptions~\ref{ass:sample} and~\ref{ass:disturbances} hold with this triangular array of designs. There is a numerical constant $c>0$ such that, for every deterministic sequence $\lambda_n\ge0$ and every deterministic $\tau_n=o((\log n)^{-2})$, every $\wh\theta$ satisfying \eqref{eq:global-box-objective} satisfies
\begin{equation}
\Pp\p{\norm{f_{\wh\theta}-f_0}_{P_X,2}^2\ge c(\log n)^{-4}}\longrightarrow1.
\label{eq:global-unit-box}
\end{equation}
\end{enumerate}
In particular, the squared $L_2(P_X)$ error of $f_{\wh\theta}$ has no polynomial rate for any deterministic sequence of penalty levels $\lambda_n$.
\end{proposition}

\begin{proof}
We first construct the architecture. In Part 1, we use it to interpolate $f$, and in Part 2, we compare $\wh\theta$ with a parameter whose neural network is close to the response at some of the observations when $\lambda_n$ is small and with a constant function below $f_0$ when $\lambda_n$ is large.

\paragraph{Architecture.}
The architecture doubles its input repeatedly, so that weights in $[-1,1]$ can represent steep functions. Let $B=n^5$, $k=\lceil\log_2(24nB)\rceil$ and $A=2^k$. We encode a scalar $z$ by the four hidden outputs $(\rho(z),\rho(z),\rho(-z),\rho(-z))$. Since $\rho(z)-\rho(-z)=z$, a layer with the four rows $(1,1,-1,-1)$, $(1,1,-1,-1)$, $(-1,-1,1,1)$, $(-1,-1,1,1)$ and zero biases maps the encoding of $z$ to the encoding of $2z$. The first hidden layer has eight units and forms the encodings of $x$ and of $1$ with weights and biases of absolute value one, and $k$ layers of width eight follow, after which the two encodings are those of $Ax$ and $A$. The last hidden layer has $3n$ units. By the identity
\[
B(x-t)=(B/A)(\rho(Ax)-\rho(-Ax))-(Bt/A)(\rho(A)-\rho(-A)),
\]
a unit of this layer computes $\rho(B(x-t))$ for a number $t$ with $\abs t\le2$ from one output of each kind in the two encodings, with weights that are at most $2B/A\le1$ in absolute value. All layers are fully connected, with the weights and biases not mentioned set to zero. The depth is $k+2\le C\log n$, and the maximum width is $3n$.

\paragraph{Part 1.}
Let $m=\lceil n^{1/3}\rceil\le n-1$. We use $3(m+1)$ units of the last hidden layer with $t\in\{j/m-1/m,j/m,j/m+1/m\}$, $j=0,\ldots,m$, and output weights $f(j/m)m/B$ times $1$, $-2$ and $1$, which are at most $2m/B\le1$ in absolute value. Replacing $\rho(Bz)/B$ by $z_+$ gives on $[0,1]$ the piecewise linear interpolant of $f$ at the points $j/m$, whose error is at most $1/m$ because $f$ is $1$-Lipschitz. Since $0\le\rho(Bz)/B-z_+\le\log2/B$, the replacement changes each of the $m+1$ terms by at most $4m\log2/B$, so the total error is at most $1/m+4(m+1)m\log2/B\le Cn^{-1/3}$. The nonzero elements are among the $8+32k$ weights and biases of the first $k+1$ layers, the $12(m+1)$ weights in the last hidden layer and the $3(m+1)$ output weights.

\paragraph{Part 2.}
We first construct neural networks whose values at the points $x_j$ are close to prescribed values. Let $h=1/(3(n+1))$, and for $v\in[-1,1]^n$, let
\begin{equation*}
g_v(x)=\sum_{j=1}^n\frac{v_j}{Bh}\p{\rho(B(x-x_j+h))-2\rho(B(x-x_j))+\rho(B(x-x_j-h))},
\end{equation*}
which uses the $3n$ units with $t\in\{x_j-h,x_j,x_j+h\}$. Replacing $\rho(Bz)/B$ by $z_+$ gives $H_v=\sum_jv_j\Lambda_j$, where $\Lambda_j$ is the hat function with peak one at $x_j$ and support $[x_j-h,x_j+h]$. These supports are disjoint because $x_{j+1}-x_j=3h$, so $H_v(x_j)=v_j$. As in Part 1, each of the $n$ terms changes by at most $4\log2/(Bh)$ in the sup norm, so $\norm{g_v-H_v}_\infty\le 4n\log2/(Bh)\le Cn^{-3}$. In the representation of $b+g_v$ with output bias $b\in[-1,1]$, the output weights are at most $2/(Bh)\le1$ in absolute value. The $\ell_1$ norm of the parameter is at most $8$ for the first layer, $32$ for each of the $k$ layers that follow it, $12nB/A\le1/2$ for the last hidden layer, $4n/(Bh)\le1$ for the output weights, and $\abs b$ for the output bias. Hence, the parameter lies in $\Theta_n$ and has $\ell_1$ norm at most $C_0\log n$ for a numerical constant $C_0$.

We next define the event on which the bounds hold. Let $b=1/2$, let $N_j$ be the number of observations at $x_j$, let $S=\sum_j\mathbbm{1}\sqb{N_j=1}$, and let $E_j=\sum_{i:X_i=x_j}\eps_i$. Since $\E\sqb{S}/n=(1-1/n)^{n-1}\to e^{-1}$ and changing one observation changes $S$ by at most two, the bounded differences inequality gives $S/n\to e^{-1}$ in probability. Also,
\begin{equation*}
\frac1n\sum_{j=1}^nE_j^2
=1+\frac2n\sum_{i<l}\eps_i\eps_l\mathbbm{1}\sqb{X_i=X_l}
\longrightarrow1
\end{equation*}
in probability, because the summands indexed by distinct pairs are uncorrelated and the variance of the second term is $4\binom n2/n^3$. For a function $u$ on the grid, $\Pn(\eps u)=n^{-1}\sum_jE_ju(x_j)$, so the Cauchy--Schwarz inequality gives, on an event whose probability tends to one,
\begin{equation}
\abs{\Pn(\eps u)}\le2\norm u_{P_X,2}
\quad\text{for every }u.
\label{eq:unit-box-grid-multiplier}
\end{equation}
Let $c_0=e^{-1}/(8C_0)$. We also use the event $\abs{\Pn\eps}\le c_0/(4\log n)$, whose probability tends to one because $\Pn\eps=O_P(n^{-1/2})$.

For every $\theta\in\Theta_n$, let $u_\theta=f_\theta-b$. Since $Y=b+\eps$ and $\eps^2=1$, we have, on the event \eqref{eq:unit-box-grid-multiplier},
\begin{equation}
Q_n(\theta)
=\frac12+\frac12\Pn u_\theta^2-\Pn(\eps u_\theta)+\lambda_n\norm\theta_1
\ge\frac12-2\norm{u_\theta}_{P_X,2}+\lambda_n\norm\theta_1.
\label{eq:unit-box-lower-objective}
\end{equation}

For $\lambda_n\le c_0/\log n$, a parameter whose neural network is close to the response at the points with a single observation has a smaller objective than any function close to $b$. Let $v_j$ be the disturbance of the single observation at $x_j$ if $N_j=1$ and zero otherwise, and let $\theta_v$ represent $b+g_v$. The residual of $b+g_v$ is $O(n^{-3})$ at each of the $S$ observations at points with $N_j=1$ and $\eps_i+O(n^{-3})$ at the others, so $\Pn\ell_{\theta_v}=1/2-S/(2n)+O(n^{-3})$, and $\lambda_n\norm{\theta_v}_1\le c_0C_0=e^{-1}/8$. Hence, with probability tending to one, $\inf_{\Theta_n}Q_n\le1/2-e^{-1}/4$, and \eqref{eq:global-box-objective} with $\tau_n\to0$ gives $Q_n(\wh\theta)\le1/2-e^{-1}/8$. By \eqref{eq:unit-box-lower-objective}, $\norm{u_{\wh\theta}}_{P_X,2}\ge e^{-1}/16$.

For $\lambda_n>c_0/\log n$, the penalty favors parameters whose functions lie below $b$. We first show that $\norm{f_\theta}_\infty\le\norm\theta_1$ whenever $\norm\theta_1\le1$. Let $r_l$ be the sum of the absolute values of the weights and biases of layer $l$, and let $S_l=\sum_{a\le l}r_a\le1$. Since $\rho\ge0$, $\rho(0)=\log2\le1$ and $\rho$ is $1$-Lipschitz, every element of $h_l$ is at most $\log2+r_l\max\cb{1,\norm{h_{l-1}}_\infty}$. With $\max\cb{1,\norm{h_0}_\infty}=1$ on $[0,1]$, induction gives $\max\cb{1,\norm{h_l}_\infty}\le1+S_l$, because $\log2+r_l(1+S_{l-1})\le1+S_{l-1}+r_l$. In the output layer, $\abs{f_\theta(x)}\le r_{L+1}(1+S_L)\le r_{L+1}+S_L=\norm\theta_1$. Since $\norm{f_\theta}_\infty\ge\norm{f_\theta}_{P_X,2}\ge b-\norm{u_\theta}_{P_X,2}$ and $b<1$, every $\theta\in\Theta_n$ satisfies $\norm\theta_1\ge\min\cb{1,\norm{f_\theta}_\infty}\ge b-\norm{u_\theta}_{P_X,2}$.

Let $\theta_a$ denote the parameter with output bias $a$ and all other elements zero. Then, we have $Q_n(\theta_b)=1/2+\lambda_nb$, and \eqref{eq:unit-box-lower-objective} gives
\begin{equation*}
Q_n(\theta)\ge Q_n(\theta_b)-(2+\lambda_n)\norm{u_\theta}_{P_X,2}.
\end{equation*}
We compare this with the value at a smaller output bias. For $\delta=\min\cb{\lambda_n/2,b/2}$, we have
\begin{equation*}
Q_n(\theta_b)-Q_n(\theta_{b-\delta})
=\lambda_n\delta-\delta\Pn\eps-\frac{\delta^2}{2}
\ge\lambda_n\delta-\frac{\lambda_n\delta}{4}-\frac{\lambda_n\delta}{4}
=\frac{\lambda_n\delta}{2},
\end{equation*}
because $\abs{\Pn\eps}\le c_0/(4\log n)\le\lambda_n/4$ and $\delta\le\lambda_n/2$. Since $\lambda_n\delta\ge\min\cb{c_0^2/(2(\log n)^2),c_0/(4\log n)}$ and $\tau_n=o((\log n)^{-2})$, we have $\tau_n\le\lambda_n\delta/4$ for all large $n$, uniformly over $\lambda_n$ in this range. Then \eqref{eq:global-box-objective} gives $Q_n(\wh\theta)\le Q_n(\theta_b)-\lambda_n\delta/4$, and therefore $\norm{u_{\wh\theta}}_{P_X,2}\ge\lambda_n\delta/(4(2+\lambda_n))$. If $\lambda_n\ge1/2$, then $\delta=1/4$ and the bound is at least $1/80$. If $c_0/\log n<\lambda_n<1/2$, then $\delta=\lambda_n/2$ and the bound is at least $\lambda_n^2/20\ge c_0^2/(20(\log n)^2)$.

In both ranges, $\norm{f_{\wh\theta}-f_0}_{P_X,2}\ge c_0^2/(20(\log n)^2)$ for all large $n$ on events whose probability tends to one and which do not depend on $\lambda_n$. Squaring proves \eqref{eq:global-unit-box}.
\end{proof}

\subsection{Penalized Estimator near \texorpdfstring{$\theta_0$}{the Sparse Parameter}}
\label{supp:penalized-estimator}

The proof of Theorem~\ref{thm:oracle} is the argument for the Lasso in linear regression with $\mathcal D_n(\Delta)$ in place of the quadratic form of the Gram matrix.

\begin{proof}[Proof of Theorem~\ref{thm:oracle}]
On $\mathcal A_n\cap\mathcal E_{\mathrm{loc},n}$, let $\Delta=\wh\theta-\theta_0$. Since $\nabla\Pn\ell_{\theta_0}=-\Pn U_{\theta_0}$, condition \eqref{eq:ideal-neural-lasso} gives
\begin{align*}
\mathcal D_n(\Delta)
&\le
\inner{\Pn U_{\theta_0}}{\Delta}
+\lambda_n\p{\norm{\theta_0}_1-\norm{\theta_0+\Delta}_1}
\\
&\le
c_0\lambda_n\norm\Delta_1
+\lambda_n\norm{\Delta_{S_0}}_1
-\lambda_n\norm{\Delta_{S_0^c}}_1
\end{align*}
by the score bound \eqref{eq:score-bound} and $\theta_{0,S_0^c}=0$, and therefore
\begin{equation}
\mathcal D_n(\Delta)
+(1-c_0)\lambda_n\norm{\Delta_{S_0^c}}_1
\le
(1+c_0)\lambda_n\norm{\Delta_{S_0}}_1.
\label{eq:oracle-cone-inequality}
\end{equation}
Since $\mathcal D_n(\Delta)\ge0$ by \eqref{eq:benchmark-one-sided-curvature} and $c_0<1/2$, we have $\norm{\Delta_{S_0^c}}_1\le3\norm{\Delta_{S_0}}_1$, that is, $\Delta\in\cC(S_0,3)$. By \eqref{eq:benchmark-localization}, the restricted strong convexity \eqref{eq:rsc} applies to $\Delta$, and with \eqref{eq:oracle-cone-inequality} it yields
\begin{equation*}
\frac\kappa2\norm\Delta_2^2
\le(1+c_0)\lambda_n\norm{\Delta_{S_0}}_1
\le\frac32\lambda_n\sqrt{s_n}\norm\Delta_2.
\end{equation*}
Hence, we have $\norm\Delta_2\le3\sqrt{s_n}\lambda_n/\kappa$, which proves \eqref{eq:l2-rate}, and $\norm\Delta_1\le4\norm{\Delta_{S_0}}_1\le4\sqrt{s_n}\norm\Delta_2\le12s_n\lambda_n/\kappa$, which proves \eqref{eq:l1-rate}. Substituting the bound on $\norm\Delta_2$ into \eqref{eq:oracle-cone-inequality} proves \eqref{eq:prediction-rate}. The three bounds hold on $\mathcal A_n\cap\mathcal E_{\mathrm{loc},n}$, which gives the claim for the class $\cP_n$.
\end{proof}

\begin{proof}[Proof of Corollary~\ref{cor:minimax-estimation}]
Under \eqref{eq:estimation-sparsity}, we have $\sqrt{s_n}\lambda_n\asymp(\log n/n)^{\beta_*/(2\beta_*+t_*)}$, and Assumption~\ref{ass:approximation} gives $\norm{f_0-f_{\theta_0}}_{P_X,2}\le c_{s_n}\lesssim(\log n/n)^{\beta_*/(2\beta_*+t_*)}(\log n)^{\gamma_c}$. Since $\Gamma_{2,n}\sqrt{s_n}\lambda_n$ is bounded and $\kappa$ is bounded away from zero, the third term in \eqref{eq:l2-rate-bound} is $O(\sqrt{s_n}\lambda_n)$. Theorem~\ref{thm:l2-rate} therefore gives \eqref{eq:minimax-estimation-rate}, and Lemma~\ref{lem:minimax-estimation-lower} with $\sigma^2=1$ gives \eqref{eq:minimax-estimation-lower}.
\end{proof}

\section{Linearization of the Debiased Estimator}
\label{supp:linearization}

This appendix proves Theorem~\ref{thm:bahadur}, extends it to sparse vectors that solve \eqref{eq:population-direction} approximately, and gives conditions under which the results hold for ReLU neural networks.

\subsection{Proof of the Linearization}

If the linear program \eqref{eq:dantzig-direction} is feasible, its solutions form a nonempty, compact and convex set, so the solution $\wh m_t$ with the smallest Euclidean norm is unique. It is a measurable function of the data. If $g(m)$ is continuous in $m$ and measurable in the data, the set $\cb{m:g(m)\le0}$ meets a compact set exactly when the minimum of $g$ over that set is at most zero, which is a measurable event, and this applies in turn to the constraint, to the minimal $\ell_1$ norm and to the minimal Euclidean norm. The following lemma bounds the distance between $\wh m_t$ and a sparse feasible vector.

\begin{lemma}[Error of $\wh m_t$]
\label[lemma]{lem:direction}
Let $m$ be a feasible vector for \eqref{eq:dantzig-direction} with support $T$ and $\abs T\le q_n$, and suppose $\Delta^\top\wh H\Delta\ge\kappa_m\norm\Delta_2^2$ holds for every $\Delta\in\cC(T,1)$. Then $\wh m_t-m\in\cC(T,1)$, $\norm{\wh m_t}_1\le\norm m_1$, and
\begin{equation*}
\norm{\wh m_t-m}_2\le\frac{4\sqrt{q_n}\mu_{t,n}}{\kappa_m},
\qquad
\norm{\wh m_t-m}_1\le\frac{8q_n\mu_{t,n}}{\kappa_m}.
\end{equation*}
\end{lemma}

\begin{proof}
Let $d=\wh m_t-m$. Since $\wh m_t$ minimizes the $\ell_1$ norm over the feasible set, $\norm{m+d}_1\le\norm m_1$ and therefore $\norm{d_{T^c}}_1\le\norm{d_T}_1$, so $d\in\cC(T,1)$ and $\norm d_1\le2\sqrt{q_n}\norm d_2$. Since both vectors are feasible, $\norm{\wh Hd}_\infty\le2\mu_{t,n}$, and
\begin{equation*}
\kappa_m\norm d_2^2\le d^\top\wh Hd\le2\mu_{t,n}\norm d_1\le4\sqrt{q_n}\mu_{t,n}\norm d_2.
\end{equation*}
This gives the first bound, and the second follows from $\norm d_1\le2\sqrt{q_n}\norm d_2$.
\end{proof}

We prove the linearization for a vector that solves \eqref{eq:population-direction} up to a residual. The exact solution $m_{0,t}$ of Assumption~\ref{ass:direction} is the case with residual zero.

\begin{definition}[Sparse approximate solution]
\label[definition]{def:approx-direction}
For $\delta_{t,n}\ge0$, a vector $m_{0,t}^{\circ}$ is a sparse approximate solution of \eqref{eq:population-direction} if it satisfies
\begin{equation}
\norm{m_{0,t}^{\circ}}_0\le q_n,
\qquad
\norm{m_{0,t}^{\circ}}_1\le M_n,
\qquad
\norm{H_0m_{0,t}^{\circ}-a_{0,t}}_\infty\le\delta_{t,n}.
\label{eq:approx-direction}
\end{equation}
With $m_{0,t}^{\circ}$ in place of $m_{0,t}$, the population counterpart of the debiased estimator and the influence function are
\begin{equation*}
\chi_{0,t}^{\circ}
=
\chi_t(\theta_0)+(m_{0,t}^{\circ})^\top\zeta_0,
\qquad
\psi_t^{\circ}(Z)=(m_{0,t}^{\circ})^\top U_{\theta_0}(Z).
\end{equation*}
\end{definition}

\begin{theorem}[Linearization under given bounds on $\wh\theta-\theta_0$]
\label[theorem]{thm:bahadur-radii}
Let $\Delta=\wh\theta-\theta_0$ and $\theta_u=\theta_0+u\Delta$, and for every $t\in\cT_n$ let $m_{0,t}^{\circ}$ satisfy Definition~\ref{def:approx-direction}. Suppose that, on an event, we have $\norm\Delta_1\le r_{1,n}$ and $\norm\Delta_2\le r_{2,n}$, the segment $\cb{\theta_u:0\le u\le1}$ lies in a region where the loss is three times and each $\chi_t$ is twice continuously differentiable, \eqref{eq:direction-re} holds for the supports $T_t$ of $m_{0,t}^{\circ}$, \eqref{eq:hessian-error}--\eqref{eq:score-noise} hold with $m_{0,t}^{\circ}$ in place of $m_{0,t}$, and, uniformly in $u\in[0,1]$ and $t\in\cT_n$,
\begin{align}
\max_{j\le p_n}\abs{\Pn D^3\ell_{\theta_u}[e_j,m_{0,t}^{\circ},\Delta]}
&\le D_n\norm\Delta_2,
\label{eq:radius-hessian-drift}\\
\abs{\Pn D^3\ell_{\theta_u}[a,\Delta,\Delta]}
&\le L_{3,n}\norm a_1\norm\Delta_2^2
\quad\text{for every }a\in\R^{p_n},
\label{eq:radius-third-envelope}\\
\abs{\Delta^\top\nabla^2\chi_t(\theta_u)\Delta}
&\le L_{\chi,n}\norm\Delta_2^2.
\label{eq:radius-target-envelope}
\end{align}
If $\mu_{t,n}\ge\delta_{t,n}+\eta_{H,n}+\eta_{a,n}+D_nr_{2,n}$ holds for every $t$, then, on this event, every $m_{0,t}^{\circ}$ is feasible for \eqref{eq:dantzig-direction} and, with $\mu_n=\sup_t\mu_{t,n}$,
\begin{equation}
\sup_{t\in\cT_n}\abs{\wt\chi_t-\chi_{0,t}^{\circ}-(\Pn-P)\psi_t^{\circ}}
\le
\mu_nr_{1,n}
+\frac{8q_n\mu_n}{\kappa_m}\p{\eta_{0,n}+\norm{\zeta_0}_\infty}
+\frac12\p{L_{3,n}M_n+L_{\chi,n}}r_{2,n}^2.
\label{eq:radius-bahadur}
\end{equation}
\end{theorem}

\begin{proof}
We first decompose the error for an arbitrary deterministic vector $m$. Let $\psi_t^{m}=m^\top U_{\theta_0}$, $\chi_{0,t}^{m}=\chi_t(\theta_0)+m^\top\zeta_0$, and $\wh e_t=\wh a_t-\wh H\wh m_t$. We show that
\begin{equation}
\wt\chi_t-\chi_{0,t}^{m}-(\Pn-P)\psi_t^{m}
=\wh e_t^\top\Delta
+(\wh m_t-m)^\top\Pn U_{\theta_0}
+Q_t,
\label{eq:supp-master-decomp}
\end{equation}
where
\begin{equation*}
Q_t=\int_0^1u\p{\Pn D^3\ell_{\theta_u}[\wh m_t,\Delta,\Delta]-\Delta^\top\nabla^2\chi_t(\theta_u)\Delta}du.
\end{equation*}
Let $g(u)=\p{\nabla\chi_t(\theta_u)-\Pn H_Z(\theta_u)\wh m_t}^\top\Delta$, where $H_Z(\theta)=\nabla_\theta^2\ell_\theta(Z)=-\nabla_\theta U_\theta(Z)$. Integrating the derivatives of $\chi_t$ and $\Pn U_\theta$ along the segment, we obtain
\begin{equation*}
\wt\chi_t-\chi_t(\theta_0)=\wh m_t^\top\Pn U_{\theta_0}+\int_0^1g(u)du,
\qquad
\int_0^1g(u)du=g(1)-\int_0^1ug'(u)du=\wh e_t^\top\Delta+Q_t.
\end{equation*}
The identity \eqref{eq:supp-master-decomp} follows because $\wh m_t^\top\Pn U_{\theta_0}=(\Pn-P)\psi_t^{m}+m^\top\zeta_0+(\wh m_t-m)^\top\Pn U_{\theta_0}$.

To show that $m_{0,t}^{\circ}$ is feasible, we use
\begin{equation*}
\wh Hm_{0,t}^{\circ}-\wh a_t
=(\Pn H_Z(\theta_0)-H_0)m_{0,t}^{\circ}
+(H_0m_{0,t}^{\circ}-a_{0,t})
-(\wh a_t-a_{0,t})
+(\wh H-\Pn H_Z(\theta_0))m_{0,t}^{\circ}.
\end{equation*}
The $j$th element of the last term is $\int_0^1\Pn D^3\ell_{\theta_u}[e_j,m_{0,t}^{\circ},\Delta]du$. By \eqref{eq:hessian-error}, \eqref{eq:approx-direction}, \eqref{eq:loading-error}, and \eqref{eq:radius-hessian-drift}, the sup norms of the four terms sum to at most $\eta_{H,n}+\delta_{t,n}+\eta_{a,n}+D_nr_{2,n}\le\mu_{t,n}$.

Lemma~\ref{lem:direction} therefore gives $\norm{\wh m_t}_1\le M_n$ and $\norm{\wh m_t-m_{0,t}^{\circ}}_1\le8q_n\mu_n/\kappa_m$. We bound the three terms on the right-hand side of \eqref{eq:supp-master-decomp} with $m=m_{0,t}^{\circ}$. The first is at most $\mu_nr_{1,n}$, since $\norm{\wh e_t}_\infty\le\mu_{t,n}$ by the constraint in \eqref{eq:dantzig-direction}. The second is at most $(8q_n\mu_n/\kappa_m)(\eta_{0,n}+\norm{\zeta_0}_\infty)$ by \eqref{eq:score-noise}, and the third is at most $(L_{3,n}M_n+L_{\chi,n})r_{2,n}^2/2$ by \eqref{eq:radius-third-envelope} and \eqref{eq:radius-target-envelope}.
\end{proof}

\begin{corollary}[Linearization with a sparse approximate solution]
\label[corollary]{cor:approx-direction}
Suppose the assumptions of Theorem~\ref{thm:bahadur} hold with a sparse approximate solution $m_{0,t}^{\circ}$ that satisfies $\norm{m_{0,t}^{\circ}}_2\le M_{2,n}$ in place of the solution $m_{0,t}$ to \eqref{eq:population-direction} for each $t$, and with \eqref{eq:mu-canonical-feasible} replaced by
\begin{equation}
\mu_{t,n}
\ge
\delta_{t,n}+\eta_{H,n}+\eta_{a,n}+3L_{3,n}M_{2,n}\frac{\sqrt{s_n}\lambda_n}{\kappa}
\label{eq:approx-mu}
\end{equation}
for every $t$. Then \eqref{eq:bahadur} holds with $\chi_{0,t}^{\circ}$ and $\psi_t^{\circ}$ in place of $\chi_{0,t}^\dagger$ and $\psi_t$ and with the same bound \eqref{eq:remainder-bound}.
\end{corollary}

\begin{proof}[Proof of Theorem~\ref{thm:bahadur} and Corollary~\ref{cor:approx-direction}]
Theorem~\ref{thm:bahadur} is the case $m_{0,t}^{\circ}=m_{0,t}$ and $\delta_{t,n}=0$ of the corollary, so we prove the corollary. We work on the intersection of the event $\mathcal A_n\cap\mathcal E_{\mathrm{loc},n}$ of Theorem~\ref{thm:oracle} with the events of Assumptions~\ref{ass:direction}--\ref{ass:empirical}. Let $\Delta=\wh\theta-\theta_0$. The proof of Theorem~\ref{thm:oracle} gives $\Delta\in\cC(S_0,3)$ and $\norm\Delta_2\le r_{2,n}=3\sqrt{s_n}\lambda_n/\kappa$, and therefore $\norm\Delta_1\le4\sqrt{s_n}\norm\Delta_2\le r_{1,n}=12s_n\lambda_n/\kappa$. By \eqref{eq:benchmark-localization}, the segment joining $\theta_0$ and $\wh\theta$ lies in $\cB_n$. Since $m_{0,t}^{\circ}\in\cS_{q_n}$, \eqref{eq:third-envelope} with $a=e_j$, $b=m_{0,t}^{\circ}$ and $c=\Delta$ gives \eqref{eq:radius-hessian-drift} with $D_n=L_{3,n}M_{2,n}$. The same bound with $b=c=\Delta$ gives \eqref{eq:radius-third-envelope}, and \eqref{eq:target-smooth} gives \eqref{eq:radius-target-envelope}. Theorem~\ref{thm:bahadur-radii} applies under \eqref{eq:approx-mu}, and its bound \eqref{eq:radius-bahadur} equals \eqref{eq:remainder-bound}.
\end{proof}

\subsection{ReLU Neural Networks}
\label{supp:relu-main}

The ReLU does not satisfy the smoothness condition of Section~\ref{sec:oracle}, because a ReLU neural network is a polynomial in $\theta$ only while the activation pattern, the set of hidden units with a positive pre-activation, does not change. The results nevertheless hold if no pre-activation at the observations is close to zero. Let $z_u(x;\theta)$ be the pre-activation of the hidden unit $u$ in the set $\mathcal U_n$ of hidden units, and let $f_\theta^{\mathrm{fr}}(x)$ be the output of the neural network when the activation pattern at $x$ is fixed at that of $\theta_0$.

\begin{theorem}[Linearization and inference for ReLU neural networks]
\label[theorem]{supp:thm:relu-extension}
Suppose $\abs{z_u(x;\theta)-z_u(x;\theta_0)}\le L_{z,n}r_n$ holds for all $u\in\mathcal U_n$, $x\in\cX\cup\supp(P_X)$ and $\theta\in\cB_n$, and there are constants $\nu,t_0>0$ and $C$ such that
\begin{equation*}
\sup_{u\in\mathcal U_n}
P_X(\abs{z_u(X;\theta_0)}\le t)
\le Ct^\nu
\quad\text{for }0<t\le t_0,
\qquad
n\abs{\mathcal U_n}(L_{z,n}r_n)^\nu\to0.
\end{equation*}
Then, with probability tending to one, $f_\theta(X_i)=f_\theta^{\mathrm{fr}}(X_i)$ for all $i$ and $\theta\in\cB_n$. If their assumptions hold with $f_\theta^{\mathrm{fr}}$ in place of $f_\theta$, Theorem~\ref{thm:oracle} and the results on coverage in Theorem~\ref{thm:bias-aware} hold for the ReLU neural network, and Theorem~\ref{thm:bahadur} holds for all estimands whose functional $\chi_t$ is the same for both neural networks on a neighborhood of $\cB_n$. If $\abs{z_u(x;\theta_0)}>L_{z,n}r_n$ for all $u\in\mathcal U_n$ and all $x$ in a finite set $\cG_n\subseteq\cX$, these estimands include $f_0(x)$ for $x\in\cG_n$, and Corollary~\ref{cor:function-pointwise} and Theorem~\ref{thm:grid-band} hold for them in the same way.
\end{theorem}

\begin{proof}
By a union bound, the probability that $\abs{z_u(X_i;\theta_0)}\le L_{z,n}r_n$ for some $i$ and $u$ is at most $Cn\abs{\mathcal U_n}(L_{z,n}r_n)^\nu$ for large $n$. Otherwise, every pre-activation at an observation is nonzero and keeps its sign on $\cB_n$, and by continuity the two neural networks agree at the observations in a neighborhood of $\cB_n$. Their empirical losses, scores and Hessians, through which the cited results depend on the observations, are then equal on $\cB_n$. The last condition gives the same agreement at the points of $\cG_n$.
\end{proof}

In this theorem, $H_0$ is the expectation of the Hessian of the loss with $f_\theta^{\mathrm{fr}}$ at $\theta_0$. It can differ from the Hessian of the population risk of the ReLU neural network, which also depends on how the activation pattern at $X$ changes with $\theta$.

\section{Proofs of the Uniform Results}
\label{supp:gaussian}

This appendix proves Theorem~\ref{thm:uniform-rate} and the results of Section~\ref{sec:process} and gives simultaneous confidence sets for finite families of estimands. The proofs of Theorems~\ref{thm:uniform-rate}, \ref{thm:process-approximation}, \ref{thm:multiplier-process} and~\ref{thm:uniform-band} and of the first two parts of Theorem~\ref{thm:matrix-estimation} use the assumptions of Theorem~\ref{thm:bahadur} only through its conclusion \eqref{eq:bahadur} for $t\in\cX$. Let $U_0=U_{\theta_0}(Z)$, $u_{0,i}=Y_i-f_{\theta_0}(X_i)$ and $U_{0,i}=U_{\theta_0}(Z_i)$. Under Assumptions~\ref{ass:sample}, \ref{ass:disturbances} and~\ref{ass:process}, $\E\sqb{\abs{u_0}^j\mid X}$ is bounded for every fixed $j$, since $\abs{u_0}\le\abs\eps+b_{A,n}$, and $\norm{U_0}_\infty\le\Gamma_{J,n}\abs{u_0}$ holds almost surely.

\subsection{Uniform Rate of Convergence}
\label{supp:uniform-rate}

\begin{proof}[Proof of Theorem~\ref{thm:uniform-rate}]
As in the proof of Theorem 4.3 of \citet{Belloni2015somenew}, we apply a maximal inequality to the standardized influence functions $f_x=\psi_x/v_x$, $x\in\cX$, after truncating $u_0$. Let $\tau_n=b_{A,n}+K_\eps(c_\tau\log n)^{1/2}$ with $c_\tau=4C_L+3$ and $f_x^\tau=f_x\mathbbm{1}\sqb{\abs{u_0}\le\tau_n}$. Since $\Pp(\abs\eps>s\mid X)\le2\exp(-s^2/K_\eps^2)$, the probability that $\abs{u_{0,i}}>\tau_n$ for some $i\le n$ is at most $2n^{1-c_\tau}\to0$, and $\E\sqb{\abs{u_0}^j\mathbbm{1}\sqb{\abs{u_0}>\tau_n}}\le C(\log n)^{j/2}n^{-c_\tau}$ for $j=1,2$. Since $\abs{f_x}\le M_{v,n}\Gamma_{J,n}\abs{u_0}$ and $M_{v,n}\Gamma_{J,n}\le n^{2C_L}$ by \eqref{eq:polynomial-complexity}, we have $\sqrt n\sup_{x\in\cX}P\sqb{\abs{f_x}\mathbbm{1}\sqb{\abs{u_0}>\tau_n}}\to0$, and therefore $\sup_{x\in\cX}\abs{\G f_x-\G f_x^\tau}\to_P0$.

The class $\cb{f_x^\tau:x\in\cX}$ is pointwise measurable, because $x\mapsto f_x^\tau(z)$ is continuous, and has the envelope $F=M_{v,n}\Gamma_{J,n}\abs{u_0}\mathbbm{1}\sqb{\abs{u_0}\le\tau_n}$. By \eqref{eq:direction-lipschitz}, $\abs{f_x^\tau-f_{x'}^\tau}\le(L_{m,n}/M_{v,n})\norm{x-x'}_\infty F$, so the covering condition in Assumption~\ref{ass:process} gives, for every probability measure $Q$ on $\operatorname{supp}(P_X)\times\R$ and $0<\delta\le1$,
\begin{equation*}
N\p{\cb{f_x^\tau:x\in\cX},L_2(Q),\delta\norm{F}_{Q,2}}
\le N\p{\cX,\norm\cdot_\infty,\delta M_{v,n}/L_{m,n}}
\le\p{\frac{\bar A_n}{\delta}}^{V},
\end{equation*}
with $V=\max\cb{d_\cX,2}$ and $\bar A_n=e^2+1+4R_\cX L_{m,n}/M_{v,n}$. Moreover, $1\le Pf_x^2=1+(m_{0,x}^\top\zeta_0)^2/v_x^2\le2$ by Assumption~\ref{ass:process}, and the truncation changes $Pf_x^2$ by at most $CM_{v,n}^2\Gamma_{J,n}^2(\log n)n^{-c_\tau}\to0$, so $\sigma_\tau^2=\sup_{x\in\cX}P(f_x^\tau)^2$ lies in $[1/2,2]$ for large $n$. Since $M_{v,n}\ge\varrho_n\ge n^{-C_L}$, \eqref{eq:polynomial-complexity} gives $\log(\bar A_n\norm{F}_{P,2}/\sigma_\tau)\le C\log n$, and Theorem 6.1 of \citet{Belloni2015somenew} gives
\begin{equation*}
\E\sqb{\sup_{x\in\cX}\abs{\G f_x^\tau}}
\le C\p{\sigma_\tau\sqrt{V\log n}+\frac{V M_{v,n}\Gamma_{J,n}\tau_n\log n}{\sqrt n}}
\le C\sqrt{\log n},
\end{equation*}
where the last inequality uses $M_{v,n}\Gamma_{J,n}\log n\le C_L\sqrt n$. Markov's inequality gives \eqref{eq:uniform-rate-linear}. By \eqref{eq:bahadur} and \eqref{eq:sup-bias}, $\abs{\wt f(x)-f_0(x)}\le v_x\abs{\G f_x}/\sqrt n+\mathfrak R_n+b_n^\dagger$ holds uniformly in $x$ with probability tending to one, which gives \eqref{eq:uniform-rate}.
\end{proof}

\subsection{Gaussian Process Approximation}
\label{supp:process-proofs}

We first bound the supremum of a Gaussian process $\mathbb B(x)=c_x^\top W$, $x\in\cX$, where $W\sim N(0,I_k)$, $\norm{c_x-c_{x'}}_2\le L\norm{x-x'}_\infty$ and $\sup_{x\in\cX}\norm{c_x}_2\le\bar\sigma$. Its intrinsic semimetric $\norm{c_x-c_{x'}}_2$ is at most $2\bar\sigma$, and by Assumption~\ref{ass:process} the covering number of $\cX$ at radius $\eta$ in this semimetric is at most $(1+4R_\cX L/\eta)^{d_\cX}$. By Dudley's entropy bound \citep[Corollary 2.2.8]{vanderVaart1996weakconvergence}, $\E\sqb{\sup_{x\in\cX}\abs{\mathbb B(x)}}$ is at most a constant times the sum of $\bar\sigma$ and the integral of $(d_\cX\log(1+4R_\cX L/\eta))^{1/2}$ over $0<\eta\le2\bar\sigma$. Since $\log(1+a/u)\le\log(1+a)+\log(1/u)$ for $a\ge0$ and $0<u\le1$,
\begin{equation}
\E\sqb{\sup_{x\in\cX}\abs{\mathbb B(x)}}
\le C\bar\sigma\sqrt{d_\cX}\p{1+\sqrt{\log(1+2R_\cX L/\bar\sigma)}}.
\label{eq:gaussian-lipschitz}
\end{equation}

\begin{proof}[Proof of Theorem~\ref{thm:process-approximation}]
Let $S_n=n^{-1/2}\sum_{i=1}^n(g(Z_i)-Pg)$, so that $\G\psi_x=\alpha_x^\top S_n$ and $\Var(S_n)=\Omega_n$. For every random vector $T_n$, we have
\begin{equation*}
a_n\sup_{x\in\cX}\frac{\abs{\alpha_x^\top(S_n-T_n)}}{v_x}
\le a_n\min\cb{\varrho_n\norm{S_n-T_n}_2,\varsigma_n\norm{S_n-T_n}_\infty},
\end{equation*}
since $\norm{\alpha_x}_2=\norm{m_{0,x}}_2\le\varrho_nv_x$ and $\norm{\alpha_x}_1\le\varsigma_nv_x$. We bound the right-hand side for some $T_n\sim N(0,\Omega_n)$.

Suppose that \eqref{eq:yurinskii-rate} holds. For every $\delta>0$, Yurinskii's coupling, in the form stated in the proof of Theorem 4.4 of \citet{Belloni2015somenew}, gives a vector $T_n\sim N(0,\Omega_n)$ on a sufficiently rich probability space such that
\begin{equation*}
\Pp(\norm{S_n-T_n}_2>3\delta)\le CB\p{1+\frac{\abs{\log(1/B)}}{k_n}},
\qquad
B=\frac{k_n}{\delta^3}\frac{\E\sqb{\norm{g(Z)-Pg}_2^3}}{\sqrt n}
\le\frac{8k_n\beta_{3,n}}{\delta^3\sqrt n}.
\end{equation*}
Let $\gamma_n$ be the left-hand side of \eqref{eq:yurinskii-rate}. For $\delta=\gamma_n^{1/6}/(a_n\varrho_n)$, we have $B\le8\gamma_n^{1/2}\to0$ and $a_n\varrho_n\delta\to0$, so $a_n\varrho_n\norm{S_n-T_n}_2\to_P0$.

Suppose that \eqref{eq:linf-coupling-rate} holds. For every $\eta>0$, Corollary 2.3 of \citet{Cattaneo2025yurinskii}, with the trivial initial $\sigma$-field and $p=\infty$, gives a vector $T_n\sim N(0,\Omega_n)$ such that
\begin{equation*}
\Pp(\norm{S_n-T_n}_\infty>\eta)\le24\p{\frac{2\beta_{\infty,n}\log(2k_n)}{\eta^3\sqrt n}}^{1/3}.
\end{equation*}
With $\gamma_n$ equal to the left-hand side of \eqref{eq:linf-coupling-rate} and $\eta=\gamma_n^{1/6}/(a_n\varsigma_n)$, the right-hand side is at most $C\gamma_n^{1/6}\to0$ and $a_n\varsigma_n\eta\to0$, so $a_n\varsigma_n\norm{S_n-T_n}_\infty\to_P0$.

Since $\R^{k_n}$ is Polish, there is a random vector $\mathcal N_n$, a measurable function of $S_n$ and of a uniform variable independent of the data, such that $(S_n,\mathcal N_n)$ has the distribution of $(S_n,T_n)$. This proves \eqref{eq:linear-coupling}. With $\mathcal N_n=\Omega_n^{1/2}W$ and $c_x=\Omega_n^{1/2}\alpha_x/v_x$, we have $\mathbb B_n(x)=c_x^\top W$, $\norm{c_x}_2=1$, and
\begin{equation*}
\norm{c_x-c_{x'}}_2
=\Var\p{\p{\frac{m_{0,x}}{v_x}-\frac{m_{0,x'}}{v_{x'}}}^\top U_0}^{1/2}
\le C\Gamma_{J,n}L_{m,n}\norm{x-x'}_\infty
\le Cn^{2C_L}\norm{x-x'}_\infty.
\end{equation*}
The paths of $\mathbb B_n$ are therefore Lipschitz continuous, and \eqref{eq:gaussian-lipschitz} with $\bar\sigma=1$ gives \eqref{eq:gaussian-sup}. The approximations \eqref{eq:process-approximation-dagger} and \eqref{eq:process-approximation} follow from \eqref{eq:linear-coupling}, \eqref{eq:uniform-linearization} and \eqref{eq:bahadur}.
\end{proof}

The moments in \eqref{eq:yurinskii-rate} and \eqref{eq:linf-coupling-rate} satisfy
\begin{equation}
\beta_{3,n}\le C\xi_{V,n}k_n\lambda_{V,n},
\qquad
\beta_{\infty,n}\le Ck_n\lambda_{V,n}\p{\xi_{V,n}^\infty+\lambda_{V,n}^{1/2}\log^{1/2}(2k_n)}.
\label{eq:projected-moment-bounds}
\end{equation}
Since the conditional moments of $u_0$ are bounded and $\E\sqb{\norm{O_n^\top J_0(X)}_2^2}=\operatorname{tr}(O_n^\top G_0O_n)\le k_n\lambda_{V,n}$, the first bound holds, and so does $\E\sqb{\norm{\bar g}_2^2\norm{\bar g}_\infty}\le C\xi_{V,n}^\infty k_n\lambda_{V,n}$, because $\norm{Pg}_2^2\le\E\sqb{\norm g_2^2}$ and $\norm{Pg}_\infty\le C\xi_{V,n}^\infty$. For $T\sim N(0,\Omega_n)$, we have $\operatorname{tr}(\Omega_n)\le Ck_n\lambda_{V,n}$ and $\max_j\Omega_{n,jj}\le C\lambda_{V,n}$, so the Cauchy--Schwarz inequality and the Gaussian moment bounds $\E\sqb{\norm T_2^4}\le3\operatorname{tr}(\Omega_n)^2$ and $\E\sqb{\norm T_\infty^2}\le4\max_j\Omega_{n,jj}\log(2k_n)$ give the second bound. When $\varrho_n$, $\varsigma_n$ and $\lambda_{V,n}$ are bounded and $\xi_{V,n}+\xi_{V,n}^\infty\lesssim\sqrt{k_n}$, both moments are at most of order $k_n^{3/2}$, and \eqref{eq:yurinskii-rate} and \eqref{eq:linf-coupling-rate} hold if $a_n^6k_n^5/n\to0$ and $a_n^6k_n^3\log^2(2k_n)/n\to0$, respectively.

\subsection{Multiplier Bootstrap}
\label{supp:multiplier}

\begin{proof}[Proof of Theorem~\ref{thm:matrix-estimation}]
Part 1: standard deviations. The estimated influence functions satisfy
\begin{equation}
\wh\psi_{i,x}-\psi_x(Z_i)=(\wh m_x-m_{0,x})^\top\wh U_i+m_{0,x}^\top(\wh U_i-U_{0,i}),
\qquad \wh U_i=U_{\wh\theta}(Z_i),
\label{eq:influence-difference}
\end{equation}
so Minkowski's inequality gives $\norm{\wh\psi_x-\psi_x}_{n,2}\le\norm{\wh m_x-m_{0,x}}_1\wh\sigma_U+\norm{m_{0,x}}_1\delta_U\le v_x\bar e_n$, and the empirical standard deviations of $\wh\psi_x$ and $\psi_x$ differ by at most $v_x\bar e_n$. The latter equals $(\alpha_x^\top\wh\Omega_n\alpha_x)^{1/2}$, and its ratio to $v_x=(\alpha_x^\top\Omega_n\alpha_x)^{1/2}$ differs from one by at most $\varrho_n^2\norm{\wh\Omega_n-\Omega_n}_{\op}$. Since $v_x\ge n^{-1}$, replacing the empirical standard deviation of $\wh\psi_x$ by its maximum with $n^{-1}$ does not increase its distance from $v_x$, which gives \eqref{eq:variance-process-bound}.

Part 2: covariance matrix. We have
\begin{equation*}
\wh\Omega_n-\Omega_n
=(\Pn-P)(gg^\top)
-\p{(\Pn g)(\Pn g)^\top-(Pg)(Pg)^\top}.
\end{equation*}
For the first term, $\norm g_2\le\xi_{V,n}\abs{u_0}$, $\norm{P\sqb{gg^\top}}_{\op}\le C\lambda_{V,n}$ and $\E\sqb{\max_{i\le n}u_{0,i}^2}\le C\log n$. The symmetrization argument in the proof of Theorem 4.6 of \citet{Belloni2015somenew}, which uses only bounds of this form, gives
\begin{equation*}
\E\sqb{\norm{(\Pn-P)(gg^\top)}_{\op}}
\le C\p{\frac{\xi_{V,n}^2\log n\log k_n^\circ}{n}+\sqrt{\frac{\xi_{V,n}^2\lambda_{V,n}\log n\log k_n^\circ}{n}}},
\end{equation*}
after a zero element is appended to $g$ if $k_n=1$. For the second term, $\E\sqb{\norm{\Pn g-Pg}_2^2}\le Ck_n\lambda_{V,n}/n$, and $\norm{Pg}_2=\norm{P\sqb{O_n^\top J_0r_0}}_2\le\lambda_{V,n}^{1/2}b_{A,n}$ by the Cauchy--Schwarz inequality, so it is $O_P(\lambda_{V,n}k_n/n+\lambda_{V,n}\sqrt{k_n/n})$. This proves \eqref{eq:matrix-rate}.

Part 3: influence functions. The proof of Theorem~\ref{thm:bahadur} shows that, on the event considered there, $\Delta=\wh\theta-\theta_0\in\cC(S_0,3)\subseteq\mathcal K_n$, $\norm\Delta_2\le3\sqrt{s_n}\lambda_n/\kappa$, and $m_{0,x}$ is feasible for \eqref{eq:dantzig-direction}, so that $\norm{\wh m_x-m_{0,x}}_1\le8q_n\mu_n/\kappa_m$ for all $x\in\cX$ by Lemma~\ref{lem:direction}. Since $\wh U^{(j)}-U_0^{(j)}=-\int_0^1e_j^\top H_Z(\theta_0+u\Delta)\Delta du$, Jensen's inequality and the assumed bound on the second derivatives of the loss give $\Pn(\wh U^{(j)}-U_0^{(j)})^2\le\Gamma_{H,n}^2\norm\Delta_2^2$, which proves the bound on $\delta_U$. The bound on $\bar e_n$ follows from $\wh\sigma_U\le\Gamma_{J,n}(\Pn u_0^2)^{1/2}+\delta_U$.
\end{proof}

\begin{proof}[Proof of Theorem~\ref{thm:multiplier-process}]
In this proof, probabilities and expectations are conditional on the data unless stated otherwise. Let $\bar\xi=\Pn\xi$ and $\wh S_n=n^{-1/2}\sum_{i=1}^n(\xi_i-\bar\xi)g(Z_i)$. The multiplier process \eqref{eq:process-multiplier} satisfies
\begin{equation*}
Z_n^*(x)=\frac{v_x}{\wh v_x}\p{Z_n^\circ(x)+E_n(x)},
\quad
Z_n^\circ(x)=\frac{\alpha_x^\top\wh S_n}{v_x},
\quad
E_n(x)=\frac{1}{v_x\sqrt n}\sum_{i=1}^n(\xi_i-\bar\xi)\p{\wh\psi_{i,x}-\psi_x(Z_i)}.
\end{equation*}

Step 1: bound on $E_n$. Let $\wh V=n^{-1/2}\sum_i(\xi_i-\bar\xi)\wh U_i$ and $V_0=n^{-1/2}\sum_i(\xi_i-\bar\xi)U_{0,i}$, whose elements are centered Gaussian. The variances of the elements of $\wh V$ and of $\wh V-V_0$ are at most $\wh\sigma_U^2$ and $\delta_U^2$, respectively. By \eqref{eq:influence-difference} and the Gaussian maximal inequality,
\begin{equation*}
\E\sqb{\sup_{x\in\cX}\abs{E_n(x)}}
\le\sup_{x\in\cX}\frac{\norm{\wh m_x-m_{0,x}}_1}{v_x}\E\sqb{\norm{\wh V}_\infty}+M_{v,n}\E\sqb{\norm{\wh V-V_0}_\infty}
\le\sqrt{2\log(2p_n)}\bar e_n.
\end{equation*}

Step 2: coupling of $Z_n^\circ$. The vector $\wh S_n$ has the distribution $N(0,\wh\Omega_n)$. Let $\wh\Pi$ be the orthogonal projection onto the range of $\wh\Omega_n$, let $W'\sim N(0,I_{k_n})$ be independent of the data and of $\xi_1,\ldots,\xi_n$, and let $W=(\wh\Omega_n^{1/2})^+\wh S_n+(I-\wh\Pi)W'$. The conditional distribution of $W$ is $N(0,I_{k_n})$, which does not depend on the data, and $\wh\Omega_n^{1/2}W=\wh S_n$ almost surely. The process $\mathbb B_n^*(x)=\alpha_x^\top\Omega_n^{1/2}W/v_x$ is therefore independent of the data, has the distribution of $\mathbb B_n$, and satisfies
\begin{equation*}
Z_n^\circ(x)-\mathbb B_n^*(x)=c_x^{*\top}W,
\qquad
c_x^*=(\wh\Omega_n^{1/2}-\Omega_n^{1/2})\alpha_x/v_x.
\end{equation*}
Let $\wh\epsilon_n=\norm{\wh\Omega_n^{1/2}-\Omega_n^{1/2}}_{\op}$. Then $\norm{c_x^*}_2\le\wh\epsilon_n\varrho_n$ and $\norm{c_x^*-c_{x'}^*}_2\le\wh\epsilon_nL_{m,n}\norm{x-x'}_\infty$ by \eqref{eq:direction-lipschitz}, and \eqref{eq:gaussian-lipschitz} and \eqref{eq:polynomial-complexity} give $\E\sqb{\sup_{x\in\cX}\abs{Z_n^\circ(x)-\mathbb B_n^*(x)}}\le C\wh\epsilon_n\varrho_n\sqrt{\log n}$. By Lemma A.2 of \citet{Belloni2015somenew}, $\wh\epsilon_n\le\epsilon_{\Omega,n}/\lambda_{\min}(\Omega_n)^{1/2}$ if $\Omega_n$ is positive definite. The proof of that lemma also gives $\wh\epsilon_n\le\epsilon_{\Omega,n}^{1/2}$ for every $\Omega_n$, since a unit eigenvector $a$ of $\wh\Omega_n^{1/2}-\Omega_n^{1/2}$ for the eigenvalue $\pm\wh\epsilon_n$ satisfies $\abs{a^\top(\wh\Omega_n-\Omega_n)a}=\wh\epsilon_na^\top(\wh\Omega_n^{1/2}+\Omega_n^{1/2})a\ge\wh\epsilon_n^2$.

Step 3: estimated standard deviations. By \eqref{eq:variance-process-bound} and \eqref{eq:multiplier-rate}, $\omega_n=\sup_{x\in\cX}\abs{\wh v_x/v_x-1}$ is $o_P(a_n^{-1}(\log n)^{-1/2})$. For $\omega_n\le1/2$,
\begin{equation*}
\sup_{x\in\cX}\abs{Z_n^*(x)-\mathbb B_n^*(x)}
\le2\omega_n\sup_{x\in\cX}\abs{\mathbb B_n^*(x)}+2\sup_{x\in\cX}\abs{Z_n^\circ(x)-\mathbb B_n^*(x)}+2\sup_{x\in\cX}\abs{E_n(x)}.
\end{equation*}
By \eqref{eq:gaussian-sup}, Steps 1 and 2, and \eqref{eq:multiplier-rate}, the expectation of the right-hand side is $o_P(a_n^{-1})$, and Markov's inequality gives \eqref{eq:multiplier-coupling}.
\end{proof}

\subsection{Uniform Confidence Bands}
\label{supp:uniform-bands}

The following lemma is used for the bands over $\cX$ and for finite families of estimands.

\begin{lemma}[Coverage with a bootstrap critical value]
\label[lemma]{lem:bootstrap-coverage}
Let $\bar{\mathbb B}_n$ be the supremum of the absolute value of a separable centered Gaussian process with unit variances, and let $\E\sqb{\bar{\mathbb B}_n}\le\ell_n$ with $\ell_n\ge1$. Let $T_n$ and $T_n'$ be statistics with $T_n-T_n'=o_P(\ell_n^{-1})$ and $\sup_z\abs{\Pp(T_n'\le z)-\Pp(\bar{\mathbb B}_n\le z)}\to0$. Let $T_n^*$ and $T_n^{*\prime}$ be random variables that satisfy the same two conditions conditionally on the data, in probability, and let $c_{1-\alpha}^*$ be the conditional $(1-\alpha)$ quantile of $T_n^*$ given the data. Then $\Pp(T_n\le c_{1-\alpha}^*)\to1-\alpha$, and $c_{1-\alpha}^*\le2\ell_n/\alpha$ holds with probability tending to one.
\end{lemma}

\begin{proof}
By Corollary 2.1 of \citet{cck2014}, $\Pp(\abs{\bar{\mathbb B}_n-z}\le\delta)\le4\delta(\ell_n+1)$ for all $z\in\R$ and $\delta\ge0$. The distribution function of $\bar{\mathbb B}_n$ is therefore continuous and changes by $o(1)$ when its argument changes by $o(\ell_n^{-1})$. Hence, there are deterministic $\rho_n\to0$ and events $\mathcal E_n$ in the data with $\Pp(\mathcal E_n)\ge1-\rho_n$ such that the distribution function of $T_n$ and, on $\mathcal E_n$, the conditional distribution function of $T_n^*$ differ from that of $\bar{\mathbb B}_n$ by at most $\rho_n$ uniformly. On $\mathcal E_n$, $c_{1-\alpha}^*$ lies between the $(1-\alpha-\rho_n)$ and $(1-\alpha+\rho_n)$ quantiles of $\bar{\mathbb B}_n$. Evaluating the distribution function of $T_n$ at these two quantiles gives $\abs{\Pp(T_n\le c_{1-\alpha}^*)-(1-\alpha)}\le3\rho_n$. By Markov's inequality, the $(1-\alpha/2)$ quantile of $\bar{\mathbb B}_n$ is at most $2\ell_n/\alpha$, which bounds $c_{1-\alpha}^*$ on $\mathcal E_n$ for large $n$.
\end{proof}

\begin{proof}[Proof of Theorem~\ref{thm:uniform-band}]
We apply Lemma~\ref{lem:bootstrap-coverage} with $\bar{\mathbb B}_n=\sup_{x\in\cX}\abs{\mathbb B_n(x)}$ and, by \eqref{eq:gaussian-sup}, $\ell_n=C\sqrt{\log n}$. The conditions on $T_n^*=\sup_{x\in\cX}\abs{Z_n^*(x)}$ hold with $T_n^{*\prime}=\sup_{x\in\cX}\abs{\mathbb B_n^*(x)}$ by Theorem~\ref{thm:multiplier-process}, since $\mathbb B_n^*$ is independent of the data and has the distribution of $\mathbb B_n$. Let
\begin{equation*}
T_n^{\mathrm{lin}}=\sup_{x\in\cX}\frac{\abs{\G\psi_x}}{\wh v_x},
\qquad
T_n=\sup_{x\in\cX}\frac{\sqrt n\abs{\wt f(x)-f_0(x)}}{\wh v_x}.
\end{equation*}
By \eqref{eq:linear-coupling}, $\sup_{x\in\cX}\abs{\G\psi_x}/v_x-\bar{\mathbb B}_n=o_P((\log n)^{-1/2})$, and $\bar{\mathbb B}_n=O_P(\sqrt{\log n})$. Since $\omega_n=\sup_{x\in\cX}\abs{\wh v_x/v_x-1}=o_P(1/\log n)$ by \eqref{eq:variance-process-bound} and \eqref{eq:multiplier-rate}, we obtain $T_n^{\mathrm{lin}}-\bar{\mathbb B}_n=o_P((\log n)^{-1/2})$. The lemma gives $\Pp(T_n^{\mathrm{lin}}\le c_{1-\alpha}^*)\to1-\alpha$ and $c_{1-\alpha}^*\le C\sqrt{\log n}$ with probability tending to one. With $\wh v_x\le(1+\omega_n)v_x$, the bound on $c_{1-\alpha}^*$ gives the third part of the theorem.

Part 1: coverage of $\cI_n$. By \eqref{eq:bahadur} and \eqref{eq:band-remainder-process}, $\abs{T_n-T_n^{\mathrm{lin}}}\le\sqrt n(\mathfrak R_n+b_n^\dagger)/\inf_{x\in\cX}\wh v_x=o_P((\log n)^{-1/2})$ with probability tending to one. The lemma applies to $T_n$, and the band covers $f_0$ on $\cX$ if and only if $T_n\le c_{1-\alpha}^*$.

Part 2: coverage of $\cI_n^{\mathrm B}$. On the intersection of $\cb{T_n^{\mathrm{lin}}\le c_{1-\alpha}^*}$, $\cb{\mathfrak R_n\le\overline R_n}$, and the event of \eqref{eq:bahadur}, we have, for all $x\in\cX$,
\begin{equation*}
\abs{\wt f(x)-f_0(x)}
\le\abs{(\Pn-P)\psi_x}+\mathfrak R_n+\abs{f_0^\dagger(x)-f_0(x)}
\le c_{1-\alpha}^*\frac{\wh v_x}{\sqrt n}+\overline R_n+b_n(x),
\end{equation*}
which proves \eqref{eq:bias-aware-process-coverage}.
\end{proof}

\begin{proof}[Proof of Theorem~\ref{thm:function-rate}]
Corollary~\ref{cor:function-pointwise} and Theorem~\ref{thm:uniform-band} use $\mathfrak R_n$ only as the bound on the remainder of the linearization at the points $x\in\cX$ and therefore hold with $\sup_{x\in\cX}\mathfrak R_{n,x}$ in its place. By \eqref{eq:function-scaling}, $v_x/\sqrt n$ is of order $\sqrt{s_n/n}$. Divided by $\sqrt{s_n/n}$, the bound \eqref{eq:corrected-bias-upper} on the approximation bias is of order $\sqrt n s_n^{-1/2-\gamma_*/\bar t_*}\ell_{s_n}^\dagger$, and the bound \eqref{eq:function-remainder} on the remainder is of order $A_n\sqrt{s_n}\log p_n/\sqrt n$. Both tend to zero under \eqref{eq:undersmooth-lower} and \eqref{eq:function-upper}, and their products with $\sqrt{\log n}$ tend to zero under \eqref{eq:simultaneous-undersmooth-lower} and \eqref{eq:simultaneous-remainder}. The first claim follows from Corollary~\ref{cor:function-pointwise} and the second from Theorem~\ref{thm:uniform-band}. Since the conditions hold uniformly over $\cF$, both results apply to every sequence of regression functions in $\cF$, which gives the uniformity over $\cF$.
\end{proof}

\subsection{Finite Families of Estimands}
\label{supp:finite-targets}

Let $\cG_n\subseteq\cT_n$ be a finite family of $N_n=\abs{\cG_n}\ge2$ estimands $\chi_{0,t}$. Its members may be values of the regression function, linear functionals, and elements $\theta_{0,j}$ of the parameter, for which $\chi_t(\theta)=\theta_j$ and $\nabla\chi_t=e_j$. Let $Z_n^*(t)$ be given by \eqref{eq:process-multiplier} with $t$ in place of $x$, and let $c_{1-\alpha}^*$ be the conditional $(1-\alpha)$ quantile of $\max_{t\in\cG_n}\abs{Z_n^*(t)}$ given $Z_1,\ldots,Z_n$. The approximations of \citet{cck2017} replace the coupling of the projected score.

\begin{assumption}[Gaussian approximation]
\label[assumption]{ass:gaussian}
For large $n$, $\min_{t\in\cG_n}v_t\ge n^{-1}$. There is a sequence $B_n\ge1$ such that $W_t=(\psi_t(Z)-P\psi_t)/v_t$ satisfies, for every $t\in\cG_n$,
\begin{equation}
P\abs{W_t}^{2+k}\le B_n^k\quad(k=1,2),
\qquad
P\exp(\abs{W_t}/B_n)\le2,
\qquad
\frac{B_n^2\log^7(N_nn)}{n}\to0.
\label{eq:gaussian-rate}
\end{equation}
Moreover,
\begin{equation}
\max_{t\in\cG_n}
\frac{1}{n}\sum^n_{i=1}
\frac{(\wh\psi_{i,t}-\psi_t(Z_i))^2}{v_t^2}
=o_P\p{\frac{1}{\log^2 N_n}}.
\label{eq:influence-replacement}
\end{equation}
\end{assumption}

On the event of Theorem~\ref{thm:bahadur}, the square root of the sample average in \eqref{eq:influence-replacement} is at most $(8q_n\mu_n\wh\sigma_U/\kappa_m+M_n\delta_U)/v_t$ by Lemma~\ref{lem:direction} and \eqref{eq:influence-difference}, and the third part of Theorem~\ref{thm:matrix-estimation} bounds $\delta_U$ under its condition on $H_Z(\theta)$.

\begin{theorem}[Simultaneous confidence sets for a finite family]
\label[theorem]{thm:grid-band}
Suppose Assumption~\ref{ass:gaussian} holds and, with probability tending to one,
\begin{equation*}
\abs{\wt\chi_t-\chi_{0,t}^\dagger-(\Pn-P)\psi_t}\le\mathfrak R_{n,t}
\qquad\text{for all }t\in\cG_n,
\end{equation*}
as in Theorem~\ref{thm:bahadur} with $\mathfrak R_{n,t}=\mathfrak R_n$.
\begin{enumerate}
\item If
\begin{equation}
\sqrt{\log N_n}
\max_{t\in\cG_n}
\frac{\sqrt n}{v_t}
\p{
\mathfrak R_{n,t}+\abs{\chi_{0,t}-\chi_{0,t}^\dagger}
}
\to_P0,
\label{eq:band-remainder}
\end{equation}
then $\Pp(\abs{\wt\chi_t-\chi_{0,t}}\le c_{1-\alpha}^*\wh v_t/\sqrt n\text{ for all }t\in\cG_n)\to1-\alpha$.
\item If deterministic $b_n(t)$ and $\overline R_{n,t}$ satisfy $\abs{\chi_{0,t}-\chi_{0,t}^\dagger}\le b_n(t)$ for all $t\in\cG_n$ and $\Pp(\mathfrak R_{n,t}\le\overline R_{n,t}\text{ for all }t\in\cG_n)\to1$, then
\begin{equation*}
\liminf_{n\to\infty}
\Pp\p{
\abs{\wt\chi_t-\chi_{0,t}}\le c_{1-\alpha}^*\frac{\wh v_t}{\sqrt n}+b_n(t)+\overline R_{n,t}
\text{ for all }t\in\cG_n
}
\ge1-\alpha.
\end{equation*}
\item With probability tending to one, $c_{1-\alpha}^*\wh v_t\le Cv_t\sqrt{\log N_n}$ holds for all $t\in\cG_n$.
\end{enumerate}
\end{theorem}

\begin{proof}
We apply Lemma~\ref{lem:bootstrap-coverage}. Let $W_{i,t}=(\psi_t(Z_i)-P\psi_t)/v_t$ and $w_{i,t}=(\psi_t(Z_i)-\Pn\psi_t)/v_t$, and let $\bar{\mathbb B}_n$ be the maximum over $\cG_n$ of the absolute values of a centered Gaussian vector with the covariance matrix of $(W_t)_{t\in\cG_n}$, so that $\E\sqb{\bar{\mathbb B}_n}\le\ell_n=\sqrt{2\log(2N_n)}$. The $2N_n$ variables $\pm W_t$ satisfy conditions (M.1) with $b=1$, (M.2) and (E.1) of \citet{cck2017} by \eqref{eq:gaussian-rate}. Their Proposition 2.1 shows that the Kolmogorov distance between $T_n'=\max_{t\in\cG_n}\abs{n^{-1/2}\sum_iW_{i,t}}$ and $\bar{\mathbb B}_n$ is at most $C(B_n^2\log^7(2N_nn)/n)^{1/6}\to0$, and their Corollary 4.2 with the level $1/\log n$ shows that the Kolmogorov distance between the conditional distribution of $T_n^{*\prime}=\max_{t\in\cG_n}\abs{n^{-1/2}\sum_i\xi_iw_{i,t}}$ and $\bar{\mathbb B}_n$ tends to zero in probability. The bound on the error of the empirical covariance matrix in the proof of their Proposition 4.1, with the same level, gives $\max_{t\in\cG_n}\abs{\Pn w_t^2-1}=o_P(1/\log^2N_n)$.

By \eqref{eq:influence-replacement}, the empirical standard deviations of $\wh\psi_t$ and $\psi_t$ differ by $o_P(v_t/\log N_n)$ uniformly in $t$. Since $\Pn w_t^2$ is the empirical variance of $\psi_t$ divided by $v_t^2$ and $v_t\ge n^{-1}$, we have $\max_{t\in\cG_n}\abs{\wh v_t/v_t-1}=o_P(1/\log N_n)$. For $\wh w_{i,t}=(\wh\psi_{i,t}-\Pn\wh\psi_t)/\wh v_t$, this and \eqref{eq:influence-replacement} give $\max_{t\in\cG_n}\norm{\wh w_t-w_t}_{n,2}=o_P(1/\log N_n)$. Conditionally on the data, $Z_n^*(t)-n^{-1/2}\sum_i\xi_iw_{i,t}$ is centered Gaussian with standard deviation $\norm{\wh w_t-w_t}_{n,2}$, and the Gaussian maximal inequality shows that $T_n^*=\max_{t\in\cG_n}\abs{Z_n^*(t)}$ satisfies $T_n^*-T_n^{*\prime}=o_P(\ell_n^{-1})$ conditionally on the data, in probability. Since $T_n'=O_P(\ell_n)$, the statistic $T_n^{\mathrm{lin}}=\max_{t\in\cG_n}\sqrt n\abs{(\Pn-P)\psi_t}/\wh v_t$ satisfies $T_n^{\mathrm{lin}}-T_n'=o_P(\ell_n^{-1})$.

The lemma gives $\Pp(T_n^{\mathrm{lin}}\le c_{1-\alpha}^*)\to1-\alpha$ and the third claim. Under \eqref{eq:band-remainder}, the maximum of $\sqrt n\abs{\wt\chi_t-\chi_{0,t}}/\wh v_t$ differs from $T_n^{\mathrm{lin}}$ by $o_P(\ell_n^{-1})$, and the lemma gives the first claim. The second claim follows as in Part 2 of the proof of Theorem~\ref{thm:uniform-band}.
\end{proof}

\section{Sufficient Conditions for Smooth Sparse Neural Networks}
\label{supp:primitive}

This appendix gives conditions under which a neural network with a smooth activation satisfies the assumptions of Sections~\ref{sec:oracle} and~\ref{sec:bahadur} and derives the order of the remainder $\mathfrak R_n$ in \eqref{eq:remainder-bound}.

\subsection{Restricted Strong Convexity}
\label{sec:primitive}

We derive the restricted strong convexity \eqref{eq:rsc} and the restricted eigenvalue condition \eqref{eq:direction-re} from the lower bounds on the quadratic form of $H_0$ in Assumption~\ref{ass:restricted-eigenvalues}.

\begin{lemma}[Integral form of the Taylor remainder]
\label[lemma]{lem:integrated-curvature}
Let the activation be twice continuously differentiable and let $\theta_0+\Delta\in\Theta_n$. Then the remainder \eqref{eq:empirical-bregman} satisfies
\begin{equation*}
\mathcal D_n(\Delta)
=
\int_0^1(1-t)\Delta^\top(\Pn H_Z(\theta_0+t\Delta))\Delta dt.
\end{equation*}
If $\Delta^\top(\Pn H_Z(\theta_0+t\Delta))\Delta\ge\kappa\norm\Delta_2^2$ for some $\kappa\ge0$ and all $t\in[0,1]$, then $\mathcal D_n(\Delta)\ge\kappa\norm\Delta_2^2/2$.
\end{lemma}

\begin{proof}
The first claim is Taylor's formula with integral remainder for $t\mapsto\Pn\ell_{\theta_0+t\Delta}$, and the second follows from $\int_0^1(1-t)dt=1/2$.
\end{proof}

For a symmetric matrix $A$ and an integer $1\le\bar k\le p_n$, let $d_{\bar k}=\bar k\log(ep_n/\bar k)$, and let $\norm{A}_{(\bar k)}$ be the supremum of $\abs{v^\top Av}$ over unit vectors $v$ with $\norm v_0\le\bar k$.

\begin{proposition}[Concentration of the empirical Hessian on cones]
\label[proposition]{prop:rsc-verification}
Let $s_n\ge1$, let $\bar k\le p_n$ be an integer with $\bar k\ge\min\{\max\{4s_n,q_n\},p_n\}$, and let $x>0$ with $d_{\bar k}+x\le n$. Suppose the lower bounds in Assumption~\ref{ass:restricted-eigenvalues} hold and $\abs{T_t}\le q_n$ for all $t\in\cT_n$. Suppose also that, for all $\bar k$-sparse unit vectors $v$,
\begin{equation}
\norm{v^\top(H_Z(\theta_0)-H_0)v}_{\psi_1}
\le K_{H,n},
\label{eq:sparse-hessian-tail}
\end{equation}
and that, with probability at least $1-e^{-x}$, for all $\theta$ with $\theta-\theta_0\in\cC(S_0,3)$ and $\norm{\theta-\theta_0}_2\le r_n$,
\begin{equation}
\norm{\Pn(H_Z(\theta)-H_Z(\theta_0))}_{(\bar k)}
\le L_{H,n}\norm{\theta-\theta_0}_2.
\label{eq:sparse-hessian-lipschitz}
\end{equation}
Then, with probability at least $1-3e^{-x}$, for all these $\theta$ and all $\Delta$ in $\cC(S_0,3)$ or in $\cC(T_t,1)$ for some $t\in\cT_n$, we have
\begin{equation}
\abs{\Delta^\top(\Pn H_Z(\theta)-H_0)\Delta}\le B_n\norm\Delta_2^2,
\quad
B_n=C\p{K_{H,n}\sqrt{\frac{d_{\bar k}+x}{n}}+L_{H,n}r_n},
\label{eq:sharp-rsc-bound}
\end{equation}
where $C$ is a numerical constant. If $B_n\le\kappa_0/2$, then, on the same event, \eqref{eq:rsc} holds with $\kappa=\kappa_0/2$, and the bound in \eqref{eq:direction-re} holds with $\kappa_m=\kappa_0/2$ if $\wh\theta-\theta_0\in\cC(S_0,3)$ and $\norm{\wh\theta-\theta_0}_2\le r_n$.
\end{proposition}

\begin{proof}
For each of the at most $(ep_n/\bar k)^{\bar k}$ supports of size $\bar k$, the unit sphere of the vectors with this support has a $1/8$-net of at most $17^{\bar k}$ points, and the supremum of $\abs{v^\top Av}$ over the sphere is at most twice its maximum over the net \citep[proof of Theorem~6.5]{Wainwright2019highdimensional}. By \eqref{eq:sparse-hessian-tail}, Bernstein's inequality for sub-exponential variables and a union bound over the points of all nets, $\norm{\Pn H_Z(\theta_0)-H_0}_{(\bar k)}\le CK_{H,n}\sqrt{(d_{\bar k}+x)/n}$ with probability at least $1-2e^{-x}$. Together with \eqref{eq:sparse-hessian-lipschitz}, this gives $\norm{\Pn H_Z(\theta)-H_0}_{(\bar k)}\le B_n$ for all $\theta$ in the statement.

To extend the bound to the cones, let $A$ be a symmetric matrix and $\Delta$ an element of one of the cones. If $\bar k=p_n$, then $\norm A_{(\bar k)}=\norm A_\op$. Otherwise, $\bar k\ge\max\{4s_n,q_n\}\ge4$, and $\norm\Delta_1$, which is at most $4\sqrt{s_n}\norm\Delta_2$ on $\cC(S_0,3)$ and $2\sqrt{q_n}\norm\Delta_2$ on $\cC(T_t,1)$, is at most $2\sqrt{\bar k}\norm\Delta_2$. Let $m=\lfloor\bar k/2\rfloor\ge\bar k/3$, and divide the indices, sorted by decreasing $\abs{\Delta_j}$, into consecutive blocks $I_1,I_2,\ldots$ of size $m$, except possibly the last. The elements of $\Delta_{I_j}$, $j\ge2$, are at most $\norm{\Delta_{I_{j-1}}}_1/m$ in absolute value, so that $\sum_{j\ge1}\norm{\Delta_{I_j}}_2\le\norm\Delta_2+m^{-1/2}\norm\Delta_1\le(1+2\sqrt3)\norm\Delta_2$. Since $I_i\cup I_j$ has at most $\bar k$ elements, $\abs{\Delta_{I_i}^\top A_{I_i,I_j}\Delta_{I_j}}\le\norm A_{(\bar k)}\norm{\Delta_{I_i}}_2\norm{\Delta_{I_j}}_2$, and summing over $i$ and $j$ gives
\begin{equation*}
\abs{\Delta^\top A\Delta}
\le C_T\norm A_{(\bar k)}\norm\Delta_2^2,
\qquad
C_T=(1+2\sqrt{3})^2.
\end{equation*}

Taking $A=\Pn H_Z(\theta)-H_0$ proves \eqref{eq:sharp-rsc-bound} after an increase of $C$. If $B_n\le\kappa_0/2$, then $\Delta^\top(\Pn H_Z(\theta))\Delta\ge\kappa_0\norm\Delta_2^2/2$. For $\Delta\in\cC(S_0,3)$ with $\norm\Delta_2\le r_n$, this holds at every $\theta$ on the segment from $\theta_0$ to $\theta_0+\Delta$, and Lemma~\ref{lem:integrated-curvature} gives \eqref{eq:rsc}. The choice $\theta=\wh\theta$ gives \eqref{eq:direction-re}.
\end{proof}

The conclusion on \eqref{eq:rsc} does not require the conditions on $T_t$ and $q_n$. The next proposition shows that, when some element of $\theta$ outside $S_0$ does not affect the neural network near $\theta_0$ and the upper bound $\Lambda$ on the curvature does not depend on $n$, $\kappa$ tends to zero as the number of nonzero elements of $\theta_0$ grows.

\begin{proposition}[Restricted strong convexity when an element of $\theta$ does not affect the neural network]
\label[proposition]{prop:inactive-rsc}
Let $s_0=\abs{S_0}\ge1$, and suppose there is $k\notin S_0$ such that $f_{\theta_0+u+\tau e_k}=f_{\theta_0+u}$ and $\mathcal D_n(u)\le\Lambda\norm u_2^2/2$ for every $\tau\in\R$ and every $u$ supported on $S_0$ with $\norm u_2\le r_n$. If \eqref{eq:rsc} holds with constant $\kappa$, then we have
\begin{equation*}
\kappa\le\frac{\Lambda}{1+9s_0}.
\end{equation*}
\end{proposition}

\begin{proof}
Let $u_*=s_0^{-1/2}\sum_{j\in S_0}e_j$ and $\Delta=c(u_*+3\sqrt{s_0}e_k)$ with $c=r_n(1+9s_0)^{-1/2}$. Since $\norm\Delta_2=r_n$ and $\norm{\Delta_{S_0^c}}_1=3c\sqrt{s_0}=3\norm{\Delta_{S_0}}_1$, \eqref{eq:rsc} applies to $\Delta$. By assumption, $\Pn\ell_{\theta_0+\Delta}=\Pn\ell_{\theta_0+cu_*}$ and the $k$th element of $\nabla\Pn\ell_{\theta_0}$ is zero. We therefore have $\kappa c^2(1+9s_0)/2\le\mathcal D_n(\Delta)=\mathcal D_n(cu_*)\le\Lambda c^2/2$.
\end{proof}

In the fully connected architecture, the hypothesis on $k$ holds for every element of $\theta$ outside $S_0$ that is an incoming weight or the bias of a hidden unit whose outgoing weights all vanish at $\theta_0$. Definition~\ref{def:embedded-architecture} gives an architecture without such elements.

\subsection{Regression Functions That Depend on a Subset of the Covariates}
\label{sec:irrelevant-inputs}

Assumption~\ref{ass:approximation} requires a small approximation error and a small population score at the same $\theta_0$. When $f_0$ depends only on some of the covariates, the following proposition gives conditions under which a minimizer of the population risk over a neural network for these covariates has both.

\begin{proposition}[Population score and approximation error when $f_0$ depends on a subset of the covariates]
\label[proposition]{prop:irrelevant-inputs}
Suppose Assumption~\ref{ass:sample} holds, $X=(X_R,X_N)$, $f_0$ depends only on $X_R$, $X_N$ is independent of $(X_R,\eps)$, and $\E\sqb{X_N}=0$. Let the architecture consist of a neural network with inputs $X_R$, whose weights and biases have the index set $A$, and of weights that connect every coordinate of $X_N$ to its first-layer units. Let $\theta_A^*$ be an interior minimizer of $P\ell_\theta$ over the parameters supported on $A$. Then, we have $PU_{\theta_A^*}=0$ in the full architecture. If, in addition, one of these parameters, $\theta^{\mathrm a}$, satisfies $\norm{f_{\theta^{\mathrm a}}-f_0}_\infty\le b_s$ and, for some $\kappa_A,\Gamma_A>0$,
\begin{equation}
P\ell_{\theta^{\mathrm a}}-P\ell_{\theta_A^*}
\ge \frac{\kappa_A}{2}\norm{\theta^{\mathrm a}-\theta_A^*}_2^2,
\qquad
\norm{f_{\theta^{\mathrm a}}-f_{\theta_A^*}}_\infty
\le \Gamma_A\norm{\theta^{\mathrm a}-\theta_A^*}_2,
\label{eq:active-quadratic-growth}
\end{equation}
then $\norm{f_{\theta_A^*}-f_0}_{P_X,2}\le b_s$ and $\norm{f_{\theta_A^*}-f_0}_\infty\le(1+\Gamma_A/\sqrt{\kappa_A})b_s$.
\end{proposition}

\begin{proof}
The elements of $PU_{\theta_A^*}$ with index in $A$ vanish by the first-order condition. For the weight that connects a coordinate $X_j$ of $X_N$ to a first-layer unit $u$, the element of $J_{\theta_A^*}(X)$ is $\delta_uX_j$, where $\delta_u$ is the derivative of the output with respect to the pre-activation of $u$. Because the weights on $X_N$ are zero, $\delta_u$ and $f_{\theta_A^*}(X)$ depend only on $X_R$, and the independence and $\E\sqb{X_j}=0$ give $P\sqb{X_j\delta_u(f_0(X)+\eps-f_{\theta_A^*}(X))}=0$.

For the second claim, \eqref{eq:model} gives $P\ell_\theta=(P\eps^2+\norm{f_\theta-f_0}_{P_X,2}^2)/2$, so $\norm{f_{\theta_A^*}-f_0}_{P_X,2}\le\norm{f_{\theta^{\mathrm a}}-f_0}_{P_X,2}\le b_s$ and $P\ell_{\theta^{\mathrm a}}-P\ell_{\theta_A^*}\le b_s^2/2$. By \eqref{eq:active-quadratic-growth}, we have $\norm{\theta^{\mathrm a}-\theta_A^*}_2\le b_s/\sqrt{\kappa_A}$, and the triangle inequality gives the bound in the sup norm.
\end{proof}

If $A$ has at most $s_n$ elements, $b_s\le c_{s_n}$, and $\Gamma_A/\sqrt{\kappa_A}$ is at most polylogarithmic in $s_n$, then the bounds in Assumption~\ref{ass:approximation} hold at $\theta_0=\theta_A^*$.

\subsection{Bounds on the Derivatives of the Neural Network}
\label{sec:derivative-recursions}

We bound the constants in Assumptions~\ref{ass:smoothness} and~\ref{ass:empirical} in terms of the first three derivatives of the neural network with respect to $\theta$ and then bound these derivatives for the Softplus activation.

\begin{proposition}[Bounds on the derivatives and concentration of the score and the Hessian]
\label[proposition]{prop:derivative-envelopes}
Suppose $u_0$ is sub-Gaussian and the suprema $\Gamma_{1,n}$, $\Gamma_{2,n}$, $\Gamma_{2,\infty,n}$ and $\Gamma_{3,n}$ of
\begin{equation}
\abs{J_{\theta,j}(x)},
\quad
\abs{K_\theta(x)[b,c]},
\quad
\abs{K_\theta(x)[e_j,c]}
\quad\text{and}\quad
\abs{\nabla_\theta^3f_\theta(x)[e_j,b,c]}
\label{eq:all-layer-envelopes}
\end{equation}
over $\theta\in\cB_n$, $x\in\operatorname{supp}(P_X)\cup\cX$, all $j$ and all unit vectors $b,c\in\mathcal K_n$ are finite, where $K_\theta(x)[b,c]=b^\top K_\theta(x)c$. Let $u_\theta=Y-f_\theta(X)$, and let $\Lambda_n$ be the supremum of $\Pn(J_\theta^\top b)^2$ over the same $\theta$ and $b$.
\begin{enumerate}
\item[(i)] The bound \eqref{eq:third-envelope} holds for every $\theta\in\cB_n$ if $L_{3,n}\ge\Gamma_{1,n}\Gamma_{2,n}+2\Gamma_{2,\infty,n}\Lambda_n^{1/2}+\Gamma_{3,n}\sup_{\theta\in\cB_n}\Pn\abs{u_\theta}$.
\item[(ii)] For function values, \eqref{eq:target-smooth} holds with $L_{\chi,n}=\Gamma_{2,n}$, and \eqref{eq:loading-error} holds if $\eta_{a,n}\ge\Gamma_{2,\infty,n}\norm{\wh\theta-\theta_0}_2$, $\wh\theta-\theta_0\in\mathcal K_n$ and $\wh\theta\in\cB_n$. For functionals $\chi_t$ that are linear in $\theta$, both hold with $L_{\chi,n}=\eta_{a,n}=0$.
\item[(iii)] For a finite set $\cT_n$, let $K_{m,n}=\sup_{t\in\cT_n,j}\norm{e_j^\top H_Z(\theta_0)m_{0,t}}_{\psi_1}$. For every $\delta\in(0,1)$ with $\log(2p_n\abs{\cT_n}/\delta)\le n$, with probability at least $1-\delta$, we have
\begin{align}
\norm{(\Pn-P)U_{\theta_0}}_\infty
&\le
C\Gamma_{1,n}\norm{u_0}_{\psi_2}
\sqrt{\frac{\log(2p_n/\delta)}{n}},\nonumber
\\
\sup_{t\in\cT_n}\norm{(\Pn H_Z(\theta_0)-H_0)m_{0,t}}_\infty
&\le
CK_{m,n}
\sqrt{\frac{\log(2p_n\abs{\cT_n}/\delta)}{n}}.
\label{eq:hessian-concentration}
\end{align}
\end{enumerate}
\end{proposition}

\begin{proof}
Claim (i) follows from $D^3\ell_\theta[a,b,c]=J_\theta^\top a K_\theta[b,c]+J_\theta^\top b K_\theta[a,c]+J_\theta^\top c K_\theta[a,b]-u_\theta\nabla_\theta^3f_\theta[a,b,c]$, the bounds $\abs{J_\theta^\top a}\le\Gamma_{1,n}\norm a_1$, $\abs{K_\theta[a,c]}\le\Gamma_{2,\infty,n}\norm a_1\norm c_2$ and $\abs{\nabla_\theta^3f_\theta[a,b,c]}\le\Gamma_{3,n}\norm a_1\norm b_2\norm c_2$, and the Cauchy--Schwarz inequality $\Pn\abs{J_\theta^\top b}\le\Lambda_n^{1/2}\norm b_2$. The first bound in (ii) is the definition of $\Gamma_{2,n}$, and the second follows from $J_{\wh\theta,j}(x)-J_{0,j}(x)=\int_0^1 K_{\theta_0+t\Delta}(x)[e_j,\Delta] dt$ with $\Delta=\wh\theta-\theta_0$. For (iii), the elements $J_{0,j}(X)u_0$ of the score have $\psi_1$-norm at most $C\Gamma_{1,n}\norm{u_0}_{\psi_2}$, and the elements of $(\Pn H_Z(\theta_0)-H_0)m_{0,t}$ are centered averages of variables with $\psi_1$-norm at most $K_{m,n}$, so that Bernstein's inequality and union bounds over $j$ and over $(j,t)$ give the two bounds.
\end{proof}

For a neural network with activation $\rho_\tau$ in which $\theta$ lists the entries of $(W_\ell,b_\ell)$, let $\omega_k$ be the supremum of $\norm{W_k}_\op$ over $\theta\in\cB_n$, let $\overline H-1$ be the supremum of $\norm{h_\ell(x)}_2$ over $\theta\in\cB_n$, $0\le\ell\le L$ and $x\in\operatorname{supp}(P_X)\cup\cX$, and let $\Omega=\max_{1\le k\le\ell\le L+1}\prod_{i=k+1}^{\ell}\omega_i$, with the empty product equal to one.

\begin{lemma}[Bounds on the derivatives of a neural network with the Softplus activation]
\label[lemma]{lem:softplus-envelopes}
Let $c_2=1/(4\tau)$, $c_3=1/(10\tau^2)$, and
\begin{equation*}
D_1=\sqrt{L+1}\Omega\overline H,
\quad
D_2=(L+1)\Omega(2D_1+c_2D_1^2),
\quad
D_3=(L+1)\Omega(3(D_2+c_2D_1^2)+3c_2D_1D_2+c_3D_1^3).
\end{equation*}
Then the suprema of the quantities in \eqref{eq:all-layer-envelopes} satisfy $\Gamma_{1,n}\le D_1$, $\max\{\Gamma_{2,n},\Gamma_{2,\infty,n}\}\le D_2$ and $\Gamma_{3,n}\le D_3$.
\end{lemma}

\begin{proof}
We have $0\le\rho_\tau'\le1$, $\abs{\rho_\tau''}\le c_2$ and $\abs{\rho_\tau'''}\le1/(6\sqrt3\tau^2)\le c_3$. For a unit vector $v$ with the component $v_\ell$ in the entries of $(W_\ell,b_\ell)$, let $\alpha_\ell$, $\beta_\ell$ and $\epsilon_\ell$ be the Euclidean norms of the first three derivatives of $z_\ell(x)$ in the direction $v$, where $z_{L+1}=f_\theta$ and $\alpha_0=\beta_0=\epsilon_0=0$. By the chain rule, the norms of the derivatives of $h_\ell(x)$ are at most $\alpha_\ell$, $\beta_\ell+c_2\alpha_\ell^2$ and $\epsilon_\ell+3c_2\alpha_\ell\beta_\ell+c_3\alpha_\ell^3$. Differentiating $z_\ell=W_\ell h_{\ell-1}+b_\ell$ gives
\begin{align*}
\alpha_\ell&\le\omega_\ell\alpha_{\ell-1}+\overline H\norm{v_\ell}_2,\\
\beta_\ell&\le\omega_\ell(\beta_{\ell-1}+c_2\alpha_{\ell-1}^2)+2\norm{v_\ell}_2\alpha_{\ell-1},\\
\epsilon_\ell&\le\omega_\ell(\epsilon_{\ell-1}+3c_2\alpha_{\ell-1}\beta_{\ell-1}+c_3\alpha_{\ell-1}^3)+3\norm{v_\ell}_2(\beta_{\ell-1}+c_2\alpha_{\ell-1}^2).
\end{align*}
Iterating the first recursion and using $\sum_\ell\norm{v_\ell}_2\le\sqrt{L+1}$ gives $\alpha_\ell\le D_1$. In the second, the terms added at step $k$ are multiplied by $\prod_{i=k+1}^\ell\omega_i\le\Omega$, the product $\omega_k\prod_{i=k+1}^\ell\omega_i$ is also at most $\Omega$ for $k\ge2$, and $\alpha_{k-1}=0$ for $k=1$. We obtain $\beta_\ell\le\Omega(2D_1\sqrt{L+1}+(L+1)c_2D_1^2)\le D_2$, and the same argument gives $\epsilon_\ell\le D_3$. For derivatives in distinct unit directions, sums over the directions take the place of the factors $2$ and $3$, and the bounds are the same. The case $\ell=L+1$ proves the lemma.
\end{proof}

\subsection{Subnetworks on a Partition}
\label{sec:local-networks}

Assumption~\ref{ass:direction} requires a sparse solution $m_{0,x}$ of \eqref{eq:population-direction}, which the sparsity of $\theta_0$ does not imply. In the following architecture, a sparse vector solves this equation up to a small error. For a partition of $\cX$ into cells $C_1,\ldots,C_N$, let
\begin{equation}
f_\theta(x)=\sum_{k=1}^N\varphi_k(x)F_{\theta_k}(x),
\label{eq:local-network}
\end{equation}
where each $F_{\theta_k}$ is a subnetwork with at most $\bar p_n$ parameters $\theta_k$, the functions $\varphi_k$ are fixed and smooth, and every $x$ belongs to the supports of at most $D$ of them, for a constant $D$. The results of Section~\ref{sec:bahadur} use only the smoothness of $f_\theta$ in $\theta$ and also apply to \eqref{eq:local-network}, in which the outputs of the subnetworks are multiplied by fixed functions. We connect $k\ne l$ by an edge when the supports of $\varphi_k$ and $\varphi_l$ intersect, and $\operatorname{dist}(k,l)$ is the distance in this graph. If it exceeds one, the block $H_{0,kl}$ of $H_0$ with rows in $\theta_k$ and columns in $\theta_l$ is zero, because the derivatives of $f_\theta$ with respect to $\theta_k$ are multiples of $\varphi_k$ and its second derivatives with respect to elements of different blocks vanish.

\begin{assumption}[Overlap of the supports and spectrum of the Hessian]
\label[assumption]{ass:block-locality}
There are constants $C_G$, $d_G$ and $0<\underline\kappa<\overline\kappa<\infty$, not depending on $N$, such that every ball of radius $j$ in the graph contains at most $C_G(1+j)^{d_G}$ vertices and the spectrum of $H_0$ is contained in $[\underline\kappa,\overline\kappa]$.
\end{assumption}

\begin{proposition}[Decay of the blocks of the inverse Hessian]
\label[proposition]{prop:inverse-decay}
Under Assumption~\ref{ass:block-locality}, there are constants $C<\infty$ and $q_G\in(0,1)$ such that, for all $k$ and $l$,
\begin{equation}
\norm{(H_0^{-1})_{kl}}_\op
\le Cq_G^{\operatorname{dist}(k,l)}.
\label{eq:block-decay}
\end{equation}
Suppose, in addition, that $\sup_{x\in\cX}\norm{J_0(x)}_2\le n^{c_J}$ for a constant $c_J$. For every $c>0$ there is a constant $C_R$ such that, for $x\in\cX$, the vector $m_{0,x}^{(R_n)}$ that equals $m_{0,x}=H_0^{-1}J_0(x)$ on the blocks within distance $R_n=C_R\log n$ of the blocks $k$ with $\varphi_k(x)\ne0$ and is zero elsewhere satisfies
\begin{equation}
\norm{H_0m_{0,x}^{(R_n)}-J_0(x)}_\infty\le n^{-c},
\qquad
\norm{m_{0,x}^{(R_n)}}_0\lesssim \bar p_n(\log n)^{d_G}.
\label{eq:direction-truncation}
\end{equation}
\end{proposition}

\begin{proof}
As for band matrices \citep{demko1984}, the decay follows from the approximation of the inverse by polynomials. Let $a=2/(\underline\kappa+\overline\kappa)$ and $q_G=(\overline\kappa-\underline\kappa)/(\overline\kappa+\underline\kappa)$. The eigenvalues of $I-aH_0$ lie in $[-q_G,q_G]$, which gives $H_0^{-1}=a\sum_{j\ge0}(I-aH_0)^j$. The block $(k,l)$ of $(I-aH_0)^j$ vanishes for $j<\operatorname{dist}(k,l)$, so the norm of $(H_0^{-1})_{kl}$ is at most $a\sum_{j\ge\operatorname{dist}(k,l)}q_G^j$, which proves \eqref{eq:block-decay}.

The vector $J_0(x)$ is zero outside the at most $D$ blocks $k$ with $\varphi_k(x)\ne0$. By \eqref{eq:block-decay}, the Euclidean norm of $m_{0,x}$ on a block at distance $r$ from these blocks is at most $Cq_G^r\norm{J_0(x)}_2$, and there are at most $DC_G(1+r)^{d_G}$ such blocks. Since $\norm{H_0}_\op\le\overline\kappa$, we have
\begin{equation*}
\norm{H_0m_{0,x}^{(R_n)}-J_0(x)}_\infty
\le\overline\kappa\norm{m_{0,x}^{(R_n)}-m_{0,x}}_2
\le Cn^{c_J}\sum_{r>R_n}(1+r)^{d_G}q_G^{r},
\end{equation*}
which is at most $n^{-c}$ when $C_R$ is large relative to $c_J+c$. The nonzero elements of $m_{0,x}^{(R_n)}$ lie in at most $DC_G(1+R_n)^{d_G}$ blocks with at most $\bar p_n$ elements each.
\end{proof}

In this architecture, we can also give a condition for $v_x^2\asymp s_n$ in \eqref{eq:function-scaling}. Suppose that, under Assumption~\ref{ass:block-locality}, the eigenvalues of the covariance matrix of $U_{\theta_0}(Z)$ also lie between two positive constants that do not depend on $N$. Since $m_{0,x}=H_0^{-1}J_0(x)$, we have
\begin{equation*}
v_x^2
=J_0(x)^\top H_0^{-1}\Var(U_{\theta_0}(Z))H_0^{-1}J_0(x)
\asymp\norm{J_0(x)}_2^2
\end{equation*}
uniformly over $x\in\cX$, and this is of order $s_n$ if $\norm{J_0(x)}_2^2\asymp s_n$ uniformly over $\cX$.

\subsection{Order of the Remainder of the Linearization}
\label{supp:remainder-order}

We give the order of $\mathfrak R_n$ for a set of estimands and then for an element of $\theta_0$ and a function value.

\begin{proposition}[Order of $\mathfrak R_n$]
\label[proposition]{prop:canonical-rate}
Suppose $\kappa$ and $\kappa_m$ are bounded away from zero, $L_{3,n}M_n+L_{\chi,n}$ is bounded, $\lambda_n\asymp\eta_{0,n}\asymp\sqrt{\log p_n/n}$, and $\norm{\zeta_0}_\infty\lesssim\lambda_n\lesssim\mu_n$. Then the bound \eqref{eq:remainder-bound} satisfies $\mathfrak R_n\lesssim(s_n+q_n)\mu_n\lambda_n$. If, in addition, $q_n\lesssim s_n$ and
\begin{equation}
\lambda_n\asymp\mu_n\asymp\eta_{0,n}\asymp\sqrt{\frac{\log p_n}{n}},
\qquad
\eta_{H,n}+\eta_{a,n}+L_{3,n}M_{2,n}\sqrt{s_n}\lambda_n\lesssim\lambda_n,
\label{eq:canonical-tuning}
\end{equation}
then we have
\begin{equation*}
\mathfrak R_n
\lesssim
\frac{s_n\log p_n}{n}.
\end{equation*}
\end{proposition}

\begin{proof}
The three terms of \eqref{eq:remainder-bound} are at most of order $s_n\mu_n\lambda_n$, $q_n\mu_n\lambda_n$ and $s_n\lambda_n^2$, and $\lambda_n\lesssim\mu_n$. The second claim is the case $\mu_n\asymp\lambda_n$ and $q_n\lesssim s_n$.
\end{proof}

The second condition in \eqref{eq:canonical-tuning} allows a tolerance of order $\lambda_n$ in \eqref{eq:mu-canonical-feasible}. By \eqref{eq:hessian-concentration} with $\delta=p_n^{-1}$, $\eta_{H,n}\lesssim\lambda_n$ for a finite set $\cT_n$ if $p_n\to\infty$, $\log(2p_n^2\abs{\cT_n})\le n$, $\log\abs{\cT_n}\lesssim\log p_n$ and $K_{m,n}$ is bounded. The other two terms can be larger when the output is nonlinear in $\theta$, and the next corollary includes their effect.

\begin{corollary}[Remainder for an element of $\theta_0$ and for a function value]
\label[corollary]{cor:target-scale}
For an estimand $t$, let $\mathfrak R_{n,t}$ denote the right-hand side of \eqref{eq:remainder-bound} for the index set $\{t\}$, with the constants in Assumptions~\ref{ass:direction}--\ref{ass:empirical} for this estimand. Suppose the conditions of Proposition~\ref{prop:canonical-rate} before \eqref{eq:canonical-tuning} hold for $\{t\}$, $\eta_{H,n}\lesssim\lambda_n$, and, with probability tending to one, \eqref{eq:l2-rate} holds, $\wh\theta-\theta_0\in\cC(S_0,3)$ and $\wh\theta\in\cB_n$. Let $A_{n,t}=1+L_{3,n}M_{2,n}\sqrt{s_n}$ if $t$ is an element of $\theta_0$, and $A_{n,t}=1+(\Gamma_{2,\infty,n}+L_{3,n}M_{2,n})\sqrt{s_n}$ if $t$ is the function value at $x$. Then \eqref{eq:loading-error} holds with some $\eta_{a,n}\lesssim A_{n,t}\lambda_n$, for which the tolerance $\mu_{t,n}=CA_{n,t}\lambda_n$ with a sufficiently large constant $C$ satisfies \eqref{eq:mu-canonical-feasible}. With this tolerance, we have
\begin{equation}
\mathfrak R_{n,t}
\lesssim
A_{n,t}\frac{(s_n+q_n)\log p_n}{n}.
\label{eq:target-scale-condition}
\end{equation}
In the architecture \eqref{eq:local-network}, under the conditions of Proposition~\ref{prop:inverse-decay}, the same holds for the function value with \eqref{eq:approx-mu} in place of \eqref{eq:mu-canonical-feasible}, the sparse approximate solution $m_{0,x}^{(R_n)}$ with $c\ge1/2$ in place of $m_{0,x}$, and $q_n\lesssim\bar p_n(\log n)^{d_G}$.
\end{corollary}

\begin{proof}
For an element of $\theta$, the gradient of $\chi_t$ is constant and $\eta_{a,n}=0$. For the function value, Proposition~\ref{prop:derivative-envelopes}~(ii) and \eqref{eq:l2-rate} allow $\eta_{a,n}\lesssim\Gamma_{2,\infty,n}\sqrt{s_n}\lambda_n$. The right-hand side of \eqref{eq:mu-canonical-feasible} is therefore at most of order $A_{n,t}\lambda_n$, and so is that of \eqref{eq:approx-mu}, because the residual of $m_{0,x}^{(R_n)}$ is at most $n^{-1/2}\lesssim\lambda_n$ by \eqref{eq:direction-truncation}. Proposition~\ref{prop:canonical-rate} gives \eqref{eq:target-scale-condition}.
\end{proof}

Suppose $q_n\lesssim s_n$ and $A_{n,t}$ is bounded, which holds with $A_{n,t}=1$ when the output is linear in $\theta$. The condition $\sqrt n\mathfrak R_{n,x}/v_x\to0$ of Corollary~\ref{cor:function-pointwise} then holds for a function value with $v_x^2\asymp s_n$ if $\sqrt{s_n}\log p_n=o(\sqrt n)$. For an element of $\theta_0$ with $v_t\asymp1$, the corresponding condition is the sparsity condition $s_n\log p_n=o(\sqrt n)$ of the debiased Lasso. If $q_n\lesssim s_n$ and the conditions for function values hold uniformly over $x\in\cX$, then \eqref{eq:function-remainder} holds with $A_n$ of the order of $\sup_{x\in\cX}A_{n,x}$.

\section{Width of Confidence Bands}
\label{supp:band-width}
\label{supp:band-lower}

The width of a band $\cI_n=\{\cI_n(x):x\in\cX\}$ is $\operatorname{width}(\cI_n)=\sup_{x\in\cX}\operatorname{diam}(\cI_n(x))$, and $\cI_n$ covers $f_0$ if $f_0(x)\in\cI_n(x)$ for all $x\in\cX$. The following theorem bounds the width of the band \eqref{eq:bias-aware-process-band} from above. It also gives lower bounds with the same polynomial exponent for the expected width of every band with uniform coverage over the class $\cF$ of Section~\ref{sec:function-class} and for the estimation error in the sup norm.

\begin{theorem}[Width of confidence bands and estimation in the sup norm]
\label[theorem]{thm:function-minimax-band}
Let $f_0\in\cF$.
\begin{enumerate}
\item Let $\mathcal P_n$ be a family of distributions. Suppose that the conditions of the second part of Theorem~\ref{thm:uniform-band} and \eqref{eq:function-scaling} hold uniformly over $\mathcal P_n$, that $\log p_n\asymp\log n$, that $s_n$ satisfies \eqref{eq:minimax-band-sparsity}, that $b_n$ and $\overline R_n$ are the same for all $P\in\mathcal P_n$, and that
\begin{equation}
\sup_{x\in\cX} b_n(x)\lesssim s_n^{-\gamma_*/\bar t_*}\ell_{s_n}^\dagger,
\qquad
\overline R_n\lesssim A_n\frac{s_n\log p_n}{n},
\label{eq:band-bias-components}
\end{equation}
where $\ell_{s_n}^\dagger$ and $A_n$ are bounded by a fixed power of $\log n$. Let
\begin{equation*}
\overline w_n=(\log n)\p{\sqrt{\frac{s_n\log n}{n}}+\sup_{x\in\cX}b_n(x)+\overline R_n},
\end{equation*}
and let $\bar\cI_n$ be the band $\cI_n^{\mathrm B}$ with each interval longer than $\overline w_n$ replaced by the interval of length $\overline w_n$ with the same midpoint. Then, uniformly over $\mathcal P_n$, $\bar\cI_n=\cI_n^{\mathrm B}$ holds with probability tending to one, and $\bar\cI_n$ covers $f_0$ with asymptotic probability at least $1-\alpha$. Its expected width satisfies
\begin{equation}
\sup_{P\in\mathcal P_n}
\E_P\sqb{\operatorname{width}(\bar\cI_n)}
\le\overline w_n
\lesssim
\p{\frac{\log n}{n}}^{\gamma_*/(2\gamma_*+\bar t_*)}
\operatorname{polylog}(n).
\label{eq:minimax-band-upper}
\end{equation}
\item Suppose that the class satisfies the restrictions on $t_i$, $[a_i,b_i]$ and $R$ in Theorem~\ref{thm:besov-global-penalty}, that $\cX$ contains a cube $Q\subseteq[0,1]^d$ of fixed side length, that the disturbances are $N(0,\sigma^2)$ with fixed $\sigma^2>0$ and independent of the covariate, and that the distribution of the covariate does not depend on $f_0$ and has a density on $[0,1]^d$ that is bounded above. Let $\eta_n\downarrow0$. Then there are constants $c_\alpha,c>0$ such that, for all large $n$,
\begin{equation}
\inf_{\cI_n}\sup_{f_0\in\cF}
\E_{f_0}\sqb{\operatorname{width}(\cI_n)}
\ge
c_\alpha
\p{\frac{\log n}{n}}^{\gamma_*/(2\gamma_*+\bar t_*)},
\label{eq:minimax-band-lower}
\end{equation}
where the infimum is over the bands that cover $f_0$ with probability at least $1-\alpha-\eta_n$ for every $f_0\in\cF$, and
\begin{equation*}
\inf_{\check f}\sup_{f_0\in\cF}
\Pp_{f_0}\p{\norm{\check f-f_0}_{\infty,\cX}\ge c\p{\frac{\log n}{n}}^{\gamma_*/(2\gamma_*+\bar t_*)}}\ge\frac12,
\end{equation*}
where the infimum is over all estimators.
\end{enumerate}
\end{theorem}

The proof of the second part uses only the finitely many functions $f^{(u)}$ in \eqref{eq:bump-functions}, and both lower bounds hold with the set of these functions in place of $\cF$. When $\gamma_*/\bar t_*<\beta_*/t_*$, the conditions of the first part therefore cannot hold uniformly over a family that contains the distributions with Gaussian disturbances and these regression functions if the faster rate $s_n^{-\beta_*/t_*}$ of Proposition~\ref{prop:besov-network-approximation} replaces $s_n^{-\gamma_*/\bar t_*}$ in \eqref{eq:band-bias-components} and $s_n$ satisfies \eqref{eq:estimation-sparsity} instead of \eqref{eq:minimax-band-sparsity}. The band $\bar\cI_n$ would then have an expected width of order $(\log n/n)^{\beta_*/(2\beta_*+t_*)}$ up to logarithmic factors, which contradicts \eqref{eq:minimax-band-lower}.

\begin{remark}[Regression on the average of the covariates]
\label[remark]{rem:projected-design}
There are compositional classes over which the conditions of the first part cannot all hold uniformly even though the covariates are uniform and the inner function is known. Let $X$ be uniform on $\cX=[0,1]^t$ with $t\ge2$, let the disturbances be $N(0,1)$ and independent of $X$, and let $f_0(x)=g(t^{-1}\sum_{j=1}^tx_j)$, where $g$ takes values in $[0,1]$ and its H\"older norm of noninteger order $\beta>0$ is bounded by a constant. Let $g_h(u)=Ah^\beta b(u/h)$ for a small $A>0$ and a smooth function $b$ supported in $(0,1)$ with $0\le b\le1$ and $b(1/2)=1$. For $g=g_h$ and $h\le1/t$, $f_0$ is nonzero only on a set of probability at most $(th)^t/t!$, so the Kullback--Leibler divergence between the distributions of the sample for $g=g_h$ and $g=0$ is at most $nA^2h^{2\beta}(th)^t/(2t!)$. For $\alpha<1/2$ and $h=c_0n^{-1/(2\beta+t)}$ with $c_0$ small, the total variation distance between these distributions is bounded by a constant smaller than $1-2\alpha$. A band with asymptotic coverage at least $1-\alpha$ uniformly over this class then covers both regression functions with probability bounded away from zero under $g=0$, and on this event its width is at least $Ah^\beta$, the difference of the two functions at $x=(h/2,\ldots,h/2)$. Its expected width under $g=0$ is therefore at least of order $n^{-\beta/(2\beta+t)}$, which is $n^{-3/10}$ for $t=2$ and $\beta=3/2$. In the compositional class with $\beta_0=4$ and $p_0=\nu_0=\infty$ for the inner function, however, $(\gamma_*,\bar t_*)=(3/2,1)$, and \eqref{eq:minimax-band-upper} would give the smaller order $n^{-3/8}$ up to logarithmic factors.
\end{remark}

\begin{proof}[Proof of the first part of Theorem~\ref{thm:function-minimax-band}]
By \eqref{eq:uniform-band-width} and \eqref{eq:function-scaling}, the width of $\cI_n^{\mathrm B}$ is at most $C\sqrt{s_n\log n/n}+2\sup_{x\in\cX}b_n(x)+2\overline R_n$ with probability tending to one uniformly over $\mathcal P_n$. For large $n$ this bound is at most $\overline w_n$, so that $\bar\cI_n=\cI_n^{\mathrm B}$ on the same event, and \eqref{eq:bias-aware-process-coverage} gives the coverage of $\bar\cI_n$. The width of $\bar\cI_n$ never exceeds $\overline w_n$, whose order follows from \eqref{eq:band-bias-components} as in the proof of Corollary~\ref{cor:sup-norm-rate}.
\end{proof}

For the second part, we reduce the coverage of a band to a testing problem over finitely many functions. Let $P_f^n$ denote the distribution of the $n$ observations under the regression function $f$, and let $\KL(P,Q)$ denote the Kullback--Leibler divergence.

\begin{lemma}[Lower bound on the width of a band that covers finitely many functions]
\label[lemma]{lem:band-testing}
Let $M\ge2$ and $\delta,\kappa_F>0$, and let $f^{(0)},\ldots,f^{(M)}$ be functions and $z_1,\ldots,z_M$ points such that $f^{(j)}(z_j)-f^{(l)}(z_j)\ge\delta$ for all distinct $j,l\in\{1,\ldots,M\}$ and $M^{-1}\sum_{j=1}^M\KL(P_{f^{(j)}}^n,P_{f^{(0)}}^n)\le\kappa_F\log M$. If a band $\cI_n$ covers each $f^{(j)}$, $1\le j\le M$, with probability at least $1-\alpha-\eta$, then its maximal width $W$ on $\{z_1,\ldots,z_M\}$ satisfies
\begin{equation*}
\max_{1\le j\le M}\Pp_{f^{(j)}}\p{W\ge\frac\delta2}\ge1-\alpha-\eta-\kappa_F-\frac{\log2}{\log M}.
\end{equation*}
\end{lemma}

\begin{proof}
Let $\wh j$ be the smallest index $j\in\{1,\ldots,M\}$ with $\inf\cI_n(z_j)>f^{(j)}(z_j)-\delta/2$, and let $\wh j=1$ if there is no such index. On the event that $\cI_n$ covers $f^{(j)}$ and $W<\delta/2$, the index $j$ has this property, while $\inf\cI_n(z_l)\le f^{(j)}(z_l)\le f^{(l)}(z_l)-\delta$ for $l\ne j$. This gives $\wh j=j$ on that event, and $\Pp_{f^{(j)}}(\wh j=j)\ge1-\alpha-\eta-\Pp_{f^{(j)}}(W\ge\delta/2)$. Fano's inequality with the bound of the mutual information by the average divergence from $P_{f^{(0)}}^n$ (equations (15.31) and (15.52) of \citet{Wainwright2019highdimensional}) gives $M^{-1}\sum_{j=1}^M\Pp_{f^{(j)}}(\wh j=j)\le\kappa_F+\log2/\log M$, and averaging the preceding bound over $j$ proves the claim.
\end{proof}

\begin{proof}[Proof of the second part of Theorem~\ref{thm:function-minimax-band}]
Both lower bounds use functions in $\cF$ with one bump of height $h^{\gamma_*}$ and width $h$. Let $j_*$ be the index with $(\gamma_*,\bar t_*)=(\gamma_{j_*}^*,t_{j_*})$, and let $\phi$ be a smooth function supported in $(0,1)^{\bar t_*}$ with $0\le\phi\le1$ and $\phi(y_0)=1$ for some $y_0$. For $h>0$, let $\mathcal U_h$ be the set of $u\in h\mathbb Z^{\bar t_*}$ for which $u+[0,h]^{\bar t_*}$ is contained in the projection of $Q$ on the first $\bar t_*$ coordinates, so that $M=\abs{\mathcal U_h}\ge c_Qh^{-\bar t_*}$ for small $h$. For $u\in\mathcal U_h$, the function $y\mapsto h^{\gamma_{j_*}}\phi((y-u)/h)$ on $[0,1]^{\bar t_*}$ satisfies the conditions of Lemma~\ref{lem:besov-codebook}(i) with $(t,\beta,p,\nu)=(t_{j_*},\beta_{j_*},p_{j_*},\nu_{j_*})$, $r=h$ and $a=\gamma_{j_*}$, because $\beta_{j_*}-\gamma_{j_*}=\bar t_*/p_{j_*}$, and its norm is therefore bounded uniformly in $h$ and $u$. Part (ii) of that lemma with $j=j_*$ and $h^{\gamma_{j_*}}$ in place of $r$ then shows that, for small $h$, the zero function and the functions
\begin{equation}
f^{(u)}(x)=h^{\gamma_*}\phi\p{\frac{x_{1:\bar t_*}-u}{h}},
\qquad u\in\mathcal U_h,
\label{eq:bump-functions}
\end{equation}
belong to $\cF$, where $x_{1:\bar t_*}$ denotes the first $\bar t_*$ coordinates of $x$. Let $z_u\in Q$ be a point whose first $\bar t_*$ coordinates are $u+hy_0$. Since the supports of the functions $f^{(u)}$ are disjoint, $f^{(u)}(z_u)=h^{\gamma_*}$ and $f^{(u)}(z_{u'})=0$ for $u'\ne u$.

If $\overline\rho$ bounds the density of the covariate, then $\norm{f^{(u)}}_{P_X,2}^2\le\overline\rho h^{2\gamma_*+\bar t_*}$, and
\begin{equation*}
\KL\p{P_{f^{(u)}}^n,P_{0}^n}
=\frac{n}{2\sigma^2}\norm{f^{(u)}}_{P_X,2}^2
\le\frac{\overline\rho}{2\sigma^2}nh^{2\gamma_*+\bar t_*}.
\end{equation*}
Let $h=c_h(\log n/n)^{1/(2\gamma_*+\bar t_*)}$. For all large $n$, $\log M\ge(\bar t_*/(4\gamma_*+2\bar t_*))\log n$, so that for small $c_h$ the divergence is at most $\kappa_F\log M$ with $\kappa_F=(1-\alpha)/4$. For a band that covers each $f^{(u)}$ with probability at least $1-\alpha-\eta_n$, Lemma~\ref{lem:band-testing} with $\delta=h^{\gamma_*}$ and Markov's inequality give
\begin{equation*}
\max_{u\in\mathcal U_h}\E_{f^{(u)}}\sqb{\operatorname{width}(\cI_n)}
\ge\frac{h^{\gamma_*}}2\p{\frac{3(1-\alpha)}4-\eta_n-\frac{\log2}{\log M}}
\ge\frac{1-\alpha}4h^{\gamma_*}
\end{equation*}
for all large $n$, which proves \eqref{eq:minimax-band-lower}.

For an estimator $\check f$, let $\wh u$ maximize $\check f(z_u)$ over $u\in\mathcal U_h$. If $\norm{\check f-f^{(u)}}_{\infty,\cX}<h^{\gamma_*}/2$, then $\check f(z_u)>h^{\gamma_*}/2>\check f(z_{u'})$ for every $u'\ne u$, and $\wh u=u$. By Fano's inequality, as in the proof of Lemma~\ref{lem:band-testing}, the maximum over $u\in\mathcal U_h$ of $\Pp_{f^{(u)}}(\norm{\check f-f^{(u)}}_{\infty,\cX}\ge h^{\gamma_*}/2)$ is at least $1-\kappa_F-\log2/\log M$, which exceeds $1/2$ for all large $n$.
\end{proof}

\section{Piecewise Linear Regression with Unknown Breaks}
\label{supp:pwa-proof}

We consider continuous piecewise linear regression in which the breaks lie on unknown affine hyperplanes, show that the debiased estimator of the parameter is asymptotically normal, and construct simultaneous confidence bands for the regression function and the breaks. Let the covariate be $x=(x_1,v)\in[0,1]^d$ with $v=(x_2,\ldots,x_d)$, and let $d$ and the number $J$ of breaks be fixed. For $\theta=(a,b,(c_j,w_j,\tau_j)_{j=1}^J)\in\R^p$ with $p=1+d+J(d+1)$, the regression function is a neural network with one ReLU unit for each break,
\begin{equation}
u_{j,\theta}(x)=x_1+w_j^\top v-\tau_j,
\qquad
f_\theta(x)=a+b^\top x+\sum_{j=1}^J c_j\p{u_{j,\theta}(x)}_+.
\label{eq:pwa-model}
\end{equation}
The breaks are the hyperplanes on which $u_{j,\theta}(x)=0$, and $h_{j,\theta}(v)=\tau_j-w_j^\top v$ denotes break $j$ as a function of $v$.

\begin{assumption}[Piecewise linear regression with separated breaks]
\label[assumption]{ass:pwa}
The parameter set $\Theta$ is compact, and the changes in slope $\abs{c_j}$ are bounded below by a positive constant on $\Theta$. For some $\delta>0$, the breaks satisfy $h_{1,\theta}(v)\ge\delta$, $h_{J,\theta}(v)\le1-\delta$, and $h_{j+1,\theta}(v)-h_{j,\theta}(v)\ge\delta$ for every $\theta\in\Theta$ and $v\in[0,1]^{d-1}$. The covariate $X$ has a density on $[0,1]^d$ bounded above and away from zero, and the observations are independent and identically distributed with $Y=f_{\theta_0}(X)+\eps$ for $\theta_0\in\Theta$, where $\E\sqb{\eps\mid X}=0$ and the conditional variance of $\eps$ is bounded above and away from zero. The distribution of $(X,Y)$ is fixed as $n\to\infty$.
\end{assumption}

Let $\wh\theta$ be a measurable minimizer of $\Pn(Y-f_\theta)^2/2+\lambda_n\norm{\theta}_1$ over $\Theta$. At a point $x$ off the breaks, the gradient of $f_\theta(x)$ with respect to $\theta$ is
\begin{equation*}
D_\theta(x)=\p{1,x^\top,\p{\p{u_{j,\theta}(x)}_+,
c_j v^\top \mathbbm{1}\sqb{u_{j,\theta}(x)>0},
-c_j \mathbbm{1}\sqb{u_{j,\theta}(x)>0}}_{j=1}^J}^\top,
\end{equation*}
and the same expression defines $D_\theta(x)$ on the breaks. Let $D_0=D_{\theta_0}$ and $G=P\sqb{D_0D_0^\top}$. Since the model is correctly specified, we use $\wh G=\Pn(D_{\wh\theta}D_{\wh\theta}^\top)$ in place of the Hessian \eqref{eq:empirical-hessian}. The debiased estimator and its covariance estimator are
\begin{equation*}
\wt\theta=\wh\theta+\wh G^{-1}\Pn\p{D_{\wh\theta}(Y-f_{\wh\theta})},
\qquad
\wh V=\wh G^{-1}\Pn\p{(Y-f_{\wh\theta})^2D_{\wh\theta}D_{\wh\theta}^\top}\wh G^{-1}.
\end{equation*}

Since $f_\theta(x)$ is not differentiable in $\theta$ when $x$ lies on a break, we construct confidence bands from a confidence set for $\theta_0$. For $0<\alpha<1$, let $\cC_n$ be the ellipsoid of all $\theta\in\R^p$ with $n(\theta-\wt\theta)^\top\wh V^{-1}(\theta-\wt\theta)\le\chi^2_{p,1-\alpha}$, where $\chi^2_{p,1-\alpha}$ is the $(1-\alpha)$ quantile of the chi-squared distribution with $p$ degrees of freedom. If $\wh G$ or $\wh V$ is not invertible, we set $\wt\theta=\wh\theta$ and $\cC_n=\cb{\wh\theta}$. For $k\in\R^p$, let $k_a,k_b,k_{c_j},k_{w_j},k_{\tau_j}$ be its elements at the positions of $a,b,c_j,w_j,\tau_j$ in $\theta$, and let $c_{0j}$ be the value of $c_j$ in $\theta_0$.

\begin{theorem}[Inference for the parameter, the regression function and the breaks]
\label[theorem]{thm:pwa-inference}
Suppose Assumption~\ref{ass:pwa} holds, and let $0\le\lambda_n=O(n^{-1/2})$. Then the following holds as $n\to\infty$.
\begin{enumerate}
\item We have $\norm{\wh\theta-\theta_0}_2=O_P(n^{-1/2})$, the matrix $G$ is positive definite, $\wh G$ and $\wh V$ are invertible with probability tending to one, and
\begin{equation}
\sqrt n(\wt\theta-\theta_0)
=\frac{1}{\sqrt n}\sum_{i=1}^n G^{-1}D_0(X_i)\eps_i+o_P(1)
 \Rightarrow N(0,V),
\qquad
\wh V \to_P V=G^{-1}P\sqb{\eps^2D_0D_0^\top}G^{-1}.
\label{eq:pwa-normal}
\end{equation}
\item For a fixed $x=(x_1,v)$ and $\Xi\sim N(0,V)$,
\begin{equation}
\sqrt n\p{f_{\wt\theta}(x)-f_{\theta_0}(x)}
\Rightarrow
D_0(x)^\top\Xi+\sum_{j=1}^J\mathbbm{1}\sqb{u_{j,\theta_0}(x)=0}c_{0j}\p{\Xi_{w_j}^\top v-\Xi_{\tau_j}}_+.
\label{eq:pwa-point}
\end{equation}
The limit is $N(0,D_0(x)^\top VD_0(x))$ if $x$ does not lie on a break of $f_{\theta_0}$.
\item The intervals
\begin{equation}
\sqb{\min_{\theta\in\cC_n} f_\theta(x), \max_{\theta\in\cC_n} f_\theta(x)},
\qquad x\in[0,1]^d,
\label{eq:pwa-band}
\end{equation}
for $f_{\theta_0}(x)$ and the corresponding intervals for the breaks $h_{j,\theta_0}(v)$ and for the values $f_{\theta_0}(h_{j,\theta_0}(v),v)$ at the breaks, with $h_{j,\theta}(v)$ and $f_\theta(h_{j,\theta}(v),v)$ in place of $f_\theta(x)$, cover these quantities simultaneously over $x$, $j$ and $v$ with asymptotic probability at least $1-\alpha$. Their maximal length is $O_P(n^{-1/2})$.
\end{enumerate}
\end{theorem}

\begin{proof}
We first show that $\theta_0$ is identified and that $G$ and $V$ are positive definite. If $f_\theta=f_{\theta_0}$ holds $P_X$-almost surely for some $\theta\in\Theta$, the two functions agree on the cube by continuity. Since the breaks are ordered and $c_j\ne0$, the locations and sizes of the changes in slope of $x_1\mapsto f_\theta(x_1,v)$ determine $h_{j,\theta}(v)$ and $c_j$, the functions $h_{j,\theta}$ determine $w_j$ and $\tau_j$, and the values of $f_\theta$ before the first break determine $a$ and $b$. This gives $\theta=\theta_0$.

Suppose that $D_0^\top k=0$ holds almost surely for some $k\in\R^p$. Since $D_0^\top k$ is affine on each region between consecutive breaks, it vanishes there. Its jump across break $j$, which is $c_{0j}(k_{w_j}^\top v-k_{\tau_j})$, vanishes for all $v$, so $k_{w_j}=0$ and $k_{\tau_j}=0$, and the change in its slope in $x_1$, which is then $k_{c_j}$, also vanishes. Before the first break $D_0^\top k=k_a+k_b^\top x$, so $k_a=0$ and $k_b=0$. Thus $G$ is positive definite, and so is $V$ by the lower bound on the conditional variance of $\eps$.

\paragraph{Expansion of $f_\theta$ around $\theta_0$.}
Let $\Delta=\theta-\theta_0$, $r=\norm{\Delta}_2$, and $I(r)=\sum_{j=1}^J\mathbbm{1}\sqb{\abs{u_{j,\theta_0}(X)}\le Cr}$ for a sufficiently large constant $C$. The positive part satisfies $\abs{(u+s)_+-u_+-s\mathbbm{1}\sqb{u>0}}\le\abs{s}\mathbbm{1}\sqb{\abs{u}\le\abs{s}}$ for $u,s\in\R$. Applying this bound to each term of \eqref{eq:pwa-model} gives, uniformly over bounded sets of $\theta$,
\begin{equation}
f_\theta-f_{\theta_0}=D_0^\top\Delta+R_\theta,
\qquad
\abs{R_\theta}\le Cr(r+I(r)),
\qquad
\norm{D_\theta-D_0}_2\le C(r+I(r)).
\label{eq:pwa-strip}
\end{equation}
Since the density of $X$ and the conditional variance of $\eps$ are bounded above, we have $P\sqb{(1+\eps^2)I(r)}\le Cr$, and Markov's inequality gives
\begin{equation}
\Pn\p{(1+\eps^2)I(\delta_n)}=o_P(1)
\qquad\text{for every deterministic }\delta_n\downarrow0.
\label{eq:pwa-strip-mean}
\end{equation}

\paragraph{Rate of convergence of $\wh\theta$.}
Since $(Y-f_\theta)^2$ is continuous in $\theta$ and has an integrable envelope on the compact set $\Theta$, it satisfies a uniform law of large numbers, and identification and $\lambda_n\to0$ give $\wh\theta\to_P\theta_0$ \citep[Example 19.8 and Theorem 5.7]{VanderVaart1998asymptoticstatistics}. Hence there is a deterministic sequence $\delta_n\downarrow0$ with $\Pp(\norm{\wh\theta-\theta_0}_2\le\delta_n)\to1$.

Let $\Theta'$ be a bounded box containing $\Theta$. The elements of $D_\theta$ that depend on $\theta$ are positive parts of affine functions and products of bounded coefficients, coordinates of $x$ and indicators of halfspaces. The affine functions and the halfspaces form VC classes, so $\cb{\eps D_\theta:\theta\in\Theta'}$ has a finite uniform entropy integral with the envelope $C\abs\eps$ and is a Donsker class \citep[Theorem 19.14, Lemma 19.15 and Examples 19.17--19.19]{VanderVaart1998asymptoticstatistics}. The measurability condition of that theorem holds because each function is the pointwise limit of functions with rational parameters if $\tau_j$ is approximated from above by more than the $\ell_1$ error in $w_j$. Since $\E\sqb{\eps\mid X}=0$, it follows that $\sup_{\theta\in\Theta'}\norm{\Pn(\eps D_\theta)}_2=O_P(n^{-1/2})$. Because $s\mapsto f_{\theta_0+s\Delta}(X)$ is absolutely continuous with derivative $D_{\theta_0+s\Delta}(X)^\top\Delta$ for almost every $s$, integration over $s\in[0,1]$ gives $\abs{\Pn(\eps(f_\theta-f_{\theta_0}))}\le O_P(n^{-1/2})\norm\Delta_2$ uniformly over $\Theta$.

By \eqref{eq:pwa-strip} and \eqref{eq:pwa-strip-mean}, $\Pn R_\theta^2=o_P(1)\norm\Delta_2^2$ uniformly over $\norm\Delta_2\le\delta_n$. Since $\Pn(D_0D_0^\top)\to_PG$ and $G$ is positive definite, we have $\Pn(f_\theta-f_{\theta_0})^2\ge c\norm{\Delta}_2^2$ for all these $\theta$ with probability tending to one. Comparing the penalized objective at $\wh\theta$ and $\theta_0$ gives $c\norm{\wh\theta-\theta_0}_2^2/2\le\Pn(\eps(f_{\wh\theta}-f_{\theta_0}))+\sqrt p\lambda_n\norm{\wh\theta-\theta_0}_2$, and the preceding bound yields $\norm{\wh\theta-\theta_0}_2=O_P(n^{-1/2})$.

\paragraph{Asymptotic normality of $\wt\theta$.}
Let $\wh\Delta=\wh\theta-\theta_0$. By \eqref{eq:pwa-strip} and \eqref{eq:pwa-strip-mean}, $\Pn\norm{D_{\wh\theta}-D_0}_2=o_P(1)$ and $\Pn\abs{R_{\wh\theta}}=o_P(n^{-1/2})$. These bounds and $\Pn(D_0D_0^\top)\to_PG$ give $\wh G\to_PG$ and
\begin{equation*}
\Pn\p{D_{\wh\theta}(f_{\wh\theta}-f_{\theta_0})}
=\Pn\p{D_0D_0^\top\wh\Delta+(D_{\wh\theta}-D_0)D_0^\top\wh\Delta+D_{\wh\theta}R_{\wh\theta}}
=G\wh\Delta+o_P(n^{-1/2}).
\end{equation*}
By \eqref{eq:pwa-strip}, $\eps(D_\theta-D_0)\to0$ in $L_2(P)$ as $\theta\to\theta_0$, and Lemma 19.24 of \citet{VanderVaart1998asymptoticstatistics} gives $\Pn(\eps D_{\wh\theta})=\Pn(\eps D_0)+o_P(n^{-1/2})$. These results give
\begin{equation*}
\wt\theta-\theta_0
=\wh\Delta+\wh G^{-1}\p{\Pn(\eps D_0)-G\wh\Delta+o_P(n^{-1/2})}
=G^{-1}\Pn(\eps D_0)+o_P(n^{-1/2}),
\end{equation*}
where $(\wh G^{-1}-G^{-1})\Pn(\eps D_0)$ and $(I-\wh G^{-1}G)\wh\Delta$ are $o_P(n^{-1/2})$ because $\wh G^{-1}\to_PG^{-1}$. The central limit theorem gives the convergence in distribution in \eqref{eq:pwa-normal}.

For $\wh V$, replacing $(Y-f_{\wh\theta})^2$ by $\eps^2$ changes the empirical moment by $o_P(1)$ because $\norm{f_{\wh\theta}-f_{\theta_0}}_\infty=o_P(1)$ and $\Pn\abs{\eps}=O_P(1)$, and replacing $D_{\wh\theta}$ by $D_0$ changes it by at most $C\Pn(\eps^2(\delta_n+I(\delta_n)))=o_P(1)$. The law of large numbers gives $\wh V\to_P V$.

\paragraph{Regression function at a fixed point.}
The terms of $f_\theta(x)$ with $u_{j,\theta_0}(x)\ne0$ are differentiable in $\theta$ at $\theta_0$. If $u_{j,\theta_0}(x)=0$, the term for break $j$ is $c_j(\Delta_{w_j}^\top v-\Delta_{\tau_j})_+$. The directional derivative of $f_\theta(x)$ at $\theta_0$ in the direction $k$ is therefore the right-hand side of \eqref{eq:pwa-point} with $k$ in place of $\Xi$, which is continuous in $k$, and \eqref{eq:pwa-point} follows from \eqref{eq:pwa-normal} and the continuous mapping theorem.

\paragraph{Confidence bands.}
By \eqref{eq:pwa-normal}, $\Pp(\theta_0\in\cC_n)\to1-\alpha$. On the event $\theta_0\in\cC_n$, every interval in the third part contains the value at $\theta_0$. The diameter of $\cC_n$ is $O_P(n^{-1/2})$, and the lengths of the intervals are of the same order because $f_\theta(x)$, $h_{j,\theta}(v)$ and $f_\theta(h_{j,\theta}(v),v)$ are Lipschitz in $\theta$ on a bounded neighborhood of $\theta_0$, uniformly in $x$, $j$ and $v$.
\end{proof}

\section{Periodic Single-Index Neural Networks}
\label{supp:psim}

We consider the single-index model $f_0(x_1,v)=g_0(x_1+w_0^\top v)$ with a smooth $1$-periodic link $g_0$ and a sparse vector $w_0$. We estimate the link and $w_0$ jointly and construct uniform confidence bands for the link and for the regression function.

\subsection{Model and Neural Network}

\begin{assumption}[Periodic sparse single-index model]
\label[assumption]{ass:psim}
The covariate is $X=(X_1,V)$ with $X_1\sim\mathrm{Unif}[0,1)$ and $V=(V_1,\ldots,V_{d-1})$ independent of $X_1$. The coordinates of $V$ are independent and uniformly distributed on $[-1,1]$. The regression function is $f_0(x)=g_0(x_1+w_0^\top v)$, where $g_0$ is $1$-periodic and continuously differentiable with
\begin{equation}
\norm{g_0}_\infty+\norm{g_0'}_\infty+\sup_{z\ne z'}\frac{\abs{g_0'(z)-g_0'(z')}}{\abs{z-z'}^{\beta-1}}\le L_g,
\qquad
\abs{\wh g_0(1)}\ge c_F,
\label{eq:psim-link}
\end{equation}
for some $1<\beta\le2$, $L_g<\infty$, and $c_F>0$, where $\wh g_0(m)=\int_0^1g_0(z)e^{-2\pi imz}dz$, and $w_0\in\R^{d-1}$ satisfies $\norm{w_0}_0\le s_w$ and $\norm{w_0}_1\le B_w$. The disturbance satisfies Assumption~\ref{ass:disturbances}.
\end{assumption}

\begin{definition}[Periodic single-index neural network]
\label[definition]{def:psim-network}
For a fixed $0<\tau\le1/2$ and the Softplus function $\rho$, let $\rho_\tau(u)=\tau\rho(u/\tau)$ and $\nu_\tau(u)=\rho_\tau(u+1)-2\rho_\tau(u)+\rho_\tau(u-1)$. For an integer $K\ge2$, the periodic basis functions are
\begin{equation}
B_k(z)=K^{1/2}\sum_{m\in\mathbb Z}\nu_\tau\p{Kz-k-mK},
\qquad k=0,\ldots,K-1.
\label{eq:periodic-units}
\end{equation}
With $B=(B_0,\ldots,B_{K-1})^\top$, the neural network with parameter $\theta=(a,w)\in\R^K\times\R^{d-1}$ is
\begin{equation}
f_\theta(x)=a^\top B(x_1+w^\top v),
\label{eq:psim-network}
\end{equation}
where $a$ is the vector of link coefficients and $w$ is the vector of the weights of $v$ in the index $x_1+w^\top v$, so that $p_n=K+d-1$. For a known constant $R_w\ge B_w$, the finite neural network is obtained by restricting the sum over $m$ to $\abs m\le\lceil R_w\rceil+2$. It has one hidden layer and is of the form \eqref{eq:affine-architecture}, and its hidden units share the input weights $Kw/\tau$ of $v$.
\end{definition}

We state the results for \eqref{eq:psim-network}, and Lemma~\ref{lem:psim-finite} extends them to the finite neural network. For $w\in\R^{d-1}$, let $Z_w=X_1+w^\top V$ and $Z_0=Z_{w_0}$. Since $X_1$ is uniform and independent of $V$, the index $Z_w$ modulo one is uniform on $[0,1)$ and independent of $V$ for every $w$. Let $g_n=a_0^\top B$ be the orthogonal projection of $g_0$ in $L_2[0,1]$ onto the span of $B_0,\ldots,B_{K-1}$, and let $\theta_0=(a_0,w_0)$, which has at most $K+s_w$ nonzero elements. The approximation error is $r_0(X)=(g_0-g_n)(Z_0)$, and we let $A=P\sqb{B(Z_0)B(Z_0)^\top}$.

\subsection{Estimation}

Since the penalized least squares objective is not convex in $w$, we split the sample into two halves of equal size with empirical distributions $\Pn^{(1)}$ and $\Pn^{(2)}$, compute a preliminary estimator of $w_0$ from the first half, and minimize the objective over a neighborhood of this estimator with the second half. For fixed constants $A_1,A_2>0$, let $\lambda_1=A_1\sqrt{\log(dn)/n}(\log n)^2$, $\lambda=A_2\sqrt{\log(dn)/n}$, and
\begin{equation*}
M^{(1)}(w)=\Pn^{(1)}\sqb{Ye^{-2\pi iZ_w}},
\qquad
\wh w\in\argmin_{\norm w_1\le R_w}\cb{-\abs{M^{(1)}(w)}^2+\lambda_1\norm w_1}.
\end{equation*}
The expectation of $M^{(1)}(w)$ is $\wh g_0(1)\E\sqb{e^{-2\pi i(w-w_0)^\top V}}$, whose absolute value is largest at $w=w_0$.

\begin{lemma}[Preliminary estimator of $w_0$]
\label[lemma]{thm:psim-pilot}
Under Assumption~\ref{ass:psim}, we have, with probability tending to one as $n\to\infty$,
\begin{equation}
\norm{\wh w-w_0}_2\le\frac{3\sqrt{s_w}\lambda_1}{2\kappa_1},
\qquad
\norm{\wh w-w_0}_1\le\frac{6s_w\lambda_1}{\kappa_1},
\qquad
\kappa_1=\frac{e^{-1/4}\pi^2c_F^2}{\max\cb{4\pi^2(R_w+B_w)^2,1}}.
\label{eq:psim-pilot-rate}
\end{equation}
\end{lemma}

With $\bar s_w=\max\cb{s_w,1}$, $\rho_n=12\bar s_w\lambda_1/\kappa_1$ and a fixed penalty weight $\omega_w>0$ for $w$, the penalized estimator is
\begin{equation}
\wh\theta\in\argmin_{(a,w)\in\Theta_n}\cb{\Pn^{(2)}\ell_{(a,w)}+\lambda\p{\norm a_1+\omega_w\norm w_1}},
\qquad
\Theta_n=\cb{(a,w):a\in\R^K,\norm{w-\wh w}_1\le\rho_n}.
\label{eq:psim-estimator}
\end{equation}

\begin{theorem}[Estimation error for periodic single-index neural networks]
\label[theorem]{thm:psim-estimation}
Suppose Assumption~\ref{ass:psim} holds.
\begin{enumerate}[label=(\roman*),leftmargin=2.2em]
\item If, as $n\to\infty$,
\begin{equation}
\bar s_w(\log(dn))^{5/2}\p{K^{-1}+(K^3/n)^{1/2}}\to0,
\label{eq:psim-growth}
\end{equation}
then, with probability tending to one, every minimizer in \eqref{eq:psim-estimator} satisfies
\begin{equation}
\norm{\wh\theta-\theta_0}_2\le C\sqrt K\lambda,
\qquad
\norm{\wh\theta-\theta_0}_1\le CK\lambda,
\qquad
\norm{f_{\wh\theta}-f_0}_{P_X,2}\le C\p{K^{-\beta}+\sqrt K\lambda}.
\label{eq:psim-oracle}
\end{equation}
\item If $K\asymp(n/\log n)^{1/(2\beta+1)}$ and $\bar s_w(\log(dn))^3=o(n^{(\beta-1)/(2\beta+1)})$, then \eqref{eq:psim-growth} holds and
\begin{equation}
\norm{f_{\wh\theta}-f_0}_{P_X,2}^2=O_P\p{\p{\frac{\log n}{n}}^{2\beta/(2\beta+1)}\frac{\log(dn)}{\log n}}.
\label{eq:psim-minimax-upper}
\end{equation}
If the disturbances are $N(0,1)$ and independent of $X$ and $c_F\le c_0L_g$ for a sufficiently small numerical constant $c_0>0$, there are $c>0$ and $n_0$ such that, for $n\ge n_0$,
\begin{equation}
\inf_{\check f}\sup_{f_0}\Pp_{f_0}\p{\norm{\check f-f_0}_{P_X,2}\ge cn^{-\beta/(2\beta+1)}}\ge\frac12,
\label{eq:psim-minimax-lower}
\end{equation}
where the supremum is over the regression functions of Assumption~\ref{ass:psim} with $w_0=0$.
\end{enumerate}
The upper bounds hold uniformly over the distributions that satisfy Assumption~\ref{ass:psim} with common constants.
\end{theorem}

When $\log(dn)$ is at most a power of $\log n$, the estimator $f_{\wh\theta}$ thus attains the minimax rate for a function of one variable up to logarithmic factors.

\subsection{Uniform Confidence Bands}

The link is the regression function at the points $x_z=(z,0,\ldots,0)$, that is, $g_0(z)=f_0(x_z)$. Let $\wt g(z)=\wt f(x_z)$ be the debiased estimator, $\wh v_z$ the estimated standard deviation of its influence function, and $c_{1-\alpha}^*$ the critical value of the multiplier bootstrap in Section~\ref{sec:multiplier} for the points $x_z$, $z\in[0,1)$. They are computed from $\wh\theta$ and the $n_2=n/2$ observations in the second half of the sample, with the tolerance $\mu_n=K^{3/2}(\log n)^3/\sqrt n$ in \eqref{eq:dantzig-direction}. For a constant $C_b\ge0$, we consider the intervals
\begin{equation}
\sqb{\wt g(z)-c^*_{1-\alpha}\frac{\wh v_z}{\sqrt{n_2}}-C_bL_gK^{-\beta},
\wt g(z)+c^*_{1-\alpha}\frac{\wh v_z}{\sqrt{n_2}}+C_bL_gK^{-\beta}},
\qquad z\in[0,1).
\label{eq:psim-link-band}
\end{equation}
The Gaussian approximation is $\mathbb B_n(z)=B(z)^\top A^{-1}\mathcal N_n/v_z$ with $\mathcal N_n\sim N(0,\Omega_n)$, $\Omega_n=P\sqb{B(Z_0)B(Z_0)^\top u_0^2}$ and $v_z^2=B(z)^\top A^{-1}\Omega_nA^{-1}B(z)$.

\begin{theorem}[Uniform confidence band for the periodic link]
\label[theorem]{thm:psim-link-band}
Suppose Assumption~\ref{ass:psim} and the variance bounds of Assumption~\ref{ass:sample} hold, $s_w$ is bounded, $d$ is at most polynomial in $n$, and $n^c\le K\le n^{1/4-c}$ for a fixed $c>0$. Then the following hold as $n\to\infty$, uniformly over the distributions that satisfy the assumptions with common constants.
\begin{enumerate}[label=(\roman*),leftmargin=2.2em]
\item With probability tending to one, the linear program \eqref{eq:dantzig-direction} is feasible for all $z\in[0,1)$. On a suitably enlarged probability space, there is a vector $\mathcal N_n$ such that
\begin{equation}
\sup_{z\in[0,1)}\abs{\frac{\sqrt{n_2}(\wt g(z)-g_n(z))}{v_z}-\mathbb B_n(z)}
=o_P\p{(\log n)^{-1/2}},
\qquad
\sup_{z\in[0,1)}\abs{\frac{\wh v_z}{v_z}-1}=o_P\p{\frac1{\log n}}.
\label{eq:psim-process-approximation}
\end{equation}
\item With $C_b=0$, the intervals \eqref{eq:psim-link-band} cover $g_n$ simultaneously on $[0,1)$ with probability tending to $1-\alpha$, and the same holds for $g_0$ if $nK^{-(2\beta+1)}\log n\to0$. For a sufficiently large $C_b$, they cover $g_0$ simultaneously on $[0,1)$ with asymptotic probability at least $1-\alpha$.
\item The maximum half-width of the intervals is $O_P(K^{-\beta}+\sqrt{K\log n/n})$. For $3/2<\beta\le2$, the choice $K\asymp(n/\log n)^{1/(2\beta+1)}$ is allowed and gives the order $(\log n/n)^{\beta/(2\beta+1)}$.
\end{enumerate}
Parts (ii) and (iii) also hold when the supremum that defines $c_{1-\alpha}^*$ is taken over a finite set that contains a point within circular distance $n^{-1}$ of every $z\in[0,1)$. When $d$ is fixed, the theorem also holds for the tolerance zero, for which $\wh m_z=\wh H^{-1}\wh a_z$ with probability tending to one.
\end{theorem}

For $x=(x_1,v)$ in $\mathcal D=[0,1)\times[-1,1]^{d-1}$, let $z_0(x)$ and $\wh z(x)$ be the values modulo one of the index $x_1+w^\top v$ at $w=w_0$ and at the component $w$ of $\wh\theta$. We estimate $f_0(x)=g_0(z_0(x))$ by $\wt g(\wh z(x))$.

\begin{corollary}[Uniform confidence band for the periodic single-index regression function]
\label[corollary]{cor:psim-surface}
Under the conditions of Theorem~\ref{thm:psim-link-band}, we have
\begin{equation}
\sup_{x\in\mathcal D}\abs{
\frac{\sqrt{n_2}(\wt g(\wh z(x))-g_n(z_0(x)))}
     {\wh v_{\wh z(x)}}-\mathbb B_n(z_0(x))}
=o_P\p{(\log n)^{-1/2}},
\label{eq:psim-surface-process}
\end{equation}
and parts (ii) and (iii) of that theorem hold for the intervals \eqref{eq:psim-link-band} evaluated at $\wh z(x)$, $x\in\mathcal D$, with $g_n(z_0(x))$ and $f_0(x)$ in place of $g_n(z)$ and $g_0(z)$.

Suppose that the disturbances are Gaussian with a fixed variance and independent of $X$ and that $c_F\le c_0L_g$ with $c_0$ as in Theorem~\ref{thm:psim-estimation}. For every band that covers $f_0$ on $\mathcal D$ with asymptotic probability at least $1-\alpha$ uniformly over the regression functions of Assumption~\ref{ass:psim} with $w_0=0$, there is a $c>0$ such that the supremum over these functions of the probability that the maximum width on $\mathcal D$ is at least $c(\log n/n)^{\beta/(2\beta+1)}$ is bounded away from zero.
\end{corollary}

The estimators in the numerical experiments are computed by iterative methods, with penalty weights and tolerances that depend on the data. The following corollary gives conditions under which the results hold for such estimators.

\begin{corollary}[Estimators computed from the data]
\label[corollary]{cor:psim-computed}
Lemma~\ref{thm:psim-pilot} also holds for every measurable $\wh w$ with $\norm{\wh w}_1\le R_w$ at which the objective of the preliminary estimator is at most its value at $w_0$. Under the conditions of Theorem~\ref{thm:psim-link-band}, its conclusions and those of the first part of Corollary~\ref{cor:psim-surface} also hold with the following changes.
\begin{enumerate}[label=(\roman*),leftmargin=2.2em]
\item The minimizer $\wh\theta$ is replaced by any measurable $(a,w)\in\Theta_n$ such that, for a fixed $C$ and with probability tending to one,
\begin{equation}
\norm{\Pn^{(2)}\sqb{B(Z_w)\p{Y-a^\top B(Z_w)}}}_\infty\le C\frac{(\log n)^{5/2}}{\sqrt n}.
\label{eq:psim-link-score}
\end{equation}
This condition holds if $a$ satisfies the first-order conditions of the penalized problem for the given $w$, with penalty levels for the elements of $a$ that may depend on the data and are at most the right-hand side of \eqref{eq:psim-link-score}.
\item The linear program \eqref{eq:dantzig-direction} is replaced by the minimization of $\norm{Dm}_1$ subject to $\norm{D^{-1}(\wh Hm-\wh a_z)}_\infty\le\mu_z$, where the diagonal matrix $D$ and $\mu_z$ may depend on the data and satisfy the following conditions with probability tending to one. The diagonal elements of $D$ lie between two positive constants, and, for all $z\in[0,1)$, the solution $m_{0,z}$ of \eqref{eq:population-direction} is feasible and $\mu_z\le C\mu_n$.
\end{enumerate}
\end{corollary}

\subsection{Basis Functions and Population Quantities}

In the rest of this appendix, $C$ and $c$ denote positive constants that depend only on $\tau$ and on the constants in the assumptions and in the definitions of the estimators, and may change from line to line. For $t\in\R$ and an integer $k$, let $d_K(t,k)=\min_{m\in\mathbb Z}\abs{t-k-mK}$ be the distance on the circle of circumference $K$.

\begin{lemma}[Periodic basis functions]
\label[lemma]{lem:psim-basis}
\begin{enumerate}[label=(\roman*),leftmargin=2.2em]
\item We have $B_k\ge0$, $\sum_kB_k=K^{1/2}$, $\int_0^1B_k=K^{-1/2}$, and $\abs{B_k^{(r)}(z)}\le CK^{r+1/2}e^{-cd_K(Kz,k)}$ for $0\le r\le4$.
\item We have $c\norm u_2^2\le u^\top Au\le\norm u_2^2$ for $u\in\R^K$ and $\abs{(A^{-1})_{kl}}\le Ce^{-cd_K(k,l)}$.
\item Under \eqref{eq:psim-link}, $\norm{g_n^{(r)}-g_0^{(r)}}_\infty\le CK^{r-\beta}$ for $r=0,1$ and $\norm{g_n^{(r)}}_\infty\le CK^{r-\beta}$ for $r=2,3$.
\end{enumerate}
\end{lemma}

\begin{proof}
(i) Let $T(u)=(1-\abs u)_+$ and $q_\tau=\rho_\tau''$, which is the density of the logistic distribution with scale $\tau$. Since $F(u+1)-2F(u)+F(u-1)=\int T(t)F''(u-t)dt$ for smooth $F$, $\nu_\tau$ is the convolution of $T$ and $q_\tau$, which is nonnegative with integral one. The integer translates of $T$ reproduce constants and linear functions, and $q_\tau$ is symmetric, so that
\begin{equation}
\sum_{j\in\mathbb Z}\nu_\tau(u-j)=1,
\qquad
\sum_{j\in\mathbb Z}j\nu_\tau(u-j)=u.
\label{eq:psi-reproduction}
\end{equation}
Since $\rho_\tau(u)=u_++\tau\log(1+e^{-\abs u/\tau})$ and the second difference of $u_+$ vanishes for $\abs u\ge1$, we have $\abs{\nu_\tau^{(r)}(u)}\le Ce^{-\abs u/\tau}$ for $r\le4$. Summation over $m$ in \eqref{eq:periodic-units} gives (i).

(ii) By (i), the elements of $A$ are nonnegative, its row sums equal one, and $A_{kl}\le Ce^{-cd_K(k,l)}$, which gives the upper bound. The $m$th Fourier coefficient of $u^\top B$ is $K^{-1/2}\wh\nu_\tau(2\pi m/K)\sum_ku_ke^{-2\pi imk/K}$, where the Fourier transform $\wh\nu_\tau(\omega)=(\sin(\omega/2)/(\omega/2))^2\pi\tau\omega/\sinh(\pi\tau\omega)$ is bounded away from zero on $[-\pi,\pi]$. By Parseval's identity, the squared absolute coefficients at $K$ consecutive integers $m$ with $\abs m\le K/2$ sum to at least $c\norm u_2^2$, which gives the lower bound.

For the inverse, let $D=I-A$, so that $\norm D_{\op}\le1-c_1$ for some $c_1>0$ and $A^{-1}=\sum_{m\ge0}D^m$. For small $c_2>0$, the norm $\max_k\sum_l\abs{D_{kl}}e^{c_2d_K(k,l)}$ is bounded, and it is submultiplicative by the triangle inequality for $d_K$. Hence, we have $\abs{(D^m)_{kl}}\le\min\cb{(1-c_1)^m,C^me^{-c_2d_K(k,l)}}$. The second bound for $m$ up to a small multiple of $d_K(k,l)$ and the first bound for larger $m$ prove the claim.

(iii) Let $\wt g_n=K^{-1/2}\sum_kg_0(k/K)B_k$ and, for fixed $z$, let $\pi_z(y)=g_0(z)+g_0'(z)(y-z)$. By \eqref{eq:psi-reproduction}, $\sum_{k\in\mathbb Z}\pi_z(k/K)\nu_\tau(Ky-k)=\pi_z(y)$, so that, for $r\le3$,
\begin{equation*}
\wt g_n^{(r)}(z)-\pi_z^{(r)}(z)=K^r\sum_{k\in\mathbb Z}\p{g_0(k/K)-\pi_z(k/K)}\nu_\tau^{(r)}(Kz-k),
\end{equation*}
and $\abs{g_0(k/K)-\pi_z(k/K)}\le L_gK^{-\beta}\abs{k-Kz}^\beta$ gives the bounds in (iii) for $\wt g_n$. The difference $g_n-\wt g_n$ is the projection of $g_0-\wt g_n$. Its coefficients $A^{-1}\int_0^1B(g_0-\wt g_n)$ are at most $CK^{-1/2-\beta}$ by (i) and (ii), and $\sum_k\abs{B_k^{(r)}}\le CK^{r+1/2}$ bounds its $r$th derivative by $CK^{r-\beta}$.
\end{proof}

By part (i), the rows of $\int_0^1B^{(r)}(z)B^{(r)}(z)^\top dz$ have $\ell_1$ norms at most $CK^{2r}$. For $\norm u_2\le1$ and $r\le2$, we therefore have
\begin{equation}
\norm{(u^\top B)^{(r)}}_\infty\le CK^{r+1/2},
\qquad
\int_0^1\bigp{(u^\top B)^{(r)}(z)}^2dz\le CK^{2r}.
\label{eq:psim-unit-bounds}
\end{equation}

\begin{lemma}[Population score, Hessian and influence functions]
\label[lemma]{lem:psim-population}
Suppose Assumption~\ref{ass:psim} holds.
\begin{enumerate}[label=(\roman*),leftmargin=2.2em]
\item We have $PU_{\theta_0}=0$, and $G_0$ and $H_0$ are block diagonal with the block $A$ for the link coefficients and the blocks $\frac13P\sqb{g_n'(Z_0)^2}I$ and $\frac13(P\sqb{g_n'(Z_0)^2}-P\sqb{r_0g_n''(Z_0)})I$ for $w$, respectively. For large $K$, their eigenvalues lie between two positive constants.
\item For the estimand $f_0(x_z)$, the vector $m_{0,z}$ with the subvector $A^{-1}B(z)$ for the link coefficients and zeros for $w$ solves \eqref{eq:population-direction}. We have $\abs{(A^{-1}B(z))_k}\le C\sqrt Ke^{-cd_K(Kz,k)}$, $\norm{m_{0,z}}_1\le C\sqrt K$ and $P\abs{m_{0,z}^\top J_0(X)}\le C$.
\item Under the variance bounds of Assumption~\ref{ass:sample}, $cK\le v_z^2\le CK$ uniformly in $z$.
\end{enumerate}
\end{lemma}

\begin{proof}
(i) We have $U_{\theta_0}=J_0(X)(\eps+r_0(X))$ with $J_0(X)=(B(Z_0)^\top,g_n'(Z_0)V^\top)^\top$ and $\E\sqb{\eps\mid X}=0$. Since $Z_0$ modulo one is uniform and independent of $V$, the definition of $g_n$ gives $P\sqb{B(Z_0)r_0}=0$, and $\E\sqb V=0$ gives $P\sqb{g_n'(Z_0)r_0V}=0$. The second derivatives of $f_\theta$ at $\theta_0$ are zero for two link coefficients, $B_k'(Z_0)V_j$ for $a_k$ and $w_j$, and $g_n''(Z_0)V_jV_l$ for $w_j$ and $w_l$. With $\E\sqb{VV^\top}=I/3$, the same independence gives the form of $G_0$ and $H_0=G_0-P\sqb{r_0K_0}$. By Lemma~\ref{lem:psim-basis}(iii), $P\sqb{g_n'(Z_0)^2}$ converges to $\int_0^1g_0'^2$, which is at most $L_g^2$ and at least $8\pi^2c_F^2$ by Parseval's identity, and integration by parts gives $\abs{P\sqb{r_0g_n''(Z_0)}}=\abs{\int_0^1(g_0'-g_n')g_n'}\le CK^{1-\beta}$. Lemma~\ref{lem:psim-basis}(ii) bounds the eigenvalues of $A$.

(ii) Since $f_\theta(x_z)=a^\top B(z)$ for every $\theta$, the gradient $J_\theta(x_z)$ has the subvector $B(z)$ for the link coefficients and zeros for $w$, and it equals $H_0m_{0,z}$. Lemma~\ref{lem:psim-basis}(i) and (ii) bound the elements of $A^{-1}B(z)$, and $P\abs{m_{0,z}^\top J_0(X)}\le\norm{A^{-1}B(z)}_1\max_k\int_0^1B_k\le C$.

(iii) Since $\psi_z=B(z)^\top A^{-1}B(Z_0)(\eps+r_0)$ and $\E\sqb{\eps\mid X}=0$, $v_z^2=P\psi_z^2$ lies between constant multiples of $P\sqb{(B(z)^\top A^{-1}B(Z_0))^2}=B(z)^\top A^{-1}B(z)$ and hence of $\norm{B(z)}_2^2$, which is at most $CK$. By Lemma~\ref{lem:psim-basis}(i), $\sum_kB_k(z)=\sqrt K$ and a fixed number of indices contributes at least half of this sum, so $\norm{B(z)}_2^2\ge cK$ by the Cauchy--Schwarz inequality.
\end{proof}

By this lemma, the bounds in Assumption~\ref{ass:restricted-eigenvalues} hold for every vector when $K$ is large, and \eqref{eq:dagger-envelope} holds for the link with a constant $L_s$.

\subsection{Proofs of the Estimation Results}

The following inequality bounds sample averages uniformly in $w$.

\begin{lemma}[Maximal inequality over $\ell_2$ and $\ell_1$ balls]
\label[lemma]{lem:psim-maximal}
Suppose Assumption~\ref{ass:psim} holds, and let $\mathcal T$ be the set of $t=(u,b,w)$ with $u\in\R^K$, $\norm u_2\le1$, $\norm{b-b_*}_1\le r$ and $\norm{w-w_*}_1\le r$ for fixed $b_*,w_*\in\R^{d-1}$. Let $\xi$ be a function of $Z$ with $P\xi^2<\infty$, and let the functions $G_t$ of $X$ satisfy, for all $t,t'\in\mathcal T$,
\begin{equation*}
\abs{G_t(X)-G_{t'}(X)}\le a_1\norm{u-u'}_2+a_2\p{\abs{(b-b')^\top V}+\abs{(w-w')^\top V}}.
\end{equation*}
Then, for every $t_*\in\mathcal T$ and a numerical constant $C$,
\begin{equation*}
\E\sqb{\sup_{t\in\mathcal T}\abs{(\Pn-P)\sqb{\xi(G_t-G_{t_*})}}}\le C(P\xi^2)^{1/2}\frac{a_1\sqrt K+a_2r\sqrt{\log(2d)}}{\sqrt n}.
\end{equation*}
\end{lemma}

\begin{proof}
Let $\gamma\sim N(0,I_K)$ and $\gamma_i,\gamma_i',\gamma_i''\sim N(0,1)$, $i\le n$, be independent of each other and of the data. By symmetrization \citep[Proposition 4.11 and Exercise 5.5]{Wainwright2019highdimensional}, it suffices to bound the expected supremum of $\abs{S(t)}$ for $S(t)=\frac1n\sum_{i=1}^n\gamma_i\xi_i(G_t-G_{t_*})(X_i)$. Conditionally on the data, the variance of $S(t)-S(t')$ is at most that of the increment of
\begin{equation*}
\p{\frac3n}^{1/2}\p{a_1\norm\xi_{n,2}\gamma^\top u+\frac{a_2}{\sqrt n}\sum_{i=1}^n\xi_i(\gamma_i'b+\gamma_i''w)^\top V_i}.
\end{equation*}
By the Sudakov--Fernique inequality \citep[Theorem 5.27]{Wainwright2019highdimensional}, the conditional expectation of $\sup_tS(t)$ is at most that of the supremum of this process, which is at most $Cn^{-1/2}\norm\xi_{n,2}(a_1\sqrt K+a_2r\sqrt{\log(2d)})$ because the elements of $n^{-1/2}\sum_i\gamma_i'\xi_iV_i$ are Gaussian with variances at most $\norm\xi_{n,2}^2$. Since $S(t_*)=0$ and $-S$ has the distribution of $S$, the expectation of $\sup_t\abs{S(t)}$ is at most twice that of $\sup_tS(t)$, and $\E\sqb{\norm\xi_{n,2}}\le(P\xi^2)^{1/2}$.
\end{proof}

\begin{proof}[Proof of Lemma~\ref{thm:psim-pilot}]
Let $M(w)=P\sqb{Ye^{-2\pi iZ_w}}$ and $\Delta=w-w_0$ with $\norm w_1\le R_w$. Since $Z_0$ modulo one is uniform and independent of $V$, $M(w)=\wh g_0(1)\prod_j\operatorname{sinc}(2\pi\Delta_j)$ with $\operatorname{sinc}(t)=\sin(t)/t$ and $\operatorname{sinc}(0)=1$. The inequalities $\operatorname{sinc}^2(t)\le1-\min\cb{t^2,1}/4$, $1-e^{-y}\ge e^{-1/4}y$ for $0\le y\le1/4$, and $\norm\Delta_2\le R_w+B_w$ give
\begin{equation*}
\abs{M(w_0)}^2-\abs{M(w)}^2\ge c_F^2\p{1-e^{-\min\cb{4\pi^2\norm\Delta_2^2,1}/4}}\ge\kappa_1\norm\Delta_2^2.
\end{equation*}

Let $E(w)=M^{(1)}(w)-M(w)$. The real and imaginary parts of $E(w)$ and of $b^\top\nabla E(w)$ with $\norm b_1\le1$ are centered averages of $Y$ times functions that satisfy the condition of Lemma~\ref{lem:psim-maximal} with $K=1$, $a_1=0$, $a_2\le C$ and $r\le C$, and at a fixed $(b,w)$ they are $O_P(n^{-1/2})$. Hence, we have $\sup_{\norm w_1\le R_w}(\abs{E(w)}+\norm{\nabla E(w)}_\infty)=O_P(\sqrt{\log(dn)/n})=o_P(\lambda_1)$. Since $\abs{M^{(1)}}^2-\abs M^2=2\operatorname{Re}(\overline ME)+\abs E^2$, $M$ and its gradient are bounded in the sup norm, and $\sup_w\abs{E(w)}\le\Pn^{(1)}\abs Y+P\abs Y=O_P(1)$, the values of this difference at $w$ and at $w_0$ differ by at most $(\lambda_1/2)\norm\Delta_1$ for all $w$ with $\norm w_1\le R_w$, with probability tending to one.

Let $w=\wh w$ and $S=\supp(w_0)$. The definition of $\wh w$ and the two bounds give
\begin{equation*}
\kappa_1\norm\Delta_2^2-\frac{\lambda_1}2\norm\Delta_1\le\abs{M^{(1)}(w_0)}^2-\abs{M^{(1)}(\wh w)}^2\le\lambda_1(\norm{w_0}_1-\norm{\wh w}_1)\le\lambda_1(\norm{\Delta_S}_1-\norm{\Delta_{S^c}}_1),
\end{equation*}
and therefore $\kappa_1\norm\Delta_2^2+(\lambda_1/2)\norm{\Delta_{S^c}}_1\le(3\lambda_1/2)\norm{\Delta_S}_1$. This gives $\norm\Delta_2\le3\sqrt{s_w}\lambda_1/(2\kappa_1)$ and $\norm\Delta_1\le4\norm{\Delta_S}_1\le4\sqrt{s_w}\norm\Delta_2$, which proves \eqref{eq:psim-pilot-rate}.
\end{proof}

In the rest of this appendix, $\Pn$ denotes the empirical distribution $\Pn^{(2)}$ of the second half of the sample.

\begin{proof}[Proof of Theorem~\ref{thm:psim-estimation}]
(i) By Lemma~\ref{thm:psim-pilot}, $\norm{\wh w-w_0}_1\le\rho_n/2$ with probability tending to one. Then $\theta_0\in\Theta_n$, and the set $\mathcal W=\cb{w:\norm{w-w_0}_1\le2\rho_n}$ contains $w$ for all $(a,w)\in\Theta_n$. For $a\in\R^K$ and $w\in\mathcal W$, let $\Delta=\theta-\theta_0=(\Delta_a,\Delta_w)$, $s=\Delta_a^\top B$, $D=\Delta_w^\top V$ and $e_w=g_n(Z_w)-g_n(Z_0)$, so that
\begin{equation}
f_\theta(X)-f_{\theta_0}(X)=s(Z_w)+e_w,
\qquad
\abs{e_w}\le C\abs D\le C\rho_n.
\label{eq:psim-decomposition}
\end{equation}
Condition \eqref{eq:psim-growth} implies $K\rho_n\to0$.

\paragraph{Population second moment.}
By Lemma~\ref{lem:psim-basis}(iii) and \eqref{eq:psim-link}, $\abs{e_w-g_n'(Z_w)D}\le C(K^{1-\beta}+\rho_n^{\beta-1})\abs D$. Since $Z_w$ modulo one is uniform and independent of $V$, $\E\sqb V=0$ and $\E\sqb{D^2}=\norm{\Delta_w}_2^2/3$, we have
\begin{equation*}
P\sqb{(s(Z_w)+g_n'(Z_w)D)^2}=\Delta_a^\top A\Delta_a+\frac13\norm{\Delta_w}_2^2\int_0^1g_n'(z)^2dz,
\end{equation*}
and Lemma~\ref{lem:psim-population}(i) gives $P\sqb{(f_\theta-f_{\theta_0})^2}\ge\kappa_2\norm\Delta_2^2$ for a constant $\kappa_2>0$ and all large $n$.

\paragraph{Deviations from the expectations.}
Let $\eta_n=((K+\log(dn))/n)^{1/2}$. By \eqref{eq:psim-unit-bounds} and \eqref{eq:psim-decomposition}, Lemma~\ref{lem:psim-maximal} with $r=2\rho_n$ and $\xi=1$ or $\xi=u_0$ applies to the following functions, which vanish at $w=w_0$, and gives, uniformly over $\norm u_2\le1$ and $w\in\mathcal W$,
\begin{equation*}
\begin{aligned}
(\Pn-P)\sqb{(u^\top B(Z_w))^2-(u^\top B(Z_0))^2}&=O_P(K^2\rho_n\eta_n)=o_P(1),\\
(\Pn-P)\sqb{u^\top B(Z_w)e_w}&=O_P(K^{1/2}\rho_n\eta_n)=o_P(\sqrt K\lambda),\\
(\Pn-P)\sqb{u_0u^\top(B(Z_w)-B(Z_0))}&=O_P(K^{3/2}\rho_n\eta_n)=o_P(\sqrt K\lambda),\\
(\Pn-P)\sqb{e_w^2}\quad\text{and}\quad(\Pn-P)\sqb{u_0e_w}&=O_P(\rho_n\lambda)=o_P(K\lambda^2).
\end{aligned}
\end{equation*}
The last expressions follow from \eqref{eq:psim-growth} and $\rho_n\le C\bar s_w(\log n)^2\lambda$. Moreover, $\norm{(\Pn-P)\sqb{B(Z_0)B(Z_0)^\top}}_{\op}=o_P(1)$ by Lemma 6.2 of \citet{Belloni2015somenew}, because $\norm{B(z)}_2^2\le CK$ and $K\log K/n\to0$, and $\norm{(\Pn-P)\sqb{u_0B(Z_0)}}_2=O_P(\sqrt{K/n})=o_P(\sqrt K\lambda)$. By \eqref{eq:psim-decomposition}, these bounds give, uniformly over $a\in\R^K$ and $w\in\mathcal W$,
\begin{align*}
\abs{(\Pn-P)\sqb{(f_\theta-f_{\theta_0})^2}}&\le o_P(1)\norm\Delta_2^2+o_P(\sqrt K\lambda)\norm\Delta_2+o_P(K\lambda^2),\\
\abs{(\Pn-P)\sqb{u_0(f_\theta-f_{\theta_0})}}&\le o_P(\sqrt K\lambda)\norm\Delta_2+o_P(K\lambda^2).
\end{align*}

\paragraph{Expectation of $u_0(f_\theta-f_{\theta_0})$.}
Let $g=a^\top B$ and $\varphi(t)=\int_0^1(g_0-g_n)(z)g(z+t)dz$. Since $\E\sqb{\eps\mid X}=0$ and $g_0-g_n$ is orthogonal to the basis functions, $P\sqb{u_0(f_\theta-f_{\theta_0})}=\E\sqb{\varphi(D)}$ and $\varphi(0)=0$. Integration by parts gives $\abs{\varphi''(t)}=\abs{\int_0^1(g_0-g_n)'(z)g'(z+t)dz}\le CK^{1-\beta}(1+K\norm{\Delta_a}_2)$. Since $\E\sqb D=0$ and $\norm{\Delta_w}_2\le2\rho_n$, a second-order expansion yields
\begin{equation*}
\abs{P\sqb{u_0(f_\theta-f_{\theta_0})}}\le CK^{1-\beta}(1+K\norm{\Delta_a}_2)\norm{\Delta_w}_2^2=o(1)\norm\Delta_2^2.
\end{equation*}

\paragraph{Conclusion.}
Let $\theta=\wh\theta$ and $S=\supp(\theta_0)$, so that $\abs S\le K+s_w\le2K$ for large $n$. By the definition of $\wh\theta$,
\begin{equation}
\frac12\Pn\sqb{(f_{\wh\theta}-f_{\theta_0})^2}\le\Pn\sqb{u_0(f_{\wh\theta}-f_{\theta_0})}+C\lambda\norm{\Delta_S}_1-c\lambda\norm{\Delta_{S^c}}_1.
\label{eq:psim-basic-inequality}
\end{equation}
The preceding bounds give, with probability tending to one,
\begin{equation*}
\frac{\kappa_2}4\norm\Delta_2^2+c\lambda\norm{\Delta_{S^c}}_1\le C\lambda\norm{\Delta_S}_1+\sqrt K\lambda\norm\Delta_2+K\lambda^2\le C\sqrt K\lambda\norm\Delta_2+K\lambda^2.
\end{equation*}
This proves the bounds on $\Delta$, and $\norm{f_{\wh\theta}-f_0}_{P_X,2}\le\norm{r_0}_\infty+C\norm\Delta_2\le CK^{-\beta}+C\norm\Delta_2$ gives the last bound in \eqref{eq:psim-oracle}.

(ii) For this $K$, $K^3/n\asymp K^{-2(\beta-1)}/\log n$ and $K^{-1}\le K^{-(\beta-1)}$, so the assumption on $\bar s_w$ implies \eqref{eq:psim-growth}, and \eqref{eq:psim-oracle} gives \eqref{eq:psim-minimax-upper}. For the lower bound, let $w_0=0$ and $g_*(z)=4c_F\cos(2\pi z)$, whose first Fourier coefficient is $2c_F$. For small $c_0$, its norms in \eqref{eq:psim-link} sum to at most $L_g/2$. Let $F_\xi$, $\xi\in\Xi$, be the functions of Lemma~\ref{lem:besov-codebook}(iii) for $t=1$ and $b=1/m_n$, where $m_n$ is as in the proof of Lemma~\ref{lem:minimax-estimation-lower} for $\beta_*=\beta$ and $t=\overline\rho=\sigma=1$. For a constant $c_2\in(0,1]$, let $g_\xi=g_*+c_2F_\xi$ on $[0,1)$, extended periodically. The derivatives of $F_\xi$ of order $r\le2$ are at most $Cb^{\beta-r}$, so that every $g_\xi$ satisfies \eqref{eq:psim-link} for small $c_2$ and large $n$. The squared distances between the functions $x\mapsto g_\xi(x_1)$ in $\norm\cdot_{P_X,2}$ lie between $c_1c_2^2b^{2\beta}/8$ and $c_1c_2^2b^{2\beta}$ with the constant $c_1$ of that lemma, and Fano's inequality, applied as in the proof of Lemma~\ref{lem:minimax-estimation-lower}, gives \eqref{eq:psim-minimax-lower}.
\end{proof}

\subsection{Proofs of the Results on Inference}

Under the conditions of Theorem~\ref{thm:psim-link-band}, let $t_n=(\log n)^{5/2}/\sqrt n$. Then \eqref{eq:psim-growth} holds, $\lambda$ and $\rho_n$ are at most $Ct_n$, and $K^2t_n\le n^{-c}$ for large $n$. By Theorem~\ref{thm:psim-estimation}, with probability tending to one, every point $\theta=(a,w)$ of the segment between $\theta_0$ and $\wh\theta$ satisfies
\begin{equation}
\norm{a-a_0}_1\le CKt_n,
\qquad
\norm{a-a_0}_2\le C\sqrt Kt_n,
\qquad
\norm{w-w_0}_1\le Ct_n.
\label{eq:psim-segment}
\end{equation}

\begin{lemma}[Empirical Hessian near $\theta_0$]
\label[lemma]{lem:psim-hessian}
Under the conditions of Theorem~\ref{thm:psim-link-band}, with probability tending to one, $\norm{\Pn U_{\theta_0}}_\infty\le Ct_n$, and, uniformly over all $\theta$ that satisfy \eqref{eq:psim-segment}, the elements of $\Pn H_Z(\theta)-H_0$ are at most $CK^2t_n$ in absolute value, those in the columns for the link coefficients are at most $CKt_n$, and those for two link coefficients $a_k$ and $a_l$ are at most $CKt_ne^{-cd_K(k,l)}$.
\end{lemma}

\begin{proof}
Let $g=a^\top B$, $\Delta_a=a-a_0$, $s=\Delta_a^\top B$ and $D=(w-w_0)^\top V$, so that $\abs D\le Ct_n$ and $\norm{s^{(r)}}_\infty\le CK^{r+1}t_n$ for $r\le1$ by \eqref{eq:psim-unit-bounds}.

\paragraph{Averages.}
By Bernstein's inequality \citep[Proposition 2.10]{Wainwright2019highdimensional} and Assumption~\ref{ass:disturbances}, a collection of at most $n^C$ functions $F$ of $X$ satisfies, with probability tending to one,
\begin{equation}
\abs{(\Pn-P)F}+\abs{\Pn\sqb{\eps F}}
\le C\p{\norm F_{P,2}\sqrt{\frac{\log n}n}+\norm F_\infty\frac{\log n}n}
\label{eq:psim-concentration}
\end{equation}
simultaneously. Since $PU_{\theta_0}=0$, this gives the bound on $\Pn U_{\theta_0}$. Let $E_k=e^{-cd_K(KZ_0,k)}$. Since $Kt_n\to0$, Lemma~\ref{lem:psim-basis}(i) bounds $\abs{B_k^{(r)}(Z_0+t)}$ by $CK^{r+1/2}E_k$ for $\abs t\le Ct_n$, and $PE_k\le C/K$ and \eqref{eq:psim-concentration} give $\max_k\Pn E_k\le C/K$. The averages of $\abs{B_k^{(r)}(Z_w)}$ and $\abs{(B_kB_l)^{(r)}(Z_w)}$ are therefore at most $CK^{r-1/2}$ and $CK^r$, and replacing $Z_0$ by $Z_w$ in the average of one of these functions changes it by at most $Ct_n$ times the bound for the next derivative.

For $r=1,2$ and a product $q(V)$ of at most two elements of $V$, we also have, uniformly in $k$ and $w$,
\begin{equation}
\abs{\Pn\sqb{\eps q(V)B_k^{(r)}(Z_w)}}\le CK^rt_n.
\label{eq:psim-noise}
\end{equation}
To show this, we expand $B_k^{(r)}(Z_w)$ around $Z_0$ to the second order. By \eqref{eq:psim-concentration}, the average with $B_k^{(r)}(Z_0)$ is at most $CK^r(\log n/n)^{1/2}$, and the term with $DB_k^{(r+1)}(Z_0)$, which is linear in $w-w_0$, is at most $Ct_nK^{r+1}(\log n/n)^{1/2}$. The remainder is at most $Ct_n^2K^{r+3/2}\max_i\abs{\eps_i}$, which is $O_P(t_n^2K^{r+3/2}\sqrt{\log n})$.

\paragraph{Columns for the link coefficients.}
The element of $\Pn H_Z(\theta)$ for $a_k$ and $a_l$ is $\Pn\sqb{B_kB_l(Z_w)}$. It differs from $A_{kl}$ by at most $C(K\log n/n)^{1/2}$ at $w=w_0$, and the change to $Z_w$ is at most $CKt_n$. Both bounds hold with the additional factor $e^{-cd_K(k,l)}$, because $E_kE_l\le e^{-cd_K(k,l)/2}(E_kE_l)^{1/2}$. Since $Y-f_\theta(X)=\eps+g_0(Z_0)-g(Z_w)$ and $g=g_n+s$, the element for $w_j$ and $a_k$ is
\begin{equation*}
\Pn\sqb{V_j\p{(B_ks)'(Z_w)+(B_kg_n')(Z_w)+(g_n(Z_w)-g_0(Z_0))B_k'(Z_w)-\eps B_k'(Z_w)}},
\end{equation*}
and the corresponding element of $H_0$ is zero. The last term is bounded by \eqref{eq:psim-noise}. The functions $V_j(B_kB_l)'(Z_0)$, $V_jB_k(Z_0)g_n'(Z_0)$ and $V_jr_0B_k'(Z_0)$ have mean zero because $\E\sqb{V_j}=0$, and \eqref{eq:psim-concentration} bounds their averages by $CK^{3/2}t_n$, $Ct_n$ and $Ct_n$. The changes from $Z_0$ to $Z_w$ are at most $CK^2t_n$ for the first function and $CK^{1/2}t_n$ for the others, and $\abs{g_n(Z_w)-g_n(Z_0)}\le Ct_n$ contributes at most $CK^{1/2}t_n$. The first function is multiplied by $\Delta_{a,l}$ and summed over $l$, which gives at most $CK^3t_n^2\le CKt_n$.

\paragraph{Elements for $w$.}
The element for $w_j$ and $w_l$ is $\Pn\sqb{V_jV_l(g'(Z_w)^2-(\eps+g_0(Z_0)-g(Z_w))g''(Z_w))}$. For $\theta=\theta_0$, \eqref{eq:psim-concentration} bounds its difference from the element of $H_0$ by $CKt_n$. The change in the first term is at most $CK^2t_n$, because $\abs{g'(Z_w)-g_n'(Z_0)}\le CK^2t_n$. In the second term, we have $g''=g_n''+s''$. Since $\abs{g_n''(Z_w)-g_n''(Z_0)}\le CK^{3-\beta}t_n$ and $\abs{g_0(Z_0)-g(Z_w)-r_0}\le CKt_n$, the change in the part with $g_n''$ is at most $CK^{3-\beta}t_n$. For the part with $s''=\sum_k\Delta_{a,k}B_k''$, \eqref{eq:psim-noise} gives $\abs{\Pn\sqb{\eps V_jV_ls''(Z_w)}}\le\norm{\Delta_a}_1CK^2t_n\le CK^3t_n^2$, and
\begin{equation*}
\abs{\Pn\sqb{V_jV_l(g_0(Z_0)-g(Z_w))s''(Z_w)}}\le C(K^{-\beta}+Kt_n)\norm{\Delta_a}_1\max_k\Pn\abs{B_k''(Z_w)}\le C(K^{-\beta}+Kt_n)K^{5/2}t_n.
\end{equation*}
All these bounds are at most $CK^2t_n$.
\end{proof}

\begin{proof}[Proof of Theorem~\ref{thm:psim-link-band}]
All bounds below hold uniformly in $z$.

\paragraph{Solution of the linear program.}
Since $\wh a_z=J_0(x_z)=H_0m_{0,z}$ and $m_{0,z}$ is zero for $w$, Lemma~\ref{lem:psim-hessian} gives $\norm{\wh Hm_{0,z}-\wh a_z}_\infty\le CKt_n\norm{m_{0,z}}_1\le CK^{3/2}t_n\le\mu_n$ for large $n$, so that $m_{0,z}$ is feasible. Let $d_z=\wh m_z-m_{0,z}$, and let $T_z$ be the set of the link coefficients with $d_K(Kz,k)\le C\log n$, where $C$ is so large that the $\ell_1$ norm of $m_{0,z}$ outside $T_z$ is at most $n^{-1}$. Since $\norm{\wh m_z}_1\le\norm{m_{0,z}}_1$, we have $\norm{d_z}_1\le2\norm{d_{z,T_z}}_1+2n^{-1}\le C\log n\norm{d_z}_\infty+2n^{-1}$. The rows of $H_0^{-1}$ have bounded $\ell_1$ norms by Lemmas~\ref{lem:psim-basis}(ii) and~\ref{lem:psim-population}(i), so that $\norm{d_z}_\infty\le C\norm{H_0d_z}_\infty\le C(2\mu_n+K^2t_n\norm{d_z}_1)$. As $K^2t_n\log n\to0$, these inequalities give
\begin{equation}
\sup_z\norm{\wh m_z-m_{0,z}}_1\le C\mu_n\log n.
\label{eq:psim-direction-error}
\end{equation}

For fixed $d$, Lemma~\ref{lem:psim-hessian} bounds the $\ell_1$ norms of the columns of $\wh H-H_0$ by $CK^2t_n$ and those of the columns for the link coefficients by $CKt_n$. Since the columns of $H_0^{-1}$ have bounded $\ell_1$ norms and $K^2t_n\to0$, $\wh H$ is then invertible, and the columns of its inverse also have bounded $\ell_1$ norms. The only feasible point for the tolerance zero is $\wh H^{-1}\wh a_z$, and $\wh H^{-1}\wh a_z-m_{0,z}=-\wh H^{-1}(\wh H-H_0)m_{0,z}$ has $\ell_1$ norm at most $CKt_n\norm{m_{0,z}}_1\le CK^{3/2}t_n$. Hence \eqref{eq:psim-direction-error} also holds in this case with $\mu_n=K^{3/2}(\log n)^3/\sqrt n$, and the rest of the proof uses the linear program only through this bound with this $\mu_n$.

\paragraph{Linearization.}
Let $\Delta=\wh\theta-\theta_0$ and $\bar H=\int_0^1\Pn H_Z(\theta_0+u\Delta)du$. Since $f_\theta(x_z)$ is linear in $\theta$ with gradient $H_0m_{0,z}$ and $\Pn U_{\wh\theta}=\Pn U_{\theta_0}-\bar H\Delta$, we have
\begin{equation}
\wt g(z)-g_n(z)-\Pn\psi_z
=m_{0,z}^\top(H_0-\bar H)\Delta+(\wh m_z-m_{0,z})^\top\Pn U_{\wh\theta}.
\label{eq:psim-link-score-expansion}
\end{equation}
By \eqref{eq:psim-segment} and Lemma~\ref{lem:psim-hessian}, the first term is at most $C\norm{m_{0,z}}_1Kt_n\norm\Delta_1\le CK^{5/2}t_n^2$, because $m_{0,z}$ is zero for $w$ and $H_0-\bar H$ is symmetric, and $\norm{\Pn U_{\wh\theta}}_\infty\le Ct_n+\norm{\bar H}_{\max}\norm\Delta_1\le CKt_n$. With \eqref{eq:psim-direction-error}, the right-hand side of \eqref{eq:psim-link-score-expansion} is at most $CK\mu_nt_n\log n$, which is $o(\sqrt{K/(n\log n)})$ because $K\le n^{1/4-c}$.

\paragraph{Gaussian approximation.}
The proofs of Theorems~\ref{thm:process-approximation}, \ref{thm:multiplier-process} and~\ref{thm:uniform-band} use the assumptions of Theorem~\ref{thm:bahadur} only through the linearization, for which we have \eqref{eq:psim-link-score-expansion}. We verify the other conditions for $n_2$ observations, $\cX=\cb{x_z:0\le z\le1}$ and $f_0^\dagger(x_z)=g_n(z)$. The columns of $O_n$ are the unit vectors for the link coefficients, so that $k_n=K$ and $\alpha_{x_z}=A^{-1}B(z)$. By Lemmas~\ref{lem:psim-basis} and~\ref{lem:psim-population}, $\norm{m_{0,z}}_1/v_z\le C$, $\norm{m_{0,z}}_2/v_z$ lies between positive constants, $\norm{J_0(X)}_\infty\le C\sqrt K$, and $\zeta_0=0$. Since $\norm{A^{-1}(B(z)-B(z'))}_1$ and $\abs{v_z-v_{z'}}$ are at most $CK^{3/2}\abs{z-z'}$, we have
\begin{equation}
\norm{\frac{m_{0,z}}{v_z}-\frac{m_{0,z'}}{v_{z'}}}_1\le CK\abs{z-z'},
\label{eq:psim-loading-lipschitz}
\end{equation}
also with the circular distance in place of $\abs{z-z'}$. This verifies Assumption~\ref{ass:process}. Since $\norm{B(z)}_\infty\le C\sqrt K$ and $\norm A_{\op}\le1$, \eqref{eq:projected-moment-bounds} gives $\beta_{\infty,n}\le CK^{3/2}$, and \eqref{eq:linf-coupling-rate} holds with the sequence $(\log n)^{1/2}$ because $K^3(\log n)^5/n\to0$. Theorem~\ref{thm:process-approximation} gives the first part of \eqref{eq:psim-process-approximation}.

\paragraph{Multiplier process.}
We bound the quantities in \eqref{eq:influence-error-process}. The bounds in the proof of Lemma~\ref{lem:psim-hessian} imply $\norm{f_{\wh\theta}-f_{\theta_0}}_\infty\le CKt_n$, $\max_k\norm{B_k(Z_w)}_{n,2}\le C$ at the component $w$ of $\wh\theta$ and $\max_i\abs{u_{0,i}}=O_P(\sqrt{\log n})$, and they bound the changes of $B_k(Z_w)$ in the norm $\norm\cdot_{n,2}$ and of $g'(Z_w)$ in the sup norm between $\theta_0$ and $\wh\theta$ by $CKt_n$ and $CK^2t_n$. Hence, we have $\delta_U\le CK^2t_n\sqrt{\log n}$ and $\wh\sigma_U\le C\sqrt{\log n}$, and with \eqref{eq:psim-direction-error}, $\bar e_n\le C(K^{-1/2}\mu_n\log n+K^2t_n)\sqrt{\log n}\le n^{-c}$ for large $n$. By \eqref{eq:matrix-rate}, $\epsilon_{\Omega,n}=O_P(\sqrt{K(\log n)^2/n})$, and $\lambda_{\min}(\Omega_n)\ge\underline\sigma^2\lambda_{\min}(A)\ge c$. Condition \eqref{eq:multiplier-rate} therefore holds with the sequence $(\log n)^{1/2}$, Theorem~\ref{thm:multiplier-process} applies, and \eqref{eq:variance-process-bound} gives the second part of \eqref{eq:psim-process-approximation}.

\paragraph{Coverage and width.}
With $g_n$ in place of $g_0$, the approximation bias is zero and the remainder satisfies \eqref{eq:band-remainder-process}, so that the proof of the first part of Theorem~\ref{thm:uniform-band} gives the coverage of $g_n$ for $C_b=0$. Since $\abs{g_0-g_n}\le CK^{-\beta}$, the coverage of $g_0$ for large $C_b$ follows. If $nK^{-(2\beta+1)}\log n\to0$, the approximation bias $g_0-g_n$ also satisfies \eqref{eq:band-remainder-process}, and Theorem~\ref{thm:uniform-band} applies to $g_0$ with $C_b=0$. Its third part and $v_z\le C\sqrt K$ give the width.

By \eqref{eq:psim-loading-lipschitz} and $\norm{\mathcal N_n}_\infty=O_P(\sqrt{\log n})$, we have, for circular distances up to $\varepsilon_n$,
\begin{equation}
\sup\abs{\mathbb B_n(z)-\mathbb B_n(z')}=O_P(K\varepsilon_n\sqrt{\log n}).
\label{eq:psim-oscillation}
\end{equation}
The same bound holds for the copy of $\mathbb B_n$ in Theorem~\ref{thm:multiplier-process}. With $\varepsilon_n=n^{-1}$, it is $o_P((\log n)^{-1/2})$, and the proof of Theorem~\ref{thm:uniform-band} applies with the supremum over the finite set.
\end{proof}

\begin{proof}[Proof of Corollary~\ref{cor:psim-surface}]
By \eqref{eq:psim-segment}, the circular distance between $\wh z(x)$ and $z_0(x)$ is at most $Ct_n$ for every $x\in\mathcal D$. Since $\sup_z\abs{\mathbb B_n(z)}=O_P(\sqrt{\log n})$, the first approximation in \eqref{eq:psim-process-approximation} also holds with $\wh v_z$ in place of $v_z$, and we evaluate it at $\wh z(x)$. Replacing $g_n(\wh z(x))$ by $g_n(z_0(x))$ changes the left-hand side by at most $C(n/K)^{1/2}t_n=C(\log n)^{5/2}K^{-1/2}$, and replacing $\mathbb B_n(\wh z(x))$ by $\mathbb B_n(z_0(x))$ changes it by $O_P(Kt_n\sqrt{\log n})$ by \eqref{eq:psim-oscillation}. Both are $o_P((\log n)^{-1/2})$, which proves \eqref{eq:psim-surface-process}. Since $z_0(x_z)=z$, the supremum of $\abs{\mathbb B_n(z_0(x))}$ over $\mathcal D$ equals that of $\abs{\mathbb B_n(z)}$ over $[0,1)$, and the argument for the coverage and the width in the preceding proof applies.

For the lower bound, let $g_*$ be as in the proof of Theorem~\ref{thm:psim-estimation}, let $\phi$ be a smooth function supported in $(0,1)$ with $0\le\phi\le1$ and maximum one, and let $h=c_1(\log n/n)^{1/(2\beta+1)}$. For small $c_2$ and large $n$, the links $z\mapsto g_*(z)+c_2h^\beta\phi((z-u)/h)$ on $[0,1)$ with $u\in h\mathbb Z$ and $[u,u+h]\subset[0,1]$, extended periodically, satisfy \eqref{eq:psim-link}. Since adding $g_*$ changes neither the divergences between the distributions nor the differences between the functions, the proof of the second part of Theorem~\ref{thm:function-minimax-band} with $\bar t_*=1$ and $c_2h^\beta$ in place of $h^{\gamma_*}$ applies for small $c_1$, and Lemma~\ref{lem:band-testing} gives the claim.
\end{proof}

\begin{proof}[Proof of Corollary~\ref{cor:psim-computed}]
The proof of Lemma~\ref{thm:psim-pilot} uses the definition of $\wh w$ only through the comparison of the objective with its value at $w_0$.

\paragraph{Part (i).}
The proofs of Theorem~\ref{thm:psim-link-band} and Corollary~\ref{cor:psim-surface} use $\wh\theta$ only through \eqref{eq:psim-segment}, which we verify for $(a,w)$. The last bound in \eqref{eq:psim-segment} follows from Lemma~\ref{thm:psim-pilot} and $\rho_n\le Ct_n$. Let $\wh A_w=\Pn\sqb{B(Z_w)B(Z_w)^\top}$. By the proof of Lemma~\ref{lem:psim-hessian}, its elements differ from those of $A$ by at most $CKt_ne^{-cd_K(k,l)}$. Since the rows of $A^{-1}$ have bounded $\ell_1$ norms by Lemma~\ref{lem:psim-basis}(ii) and $Kt_n\to0$, $\wh A_w$ is invertible and the rows of its inverse have bounded $\ell_1$ norms. We have
\begin{equation*}
\wh A_w(a-a_0)=\Pn\sqb{B(Z_w)\p{Y-g_n(Z_w)}}-\Pn\sqb{B(Z_w)\p{Y-a^\top B(Z_w)}},
\end{equation*}
and the second term is at most $Ct_n$ in the sup norm by \eqref{eq:psim-link-score}. In the first term, $Y-g_n(Z_w)=\eps+r_0(X)+g_n(Z_0)-g_n(Z_w)$. With $B(Z_0)$ in place of $B(Z_w)$, the average of $\eps+r_0(X)$ times this vector is at most $Ct_n$ by Lemma~\ref{lem:psim-hessian}. The expansion used for \eqref{eq:psim-noise}, with $r=0$, bounds the change in the term with $\eps$ by $Ct_n$, and the change in the term with $r_0$ is at most $CK^{-\beta}K^{1/2}t_n$. Finally, $\abs{g_n(Z_0)-g_n(Z_w)}\le Ct_n$ and $\Pn\abs{B_k(Z_w)}\le CK^{-1/2}$. Hence, we have $\norm{a-a_0}_\infty\le Ct_n$, which gives the first two bounds in \eqref{eq:psim-segment}.

\paragraph{Part (ii).}
The proof of \eqref{eq:psim-direction-error} uses three properties of the linear program. The vector $m_{0,z}$ is feasible, $\norm{\wh Hm-\wh a_z}_\infty\le C\mu_n$ holds for every feasible $m$, and $\norm{\wh m_z}_1\le\norm{m_{0,z}}_1$. The first two hold by assumption. In place of the third, we have $\norm{D\wh m_z}_1\le\norm{Dm_{0,z}}_1$, which gives $\norm{d_z}_1\le C\norm{d_{z,T_z}}_1+Cn^{-1}$ by the bounds on the diagonal elements of $D$. The rest of the proof is unchanged.
\end{proof}

\begin{lemma}[Finite neural network]
\label[lemma]{lem:psim-finite}
Theorem~\ref{thm:psim-estimation}(i), the bound \eqref{eq:psim-minimax-upper}, Theorem~\ref{thm:psim-link-band}, and the first part of Corollary~\ref{cor:psim-surface} also hold when the estimators are computed with the finite neural network of Definition~\ref{def:psim-network}, with $\theta_0$, $g_n$, $v_z$ and $\mathbb B_n$ as defined above.
\end{lemma}

\begin{proof}
For $\norm w_1\le R_w+1$ and $x\in\mathcal D$, the index lies in $[-R_w-1,R_w+2)$, and the arguments of $\nu_\tau$ in the omitted terms of \eqref{eq:periodic-units} are at least $K$ in absolute value. By the exponential bound on $\nu_\tau^{(r)}$ in the proof of Lemma~\ref{lem:psim-basis}, the values of the two neural networks and their derivatives in $\theta$ of order at most two differ by at most $C(1+\norm a_1)K^4e^{-cK}$. Since \eqref{eq:psim-growth} implies $K/\log n\to\infty$, this is smaller than every power of $n^{-1}$ for $\norm a_1\le n$.

The penalized objective of the finite neural network at $\theta_0$ is $O_P(1)$, so its minimizer satisfies $\norm{\wh\theta}_1=O_P(\lambda^{-1})$, and the value of the objective in \eqref{eq:psim-estimator} at this minimizer exceeds that at $\theta_0$ by at most $n^{-1}$ with probability tending to one. The proof of Theorem~\ref{thm:psim-estimation}(i) applies with the additional term $n^{-1}=o(K\lambda^2)$ in \eqref{eq:psim-basic-inequality}. In the proofs of the results on inference, the elements of the score, of the Hessian and of the gradient at $x_z$, which does not depend on $\theta$ for either neural network, change by at most $n^{-1}$, and the bounds that these proofs use remain valid with other constants.
\end{proof}

\section{Hessian and Gauss--Newton Matrix in the Debiasing Step}
\label{supp:full-hessian}

The Gauss--Newton matrix $G_0$ omits the second derivatives of the neural network from the Hessian $H_0$ and equals $H_0$ in the exactly sparse model by \eqref{eq:exact-hessian}. When $f_0\ne f_{\theta_0}$, debiasing with $G_0$ can leave a first-order bias (Theorem~\ref{thm:gn-failure}), and the resulting confidence band can have asymptotic coverage below its nominal level (Corollary~\ref{cor:gn-function}).

\subsection{Bias of Debiasing with the Gauss--Newton Matrix}

Let $B_0=P\sqb{r_0K_0}$, so that $H_0=G_0-B_0$ by \eqref{eq:misspecified-hessian}. If $m_{0,t}^{G}$ solves $G_0m_{0,t}^{G}=a_{0,t}$, its residual in \eqref{eq:population-direction} is $a_{0,t}-H_0m_{0,t}^{G}=B_0m_{0,t}^{G}$, and the linearization of the debiased estimator \eqref{eq:onestep} with $m_{0,t}^{G}$ in place of $\wh m_t$ contains the additional term $(m_{0,t}^{G})^\top B_0(\wh\theta-\theta_0)$. This term is negligible if $\norm{B_0m_{0,t}^{G}}_\infty\norm{\wh\theta-\theta_0}_1=o_P(v_t/\sqrt n)$. Otherwise it can be of the same order as the standard error, as the following theorem shows.

\begin{theorem}[First-order bias of debiasing with the Gauss--Newton matrix]
\label[theorem]{thm:gn-failure}
Let $f_\theta$ be twice continuously differentiable in $\theta\in\R^2$, let both elements of $\theta_0$ be nonzero, and let $f_\theta$, $\theta_0$ and the distribution of $(X,Y)$ not depend on $n$. Suppose that $P\sqb{J_0r_0}=0$, that $G_0$ and $H_0$ are positive definite, and that $\Omega_0=\Var(J_0(X)u_0)$ is finite. Let $\lambda_n=c_\lambda/\sqrt n$ with $c_\lambda>0$, and suppose that $\wh\theta\to_P\theta_0$ and $\norm{\Pn U_{\wh\theta}-\lambda_n\sgn(\wh\theta)}_2=o_P(n^{-1/2})$, where $\sgn(\theta)$ is the vector of the signs of the elements of $\theta$. Suppose also that $\Pn\nabla_\theta U_\theta$ converges in probability to $P\nabla_\theta U_\theta$ uniformly on a neighborhood of $\theta_0$ and that the limit is continuous at $\theta_0$. Then $\wt\theta_H=\wh\theta+H_0^{-1}\Pn U_{\wh\theta}$ and $\wt\theta_G=\wh\theta+G_0^{-1}\Pn U_{\wh\theta}$ satisfy
\begin{align}
\sqrt n(\wt\theta_H-\theta_0)
&=H_0^{-1}\sqrt n\Pn U_{\theta_0}+o_P(1),\nonumber\\
\sqrt n(\wt\theta_G-\theta_0)
&=H_0^{-1}\sqrt n\Pn U_{\theta_0}
-c_\lambda G_0^{-1}B_0H_0^{-1}\sgn(\theta_0)+o_P(1).
\label{eq:gn-biased}
\end{align}
The expansions also hold with consistent estimators of $H_0$ and $G_0$ in the debiasing step. If the $j$th element of the asymptotic bias in \eqref{eq:gn-biased} is nonzero and $\wh\sigma_j^2\to_Pe_j^\top H_0^{-1}\Omega_0H_0^{-1}e_j>0$, then the interval $\wt\theta_{G,j}\pm z_{1-\alpha/2}\wh\sigma_j/\sqrt n$ has asymptotic coverage strictly below $1-\alpha$ for every $0<\alpha<1$.
\end{theorem}

\begin{proof}
With probability tending to one, $\sgn(\wh\theta)=\sgn(\theta_0)$. Since $P\nabla_\theta U_\theta$ equals $-H_0$ at $\theta_0$, the condition on $\Pn U_{\wh\theta}$ and an expansion of $\Pn U_\theta$ around $\theta_0$ give
\begin{equation*}
\lambda_n\sgn(\theta_0)+o_P(n^{-1/2})
=\Pn U_{\wh\theta}=\Pn U_{\theta_0}-H_0(\wh\theta-\theta_0)+o_P(\norm{\wh\theta-\theta_0}_2).
\end{equation*}
Since $U_{\theta_0}$ has mean zero and finite variance, we have $\sqrt n\Pn U_{\theta_0}=O_P(1)$, and therefore
\begin{equation*}
\sqrt n(\wh\theta-\theta_0)
=H_0^{-1}\sqrt n\Pn U_{\theta_0}-c_\lambda H_0^{-1}\sgn(\theta_0)+o_P(1).
\end{equation*}
The debiasing steps add $c_\lambda H_0^{-1}\sgn(\theta_0)+o_P(1)$ and $c_\lambda G_0^{-1}\sgn(\theta_0)+o_P(1)$, also with estimated matrices. The identity $H_0^{-1}-G_0^{-1}=G_0^{-1}B_0H_0^{-1}$ then gives the two expansions. Finally, $\sqrt n(\wt\theta_{G,j}-\theta_{0,j})/\wh\sigma_j$ converges in distribution to a normal variable with unit variance and nonzero mean, whose absolute value is at most $z_{1-\alpha/2}$ with probability strictly below $1-\alpha$.
\end{proof}

\subsection{Confidence Bands Based on the Two Matrices}
\label{supp:gn-bands}

Consider a neural network with one hidden unit and the parameter $\theta=(a,b)$,
\begin{equation}
f_{a,b}(x)=a\rho(bx),
\qquad \rho(z)=\log(1+e^z).
\label{eq:softplus-network}
\end{equation}
For $M=H,G$, let $\wt f_M(x)=f_{\wh\theta}(x)+J_{\wh\theta}(x)^\top\wh M^{-1}\Pn U_{\wh\theta}$, where $\wh H$ is the empirical Hessian \eqref{eq:empirical-hessian} and $\wh G=\Pn\sqb{J_{\wh\theta}J_{\wh\theta}^\top}$. Let $\wh\Omega$ be the sample covariance matrix of $U_{\wh\theta}(Z_i)$, let $\wh V=\wh H^{-1}\wh\Omega\wh H^{-1}$, and let $\wh v_x^2=J_{\wh\theta}(x)^\top\wh VJ_{\wh\theta}(x)$. For an interval $I$, let $\wh q_\alpha$ be the $(1-\alpha)$ quantile of $\sup_{x\in I}\abs{J_{\wh\theta}(x)^\top\Xi^*}/\wh v_x$ given the data, where $\Xi^*\sim N(0,\wh V)$.

\begin{corollary}[Coverage of the confidence bands based on the two matrices]
\label[corollary]{cor:gn-function}
In the neural network \eqref{eq:softplus-network}, let $\theta_0=(1,1)$, let $X$ be uniform on $[-1,1]$, and let the disturbance be standard Gaussian and independent of $X$. Let $\wh\theta$ minimize $Q_n$ over $[-2,2]^2$ with $\lambda_n=c_\lambda/\sqrt n$ and $c_\lambda>0$ fixed. There is a smooth regression function $f_0$ equal to $f_{\theta_0}$ on $I=[-1/4,1/4]$ such that, for every $0<\alpha<1$, the asymptotic simultaneous coverage of the band $\wt f_M(x)\pm\wh q_\alpha\wh v_x/\sqrt n$, $x\in I$, is $1-\alpha$ for $M=H$ and strictly below $1-\alpha$ for $M=G$. The maximum width of the bands is of order $n^{-1/2}$ in probability. The same conclusions hold if the minimization over $b$ is restricted to a grid on $[-2,2]$ with spacing at most $n^{-1}$.
\end{corollary}

\begin{proof}
Let $q(x)=x^2\rho''(x)$. The elements of $J_0(x)$ are $\rho(x)$ and $x\rho'(x)$. At zero, $\rho(x)$, $x\rho'(x)$ and $q(x)$ and their first two derivatives equal $(\log2,1/2,1/4)$, $(0,1/2,1/2)$ and $(0,0,1/2)$, so these analytic functions are linearly independent on any open interval. Let $\eta$ be a smooth nonnegative function on $[-1,1]$ that vanishes on $I$ and is positive on an open interval, let $\Pi_\eta$ be the projection in $L_2(\eta dP_X)$ onto the span of the elements of $J_0$, and let $f_0=f_{\theta_0}+r$ with $r=h\eta(q-\Pi_\eta q)$ and $h>0$. Then, we have $P\sqb{J_0r}=0$ and $\beta=P\sqb{rq}=hP\sqb{\eta(q-\Pi_\eta q)^2}>0$, and $G_0$ is positive definite.

We verify the conditions of Theorem~\ref{thm:gn-failure}. For $h=0$, the population loss over $[-2,2]^2$ has the unique minimizer $\theta_0$, because the value $a\log2$ and the derivative $ab/2$ of $f_{a,b}$ at zero equal those of $f_{1,1}$ only for $(a,b)=(1,1)$, and its Hessian at $\theta_0$ is $G_0$. The loss and its first two derivatives change uniformly by $O(h)$, and the score at $\theta_0$ remains zero. For a small fixed $h$, the loss is therefore strictly convex near $\theta_0$ and, by compactness, exceeds its value at $\theta_0$ by a positive constant elsewhere, so $\theta_0$ is the unique minimizer and $H_0$ is positive definite. Uniform convergence of $Q_n$ gives $\wh\theta\to_P\theta_0$, so that, with probability tending to one, $\wh\theta$ is an interior point with nonzero elements and satisfies $\Pn U_{\wh\theta}=\lambda_n\sgn(\wh\theta)$. The uniform law of large numbers for $\nabla_\theta U_\theta$ and $J_\theta J_\theta^\top$ on $[-2,2]^2$ gives the remaining conditions and the consistency of $\wh H$ and $\wh G$.

The asymptotic bias $-\delta$ in \eqref{eq:gn-biased} is nonzero. The second derivative of $f_{a,b}$ in $a$ is zero and its mixed derivative at $\theta_0$ is the second element of $J_0$, so $P\sqb{J_0r}=0$ gives $B_0=\beta e_2e_2^\top$ and, with $\mathbf 1=(1,1)^\top$,
\begin{equation*}
\delta=c_\lambda G_0^{-1}B_0H_0^{-1}\mathbf 1
=c_\lambda\beta(e_2^\top H_0^{-1}\mathbf 1)G_0^{-1}e_2,
\qquad
e_2^\top H_0^{-1}\mathbf 1
=\frac{P\sqb{\rho(X)(\rho(X)-X\rho'(X))}}{\det H_0}.
\end{equation*}
The last expression is positive, because $\rho(x)>\max\cb{x,0}$ and $0<\rho'(x)<1$ imply $\rho(x)>x\rho'(x)$.

Since $f_0=f_{\theta_0}$ on $I$ and the derivatives of the neural network in its parameter are bounded, Taylor expansions around $\theta_0$ and Theorem~\ref{thm:gn-failure} show that $\sqrt n(\wt f_H-f_0)$ and $\sqrt n(\wt f_G-f_0)$ converge in distribution, as processes on $I$, to $J_0(x)^\top\Xi$ and $J_0(x)^\top(\Xi-\delta)$ with $\Xi\sim N(0,V)$ and $V=H_0^{-1}\Omega_0H_0^{-1}$. Here $V$ is nonsingular because $\Omega_0=G_0+P\sqb{r^2J_0J_0^\top}$. Let $v_x^2=J_0(x)^\top VJ_0(x)$ and $N_I(u)=\sup_{x\in I}\abs{J_0(x)^\top u}/v_x$, which is a norm because $J_0(0)$ and $J_0(x)$ span $\R^2$ for $x\ne0$, and let $q_\alpha$ be the $(1-\alpha)$ quantile of $N_I(\Xi)$. Since $\wh V\to_PV$ and $J_{\wh\theta}\to_PJ_0$ uniformly on $I$ and the distribution function of $N_I(\Xi)$ is continuous and strictly increasing on $(0,\infty)$, we have $\wh v_x\to_Pv_x$ uniformly on $I$ and $\wh q_\alpha\to_Pq_\alpha$. The two bands therefore have the stated width and the asymptotic coverages $\Pp(N_I(\Xi)\le q_\alpha)=1-\alpha$ and $\Pp(N_I(\Xi-\delta)\le q_\alpha)$. By Anderson's inequality, $g(t)=\Pp(N_I(\Xi-t\delta)\le q_\alpha)$ is nonincreasing in $t\ge0$. Since $g$ is real analytic and tends to zero as $t\to\infty$, it is not constant on $[0,1]$, and $g(1)<g(0)=1-\alpha$.

Finally, the grid search computes, at each grid point $b$, the minimizer of $Q_n$ over $a\in[-2,2]$, a soft-thresholded and truncated least squares coefficient, and selects the grid point with the smallest objective. The selected point is consistent by uniform convergence. With probability tending to one, the Hessian of $Q_n$ near $\theta_0$ is bounded and uniformly positive definite. Since the gradient of $Q_n$ is zero at $\wh\theta$, rounding the second element of $\wh\theta$ to the grid increases $Q_n$ by $O_P(n^{-2})$. The selected point is therefore within $O_P(n^{-1})$ of $\wh\theta$ and satisfies the conditions of Theorem~\ref{thm:gn-failure}, so the previous arguments apply.
\end{proof}

\section{Debiased Inference at a Global Minimizer}
\label{supp:global-fit}

This appendix concerns the debiased estimator computed from a global minimizer $\wh\theta$ in Theorem~\ref{thm:besov-global-penalty}. In the Gaussian submodel of the following proposition, the bound on the empirical score in Assumption~\ref{ass:rsc} fails at the penalty level of that theorem for every deterministic sequence of parameters whose neural networks converge to $f_0$ in $L_2(P_X)$. Throughout, $\wh f=F_{\wh\theta}$ and $J_\theta=\nabla_\theta F_\theta$, and the score $U_\theta$, the Hessian $\wh H$, the vector $\wh m_x$ and the debiased estimator $\wt f(x)$ are defined by \eqref{eq:score}, \eqref{eq:empirical-hessian}, \eqref{eq:dantzig-direction} and \eqref{eq:onestep} with $F_\theta$ in place of $f_\theta$.

\begin{proposition}[Empirical score at the penalty level $(\log n)^2/n$]
\label[proposition]{prop:global-reference-score}
In Theorem~\ref{thm:besov-global-penalty}, let $N=N_n\to\infty$ and suppose the output bias, the scalar added in the last affine map, is an element of $\theta$ that appears in no other position of the neural network. Let the disturbances be independent $N(0,\sigma^2)$ variables, independent of the covariates, with $\sigma>0$. Suppose $P_X(\ell+2\eta\le f_0(X)\le u-2\eta)\ge p_0$ for fixed $\eta,p_0>0$. For every deterministic parameter sequence $\theta_{0,n}$ satisfying $\norm{F_{\theta_{0,n}}-f_0}_{P_X,2}\to0$ and every fixed $c>0$, we have
\begin{equation*}
\Pp\p{\norm{(\Pn-P)U_{\theta_{0,n}}}_\infty\le c\lambda_n}\longrightarrow0
\qquad\text{for }\lambda_n=(\log n)^2/n .
\end{equation*}
\end{proposition}

\begin{proof}
We bound the element of the empirical score for the output bias. Let $z_n(x)$ be the output of the neural network at $\theta_{0,n}$ before the map $C_\tau$ is applied, so that $F_{\theta_{0,n}}=C_\tau(z_n)$ and the derivative of $F_{\theta_{0,n}}(x)$ with respect to the output bias is $d_n(x)=C_\tau'(z_n(x))$. The map $C_\tau$ differs from the clipping to $[\ell,u]$ by at most $\tau\log2$. Since $C_\tau'(v)=\rho_\tau'(v-\ell)-\rho_\tau'(v-u)$, we have, for every $h>0$,
\begin{equation}
\abs{C_\tau'(v)-1}\le2e^{-h/\tau}
\qquad\text{for }v\in[\ell+h,u-h].
\label{eq:output-clip-interior}
\end{equation}

By the convergence in $L_2(P_X)$, $F_{\theta_{0,n}}(X)$ lies in $[\ell+\eta,u-\eta]$ with probability at least $p_0-o(1)$. On this event, $z_n(X)$ lies in $[\ell+\eta/2,u-\eta/2]$ and \eqref{eq:output-clip-interior} gives $d_n(X)\ge1/2$ for large $n$, because $\tau\to0$. With probability tending to one, at least $np_0/4$ observations satisfy this bound. The element of $(\Pn-P)U_{\theta_{0,n}}$ for the output bias is then, conditionally on the covariates, Gaussian with variance $\sigma^2n^{-2}\sum_i d_n(X_i)^2\ge\sigma^2p_0/(16n)$. For any conditional mean, it lies in $[-c\lambda_n,c\lambda_n]$ with probability at most $C\sqrt n\lambda_n$, which tends to zero.
\end{proof}

Every global minimizer, however, satisfies $\norm{\Pn U_{\wh\theta}}_\infty\le\lambda_n$ by the first-order condition. This bound and the bound on the $L_2$ norm of $\wh f-f_0$ in Theorem~\ref{thm:besov-global-penalty} control the estimation error of the debiased estimator at each point and uniformly over a set of points. For a nonempty set $T\subseteq[a_0,b_0]^{d_0}$ and $h>0$, let $B(x,h)=\cb{y\in[a_0,b_0]^{d_0}:\norm{y-x}_\infty\le h}$ and
\begin{equation*}
m_T(h)=\inf_{x\in T}P_X(B(x,h)),\qquad
\omega_{g,T}(h)=\sup\cb{\abs{g(y)-g(x)}:x\in T,y\in B(x,h)}.
\end{equation*}
Since $\rho_\tau$ and $C_\tau$ are $1$-Lipschitz, $\omega_{\wh f,T}(h)$ is at most $h/(b_0-a_0)$ times the product of the norms $\norm\cdot_{\infty\to\infty}$ of the estimated weight matrices.

\begin{proposition}[Pointwise and uniform rates of convergence of the debiased estimator at a global minimizer]
\label[proposition]{prop:global-function-error}
In Theorem~\ref{thm:besov-global-penalty}, let $T\subseteq[a_0,b_0]^{d_0}$ be nonempty and let $h>0$ satisfy $m_T(h)>0$. Then, we have
\begin{equation}
\sup_{x\in T}\abs{\wt f(x)-f_0(x)}
\le \omega_{\wh f,T}(h)+\omega_{f_0,T}(h)
+\frac{\norm{\wh f-f_0}_{P_X,2}}{\sqrt{m_T(h)}}
+\lambda_n\sup_{x\in T}\norm{\wh m_x}_1 .
\label{eq:global-corrected-function-error}
\end{equation}
Let $R_n$ be the bound in \eqref{eq:besov-global-risk}, and suppose that $R_n\to0$ and, for constants $c,d_T>0$ and $0<a\le1$, that $m_T(h)\ge ch^{d_T}$ for small $h$, $\omega_{\wh f,T}(h_n)+\omega_{f_0,T}(h_n)=O_P(h_n^a)$ at $h_n=R_n^{1/(2a+d_T)}$, and $\sup_{x\in T}\norm{\wh m_x}_1=O_P(M_n)$. Then, we have
\begin{equation*}
\sup_{x\in T}\abs{\wt f(x)-f_0(x)}=O_P\p{R_n^{a/(2a+d_T)}+\lambda_n M_n}.
\end{equation*}
\end{proposition}

\begin{proof}
Since the minimization in \eqref{eq:besov-global-objective} is unconstrained, $\Pn U_{\wh\theta}$ belongs to $\lambda_n$ times the subdifferential of the $\ell_1$ norm at $\wh\theta$, so that $\abs{\wt f(x)-\wh f(x)}=\abs{\wh m_x^\top\Pn U_{\wh\theta}}\le\lambda_n\norm{\wh m_x}_1$. For $y\in B(x,h)$, the triangle inequality bounds $\abs{\wh f(x)-f_0(x)}$ by the sum of the two moduli and $\abs{\wh f(y)-f_0(y)}$. Averaging over $y\in B(x,h)$ under $P_X$ and applying the Cauchy--Schwarz inequality to the last term gives \eqref{eq:global-corrected-function-error}. By Theorem~\ref{thm:besov-global-penalty} and Markov's inequality, $\norm{\wh f-f_0}_{P_X,2}=O_P(\sqrt{R_n})$, and the rate of convergence follows for $h=h_n$.
\end{proof}

The next proposition holds for every estimator and shows that a normal approximation centered at the regression function at a fixed point cannot hold uniformly over a H\"older class if the estimator converges at the rate $n^{-1/2}$ when $f_0=0$.

\begin{proposition}[Normal approximation at a fixed point, uniformly over a class]
\label[proposition]{prop:global-pointwise-obstructions}
Let $X$ be uniformly distributed on $[0,1]^d$, let the disturbances be $N(0,\sigma^2)$ with $\sigma>0$ and independent of the covariates, and let $\mathcal H$ be the set of functions on $[0,1]^d$ whose H\"older norm of order $\beta$ is at most $K$, for fixed $\beta,K>0$. Fix $x_*\in[0,1]^d$, and let $\check f(x_*)$ be an estimator of $f_0(x_*)$, that is, a function of the data that does not depend on $f_0$, with $\check f(x_*)=O_P(n^{-1/2})$ under $f_0=0$. For any positive $v_n$, which may depend on the data and on $f_0$, the distribution of $(\check f(x_*)-f_0(x_*))/v_n$ does not converge to $N(0,1)$ uniformly over $f_0\in\mathcal H$.
\end{proposition}

\begin{proof}
Let $\psi$ be a smooth function supported in the unit ball of $\R^d$ with $0\le\psi\le1$ and $\psi(0)=1$, let $a_n=n^{-1/2}\log n$, and let $g_n(x)=a_n\psi((x-x_*)/(C_\psi a_n^{1/\beta}))$. For a sufficiently large constant $C_\psi$, the functions $g_n$ belong to $\mathcal H$ for all large $n$. The Kullback--Leibler divergence between the distributions of the sample under $f_0=g_n$ and $f_0=0$ is $n\norm{g_n}_{P_X,2}^2/(2\sigma^2)\le Cna_n^{2+d/\beta}$, which tends to zero, and by Pinsker's inequality the total variation distance between these distributions tends to zero. Since $\sqrt na_n\to\infty$, the probability that $\check f(x_*)<a_n$ tends to one under $f_0=0$ and hence also under $f_0=g_n$. As $g_n(x_*)=a_n$, this is the event that $(\check f(x_*)-g_n(x_*))/v_n$ is negative, whose probability would tend to $1/2$ if the normal approximation held uniformly over $\mathcal H$.
\end{proof}

The debiased estimator $\wt f(x_*)$ is such a function of the data if the rules that select the minimizer and the tolerance do not depend on $f_0$. When $\ell=-u$, we have $C_\tau(0)=0$ and $C_\tau'(0)\ne0$, so the zero parameter represents $f_0=0$. Its gradient $J_0(x)$ does not depend on $x$, its element for the output bias is $C_\tau'(0)$, and \eqref{eq:population-direction} with $\theta_0=0$ gives $\psi_x=\eps$ and $v_x=\sigma$ for every $x$. A normal approximation for $\wt f(x_*)$ at $f_0=0$ with this standard deviation, as in Corollary~\ref{cor:function-pointwise}, therefore implies $\wt f(x_*)=O_P(n^{-1/2})$ and cannot hold uniformly over $\mathcal H$ when it is centered at $f_0(x_*)$.

\section{Inference on Neural Network Weights}
\label{sec:weights}

This appendix gives confidence intervals for one element $\theta_{0,j}$ of the parameter in the exactly sparse model, in which $f_0=f_{\theta_0}$ and $\norm{\theta_0}_0\le s_n$. For the sparse linear model, \citet{VandeGeer2014onasymptoticallyoptimal} shows that the Wald interval based on the debiased Lasso is valid uniformly over sparse parameters, \citet{Jankova2018semiparametric} shows its asymptotic efficiency, and \citet{Cai2017confidenceintervals} derives the minimax expected length of a confidence interval and shows that it cannot adapt to unknown sparsity. Theorems~\ref{thm:bias-aware}, \ref{thm:efficiency} and~\ref{thm:embedded-minimax} extend these results to a weight of a neural network, and Theorem~\ref{thm:pl-minimax} concerns partially linear neural networks. Assumption~\ref{ass:sample} is not imposed, because some results use Gaussian covariates.

\subsection{Confidence Intervals and Asymptotic Efficiency}
\label{sec:parameter-inference}

For the $j$th element, the functional is $\chi_j(\theta)=\theta_j$, whose gradient is $a_{0,j}=\wh a_j=e_j$, so that $\eta_{a,n}=L_{\chi,n}=0$ in Assumptions~\ref{ass:smoothness} and~\ref{ass:empirical}. Let $\wt\theta_j=\wt\chi_j$ be the debiased estimator \eqref{eq:onestep}, and let $\cP_n(s_n)$ be a class of distributions that satisfy the exactly sparse model.

\begin{theorem}[Confidence intervals for an element of the parameter]
\label[theorem]{thm:bias-aware}
Suppose the conditions of Theorem~\ref{thm:bahadur} for the estimand $\theta_{0,j}$ and Assumption~\ref{ass:clt} hold uniformly over $\cP_n(s_n)$. Let $\overline R_n$ be a deterministic sequence such that $\mathfrak R_n\le\overline R_n$ with probability tending to one uniformly over this class. All suprema over $P$ below are over $P\in\cP_n(s_n)$.
\begin{enumerate}[label=(\roman*),leftmargin=2.2em]
\item If $\sup_P\sqrt n\overline R_n/v_j\to0$, then
\begin{equation*}
\sup_P\sup_{z\in\R}
\abs{\Pp_P\p{\sqrt n(\wt\theta_j-\theta_{0,j})/\wh v_j\le z}-\Phi(z)}\to0,
\end{equation*}
and the Wald interval $\sqb{\wt\theta_j\pm z_{1-\alpha/2}\wh v_j/\sqrt n}$ has asymptotic coverage $1-\alpha$ uniformly over the class.
\item Without the condition in (i), the interval
\begin{equation}
\cI_{n,j}^{\mathrm B}=\sqb{\wt\theta_j\pm\p{z_{1-\alpha/2}\frac{\wh v_j}{\sqrt n}+\overline R_n}}
\label{eq:bias-aware-ci}
\end{equation}
has asymptotic coverage at least $1-\alpha$ uniformly over the class. The same holds when $\wh v_j$ is replaced by a constant $\overline V\ge\sup_Pv_j$, and the consistency of $\wh v_j$ is then not required. If $\sup_P\E_P\sqb{\wh v_j}$ is bounded, the expected length of \eqref{eq:bias-aware-ci} is at most of order $n^{-1/2}+\overline R_n$.
\end{enumerate}
\end{theorem}

\begin{proof}
In the exactly sparse model, $\zeta_0=0$ and $\chi_{0,j}^\dagger=\theta_{0,j}$. By Theorem~\ref{thm:bahadur}, $\abs{\wt\theta_j-\theta_{0,j}-(\Pn-P)\psi_j}\le\overline R_n$ with probability tending to one uniformly. The Lindeberg condition gives the normal approximation to $\sqrt n(\Pn-P)\psi_j/v_j$ uniformly over the class, and the consistency of $\wh v_j$ and Slutsky's lemma prove (i). On the same event, the interval in (ii) contains $\theta_{0,j}$ whenever $\sqrt n\abs{(\Pn-P)\psi_j}\le z_{1-\alpha/2}\wh v_j$. The probability of this inequality tends to $1-\alpha$ uniformly, and its limit inferior is at least $1-\alpha$ when $\overline V$ replaces $\wh v_j$. The length follows from \eqref{eq:bias-aware-ci}.
\end{proof}

When the conditions of Proposition~\ref{prop:canonical-rate} for a remainder of order $s_n\log p_n/n$ hold uniformly, $\overline R_n$ can be taken of this order. Since $v_j$ is bounded away from zero, the condition in (i) then holds if $s_n\log p_n/\sqrt n\to0$. The penalty $\lambda_n\sum_j\omega_j\abs{\theta_j}$ with known $\omega_j>0$ is covered by applying the theorem to the parameter with elements $\omega_j\theta_j$, for which the penalty is unweighted.

When the disturbances are Gaussian, the debiased estimator is asymptotically efficient. The lower bound on the variance uses the submodel through $\theta_0$ in the direction $h_n=G_0^{-1}e_j/(e_j^\top G_0^{-1}e_j)$, which is the worst possible sub-direction of \citet[Definition~3]{Jankova2018semiparametric} for the matrix $G_0$. Their Corollary~2 gives the bound for asymptotically linear estimators under conditions that include bounds on the second derivatives of the score. The following theorem instead bounds the second derivatives of the neural network and covers every estimator that is regular along the submodel.

\begin{theorem}[Asymptotic efficiency of the debiased estimator]
\label[theorem]{thm:efficiency}
Consider the exactly sparse model with a disturbance $\eps\sim N(0,\sigma^2)$ independent of $X$, where $\sigma$ is bounded and bounded away from zero. Suppose $G_0$ is nonsingular and $v_j^2=\sigma^2e_j^\top G_0^{-1}e_j\to V\in(0,\infty)$. For $\abs r\le1$, let $\theta_{(r)}=\theta_0+rh_n/\sqrt n$ belong to $\Theta_n$ and have at most $s_n$ nonzero elements, and suppose
\begin{equation}
\Gamma_{h}=\sup_{\abs r\le1}\sup_{x\in\operatorname{supp}(P_X)}\abs{K_{\theta_{(r)}}(x)[h_n,h_n]}=o(\sqrt n),
\qquad
h_n^\top\p{\Pn(J_0J_0^\top)-G_0}h_n=o_P(1).
\label{eq:lan-conditions}
\end{equation}
\begin{enumerate}[label=(\roman*),leftmargin=2.2em]
\item With $S_n=(\sigma^2\sqrt n)^{-1}\sum_{i=1}^n\eps_iJ_0(X_i)^\top h_n$, for every $\abs r\le1$, under $\theta_0$,
\begin{equation*}
\log\frac{dP_{\theta_{(r)}}^n}{dP_{\theta_0}^n}=rS_n-\frac{r^2}{2V}+o_P(1),
\qquad
S_n\Rightarrow N(0,1/V).
\end{equation*}
\item Suppose that, for every $\abs r\le1$, $\sqrt n(T_n-\theta_{0,j}-r/\sqrt n)$ converges in distribution under $\theta_{(r)}$ to the same distribution $\mathcal L$. Then $\mathcal L$ is the convolution of $N(0,V)$ and another probability distribution, and its variance is at least $V$ if it is finite.
\item If the conditions of Theorem~\ref{thm:bahadur} hold for $\theta_{0,j}$ and $\sqrt n\mathfrak R_n\to0$, then $\wt\theta_j$ satisfies the condition in (ii) with $\mathcal L=N(0,V)$.
\end{enumerate}
\end{theorem}

\begin{proof}
For (i), let $\delta_i=f_{\theta_{(r)}}(X_i)-f_{\theta_0}(X_i)$. A Taylor expansion gives $\delta_i=rJ_0(X_i)^\top h_n/\sqrt n+\rho_i$ with $\abs{\rho_i}\le\Gamma_h/(2n)$, and the log likelihood ratio is $\sigma^{-2}\sum_i\eps_i\delta_i-(2\sigma^2)^{-1}\sum_i\delta_i^2$. Given the covariates, $\sigma^{-2}\sum_i\eps_i\rho_i$ has mean zero and variance at most $\Gamma_h^2/(4\sigma^2n)\to0$. Since $h_n^\top G_0h_n=\sigma^2/v_j^2$ and $\sum_i\rho_i^2\le\Gamma_h^2/(4n)\to0$, the second part of \eqref{eq:lan-conditions} and the Cauchy--Schwarz inequality for the cross term give $\sum_i\delta_i^2=r^2\sigma^2/v_j^2+o_P(1)$, which proves the expansion. Given the covariates, $S_n$ is centered Gaussian with variance $h_n^\top\Pn(J_0J_0^\top)h_n/\sigma^2\to_P1/V$.

For (ii), consider a subsequence along which $(\sqrt n(T_n-\theta_{0,j}),S_n)$ converges in distribution under $\theta_0$ to $(U,S)$, where $U$ has the distribution $\mathcal L$. By (i), Le Cam's third lemma, and the assumption on $T_n$, for $u\in\R$ and $\abs r\le1$,
\begin{equation*}
\E\sqb{e^{\mathrm iuU+rS-r^2/(2V)}}=e^{\mathrm iur}\E\sqb{e^{\mathrm iuU}}.
\end{equation*}
Both sides are analytic in $r$ because $S$ is Gaussian, so the identity also holds at $r=-\mathrm iuV$, where it becomes $\E\sqb{e^{\mathrm iuU}}=e^{-u^2V/2}\E\sqb{e^{\mathrm iu(U-VS)}}$. Hence $\mathcal L$ is the convolution of $N(0,V)$ and the distribution of $U-VS$.

For (iii), $H_0=G_0$ gives $m_{0,j}=G_0^{-1}e_j=(v_j^2/\sigma^2)h_n$, so $\sqrt n(\Pn-P)\psi_j=v_j^2S_n$ and, by Theorem~\ref{thm:bahadur}, $\sqrt n(\wt\theta_j-\theta_{0,j})=VS_n+o_P(1)$ under $\theta_0$. By (i) and Le Cam's third lemma, $S_n\Rightarrow N(r/V,1/V)$ under $\theta_{(r)}$, and the remainder is negligible there by contiguity. The limit is therefore $N(r,V)$.
\end{proof}

\subsection{Neural Networks That Represent Sparse Linear Functions}
\label{sec:minimax}

We construct neural networks that represent a sparse linear function and in which one weight of a prescribed layer equals its first coefficient. Lower bounds for linear regression then apply to this weight. The Softplus function $\rho(z)=\log(1+e^z)$ satisfies
\begin{equation}
\rho(z)-\rho(-z)=z,
\label{eq:supp-softplus-id}
\end{equation}
so two hidden units with the outputs $\rho(g)$ and $\rho(-g)$, which we call a pair, represent a linear function $g$ of $x$ by the difference of their outputs.

For $\beta=(\beta_1,\gamma^\top)^\top\in\R^{d_n}$ and $\ell_*\in\cb{1,\ldots,L_n+1}$, where layer $L_n+1$ is the output layer, let $\theta^{(\ell_*)}(\beta)$ be the parameter of the following neural network with hidden layers of width at least four. All biases and all weights not mentioned are zero. Every hidden layer before layer $\ell_*$ has two pairs, which represent $x_1$ and $\gamma^\top x_{-1}$. If $\ell_*\le L_n$, layer $\ell_*$ and every later hidden layer have one pair, which represents $\beta^\top x$, and the output is the difference of the last pair. If $\ell_*=L_n+1$, the output is $\beta_1$ times the difference of the pair for $x_1$ plus the difference of the pair for $\gamma^\top x_{-1}$. After the first layer, all nonzero weights are therefore $\pm1$ except for the weights $\pm\beta_1$ of layer $\ell_*$ on the pair for $x_1$. The designated weight is the weight $\beta_1$ of the first unit of layer $\ell_*$ on $x_1$, or on the first unit of the pair for $x_1$ if $\ell_*\ge2$.

\begin{lemma}[Representation of sparse linear functions]
\label[lemma]{lem:softplus-linear-embedding}
For every $\beta\in\R^{d_n}$ and $\ell_*\in\cb{1,\ldots,L_n+1}$, the neural network with the parameter $\theta^{(\ell_*)}(\beta)$ satisfies $f_{\theta^{(\ell_*)}(\beta)}(x)=x^\top\beta$ for every $x\in\R^{d_n}$. The parameter has at most $2\norm\beta_0+8L_n+4$ nonzero elements, whose absolute values are at most $\max\cb{1,\norm\beta_\infty}$.
\end{lemma}

\begin{proof}
The first claim follows from \eqref{eq:supp-softplus-id}. The first layer has at most $2\norm\beta_0+2$ nonzero weights, every other hidden layer at most eight, and the output layer at most four, and each of them is $1$, $-1$ or, up to sign, an element of $\beta$.
\end{proof}

The designated weight is not locally identified in the fully connected architecture, because a pair can be rescaled without changing the output.

\begin{proposition}[Failure of local identifiability in the fully connected architecture]
\label[proposition]{prop:embedding-nonidentifiable}
In the fully connected architecture, let $\theta_*=\theta^{(\ell_*)}(\beta)$ with $\beta_1\ne0$, and consider the pair in layer $\ell_*$ if $\ell_*\le L_n$ and the pair for $x_1$ in layer $L_n$ if $\ell_*=L_n+1$. Let $h$ equal $\theta_*$ at the incoming weights of this pair, $-\theta_*$ at its outgoing weights, and zero elsewhere. Then $h_{j_\star}\in\cb{\beta_1,-\beta_1}$ at the position $j_\star$ of the designated weight, and $J_{\theta_*}(x)^\top h=0$ for every $x$. Consequently, in the exactly sparse model at $\theta_*$ with $\E\sqb{\norm X_2^2}<\infty$, we have $H_0h=0$, the lower bound in \eqref{eq:restricted-eigenvalues} fails on $\cC(\supp(\theta_*),3)$, and $\norm{H_0m-e_{j_\star}}_\infty\ge\abs{\beta_1}/\norm h_1>0$ for every $m$, so that \eqref{eq:population-direction} has no solution for the designated weight.
\end{proposition}

\begin{proof}
For $\tau\in\R$, multiply all incoming weights of the pair by $e^\tau$ and all its outgoing weights by $e^{-\tau}$. If the pair represents $g$, every unit that receives it does so with weights $(a,-a)$ for some $a$, and the contribution $e^{-\tau}a(\rho(e^\tau g)-\rho(-e^\tau g))=ag$ does not depend on $\tau$ by \eqref{eq:supp-softplus-id}. Differentiating the output at $\tau=0$ gives $J_{\theta_*}(x)^\top h=0$. The designated weight is an incoming weight of the pair if $\ell_*\le L_n$ and an outgoing weight if $\ell_*=L_n+1$, which gives the value of $h_{j_\star}$. In the exactly sparse model, $H_0=G_0=P\sqb{J_{\theta_*}J_{\theta_*}^\top}$, so $H_0h=0$, where $\supp(h)\subseteq\supp(\theta_*)$. Finally, $\abs{\beta_1}=\abs{h^\top(H_0m-e_{j_\star})}\le\norm h_1\norm{H_0m-e_{j_\star}}_\infty$.
\end{proof}

The rescaling is excluded when the weights equal to $\pm1$ in the construction are fixed, as in the following instance of \eqref{eq:affine-architecture}.

\begin{definition}[Embedded architecture]
\label[definition]{def:embedded-architecture}
The embedded architecture $\mathsf A_n^{(\ell_*)}$ is the neural network with the parameter $\theta\in\R^{d_n}$ and the weights and biases $\theta^{(\ell_*)}(\beta)$ at $\beta=\theta$, where all biases and all weights other than $\pm\theta_1,\ldots,\pm\theta_{d_n}$ are fixed. Its designated weight is $\theta_1$, and $f_\theta(x)=\theta^\top x$ for all $\theta$ and $x$ by Lemma~\ref{lem:softplus-linear-embedding}.
\end{definition}

\subsection{Minimax Expected Length of Confidence Intervals}
\label{supp:expected-length}

We show that the interval in Theorem~\ref{thm:bias-aware}(ii) has the smallest possible order of expected length for the designated weight of the embedded architecture. For constants $M_1>1$, $M_2>0$ and $0<\sigma_*<M_2/2$, let $\cP_n^{\mathrm{emb}}(k)$ be the set of distributions of $(X,Y)$ such that $X\sim N(0,\Sigma)$, $Y=\theta^\top X+\eps$ with $\eps\sim N(0,\sigma^2)$ independent of $X$, and
\begin{equation}
\norm\theta_0\le k,
\qquad
M_1^{-1}I\preceq\Sigma\preceq M_1I,
\qquad
\norm{\Sigma^{-1}e_1}_0\le k,
\qquad
\sigma_*\le\sigma\le M_2.
\label{eq:embedded-class}
\end{equation}

\begin{theorem}[Confidence intervals for a weight of the embedded architecture]
\label[theorem]{thm:embedded-minimax}
Let $0<\alpha<1/2$ and $8\le k\le c\min\cb{d_n^\gamma,n/\log d_n}$ with $0\le\gamma<1/2$ and a constant $c>0$ that is sufficiently small given $\alpha$, $M_1$, $M_2$ and $\sigma_*$, and let $d_n\to\infty$.
\begin{enumerate}[label=(\roman*),leftmargin=2.2em]
\item Let $\cI_n$ be a confidence interval for $\theta_1$ with asymptotic coverage at least $1-\alpha$ uniformly over $\cP_n^{\mathrm{emb}}(k)$. There is a constant $c_\alpha>0$ such that, for all large $n$,
\begin{equation*}
\E_P\sqb{\operatorname{length}(\cI_n)}\ge c_\alpha\p{\frac{1}{\sqrt n}+\frac{k\log d_n}{n}}
\end{equation*}
at every $P\in\cP_n^{\mathrm{emb}}(k_0)$ with $k_0\le2\lfloor k/4\rfloor-1$, $\Sigma=I$ and $\sigma\ge2\sigma_*$.
\item Suppose $\limsup_{n\to\infty}k\log d_n/\sqrt n>0$. Let $T_n$ be an estimator of $\theta_1$ and $\wh\sigma_n>0$ a scale estimator with $\sup_{P\in\cP_n^{\mathrm{emb}}(k)}\Pp_P(\wh\sigma_n>C)\to0$ for a constant $C$. Then
\begin{equation*}
\sup_{P\in\cP_n^{\mathrm{emb}}(k)}\sup_{z\in\R}
\abs{\Pp_P\p{\sqrt n(T_n-\theta_1)/\wh\sigma_n\le z}-\Phi(z)}
\not\longrightarrow0.
\end{equation*}
\item Let $\wh\theta$ minimize \eqref{eq:pen-objective} on $\mathsf A_n^{(\ell_*)}$ over $\Theta_n=\R^{d_n}$, and let $\wt\chi$ be the debiased estimator \eqref{eq:onestep} of $\theta_1$, with $\lambda_n=\mu_n=A\sqrt{\log d_n/n}$. There are constants $A$ and $C_R$, depending only on $M_1$ and $M_2$, such that the interval
\begin{equation}
\cI_n^{\mathrm{emb}}=\sqb{\wt\chi\pm\p{z_{1-\alpha/2}\frac{M_1^{1/2}M_2}{\sqrt n}+C_R\frac{k\log d_n}{n}}}
\label{eq:embedded-ci}
\end{equation}
has asymptotic coverage at least $1-\alpha$ uniformly over $\cP_n^{\mathrm{emb}}(k)$.
\end{enumerate}
\end{theorem}

By (i) and (iii), the minimax expected length over $\cP_n^{\mathrm{emb}}(k)$ is of order $n^{-1/2}+k\log d_n/n$, and \eqref{eq:embedded-ci} attains it for a weight in any prescribed layer. This order is $n^{-1/2}$ if $k\log d_n=O(\sqrt n)$ and $k\log d_n/n$ if $\sqrt n=O(k\log d_n)$. If $k\log d_n=o(\sqrt n)$, the second term of the half-width in \eqref{eq:embedded-ci} is negligible relative to the first. If $k\log d_n/\sqrt n$ does not tend to zero, (ii) excludes a normal approximation to $\sqrt n(T_n-\theta_1)/\wh\sigma_n$ that holds uniformly over the class, for every estimator $T_n$ and every scale estimator $\wh\sigma_n$ that is bounded by a constant with probability tending to one uniformly over the class. By (i), an interval valid for the sparsity level $k$ has an expected length of at least this order also at sparser parameters, so it cannot adapt to a level $k_0$ for which $n^{-1/2}+k_0\log d_n/n$ is of smaller order. Parts (i) and (ii) also hold for every larger class and every functional that equals $\theta_1$ on $\cP_n^{\mathrm{emb}}(k)$, since their proofs use only this subclass.

\begin{proof}
In (i) and (ii), we may suppose that $k$ is divisible by four, because $4\lfloor k/4\rfloor\ge5k/8$ and $\cP_n^{\mathrm{emb}}(k)$ increases with $k$. Let $P_0$ have $\Sigma=I$, a disturbance with standard deviation $\sigma\in[2\sigma_*,M_2]$, and a coefficient vector $\theta^*$ with at most $k/2-1$ nonzero elements. We use the alternatives in the proof of Theorem 3 of \citet{Cai2017confidenceintervals} for the first coefficient, with the constant $\zeta_0$ there equal to $1/2$. Under an alternative, $\Sigma=I+e_1\delta^\top+\delta e_1^\top$, where $\delta$ has $k/4$ nonzero elements, all equal and at positions outside $\supp(\theta^*)\cup\cb{1}$, and $\norm\delta_2^2\le Ck\log d_n/n$. By that proof, the first two conditions in \eqref{eq:embedded-class} hold, the first coefficient is $\theta_1^*-a_n$, and the variance of the disturbance is $\sigma^2(1-2\norm\delta_2^2)/(1-\norm\delta_2^2)$, where
\begin{equation}
a_n=\frac{\sigma\norm\delta_2^2}{1-\norm\delta_2^2}\ge c_1\sigma\frac{k\log d_n}{n}
\label{eq:lower-separation}
\end{equation}
is the same for all alternatives. Moreover, $\Sigma^{-1}e_1=(e_1-\delta)/(1-\norm\delta_2^2)$ has $1+k/4$ nonzero elements, and the variance of the disturbance lies in $[\sigma^2/2,\sigma^2]$ for $\norm\delta_2^2\le1/3$. Hence $P_0$ and all alternatives belong to $\cP_n^{\mathrm{emb}}(k)$.

For (i), let $\alpha'=(\alpha+1/2)/2$, so that the coverage of $\cI_n$ is at least $1-\alpha'$ over the class for large $n$. The proof of their Theorem 3 uses the coverage only at $P_0$ and at the alternatives and gives $\E_{P_0}\sqb{\operatorname{length}(\cI_n)}\ge c_2\sigma k\log d_n/n$. For the term $n^{-1/2}$, we replace $\theta^*$ by $\theta^*+hn^{-1/2}e_1$ with $h=\sigma(1-2\alpha')/2$, which also gives a distribution in the class. The $L_1$ distance between the two densities of the sample is at most $h/\sigma$ by Pinsker's inequality, so Lemma 1 of \citet{Cai2017confidenceintervals} bounds the expected length under $P_0$ from below by $hn^{-1/2}(1-2\alpha'-h/\sigma)=\sigma(1-2\alpha')^2/(4\sqrt n)$.

For (ii), suppose that the normal approximation holds uniformly, let $\theta^*=0$ and fix $\sigma$. By \eqref{eq:lower-separation}, there are $b>0$ and a subsequence along which $\sqrt na_n\ge b$. Under $P_0$, $\Pp(T_n\le0)\to\Phi(0)=1/2$. Under an alternative, $\theta_1=-a_n$, and $\sqrt n(T_n+a_n)/\wh\sigma_n\le b/C$ and $\wh\sigma_n\le C$ imply $T_n\le0$, so $\Pp(T_n\le0)\ge\Phi(b/C)-o(1)$ uniformly over the alternatives and hence under their uniform mixture. This is a contradiction, because $\Phi(b/C)>1/2$ and the $\chi^2$ divergence of the mixture from the distribution of the sample under $P_0$ tends to zero by the bound given immediately before (7.20) of \citet{Cai2017confidenceintervals}, since $\gamma<1/2$ and $d_n\to\infty$.

For (iii), we apply Theorem~\ref{thm:bias-aware}(ii) with $\overline V=M_1^{1/2}M_2$. Since $f_\theta(X)=\theta^\top X$, we have $H_Z(\theta)=XX^\top$, $\wh H=\wh\Sigma=\Pn\sqb{XX^\top}$ and $L_{3,n}=0$, and the minimizer of the convex objective satisfies \eqref{eq:ideal-neural-lasso}--\eqref{eq:benchmark-one-sided-curvature} with $r_n=\infty$. The solution of \eqref{eq:population-direction} is $m_0=\Sigma^{-1}e_1$, whose support $T$ has at most $k$ elements. The elements of $X\eps$ and of $XX^\top m_0-e_1$ are centered products of two Gaussian variables whose variances are at most $\max\cb{M_1,M_2^2}$, because $\Var(X^\top m_0)=e_1^\top\Sigma^{-1}e_1\le M_1$. By Bernstein's inequality and $\log d_n\le n$, for $A$ large and with probability tending to one,
\begin{equation}
\norm{\Pn\sqb{X\eps}}_\infty\le\lambda_n/4,
\qquad
\norm{\wh\Sigma m_0-e_1}_\infty\le\mu_n/2.
\label{eq:embedded-score}
\end{equation}
The first bound gives \eqref{eq:population-score-bound}, \eqref{eq:empirical-score-bound} and \eqref{eq:score-noise} with $c_S=0$, $c_E=1/4$ and $\eta_{0,n}=\lambda_n/4$, and the second gives \eqref{eq:mu-canonical-feasible}. By Theorem 1 of \citet{Raskutti2010restricted} and the inequality $(a-b)_+^2\ge a^2/2-b^2$, with probability tending to one,
\begin{equation}
v^\top\wh\Sigma v\ge\frac{\norm v_2^2}{32M_1}-81M_1\frac{\log d_n}{n}\norm v_1^2
\qquad\text{for all }v\in\R^{d_n}.
\label{eq:supp-gaussian-re}
\end{equation}
On $\cC(S_0,3)$ and $\cC(T,1)$, we have $\norm v_1\le4\sqrt k\norm v_2$, so \eqref{eq:rsc} and \eqref{eq:direction-re} hold with $\kappa=\kappa_m=(64M_1)^{-1}$ for small $c$. Then \eqref{eq:remainder-bound} is $\mathfrak R_n=896M_1A^2k\log d_n/n$, and we take $C_R=896M_1A^2$. The influence function is $\psi=\eps X^\top\Sigma^{-1}e_1$ with $v^2=\sigma^2e_1^\top\Sigma^{-1}e_1\in[\sigma_*^2/M_1,M_1M_2^2]$, so that $v\le\overline V$. Since $\psi/v$ is the product of two independent standard Gaussian variables for every distribution in the class, the Lindeberg condition holds uniformly, and Theorem~\ref{thm:bias-aware}(ii) gives (iii).
\end{proof}

\subsection{Partially Linear Neural Networks}
\label{sec:partially-linear}

The minimax expected length has the same order when a part that is nonlinear in its parameters is added to the neural network.

\begin{definition}[Partially linear neural network]
\label[definition]{def:partially-linear}
The neural network has the input $(x,v)\in\R^{d_n}\times\R^{d_v}$ with $d_v$ fixed. It consists of the embedded architecture $\mathsf A_n^{(\ell_*)}$ with input $x$ and, in parallel units, a subnetwork $g_\eta(v)$ with the Softplus activation, fixed width and depth, and weights and biases $\eta\in\R^r$. The output unit adds the two outputs, so that $f_\theta(x,v)=\theta_L^\top x+g_\eta(v)$ with $\theta=(\theta_L^\top,\eta^\top)^\top\in\R^{d_n+r}$, and the designated weight is $\theta_{L,1}$.
\end{definition}

For a compact convex set $\mathcal E\subset\R^r$ and $\kappa_g>0$, let $\cP_n^{\mathrm{PL}}(k)$ be the set of distributions of $(X,V,Y)$ such that $X$, $V$ and $\eps$ are independent, $Y=\theta_L^\top X+g_{\eta_0}(V)+\eps$, $X\sim N(0,\Sigma)$, $\eps\sim N(0,\sigma^2)$, the conditions on $\Sigma$ and $\sigma$ in \eqref{eq:embedded-class} hold, $\norm{\theta_L}_0+\norm{\eta_0}_0\le k$, $V\sim P_V$ for a fixed $P_V$ with compact support, and $\eta_0\in\mathcal E$ satisfies
\begin{equation}
P\sqb{(g_\eta(V)-g_{\eta_0}(V))^2}\ge\kappa_g\norm{\eta-\eta_0}_2^2
\text{ for every }\eta\in\mathcal E,
\qquad
P\sqb{\nabla_\eta g_{\eta_0}(V)\nabla_\eta g_{\eta_0}(V)^\top}\succeq\kappa_gI.
\label{eq:pl-identifiability}
\end{equation}
We assume that such an $\eta_0$ exists.

\begin{theorem}[Confidence intervals in partially linear neural networks]
\label[theorem]{thm:pl-minimax}
Let $0<\alpha<1/2$ and $\max\cb{16,2r}\le k\le c\min\cb{d_n^\gamma,n/\log d_n}$ with $0\le\gamma<1/2$ and $c>0$ sufficiently small, and let $d_n\to\infty$.
\begin{enumerate}[label=(\roman*),leftmargin=2.2em]
\item If a confidence interval for $\theta_{L,1}$ has asymptotic coverage at least $1-\alpha$ uniformly over $\cP_n^{\mathrm{PL}}(k)$, the supremum of its expected length over this class is at least $c_\alpha(n^{-1/2}+k\log d_n/n)$ for all large $n$.
\item Let $\wh\theta=(\wh\theta_L^\top,\wh\eta^\top)^\top$ be a measurable minimizer of \eqref{eq:pen-objective} over $\R^{d_n}\times\mathcal E$, and let $\wt\chi$ be the debiased estimator of $\theta_{L,1}$, with $\lambda_n=\mu_n=A\sqrt{\log d_n/n}$. Let $\psi=\eps X^\top\Sigma^{-1}e_1$. There are constants $A$ and $C_R$, depending only on $(M_1,M_2,\kappa_g,g,\mathcal E,P_V)$, such that, with probability tending to one uniformly over $\cP_n^{\mathrm{PL}}(k)$,
\begin{equation}
\abs{\wt\chi-\theta_{L,1}-(\Pn-P)\psi}\le C_R\frac{k\log d_n}{n}.
\label{eq:pl-remainder}
\end{equation}
The interval \eqref{eq:embedded-ci} with these $\wt\chi$ and $C_R$ has asymptotic coverage at least $1-\alpha$ uniformly over this class, and its length is of the order in (i).
\end{enumerate}
\end{theorem}

The bound \eqref{eq:remainder-bound} does not give \eqref{eq:pl-remainder}, because $L_{3,n}M_n$ can grow with $k$.

\begin{proof}
For (i), let $\eta_0$ satisfy \eqref{eq:pl-identifiability} and let $k'=\lfloor k/2\rfloor$, so that $k'+\norm{\eta_0}_0\le k$. If $(X_i,Y_i)$ has a distribution in $\cP_n^{\mathrm{emb}}(k')$ and $V_i\sim P_V$ is independent of it, the distribution of $(X_i,V_i,Y_i+g_{\eta_0}(V_i))$ belongs to $\cP_n^{\mathrm{PL}}(k)$ and has the same designated weight. An interval computed from these variables is therefore a randomized interval for $\theta_1$ with the same coverage and expected length. Theorem~\ref{thm:embedded-minimax}(i) with $k'$ in place of $k$ also holds for randomized intervals, because Lemma 1 of \citet{Cai2017confidenceintervals} uses only coverage probabilities.

For (ii), let $\tau_n=\sqrt{\log d_n/n}$, $W=X^\top\Sigma^{-1}e_1$, $\Delta=\wh\theta-\theta_0=(\Delta_L,\Delta_\eta)$ and $\delta_g=g_{\wh\eta}-g_{\eta_0}$. The constants $C$ and $\kappa>0$ depend only on the quantities listed in the theorem and on $A$, but $C$ in \eqref{eq:supp-pl-gaussian} and \eqref{eq:supp-pl-quadratic} does not depend on $A$. All bounds hold with probability tending to one uniformly over the class, and $\sqrt k\tau_n\le\sqrt c$.

\paragraph{Uniform bounds.}
Let $a(v,\eta)$ be an element of $\nabla_\eta g_\eta(v)$ or $\nabla_\eta^2g_\eta(v)$, which is bounded and Lipschitz in $\eta$ on $\operatorname{supp}(P_V)\times\mathcal E$ because $g$ is smooth. Conditionally on $V_1,\ldots,V_n$, the averages of $a(V,\eta)$ times an element of $X$, $W$ or $\eps$ form a centered Gaussian process indexed by these $d_n+2$ variables and $\eta\in\mathcal E$, with standard deviations at most $Cn^{-1/2}$ and those of the increments in $\eta$ at most $Cn^{-1/2}\norm{\eta-\eta'}_2$. Since $r$ is fixed, Dudley's entropy bound \citep[Theorem 5.22]{Wainwright2019highdimensional} and the concentration of Lipschitz functions of Gaussian vectors (Theorem 2.26 there) give
\begin{equation}
\sup_{\eta\in\mathcal E}\p{\norm{\Pn\sqb{Xa(V,\eta)}}_\infty+\abs{\Pn\sqb{Wa(V,\eta)}}+\abs{\Pn\sqb{\eps a(V,\eta)}}}\le C\tau_n.
\label{eq:supp-pl-gaussian}
\end{equation}
Hence $\abs{\Pn\sqb{X^\top ba(V,\eta)}}\le C\tau_n\norm b_1$ for every $b\in\R^{d_n}$, and these bounds also hold for averages of $a(V,\eta)$ over $\eta$. Let $D$ be $\nabla_\eta g_{\wh\eta}(V)$ or $\int_0^1\nabla_\eta g_{\eta_0+t\Delta_\eta}(V)dt$. By \eqref{eq:supp-gaussian-re}, by this bound for the cross term, and by the uniform law of large numbers for the products of two elements of $\nabla_\eta g_\eta(V)$ over the compact set $\mathcal E$, all $b=(b_L,b_\eta)$ with $\norm b_1\le4\sqrt k\norm b_2$ satisfy
\begin{equation}
\Pn\sqb{(X^\top b_L+D^\top b_\eta)^2}
\ge\frac{\norm{b_L}_2^2}{32M_1}+\int(D^\top b_\eta)^2dP_V-\p{C\sqrt k\tau_n+o_P(1)}\norm b_2^2.
\label{eq:supp-pl-quadratic}
\end{equation}

\paragraph{Error of $\wh\theta$.}
Since $Y-f_{\wh\theta}(X,V)=\eps-X^\top\Delta_L-\delta_g$, the inequality $Q_n(\wh\theta)\le Q_n(\theta_0)$ gives
\begin{equation*}
\frac12\Pn\sqb{(X^\top\Delta_L+\delta_g)^2}
\le\Pn\sqb{\eps(X^\top\Delta_L+\delta_g)}+\lambda_n(\norm{\theta_0}_1-\norm{\wh\theta}_1).
\end{equation*}
As $\delta_g=\int_0^1\nabla_\eta g_{\eta_0+t\Delta_\eta}^\top\Delta_\eta dt$, \eqref{eq:embedded-score} and \eqref{eq:supp-pl-gaussian} bound the first term on the right by $\lambda_n\norm\Delta_1/2$ for $A$ large. The right-hand side is then at most $\lambda_n(3\norm{\Delta_{S_0}}_1-\norm{\Delta_{S_0^c}}_1)/2$, so $\Delta\in\cC(S_0,3)$ and $\norm\Delta_1\le4\sqrt k\norm\Delta_2$. For $c$ small, the left-hand side is at least $\kappa\norm\Delta_2^2$ by \eqref{eq:supp-pl-quadratic} and the first part of \eqref{eq:pl-identifiability}, which gives $\norm\Delta_2\le C\sqrt k\tau_n$ and $\norm\Delta_1\le Ck\tau_n$.

\paragraph{Error of $\wh m$.}
Let $m_0=(e_1^\top\Sigma^{-1},0)^\top$, $J=(X^\top,\nabla_\eta g_{\wh\eta}(V)^\top)^\top$ and $\wh u=\eps-X^\top\Delta_L-\delta_g$, so that $\wh H=\Pn\sqb{JJ^\top-\wh u\operatorname{blockdiag}(0,\nabla_\eta^2g_{\wh\eta}(V))}$. Since $J^\top m_0=W$, the vector $\wh Hm_0-e_1$ consists of $\wh\Sigma\Sigma^{-1}e_1-e_1$ and $\Pn\sqb{W\nabla_\eta g_{\wh\eta}(V)}$, and $m_0$ is feasible for \eqref{eq:dantzig-direction} by \eqref{eq:embedded-score} and \eqref{eq:supp-pl-gaussian} for $A$ large. As in the proof of Lemma~\ref{lem:direction}, $d=\wh m-m_0=(d_L,d_\eta)$ belongs to $\cC(\supp(m_0),1)$ and $\norm{\wh Hd}_\infty\le2\mu_n$. By \eqref{eq:supp-pl-gaussian} and the bounds on $\Delta$, for all $b,b'\in\R^r$,
\begin{equation}
\abs{\Pn\sqb{\wh u\nabla_\eta^2g_{\wh\eta}(V)[b,b']}}
\le C\p{\tau_n+\tau_n\norm{\Delta_L}_1+\norm{\Delta_\eta}_2}\norm b_2\norm{b'}_2
\le C\sqrt k\tau_n\norm b_2\norm{b'}_2.
\label{eq:supp-pl-curvature}
\end{equation}
The second part of \eqref{eq:pl-identifiability} and the bound on $\Delta_\eta$ give $\int(\nabla_\eta g_{\wh\eta}^\top d_\eta)^2dP_V\ge(\kappa_g/2-Ck\tau_n^2)\norm{d_\eta}_2^2$. With \eqref{eq:supp-pl-quadratic} and \eqref{eq:supp-pl-curvature}, we obtain, for $c$ small, $\kappa\norm d_2^2\le d^\top\wh Hd\le2\mu_n\norm d_1\le4\mu_n\sqrt k\norm d_2$, since $\norm{m_0}_0\le k$, so that $\norm d_2\le C\sqrt k\tau_n$ and $\norm d_1\le Ck\tau_n$.

\paragraph{Remainder.}
Let $\varrho=\nabla_\eta g_{\wh\eta}^\top\Delta_\eta-\delta_g=\int_0^1(1-t)\nabla_\eta^2g_{\wh\eta-t\Delta_\eta}[\Delta_\eta,\Delta_\eta]dt$, so that $\wh u=\eps-J^\top\Delta+\varrho$. Substituting this into $\wt\chi=\wh\theta_{L,1}+\wh m^\top\Pn\sqb{J\wh u}$ and using $J^\top\wh m=W+J^\top d$ and the expression for $\wh H$ gives
\begin{equation*}
\wt\chi-\theta_{L,1}-\Pn\psi
=(e_1-\wh H\wh m)^\top\Delta
+\Pn\sqb{\eps J^\top d}
-\Pn\sqb{\wh u\nabla_\eta^2g_{\wh\eta}(V)[d_\eta,\Delta_\eta]}
+\Pn\sqb{(W+J^\top d)\varrho}.
\end{equation*}
The first term is at most $\mu_n\norm\Delta_1$ by \eqref{eq:dantzig-direction}, the second at most $C\tau_n\norm d_1$ by \eqref{eq:embedded-score} and \eqref{eq:supp-pl-gaussian}, the third at most $C\sqrt k\tau_n\norm d_2\norm\Delta_2$ by \eqref{eq:supp-pl-curvature}, and the fourth at most $C(\tau_n+\tau_n\norm{d_L}_1+\norm{d_\eta}_2)\norm\Delta_2^2$ by \eqref{eq:supp-pl-gaussian}. Each bound is at most $Ck\tau_n^2$, which proves \eqref{eq:pl-remainder} because $P\psi=0$. Since $\psi$ is the influence function in the proof of Theorem~\ref{thm:embedded-minimax}(iii), the coverage and the length follow from \eqref{eq:pl-remainder} as in the proof of Theorem~\ref{thm:bias-aware}(ii).
\end{proof}

\section{Approximate Optimization by the Damped Prox-Linear Method}
\label{supp:algorithmic}
\label{sec:prox-linear-attainment}

The penalized estimator is computed by an optimization algorithm, which returns an approximate minimizer of the penalized objective. We give an accuracy under which the debiased estimator computed from such a point has the linearization of Theorem~\ref{thm:bahadur} with a remainder of the same order (Proposition~\ref{prop:algorithmic-transfer}), and we show that the penalized objective at the iterates of the damped prox-linear method converges geometrically to its minimum over $\cB_n$ (Theorem~\ref{thm:supp-prox-linear}).

\begin{proposition}[Debiased estimator at an approximate minimizer]
\label[proposition]{prop:algorithmic-transfer}
Suppose the score bound \eqref{eq:score-bound} holds, and let $\theta^{\mathrm A}\in\cB_n$ satisfy, for a constant $K\ge0$,
\begin{equation}
Q_n(\theta^{\mathrm A})\le Q_n(\theta_0)+Ks_n\lambda_n^2/\kappa,
\qquad
\mathcal D_n(\theta^{\mathrm A}-\theta_0)
\ge \frac{\kappa}{2}\norm{\theta^{\mathrm A}-\theta_0}_2^2.
\label{eq:algorithmic-tolerances}
\end{equation}
Then, for a constant $C$ that depends only on $K$,
\begin{equation}
\norm{\theta^{\mathrm A}-\theta_0}_2\le C\sqrt{s_n}\lambda_n/\kappa,\quad\norm{\theta^{\mathrm A}-\theta_0}_1\le Cs_n\lambda_n/\kappa.
\label{eq:algorithmic-l2}
\end{equation}
If the remaining conditions of Theorem~\ref{thm:bahadur-radii} hold with $\theta^{\mathrm A}$ in place of $\wh\theta$, $m_{0,t}^{\circ}=m_{0,t}$, $\delta_{t,n}=0$, and $r_{2,n}$ and $r_{1,n}$ equal to the bounds in \eqref{eq:algorithmic-l2}, then the debiased estimator computed at $\theta^{\mathrm A}$ satisfies \eqref{eq:bahadur} with $\mathfrak R_n$ multiplied by a constant that depends only on $K$.
\end{proposition}

\begin{proof}
Let $\Delta=\theta^{\mathrm A}-\theta_0$. The first condition in \eqref{eq:algorithmic-tolerances}, \eqref{eq:empirical-bregman} and \eqref{eq:score-bound} give
\begin{equation*}
\mathcal D_n(\Delta)+(1-c_0)\lambda_n\norm{\Delta_{S_0^c}}_1
\le(1+c_0)\lambda_n\norm{\Delta_{S_0}}_1+Ks_n\lambda_n^2/\kappa.
\end{equation*}
Since $c_0<1/2$ and $\norm{\Delta_{S_0}}_1\le\sqrt{s_n}\norm\Delta_2$, the second condition gives $\kappa\norm\Delta_2^2\le3\sqrt{s_n}\lambda_n\norm\Delta_2+2Ks_n\lambda_n^2/\kappa$, which implies the first bound in \eqref{eq:algorithmic-l2}. The second bound follows from $\norm\Delta_1\le4\sqrt{s_n}\norm\Delta_2+2Ks_n\lambda_n/\kappa$, which holds since $\mathcal D_n(\Delta)\ge0$. The last claim follows from \eqref{eq:radius-bahadur} and \eqref{eq:remainder-bound}.
\end{proof}

The prox-linear method \citep{lewiswright2016,drusvyatskiypaquette2019} linearizes $f_\theta$ in $\theta$ at each step. Let
\begin{equation*}
\bar Q_n(\vartheta;\theta)
=\frac12\Pn\sqb{\p{Y-f_\theta(X)-J_\theta(X)^\top(\vartheta-\theta)}^2}+\lambda_n\norm\vartheta_1.
\end{equation*}
From $\theta^{(k)}\in\Theta_n$, the damped method with step size $\tau_k>0$ computes
\begin{equation}
\theta^{(k+1)}
=\argmin_{\vartheta\in\Theta_n}\cb{\bar Q_n(\vartheta;\theta^{(k)})+\frac{1}{2\tau_k}\norm{\vartheta-\theta^{(k)}}_2^2}.
\label{eq:supp-prox-linear-model}
\end{equation}
The stationarity residual of $\theta\in\Theta_n$ is
\begin{equation}
\delta_{\mathrm A,n}(\theta)
=\inf_{z\in\partial\norm{\theta}_1,\nu\in N_{\Theta_n}(\theta)}
\norm{-\Pn U_{\theta}+\lambda_n z+\nu}_\infty,
\label{eq:algorithm-kkt-residual}
\end{equation}
where $N_{\Theta_n}(\theta)$ is the normal cone of $\Theta_n$ at $\theta$. Since $f_\theta(x)$ is twice continuously differentiable in $\theta$ and $\cB_n$ is compact, Taylor expansions give a data-dependent constant $L_n$ such that, for all $\theta,\vartheta\in\cB_n$,
\begin{equation}
\begin{aligned}
Q_n(\vartheta)&\le\bar Q_n(\vartheta;\theta)+\frac{L_n}{2}\norm{\vartheta-\theta}_2^2,\\
\norm{\Pn U_\vartheta-\Pn\sqb{J_\theta(Y-f_\theta-J_\theta^\top(\vartheta-\theta))}}_\infty&\le L_n\norm{\vartheta-\theta}_2.
\end{aligned}
\label{eq:supp-model-accuracy}
\end{equation}

\begin{theorem}[Convergence of the damped prox-linear method]
\label[theorem]{thm:supp-prox-linear}
Suppose that all iterates $\theta^{(k)}$ lie in $\cB_n$, that $\tau_{\min}\le\tau_k\le1/L_n$ for some $\tau_{\min}>0$, and that, with $Q_n^\star=\min_{\theta\in\cB_n}Q_n(\theta)$ and some $\alpha_n>0$,
\begin{equation}
\delta_{\mathrm A,n}(\theta)^2
\ge 2\alpha_n(Q_n(\theta)-Q_n^\star)
\label{eq:algorithm-local-error-bound}
\end{equation}
for every $\theta\in\cB_n$ with $Q_n(\theta)\le Q_n(\theta^{(0)})$. Then, for every $k\ge0$,
\begin{align*}
Q_n(\theta^{(k)})-Q_n^\star
&\le\p{1+\alpha_n\tau_{\min}/4}^{-k}(Q_n(\theta^{(0)})-Q_n^\star),\\
\delta_{\mathrm A,n}(\theta^{(k+1)})^2
&\le8(Q_n(\theta^{(k)})-Q_n^\star)/\tau_{\min}.
\end{align*}
\end{theorem}

\begin{proof}
Let $\Delta^{(k)}=\theta^{(k+1)}-\theta^{(k)}$. The objective in \eqref{eq:supp-prox-linear-model} is strongly convex with constant $1/\tau_k$ and equals $Q_n(\theta^{(k)})$ at $\theta^{(k)}$, so \eqref{eq:supp-model-accuracy} and $L_n\le1/\tau_k$ give
\begin{equation}
Q_n(\theta^{(k)})
\ge\bar Q_n(\theta^{(k+1)};\theta^{(k)})+\norm{\Delta^{(k)}}_2^2/\tau_k
\ge Q_n(\theta^{(k+1)})+\norm{\Delta^{(k)}}_2^2/(2\tau_k).
\label{eq:supp-prox-linear-descent}
\end{equation}
The first-order condition of \eqref{eq:supp-prox-linear-model} and the second bound in \eqref{eq:supp-model-accuracy} give $\delta_{\mathrm A,n}(\theta^{(k+1)})\le(L_n+1/\tau_k)\norm{\Delta^{(k)}}_2\le2\norm{\Delta^{(k)}}_2/\tau_k$, whose square is at most $8(Q_n(\theta^{(k)})-Q_n(\theta^{(k+1)}))/\tau_{\min}$ by \eqref{eq:supp-prox-linear-descent}, which proves the second bound. Since $Q_n(\theta^{(k+1)})\le Q_n(\theta^{(0)})$, \eqref{eq:algorithm-local-error-bound} bounds $Q_n(\theta^{(k+1)})-Q_n^\star$ by $4(Q_n(\theta^{(k)})-Q_n(\theta^{(k+1)}))/(\alpha_n\tau_{\min})$, and rearrangement gives the first bound.
\end{proof}

Since $Q_n^\star\le Q_n(\theta_0)$, an iterate satisfies the first condition in \eqref{eq:algorithmic-tolerances} with $K=1$ if $Q_n(\theta^{(k)})-Q_n^\star\le s_n\lambda_n^2/\kappa$, which by \eqref{eq:algorithm-local-error-bound} holds if $\delta_{\mathrm A,n}(\theta^{(k)})^2\le2\alpha_ns_n\lambda_n^2/\kappa$. The second condition does not follow from Theorem~\ref{thm:supp-prox-linear}, but it holds at every iterate if it holds for all $\theta\in\cB_n$ with $Q_n(\theta)\le Q_n(\theta^{(0)})$. The iterates remain in $\cB_n$ if these $\theta$ include $\theta^{(0)}$ and have distance at least $(\tau_kQ_n(\theta^{(0)}))^{1/2}$ from the boundary of $\cB_n$, because the first inequality in \eqref{eq:supp-prox-linear-descent} gives $\norm{\Delta^{(k)}}_2^2\le\tau_kQ_n(\theta^{(k)})$.

Each step \eqref{eq:supp-prox-linear-model} can be computed by an accelerated proximal gradient method. The linear program \eqref{eq:dantzig-direction} can be solved by a primal--dual first-order method that uses $\wh H$ only through products $\wh Hv$, which automatic differentiation computes without forming the matrix. The solution with the smallest Euclidean norm then minimizes $\norm m_2$ under the constraint of \eqref{eq:dantzig-direction} and the bound on $\norm m_1$ by the optimal value.

\section{Additional Numerical Experiments}
\label{supp:additional-numerical-experiments}

This appendix gives the designs and further results of the experiments in Section~\ref{sec:numerical-experiments}, followed by two experiments on the inference on weights in Appendix~\ref{sec:weights}. Table~\ref{tab:experiment-design} lists the sample sizes and the numbers of estimated parameters. The nominal level is $95\%$ and the number of replications is $1{,}000$ in every experiment, so that the Monte Carlo standard error of a coverage probability is at most $0.016$. The activation is the Softplus function $\rho(u)=\log(1+e^u)$ except in piecewise linear regression.

\begin{table}[t]
\centering
\caption{Designs of the numerical experiments.}
\label{tab:experiment-design}
\setlength{\tabcolsep}{5pt}
\begin{tabular}{llrr}
\toprule
\multicolumn{2}{l}{Experiment} & $n$ & $p_n$ \\
\midrule
\multirow{2}{*}{Fixed hidden units} & Joint inference & 1,000 & 20 \\
 & Number of basis functions & 500, 1,000, 2,000 & 5, 10, 15, 20, 25, 30, 35, 40 \\
\multicolumn{2}{l}{Two-unit neural network} & 1,000, 2,000, 4,000, 8,000 & 1,005 \\
\multicolumn{2}{l}{Two-weight neural network} & 500, 5,000, 50,000 & 2 \\
\multirow{2}{*}{Periodic single-index model} & $d=10$ & 500, 1,000, 2,000, 4,000, 8,000 & 18--25 \\
 & $d=500$ & 500, 1,000, 2,000, 4,000, 8,000 & 508--515 \\
\multicolumn{2}{l}{Piecewise linear regression} & 500, 2,000, 8,000 & 9 \\
\multicolumn{2}{l}{Weights and biases} & 1,000, 2,000, 4,000 & 9 \\
\multicolumn{2}{l}{Embedded sparse linear model} & 500 & 1,000 \\
\bottomrule
\end{tabular}
\end{table}

In the two-unit neural network and in the periodic single-index model, the penalty is $\lambda\sum_{j=1}^{p_n}l_j\abs{\theta_j}$ with the penalty level and the penalty weights of \citet{Belloni2012sparsemodels}. The level is $\lambda=1.1\Phi^{-1}(1-\gamma/(2p_n))/\sqrt n$ with $\gamma=0.1/\log(\max\cb{p_n,n})$, where $\Phi$ is the standard normal distribution function and $n$ is replaced by $n/2$ in the single-index model, whose parameter is estimated from half of the sample. The square $l_j^2$ is the sample average of $(Y-f_\theta(X))^2J_{\theta,j}(X)^2$ at a preliminary estimate of $\theta$, which is updated twice. In place of \eqref{eq:dantzig-direction}, the vector $\wh m_t$ minimizes $\sum_{j=1}^{p_n}l_j\abs{m_j}$ subject to $\abs{(\wh Hm-\wh a_t)_j}\le\mu_{t,j}$ for all $j$, with the tolerances $\mu_{t,j}$ given in the following subsections. The critical values in these two experiments are computed from $999$ Gaussian multiplier draws.

\subsection{Regression with Fixed Hidden Units}
\label{supp:fixed-hidden-units}

With $K$ basis functions, the $k$th one is proportional to $\rho(10(x-c_k+h)/h)-2\rho(10(x-c_k)/h)+\rho(10(x-c_k-h)/h)$, where $c_k=k/(K+1)$ and $h=1/(K+1)$, and has unit norm in $L_2[0,1]$. The disturbances are Gaussian with standard deviation $0.25$, the standard errors are computed from this value, and the critical values come from $10{,}000$ draws of the Gaussian multiplier process for the least squares estimates.

\paragraph{Joint inference on output weights and function values.}
The design points are drawn once, each from the beta distribution with parameters $2$ and $5$ with probability $0.75$ and from the uniform distribution on $[0,1]$ otherwise. The output weights of the basis functions $2$, $6$, $10$, $14$ and $18$ are $1$, $-0.8$, $0.6$, $-0.4$ and $0.2$, and the others are zero. The estimands are the function values at the $91$ evaluation points of Section~\ref{sec:experiments-fixed} and the output weights of the basis functions $2$, $10$ and $18$.

Separate multiplier critical values for the output weights and for the function values give coverage $0.962$ and $0.961$ for the two groups, but joint coverage $0.925$. One multiplier critical value for all $94$ estimands gives joint coverage $0.961$, and the critical value $1.96$ of the pointwise confidence intervals gives $0.209$.

\paragraph{Number of basis functions.}
For the regression function $\sin(2\pi x)+0.5\sin(4\pi x)$, the design points are $(i-1/2)/n$, $i=1,\ldots,n$, and coverage is evaluated at the same $91$ points. The mean width of the enlarged band $\cI_n^{\mathrm B}$ exceeds that of $\cI_n$ by twice the maximum absolute approximation error, and Table~\ref{tab:basis-functions} shows the two quantities. From $10$ to $15$ basis functions, twice this error falls by $0.032$, whereas the mean width of $\cI_n$ increases by $0.059$, $0.041$ and $0.030$ at $n=500$, $1{,}000$ and $2{,}000$. The enlarged band is therefore narrowest with $10$ basis functions at the two smaller sample sizes and with $15$ at $n=2{,}000$ (Figure~\ref{fig:sieve-frontier}, right).

\begin{table}[t]
\centering
\caption{Maximum absolute approximation error, which agrees to four decimal places across the three sample sizes, mean width of the band $\cI_n$, and simultaneous coverage of the enlarged band $\cI_n^{\mathrm B}$ in the regression with fixed hidden units.}
\label{tab:basis-functions}
\setlength{\tabcolsep}{4pt}
\begin{tabular}{lrrrrrrrrr}
\toprule
& & \multicolumn{8}{c}{Number of basis functions} \\
\cmidrule(lr){3-10}
& $n$ & 5 & 10 & 15 & 20 & 25 & 30 & 35 & 40 \\
\midrule
Maximum approximation error & & 0.1310 & 0.0284 & 0.0121 & 0.0070 & 0.0037 & 0.0034 & 0.0025 & 0.0018 \\
\midrule
\multirow{3}{*}{Mean width of $\cI_n$} & 500 & 0.1425 & 0.2219 & 0.2805 & 0.3316 & 0.3714 & 0.4110 & 0.4494 & 0.4789 \\
 & 1,000 & 0.1010 & 0.1566 & 0.1981 & 0.2343 & 0.2641 & 0.2891 & 0.3164 & 0.3401 \\
 & 2,000 & 0.0719 & 0.1100 & 0.1401 & 0.1651 & 0.1868 & 0.2054 & 0.2242 & 0.2416 \\
\midrule
\multirow{3}{*}{Coverage of $\cI_n^{\mathrm B}$} & 500 & 0.989 & 0.993 & 0.978 & 0.969 & 0.967 & 0.959 & 0.947 & 0.936 \\
 & 1,000 & 0.991 & 0.979 & 0.976 & 0.973 & 0.955 & 0.957 & 0.958 & 0.942 \\
 & 2,000 & 0.994 & 0.996 & 0.985 & 0.975 & 0.969 & 0.965 & 0.973 & 0.966 \\
\bottomrule
\end{tabular}
\end{table}

\subsection{Two-Unit Neural Network}
\label{supp:two-unit-experiment}

We describe the design of the experiment in Table~\ref{tab:softplus-function}. The covariates are independent and uniform on $[-1,1]$, and the disturbance is Gaussian conditionally on $X$ with standard deviation $0.25(1+0.5\cos(\pi X_1))$. In the regression function $\rho(3x_1-3x_2-1)-\rho(2x_1+3x_2-1)$, the weights of $x_1$ and $x_2$ are integers of absolute value at most three and the hidden biases are in $\cb{-1,0,1}$. Among such values, this choice maximizes the smallest eigenvalue of the population Hessian for the output bias and the weights and biases that involve $x_1$ and $x_2$, after the diagonal elements are scaled to one. The second regression function has the same weights and hidden biases equal to zero, the value toward which the $\ell_1$ penalty shrinks them.

The minimization starts from ten random values and, after each update of the penalty weights, also from the previous estimate. We use the solution with the smallest objective value, which satisfies \eqref{eq:ideal-neural-lasso} for the objective with the penalty weights. The derivatives of the neural network with respect to the weights and the bias of a hidden unit are zero when its output weight is zero, and the penalty weights of these elements are then not updated. If all weights of a hidden unit are estimated as zero, the unit is constant. We add this constant to the output bias and set the bias and the output weight of the unit to zero whenever this does not increase the penalty.

The tolerance is $\mu_{t,j}=\lambda\wh s_{t,j}$, where $\wh s_{t,j}$ is the standard deviation over the sample of the terms whose average is the $j$th element of $\wh Hm$. It is evaluated first at the solution $m$ of $\wh Hm=\wh a_t$ restricted to the nonzero elements of $\wh\theta$ and then at the solution of the linear program with the resulting tolerance.

The bands are evaluated on the $10\times10$ grid of the points at which $x_1$ and $x_2$ take the values $-0.9,-0.7,\ldots,0.9$ and the other covariates are zero. The $L_2(P_X)$ norm of the estimation error is computed from $20{,}000$ independent draws of the covariates in each sample. Interchanging the two hidden units does not change $f_\theta$, and $\theta_0$ in $\norm{\wh\theta-\theta_0}_1$ and in Table~\ref{tab:two-unit-terms} has the order of the hidden units with the smaller $\ell_1$ distance from $\wh\theta$. The band around the penalized estimator uses the standard errors and the critical value of the debiased estimator based on the Hessian.

Table~\ref{tab:two-unit-terms} gives the three terms of the error $\wt f(x)-f_0(x)$ from Section~\ref{sec:experiments-estimated}, each divided by the standard error of $\wt f(x)$. For the Gauss--Newton matrix, this matrix replaces $\wh H$ in the second term. The second term is the largest of the three at every sample size.

\begin{table}[t]
\centering
\caption{Error of the debiased estimators in the two-unit neural network and its three terms, divided by the standard error. The first term is $\wh m_x^\top\Pn U_{\theta_0}$, the second is $(\wh a_x-\wh H\wh m_x)^\top(\wh\theta-\theta_0)$, and the third is the rest of the error. Each entry is the median over $1{,}000$ samples of the maximum absolute value over the $100$ points.}
\label{tab:two-unit-terms}
\begin{tabular}{crrrrrrrrr}
\toprule
\multirow{2}{*}{\shortstack{Hidden\\biases}} & & \multicolumn{4}{c}{Hessian} & \multicolumn{4}{c}{Gauss--Newton} \\
\cmidrule(lr){3-6}\cmidrule(lr){7-10}
& $n$ & Error & First & Second & Third & Error & First & Second & Third \\
\midrule
\multirow{4}{*}{$-1$} & 1,000 & 14.5 & 1.6 & 15.5 & 9.0 & 13.5 & 1.9 & 13.9 & 5.8 \\
 & 2,000 & 17.6 & 1.9 & 21.0 & 10.9 & 17.3 & 2.0 & 21.3 & 7.8 \\
 & 4,000 & 21.5 & 2.1 & 29.4 & 13.7 & 20.6 & 2.2 & 26.0 & 11.2 \\
 & 8,000 & 27.3 & 2.2 & 32.7 & 19.6 & 25.8 & 2.2 & 28.1 & 14.7 \\
\midrule
\multirow{4}{*}{$0$} & 1,000 & 6.9 & 1.8 & 9.9 & 4.6 & 6.6 & 2.1 & 8.4 & 2.9 \\
 & 2,000 & 6.9 & 2.0 & 9.6 & 4.7 & 6.8 & 2.1 & 7.9 & 3.2 \\
 & 4,000 & 6.9 & 2.0 & 9.2 & 4.1 & 6.9 & 2.1 & 7.8 & 3.0 \\
 & 8,000 & 7.2 & 2.0 & 8.8 & 3.5 & 7.1 & 2.1 & 7.3 & 2.3 \\
\bottomrule
\end{tabular}
\end{table}

\subsection{Hessian and Gauss--Newton Matrix in a Two-Weight Neural Network}
\label{supp:two-weight-bands}

We compare the debiased estimators based on the Hessian and on the Gauss--Newton matrix when the neural network only approximates the regression function. The regression function is the neural network $a\rho(bx)$ of \eqref{eq:softplus-network} at $(a,b)=(1,1)$ plus an approximation error $r_0$, for which the population score is zero and $P\sqb{r_0K_0}$ is nonzero. The two corrections are applied to the same penalized estimate.

\paragraph{Bands for the regression function.}
As in Corollary~\ref{cor:gn-function}, $X$ is uniform on $[-1,1]$, the disturbance is standard Gaussian, and both weights are estimated over $[-2,2]^2$. The penalty level is $2/\sqrt n$. With $q(x)=x^2\rho''(x)$, the approximation error is $r_0=6\eta(q-\Pi_\eta q)$. Here $\Pi_\eta$ is the projection in $L_2(\eta dP_X)$ onto the span of $\rho(x)$ and $x\rho'(x)$ and $\eta(x)$ is zero for $\abs x\le1/4$, one for $\abs x\ge2/5$ and $(1+\exp(1/u-1/(1-u)))^{-1}$ with $u=(\abs x-1/4)/(3/20)$ in between, so that $r_0$ vanishes on the interval $[-1/4,1/4]$ on which the bands are evaluated. The penalized estimator is computed on a grid of values of $b$ with spacing $1/n$ and the minimizing $a$ at each of them, and both bands use the standard error and the Gaussian critical value of Appendix~\ref{supp:gn-bands}. Coverage is evaluated over the whole interval by bisection with a bound on the derivative in $x$ of the difference between the absolute error and the half-width.

The population loss has its unique minimum over $[-2,2]^2$ at $(1,1)$ and a positive definite Hessian there. To see this, let $m_1(b)=P\sqb{f_0(X)\rho(bX)}$, $m_2(b)=P\sqb{\rho(bX)^2}$ and $F=m_1m_2'/2-m_1'm_2$. For fixed $b$, the loss is smallest at $a=m_1(b)/m_2(b)$, and the derivative of this smallest value in $b$ is $m_1F/m_2^2$. Numerical evaluation of the integrals gives $m_1>0$ and $F'>0$ on $[-2,2]$. Since the population score is zero at $(1,1)$, we have $F(1)=0$, so that this value decreases on $[-2,1]$, increases on $[1,2]$ and has a positive second derivative at $b=1$.

At $n=500$, the penalty sets the input weight to zero in $97.3\%$ of the samples, and the band based on the Hessian has the lower coverage (Table~\ref{tab:two-weight-bands}). At $n=50{,}000$ its coverage is higher than that of the band based on the Gauss--Newton matrix. The means of the $t$-statistics at $-1/4$, $0$ and $1/4$ are then $1.09$, $0.86$ and $0.26$ with the Gauss--Newton matrix, for which Theorem~\ref{thm:gn-failure} gives asymptotic biases of $1.00$, $0.79$ and $0.28$ standard deviations. With the Hessian they are $0.47$, $0.53$ and $0.43$, although their limits are zero, and the coverage is still below the nominal level.

\begin{table}[t]
\centering
\caption{Simultaneous coverage of the regression function on $[-1/4,1/4]$ in the two-weight neural network. The difference is the coverage with the Hessian minus that with the Gauss--Newton matrix in the same samples. The two bands have the same width, and the last column gives the mean over the samples of its maximum over the interval. The last row gives the limits of the coverages and of their difference as $n\to\infty$.}
\label{tab:two-weight-bands}
\begin{tabular}{rrrrr}
\toprule
& \multicolumn{2}{c}{Coverage} & & \\
\cmidrule(lr){2-3}
$n$ & Hessian & Gauss--Newton & Difference (95\% interval) & Mean maximum width \\
\midrule
500 & 0.035 & 0.793 & $-0.758$ $[-0.785,-0.731]$ & 0.609 \\
5,000 & 0.706 & 0.756 & $-0.050$ $[-0.066,-0.034]$ & 0.074 \\
50,000 & 0.904 & 0.832 & $0.072$ $[\phantom{-}0.055,\phantom{-}0.089]$ & 0.026 \\
\midrule
Limit & 0.950 & 0.867 & $0.083$ \phantom{$[-0.785,-0.731]$} & \\
\bottomrule
\end{tabular}
\end{table}

\paragraph{Confidence intervals for the input weight.}
In the second experiment, $X$ is uniform on $[-2,2]$, $r_0$ is the residual of $q$ after projection in $L_2(P_X)$ onto the span of $\rho(x)$ and $x\rho'(x)$, and the disturbance is independent of $X$ and Gaussian with standard deviation $0.3$. We minimize the penalized objective with $\lambda_n=1/\sqrt n$ over $[0.5,2]^2$ by a quasi-Newton method that starts from $(1,1)$, and we construct Wald intervals for $b$ whose standard errors use the same matrix as the correction. As $n$ increases, the mean of the $t$-statistic approaches zero with the Hessian and stays between $-0.82$ and $-0.85$ with the Gauss--Newton matrix, and the coverage increases only with the Hessian (Table~\ref{tab:two-weight-intervals}).

\begin{table}[t]
\centering
\caption{Coverage of the intervals for the input weight $b$ in the two-weight neural network and mean of the $t$-statistic, the error of the debiased estimator divided by its standard error.}
\label{tab:two-weight-intervals}
\begin{tabular}{rrrrr}
\toprule
& \multicolumn{2}{c}{Coverage} & \multicolumn{2}{c}{Mean of the $t$-statistic} \\
\cmidrule(lr){2-3}\cmidrule(lr){4-5}
$n$ & Hessian & Gauss--Newton & Hessian & Gauss--Newton \\
\midrule
500 & 0.836 & 0.815 & $-0.68$ & $-0.82$ \\
5,000 & 0.903 & 0.803 & $-0.36$ & $-0.85$ \\
50,000 & 0.937 & 0.805 & $-0.12$ & $-0.85$ \\
\bottomrule
\end{tabular}
\end{table}

\subsection{Periodic Single-Index Model}
\label{supp:periodic-grid-comparisons}

We study how the error in estimating $w_0$ and the tolerance of the linear program affect the bands for the link and for the regression function in the model of Appendix~\ref{supp:psim}.

\paragraph{Design and estimators.}
The covariates are distributed as in Assumption~\ref{ass:psim} with $d=10$ or $d=500$. The nonzero elements of $w_0$ are $0.5$, $-0.3$ and $0.2$ at randomly chosen positions, the link is $g_0(z)=\sin(2\pi z)+0.3\cos(4\pi z)$, and the disturbance is Gaussian conditionally on $X$ with standard deviation $0.25(1+0.5\cos(2\pi X_1))$. We use $\tau=0.25$ and $K=\lceil2n^{0.225}\rceil$ basis functions. The exponent is the midpoint of the interval from $1/5$ to $1/4$, in which part (ii) of Theorem~\ref{thm:psim-link-band} holds for $g_0$ with $\beta=2$ and $C_b=0$.

The first half of the sample gives the preliminary estimate of $w_0$ in Lemma~\ref{thm:psim-pilot} with $R_w=2$. The constant $A_1$ is chosen by five-fold cross-validation from $\cb{0.001,0.002,0.005,0.01,0.02,0.05}$. The objective is minimized over one element of $w$ at a time in ten random orders, and we use the solution with the smallest objective value. The first half also gives the penalty weights, which we set to the largest $l_j$ among the elements of $a$ and to the largest $l_j$ among those of $w$. The penalized estimator is computed from the second half, starting from the preliminary estimate and the least squares coefficients of the link at this estimate. We minimize the objective over all $a$ and $w$, and the solution lies in the set $\Theta_n$ of \eqref{eq:psim-estimator} with $s_w=3$, $B_w=1$ and $c_F=1/2$, as Corollary~\ref{cor:psim-computed}(i) requires.

The tolerance of the linear program for the point $z$ is $\mu_{z,j}=\mu_zl_j$ with the smallest $\mu_z$ for which the solution $m_{0,z}=(A^{-1}B(z),0)$ of \eqref{eq:population-direction} satisfies the constraints. This solution is known, because $A$ depends neither on $w_0$ nor on $g_0$, and the tolerance satisfies the condition of Corollary~\ref{cor:psim-computed}(ii). We compare the debiased estimators based on the Hessian and on the Gauss--Newton matrix with two series estimators of the link, which are the least squares estimators in the same basis with the preliminary estimate and with the true $w_0$ in the index.

\paragraph{Estimation of the index.}
With $d=500$, the penalized estimate of $w_0$ has a median $\ell_1$ error of $0.062$, $0.035$ and $0.023$ at $n=2{,}000$, $4{,}000$ and $8{,}000$, compared with $0.628$, $0.300$ and $0.040$ for the preliminary estimate. With $d=10$, the medians for the penalized and the preliminary estimates are $0.044$ and $0.036$ at $n=2{,}000$, and both are $0.018$ at $n=8{,}000$. At $n=500$, the penalized estimate is zero in $24.1\%$ of samples with $d=10$ and in $98.2\%$ with $d=500$. The estimated index is then $X_1$. Since $0.5V_j$ is uniformly distributed over a full period, $\E\sqb{Y\mid X_1}=\int_0^1g_0(u)du=0$, and the estimated link is close to zero.

\paragraph{Bands for the link.}
Table~\ref{tab:periodic-coverage} shows the coverage of the link at $400$ equally spaced points. The coverage of the bands around the debiased estimators is at most $0.032$ at $n=500$ and $n=1{,}000$ and then increases with $n$. It is at least as high with the Gauss--Newton matrix as with the Hessian, and it is below the nominal level at every sample size. With $d=10$ and $n\ge1{,}000$, the band of the series estimator has similar coverage with the preliminary estimate and with the true $w_0$. With $d=500$, the preliminary estimate becomes accurate only at the largest sample sizes, and the coverage of this band increases from $0.187$ at $n=500$ to $0.928$ at $n=8{,}000$. The band around the penalized estimator, with the standard errors and the critical value of the debiased estimator based on the Hessian, does not cover the link in any sample.

By \eqref{eq:supp-master-decomp} with $m=0$, the error $\wt g(z)-g_n(z)$ is the sum of the same three terms as in Table~\ref{tab:two-unit-terms}, where $g_n$ is the projection of $g_0$ onto the span of the basis functions. With the Hessian, the second term $(\wh a_z-\wh H\wh m_z)^\top(\wh\theta-\theta_0)$ is the largest of the three at every $n$ and $d$. At $n=8{,}000$, the median over the samples of its maximum over the $400$ points is $2.4$ standard errors for $d=10$ and $3.3$ for $d=500$, compared with a critical value of about $3.2$. When $m_{0,z}$ replaces $\wh m_z$ in the debiased estimator and its standard error, this median is $0.8$ for $d=10$ and $0.9$ for $d=500$, and the coverage at this sample size is similar to that of the series estimators.

\paragraph{Bands for the regression function.}
As in Corollary~\ref{cor:psim-surface}, the band for $f_0(x)$ is the band for the link at the estimated index of $x$ modulo one. At each of $400$ equally spaced values of the estimated index, we compare it with the range of $f_0(x)$ over all covariate values $x$ with this estimated index. The true index of these $x$, modulo one, varies over the interval around the estimated index whose half-length is the $\ell_1$ error of the estimate of $w_0$ used in the band. For the penalized estimator, the two debiased estimators and the series estimator with the preliminary estimate, the band covers the regression function in at most one of the $1{,}000$ samples at each $n$ and $d$. At $n=8{,}000$ and $d=10$, the median half-length is $0.018$, over which $f_0$ changes by $0.15$ where the derivative of the link attains its largest absolute value $8.7$, whereas the mean half-width of the band based on the Hessian is $0.047$. This change is of smaller order than the width of the band as $n\to\infty$ because $K\to\infty$, but $K$ is only $16$ at $n=8{,}000$.

\begin{table}[t]
\centering
\caption{Simultaneous coverage and mean width of the bands for the link in the periodic single-index model at $400$ points.}
\label{tab:periodic-coverage}
\scalebox{0.8}{
\begin{tabular}{l*{10}{r}}
\toprule
& \multicolumn{5}{c}{$d=10$} & \multicolumn{5}{c}{$d=500$} \\
\cmidrule(lr){2-6}\cmidrule(lr){7-11}
\multicolumn{1}{r}{$n$} & 500 & 1,000 & 2,000 & 4,000 & 8,000 & 500 & 1,000 & 2,000 & 4,000 & 8,000 \\
\midrule
\multicolumn{11}{l}{Coverage} \\
\quad Debiased, Hessian & 0.002 & 0.001 & 0.010 & 0.111 & 0.325 & 0.000 & 0.000 & 0.000 & 0.001 & 0.029 \\
\quad Debiased, Gauss--Newton matrix & 0.032 & 0.031 & 0.098 & 0.275 & 0.490 & 0.000 & 0.000 & 0.020 & 0.064 & 0.310 \\
\quad Debiased, $m_{0,z}$ in place of $\wh m_z$ & 0.454 & 0.828 & 0.882 & 0.926 & 0.929 & 0.001 & 0.540 & 0.846 & 0.920 & 0.933 \\
\quad Series, preliminary estimate & 0.872 & 0.928 & 0.923 & 0.941 & 0.936 & 0.187 & 0.204 & 0.593 & 0.882 & 0.928 \\
\quad Series, true index & 0.912 & 0.928 & 0.919 & 0.943 & 0.934 & 0.914 & 0.926 & 0.937 & 0.933 & 0.951 \\
\midrule
\multicolumn{11}{l}{Mean width} \\
\quad Debiased, Hessian & 0.297 & 0.204 & 0.156 & 0.116 & 0.094 & 0.014 & 0.190 & 0.146 & 0.109 & 0.089 \\
\quad Debiased, Gauss--Newton matrix & 0.431 & 0.222 & 0.164 & 0.121 & 0.098 & 0.679 & 0.278 & 0.166 & 0.120 & 0.097 \\
\quad Debiased, $m_{0,z}$ in place of $\wh m_z$ & 0.585 & 0.285 & 0.200 & 0.140 & 0.110 & 0.886 & 0.373 & 0.212 & 0.144 & 0.112 \\
\quad Series, preliminary estimate & 0.334 & 0.238 & 0.184 & 0.136 & 0.108 & 0.623 & 0.353 & 0.222 & 0.145 & 0.110 \\
\quad Series, true index & 0.299 & 0.228 & 0.180 & 0.134 & 0.107 & 0.299 & 0.227 & 0.180 & 0.134 & 0.108 \\
\bottomrule
\end{tabular}
}
\end{table}

\subsection{Piecewise Linear Regression}
\label{supp:pwa-experiment}

We evaluate the bands of Theorem~\ref{thm:pwa-inference} for the regression function and the breaks. The covariates are uniform on the unit square, and the disturbance is Gaussian conditionally on $X=x$ with standard deviation $0.2(1+0.5x_1)$. The regression function has the linear term $0.2+0.5x_1-0.3x_2$ and two break lines, $x_1=0.45-0.3x_2$ and $x_1=0.6+0.25x_2$, across which its slope in $x_1$ changes by $1.5$ and $-2$, respectively.

We compute the estimator with $\lambda_n=0$ under the separation conditions of Assumption~\ref{ass:pwa} with $\delta=0.1$, starting the optimization from the five best points of a grid of break positions. The band \eqref{eq:pwa-band} for the regression function is computed on a $25\times25$ grid by numerical optimization over the confidence ellipsoid, and the bands for the break lines, which have a closed form, at $51$ points along each line. A sample in which the minimization does not converge counts as not covered.

The coverage of the bands is above the nominal level, and their widths fall by about half when the sample size is multiplied by four (Table~\ref{tab:unknown-break-simulation}). For comparison, we fit tensor-product linear splines with three or five fixed knots per coordinate by least squares and form multiplier bands. The band with five knots covers the regression function in $40.5\%$ of samples at $n=500$, where it is wider on average ($0.399$) than the band \eqref{eq:pwa-band} ($0.299$), and in at most one sample at the larger sample sizes. The band with three knots does not cover it in any sample. Since the knots are fixed, the approximation error of the splines does not decrease with $n$.

\begin{table}[t]
\centering
\caption{Coverage and mean width of the confidence bands for the regression function and the break lines in piecewise linear regression. The width for the regression function is averaged over the grid, and the width for the breaks is the maximum over both lines and the points on them.}
\label{tab:unknown-break-simulation}
\begin{tabular}{rrrrrr}
\toprule
& \multicolumn{3}{c}{Coverage} & \multicolumn{2}{c}{Mean width} \\
\cmidrule(lr){2-4}\cmidrule(lr){5-6}
$n$ & Function & Breaks & Joint & Function & Breaks \\
\midrule
500 & 0.977 & 0.963 & 0.951 & 0.299 & 0.395 \\
2,000 & 0.989 & 0.990 & 0.983 & 0.140 & 0.193 \\
8,000 & 0.999 & 0.997 & 0.997 & 0.069 & 0.096 \\
\bottomrule
\end{tabular}
\end{table}

\subsection{Weights and Biases of a Neural Network}
\label{supp:weights-experiment}

We study the confidence intervals for individual weights and biases and how they depend on the tolerance in the linear program \eqref{eq:dantzig-direction} and on approximate optimization. The neural network has two inputs, two hidden units and one output, and the regression function is
\begin{align*}
f_{\theta_0}(x)
&=2\rho(-x_1-x_2-0.5)-1.5\rho(-0.5x_1+1.5x_2-1)+0.5.
\end{align*}
The covariates are independent Gaussian variables with mean zero and variance $4$, and the disturbance is Gaussian with standard deviation $0.4$. The penalty level is $0.4/\sqrt n$, and the damped prox-linear method in Appendix~\ref{sec:prox-linear-attainment} starts from $\theta_0$ plus independent Gaussian perturbations with standard deviation $0.01$. The estimands are the weight on $x_1$ in the first hidden unit, the output weight of this unit and the output bias.

\begin{figure}[t]
\centering
\includegraphics[width=0.6\linewidth]{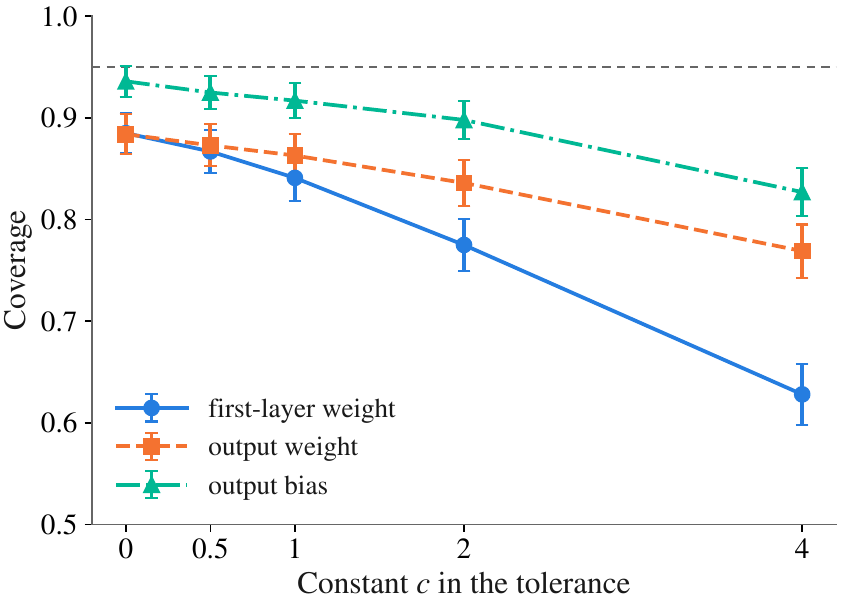}
\caption{Coverage of the confidence intervals for a first-layer weight, an output weight and the output bias at $n=4{,}000$ against the constant $c$ in the tolerance $c\sqrt{\log(p_n)/n}$ of \eqref{eq:dantzig-direction}. Vertical bars extend $1.96$ Monte Carlo standard errors in each direction, and the dashed line indicates the nominal level.}
\label{fig:weight-coverage}
\end{figure}

\paragraph{Coverage and the tolerance of the linear program.}
The tolerance is $c\sqrt{\log(p_n)/n}$ with $c=0$, $0.5$, $1$, $2$ and $4$, and $c=0$ gives $\wh m_t=\wh H^{-1}\wh a_t$. With $c=0$, the coverage for the two weights increases from $0.828$ and $0.835$ at $n=1{,}000$ to $0.885$ and $0.884$ at $n=4{,}000$, and the coverage for the output bias is between $0.932$ and $0.936$ (Table~\ref{tab:weight-coverage}). For the two weights, the $t$-statistic has a standard deviation between $1.24$ and $1.38$, so that the standard errors are too small at these sample sizes. Increasing $c$ from zero to one and to four at $n=4{,}000$ reduces the mean $\ell_1$ norm of $\wh m_t$ over the three estimands from $87.3$ to $78.0$ and $51.6$, but the mean coverage also falls, from $0.902$ to $0.874$ and $0.741$ (Figure~\ref{fig:weight-coverage}).

\begin{table}[t]
\centering
\caption{Confidence intervals for a first-layer weight, an output weight and the output bias with $\wh m_t=\wh H^{-1}\wh a_t$. The $t$-statistic is the estimation error divided by its standard error.}
\label{tab:weight-coverage}
\scalebox{0.8}{
\begin{tabular}{rrrrrrr}
\toprule
& \multicolumn{3}{c}{Coverage} & \multicolumn{3}{c}{Standard deviation of the $t$-statistic} \\
\cmidrule(lr){2-4}\cmidrule(lr){5-7}
$n$ & First-layer weight & Output weight & Output bias & First-layer weight & Output weight & Output bias \\
\midrule
1,000 & 0.828 & 0.835 & 0.932 & 1.37 & 1.38 & 1.02 \\
2,000 & 0.871 & 0.869 & 0.934 & 1.28 & 1.31 & 1.08 \\
4,000 & 0.885 & 0.884 & 0.936 & 1.24 & 1.25 & 1.05 \\
\bottomrule
\end{tabular}
}
\end{table}

\paragraph{Approximate optimization.}
With $n=2{,}000$ and $c=0$, we run the prox-linear method from the same starting value under five stopping rules and compare the debiased estimates with those under the strictest rule, for which the median of the stationarity residual \eqref{eq:algorithm-kkt-residual} is $2.4\times10^{-6}$. When the median residual is $2.4\times10^{-4}$, the median absolute difference between the two estimates is at most $0.05$ standard errors for each of the three estimands, and it reaches $0.22$ standard errors when the median residual is $5.0\times10^{-3}$.

\subsection{Embedded Sparse Linear Model}
\label{supp:embedded-experiment}

We study confidence intervals for a weight of a neural network as the number $k$ of nonzero elements of the parameter grows. In the embedded architecture of Definition~\ref{def:embedded-architecture}, the neural network is $f_\theta(x)=\theta^\top x$, and the weight equals the first coefficient of this linear function. The covariates and the disturbance are independent standard Gaussian variables. The first coefficient is one, the other nonzero coefficients are $\pm0.5$ with alternating signs, and the penalty level is $\lambda_n=\sqrt{2\log p_n/n}$. The debiased estimator uses $e_1$, the solution of \eqref{eq:population-direction}. We compare the Wald interval of Theorem~\ref{thm:bias-aware}(i) with the enlarged interval \eqref{eq:bias-aware-ci}, where $\overline R_n=4k\lambda_n\norm{\wh\Sigma e_1-e_1}_\infty$ and $\wh\Sigma=\Pn\sqb{XX^\top}$. This $\overline R_n$ bounds the remainder of the linearization when the $\ell_1$ error of the penalized estimator is at most $4k\lambda_n$, and it can depend on the data because the proof of Theorem~\ref{thm:bias-aware}(ii) uses only such a bound.

The coverage of the Wald interval is between $0.934$ and $0.955$ for $k\le20$ and falls to $0.758$ at $k=100$ (Table~\ref{tab:embedded}). The enlarged interval contains the weight in every sample, and its mean length at $k=100$ is $58$ times as large.

\begin{table}[!htb]
\centering
\caption{Coverage of the Wald interval and mean lengths of the two intervals in the embedded sparse linear model.}
\label{tab:embedded}
\begin{tabular}{llrrrrrrr}
\toprule
& & \multicolumn{7}{c}{Number $k$ of nonzero coefficients} \\
\cmidrule(lr){3-9}
& & 1 & 2 & 5 & 10 & 20 & 50 & 100 \\
\midrule
Coverage & Wald & 0.942 & 0.939 & 0.955 & 0.945 & 0.934 & 0.890 & 0.758 \\
\midrule
\multirow{2}{*}{Mean length} & Wald & 0.179 & 0.181 & 0.188 & 0.198 & 0.218 & 0.272 & 0.356 \\
 & Enlarged & 0.384 & 0.588 & 1.208 & 2.245 & 4.301 & 10.483 & 20.788 \\
\bottomrule
\end{tabular}
\end{table}

\end{document}